\documentclass[11pt,letterpaper]{article}
\usepackage[twoside, hmarginratio=1:1, vmarginratio=1:1, left=1in,top=1in]{geometry}
\usepackage[T1]{fontenc}
\usepackage{lmodern}
\usepackage{amsmath,amssymb,amsthm,mathtools,mathrsfs,bm}
\usepackage{enumitem,booktabs,microtype}
\usepackage{xcolor}

\usepackage[round]{natbib}

\usepackage[breaklinks=true, hidelinks]{hyperref}
\allowdisplaybreaks[2]
\newcommand{\R}{\mathbb R}
\newcommand{\E}{\mathbb E}
\newcommand{\cE}{\mathcal E}
\newcommand{\cP}{\mathcal P}
\newcommand{\cU}{\mathcal U}
\newcommand{\cJ}{\mathcal J}
\newcommand{\cB}{\mathcal B}
\newcommand{\cT}{\mathcal T}
\newcommand{\cK}{\mathcal K}
\newcommand{\cV}{\mathcal V}
\newcommand{\Ent}{\operatorname{Ent}}
\newcommand{\KL}{\operatorname{KL}}
\newcommand{\Id}{\operatorname{Id}}
\newcommand{\diver}{\operatorname{div}}
\newcommand{\Tr}{\operatorname{tr}}
\newcommand{\esssup}{\operatorname*{ess\,sup}}
\newcommand{\dd}{\mathrm d}
\newcommand{\norm}[1]{\left\lVert #1\right\rVert}
\newcommand{\abs}[1]{\left\lvert #1\right\rvert}
\newcommand{\ip}[2]{\left\langle #1,#2\right\rangle}
\newcommand{\dE}{d_{\cE}}
\newcommand{\Ical}{\mathcal I}
\newcommand{\Gcal}{\mathcal G}
\newcommand{\Hcal}{\mathcal H}
\newcommand{\Tan}{\operatorname{Tan}}

\newcommand{\supp}{\operatorname{supp}}
\newcommand{\ind}{\mathbf 1}
\newcommand{\Dom}{\operatorname{Dom}}
\newcommand{\Slope}{\lvert\partial\cJ_\beta\rvert}
\newcommand{\Law}{\operatorname{Law}}
\newcommand{\Wtwo}{W_2}

\newtheorem{theorem}{Theorem}

\newtheorem{assumption}[theorem]{Assumption}

\newtheorem{corollary}[theorem]{Corollary}

\newtheorem{definition}[theorem]{Definition}

\newtheorem{lemma}[theorem]{Lemma}

\newtheorem{proposition}[theorem]{Proposition}
\newtheorem{remark}[theorem]{Remark}

\theoremstyle{definition}

\numberwithin{equation}{section}
\numberwithin{theorem}{section}

\begin{document}
	
	\title{Conditional optimal transport with mean-variance constraints\footnote{Bingyan Han is partially supported by the National Natural Science Foundation of China (grant 12401621). }}
	
	\author{ Bingyan Han\thanks{Thrust of Financial Technology, The Hong Kong University of Science and Technology (Guangzhou), Email: bingyanhan@hkust-gz.edu.cn.}
	}
	\date{\today}
	\maketitle
	
	\begin{abstract}			
			We develop a constrained conditional Wasserstein gradient flow framework for training infinitely deep and wide residual neural networks, represented by mean-field neural ordinary differential equations. Motivated by parameter normalization in deep learning, we incorporate the mean-variance constraints of Carlen and Gangbo into the conditional optimal transport framework and study the resulting intrinsic geometry. We derive the associated nonlinear Fokker--Planck equation and prove its well-posedness. We establish chain rules, characterize the descending local slope of the free energy, and identify the solutions as constrained Wasserstein gradient flows. Exploiting the strong geodesic convexity of entropy under the moment constraints, we obtain a global Polyak--{\L}ojasiewicz inequality and prove exponential convergence to the unique minimizer of the free energy under a quantitative condition. Finally, we verify our assumptions for three neural network architectures, including softmax attention with a bounded value matrix.
		\\[2ex] 
		\\[2ex]
	\end{abstract}

\setcounter{tocdepth}{1}
\tableofcontents
\section{Introduction}

Understanding the training dynamics of deep neural networks is a challenging problem, since the empirical risk is typically a nonconvex function of a large number of parameters. For wide neural networks, a useful approach is to represent the parameters of a layer by a probability measure on the parameter space. This mean-field representation provides a connection between the training dynamics of neural networks and Wasserstein gradient flows, as studied for shallow networks in \citet{ChizatBach2018,MeiMontanariNguyen2018}. Another useful perspective comes from residual neural networks (ResNets), introduced by \citet{HeZhangRenSun2016}, in which each layer adds a learnable residual to the output of the preceding layer. With a suitable rescaling of the residuals, the forward propagation of a ResNet can be interpreted as an Euler discretization of an ordinary differential equation (ODE), leading to the neural ODE model of \citet{ChenRubanovaBettencourtDuvenaud2018}. Combining the mean-field representation of wide layers with the continuous-depth formulation of ResNets leads to neural ODEs parameterized by a family of probability measures \citep{LuEtAl2020,DingChenLiWright2022,BPV}.  \citet{BarboniEtAl2026} study infinitely deep and wide Transformers through conditional Wasserstein gradient flows. Besides, \citet{ConfortiKazeykinaRen2023} establish convergence properties of mean-field Langevin systems, with applications to deep neural network training. \citet{KazeykinaEtAl2024} obtain convergence results for underdamped mean-field Langevin dynamics motivated by overparameterized optimization. \citet{ClaisseEtAl2026} study mean-field optimization regularized by Fisher information.

\subsection{Mean-field neural ODEs}

Let $E$ be a finite-dimensional Euclidean state space. Denote the depth index space as $I=[0,1]$, and the neural network parameter space is $\Theta = \R^p$ with $p \ge 1$. We consider a common residual vector field
\[
F:I\times E\times\Theta\longrightarrow E.
\]
All training samples are propagated by this field. For $j=1,\ldots,n$, let $z_0^j\in E$ be the $j$-th data sample.

To motivate our formulation, consider a ResNet with $L$ residual layers and $M$ parameterized features in each layer. Let $s_\ell=\ell/L$, $\ell=0,\ldots,L$, be the depth nodes, and let $\theta_{\ell,k}\in\Theta$, $k=1,\ldots,M$, be the parameters of the features in layer $\ell$, where $\ell=0,\ldots,L-1$. The parameter distribution in each layer can be represented by the empirical measure
\[
\rho_s^{L,M}=\frac1M\sum_{k=1}^M\delta_{\theta_{\ell,k}},\qquad s\in[s_\ell,s_{\ell+1}),
\]
where $\delta_{\theta_{\ell,k}}$ is the Dirac measure at $\theta_{\ell,k}$. Depending on the architecture, each feature may represent a neuron, a convolutional component, or an attention head; see \citet[Section~1.1]{BPV}. With the residual increments scaled by $1/L$, the forward propagation of the $j$-th training sample starting at $Z_0^{j,L,M}=z_0^j$ is given by
\begin{equation}\label{eq:finiteNN}
	Z_{s_{\ell+1}}^{j,L,M}
	=Z_{s_\ell}^{j,L,M}+\frac{1}{LM}\sum_{k=1}^M F_{s_\ell}(Z_{s_\ell}^{j,L,M},\theta_{\ell,k}) = Z_{s_\ell}^{j,L,M}+\frac1L\int_\Theta F_{s_\ell}(Z_{s_\ell}^{j,L,M},\theta)\rho_{s_\ell}^{L,M}(\dd\theta).
\end{equation}
Under suitable assumptions, the empirical measures may converge to probability distributions $\rho_s$ as $M\to\infty$. Similarly, as $L\to\infty$, the rescaled residual increments formally approximate the derivative of the state with respect to depth. These observations motivate the mean-field neural ODE formulation.

For rigorous studies of depth limits and joint depth-width limits in specific ResNet models, we refer to \citet{ThorpeVanGennip2023,DingChenLiWright2022}. It should be noted that the limiting dynamics depend on the scaling of the residual increments, the initialization and dependence structure of the parameters across layers, and potentially the relative growth rates of depth and width. In particular, alternative scaling regimes may lead to different neural ODEs or even neural stochastic differential equations (SDEs); see \citet{PeluchettiFavaro2020,CohenContRossierXu2021,MarionFermanianBiauVert2025}. The interplay between depth and width in joint limiting regimes has also been investigated by \citet{LiNicaRoy2021}. More recently, \citet{Chizat2025HiddenWidth} has established quantitative convergence estimates for mean-field neural ODE limits and identified different feature-learning regimes depending on the residual scaling. 

In this work, we follow \citet{BPV} to consider a deterministic forward ODE and represent the family of parameter distributions across depths by a Borel probability measure $\rho$ on $I\times\Theta$. Consider the space for $\rho$ as
\[
\cP_2^{\rm Leb}(I\times\Theta)
:=\left\{\rho\in\cP_2(I\times\Theta):
(\pi_1)_\#\rho=\mathrm{Leb}|_I\right\},
\]
where $\pi_1:I\times\Theta\to I$ is the projection onto the first coordinate, $\mathrm{Leb}|_I$ is the Lebesgue measure restricted to $I$, and $\cP_2(I\times\Theta)$ denotes the set of Borel probability measures on $I\times\Theta$ with finite second moment. By the disintegration theorem, every $\rho\in\cP_2^{\rm Leb}(I\times\Theta)$ admits the representation
\[
\rho(\dd s,\dd\theta)=\rho_s(\dd\theta)\dd s,
\]
where $(\rho_s)_{s\in I}$ is a Borel family of probability measures on $\Theta$, uniquely determined up to a Lebesgue-null set of depths. Then we define the forward state by
\begin{equation}\label{eq:controlled-ode}
	\dot Z_s^{j,\rho}=\int_\Theta F_s(Z_s^{j,\rho},\theta)\rho_s(\dd\theta),
	\qquad Z_0^{j,\rho}=z_0^j.
\end{equation}
The integral form is given by
\begin{equation}\label{eq:forward-integral-coupling}
	Z_s^{j,\rho}=z_0^j+\int_0^s\int_\Theta F_r(Z_r^{j,\rho},\theta)\rho_r(\dd\theta)\dd r.
\end{equation}
Here, the state $Z_s^{j,\rho}$ depends on the parameter laws at the preceding depths.

Training the neural ODE \eqref{eq:forward-integral-coupling} amounts to choosing the conditional parameter law to minimize the average terminal loss. Let $\ell_j : E \to \R$ be the loss function associated with the $j$-th data sample. The risk objective is
\begin{equation}\label{eq:controlled-risk}
	\cU(\rho)=\frac1n\sum_{j=1}^n\ell_j(Z_1^{j,\rho}).
\end{equation}
In this paper, we always use the variable $s \in I$ to denote the depth, while the variable $t\in(0,T)$ denotes training time.

Besides the risk functional, we introduce entropy regularization and consider the objective
	\begin{equation}
	\cJ_\beta(\rho):=\cU(\rho)+\beta\Hcal(\rho), \qquad \Hcal(\rho):=\int_I\Ent(\rho_s)\dd s, \qquad \beta>0,
	\end{equation}
	where the entropy $\Ent(\mu)$ is defined as
	\[
	\Ent(\mu) := \begin{cases}
		\int f\log f\dd\theta,&\mu=f\dd\theta,\\
		+\infty,&\mu\not\ll\dd\theta.
	\end{cases}
	\]
	It is well defined in $(-\infty,+\infty]$ on $\cP_2(\Theta)$.
	
	From a training perspective, entropy regularization introduces diffusion into the parameter dynamics, encouraging exploration of the parameter space. Moreover, from a mathematical perspective, entropy becomes strongly geodesically convex under the Carlen--Gangbo constraints introduced below.

\subsection{Moment constraints}

Controlling the moments of neural network parameters is an important ingredient in efficient training. Weight normalization \citep{SalimansKingma2016} separates the magnitude of weights from their direction, while weight standardization \citep{QiaoEtAl2019} centers and rescales weights to control their first and second moments. In networks with scale-invariant parameterizations, weight decay also regulates the effective learning rate through its control of the weight norm \citep{LiLyuArora2020,KossonMessmerJaggi2024}. Recent studies advocate replacing such indirect control with explicit parameter constraints, including constrained parameter regularization \citep{FrankeEtAl2024}, spherical normalization \citep{LoshchilovEtAl2025,FrankeEtAl2025}, and variance control \citep{OwenEtAl2025}. More recently, \citet{WenEtAl2026} demonstrate that fixing the Frobenius norms of weight matrices and controlling their update norms can improve training efficiency and learning rate transfer across network depths and widths. Motivated by these developments, we prescribe the mean and variance of the conditional parameter law at each depth:
\begin{equation}\label{eq:moment}
\int_\Theta\theta\rho_s(\dd\theta)=m_s, \qquad \frac1p\int_\Theta|\theta-m_s|^2\rho_s(\dd\theta)=e_s.
\end{equation}

Notably, the mean-variance constraint \eqref{eq:moment} has also been studied by \citet{CG} based on different motivations. It turns out that these constraints are particularly tractable. They admit explicit formulas for the intrinsic distance, geodesics, and tangent projections. Moreover, entropy becomes uniformly geodesically convex on the constraint manifold.  It provides a new motivation for efficient training with moment constraints.

In general, imposing constraints on probability measures introduces substantial difficulties into the theory of Wasserstein gradient flows. Constrained subsets are generally not geodesically convex in the ambient Wasserstein space, and the existence and characterization of intrinsic geodesics, tangent projections, and geodesic convexity of functionals are nontrivial. Only a few works are available. \cite{ConfortiLackerPal2025} consider the projected Langevin dynamics under marginal constraints. More recently, \cite{ChaintronLacker2025} develop general criteria for geodesic existence and convexity in Wasserstein submanifolds.

\subsection{Our contributions}

We develop a constrained conditional Wasserstein gradient flow framework for training mean-field neural ODEs. We incorporate the mean-variance constraints of \citet{CG} into the conditional optimal transport framework of \citet{BPV}, and develop the corresponding intrinsic geometry and tangent space characterization. We establish the well-posedness of the associated nonlinear Fokker--Planck equation and characterize its solutions as constrained Wasserstein gradient flows. In particular, we obtain a representation of the descending local slope of the free energy and derive an explicit geodesic semiconvexity constant for the risk functional. These results yield a global Polyak--{\L}ojasiewicz inequality and exponential convergence to the unique minimizer under an explicit condition \eqref{eq:lambda-positive} relating the entropy coefficient, the prescribed variances, and the nonconvexity of the risk. Unlike \citet{BPV}, our convergence result does not require the initial risk to be sufficiently small. Finally, we verify our assumptions for three neural network architectures including softmax attention with a bounded value matrix.

The rest of the paper is organized as follows. Section~\ref{sec:setting} develops the geometry of the constrained parameter space. Section~\ref{sec:forwardbackward} studies the regularity and linear functional derivative of the risk. Section~\ref{sec:projdrfit} constructs the projected drift and establishes its regularity properties. Section~\ref{sec:conditional-FP} establishes the well-posedness of the nonlinear Fokker--Planck equation through its probabilistic representation. Section~\ref{sec:flowdynamics} derives the chain rules for the risk and entropy and establishes the free-energy dissipation identity. Section~\ref{sec:convergence} characterizes the local slope of the free energy and establishes exponential convergence. Section~\ref{sec:NNs} presents three neural network examples satisfying our assumptions. All proofs are provided in the appendices.

\section{Geometry of the constrained parameter space}\label{sec:setting}
\subsection{Conditional optimal transport}

During training, the parameters of each layer evolve, whereas their depth coordinate remains fixed. It is therefore natural to compare parameter distributions at the same depth rather than transport parameters between different layers, which motivates the conditional optimal transport metric of \citet{BPV}.

First, recall the Wasserstein-2 distance between $\mu,\nu\in\cP_2(\Theta)$ given by
\begin{equation*}
	W_2^2(\mu,\nu)=\inf_{\pi\in\Pi(\mu,\nu)}\int\abs{\theta-\vartheta}^2\dd\pi,
\end{equation*}
where $\Pi(\mu,\nu)$ denotes the set of couplings of $\mu$ and $\nu$. We denote by $\Pi_o(\mu,\nu)$ the set of optimal couplings attaining the above infimum.

The conditional optimal transport (COT) distance \citep{BPV} between $\rho,\nu\in\cP_2^{\rm Leb}(I\times\Theta)$ is given by
\begin{equation}\label{eq:COT-distance}
	d(\rho,\nu)^2=\int_I W_2(\rho_s,\nu_s)^2\dd s.
\end{equation}
The COT distance can thus be viewed as a layerwise sum of the Wasserstein-2 distances between the conditional parameter laws. Unlike the ordinary Wasserstein distance on $I\times\Theta$, it only allows transport within each layer. This geometry is consistent with the evolution of parameters during training and serves as the ambient metric structure for our constrained optimization problem. We refer readers to \cite{BPV} for more properties of the COT distance.

\subsection{Carlen--Gangbo constraint manifold}

We first consider the geometry of the moment constraints at a fixed layer $s$. Given a prescribed mean $m_s$ and a prescribed centered second moment $R_s^2=pe_s$, define the constraint set
\begin{equation}
	\cE_s
	:=\left\{\mu\in\cP_2(\Theta):\ \int\theta\dd\mu=m_s,\quad
	\int\abs{\theta-m_s}^2\dd\mu=R_s^2\right\}.
\end{equation}
Following the terminology of \citet{CG} and \citet{ChaintronLacker2025}, we refer to $\cE_s$ as the Carlen--Gangbo constraint manifold, without presupposing a differentiable manifold structure. Our analysis relies only on its metric geometry and the associated tangent structure in the Wasserstein sense.

While the mean constraint is preserved along ordinary Wasserstein geodesics, the centered second moment generally decreases at intermediate points. Consequently, the ordinary Wasserstein geodesic joining two elements of $\cE_s$ need not remain in $\cE_s$. This motivates the use of the intrinsic distance on the constraint manifold. Let $d_s (\mu_s, \nu_s)$ denote the distance between any two probability measures $\mu_s$ and $\nu_s$ of $\cE_s$ in the metric induced on $\cE_s$ by the Wasserstein-2 metric. Its explicit formula is
\begin{equation}\label{eq:fiber-distance}
	d_s(\mu_s, \nu_s) = 2R_s\arcsin\left(\frac{W_2(\mu_s, \nu_s)}{2R_s}\right).
\end{equation}
Originally, \citet[Theorem 3.5]{CG} proved \eqref{eq:fiber-distance} for probability densities. It remains valid for arbitrary measures in $\cE_s$, including singular measures; see \citet[Remarks~4.2--4.3]{TakatsuYokota2012} and \citet[Theorem~4.1]{ChaintronLacker2025}. This formula reflects the spherical geometry induced by the fixed centered second moment and provides an explicit relation between the ambient and intrinsic distances.

Another important consequence is that entropy, which is merely displacement convex in the unconstrained Wasserstein space, becomes geodesically $1/e_s$-convex with respect to $d_s$; see \citet[Theorems~3.5--3.6]{CG} and \citet[Theorem~4.1]{ChaintronLacker2025}. This stronger convexity property plays a central role in our subsequent convergence analysis.

We impose the mean and variance constraints separately at each layer, allowing the prescribed moments to vary with depth. Consider Borel functions $m_s\in\Theta$ and $e_s>0$ satisfying
\begin{equation}\label{eq:profile-bounds}
	|m_s|\leq\norm m_{L^\infty}<\infty,
	\qquad 0<e_{\min}\le e_s\le e_{\max}<\infty.
\end{equation}
By modifying prescribed moments on a Lebesgue-null set if needed, we have \eqref{eq:profile-bounds} for every $s\in I$. The uniform upper bounds provide control of the second moments of the parameter laws across all layers, while the strictly positive lower bound on $e_s$ prevents the constraint geometry from degenerating.

Denote $R_s=\sqrt{pe_s}$, $R_{\min}=\sqrt{pe_{\min}}$, and $R_{\max}=\sqrt{pe_{\max}}$. The conditional constraint set is
\begin{equation}\label{eq:constraint-space}
	\cE=\cE_{m,e}^{\rm COT}
	:=\left\{\rho\in\cP_2^{\rm Leb}(I\times\Theta):\ \int\theta\dd\rho_s=m_s,\quad
	\int\abs{\theta-m_s}^2\dd\rho_s=R_s^2
	\text{ for a.e. }s\in I\right\}.
\end{equation}
The moment constraints are imposed independently at each depth, consistently with the layerwise structure of the COT distance. The exceptional Lebesgue-null set of depths may depend on $\rho$.

Another way to control the moments is to include the quadratic regularization in the objective; see \citet{BayraktarHanZhang2026} for example. The quadratic penalty acts as weight decay and introduces a linear confinement drift into the training dynamics. In contrast to such soft constraints, we consider hard constraints in \eqref{eq:constraint-space}. This allows us to control the moments exactly throughout training and exploit the intrinsic geometry of the constraint set.

To incorporate the moment constraints into the COT geometry, we replace the fiberwise Wasserstein distance in \eqref{eq:COT-distance} by the intrinsic distance \eqref{eq:fiber-distance}, and introduce the metric on $\cE$ as below.
\begin{definition}
	The metric on the constrained set $\cE$ is defined as	\begin{equation}\label{eq:intrinsic-dist}
		\dE(\rho,\nu)^2 := \int_I d_s(\rho_s,\nu_s)^2\dd s.
	\end{equation}
\end{definition}

\begin{proposition}\label{prop:geometry}
	The $\dE$ defined by \eqref{eq:intrinsic-dist}
	is a metric on $\cE$. Moreover,
	\begin{equation}\label{eq:metric-comparison}
		d(\rho,\nu)
		\le \dE(\rho,\nu)
		\le \frac{\pi}{2}d(\rho,\nu),
		\qquad \rho,\nu\in\cE,
	\end{equation}
	and $(\cE,\dE)$ is complete.
\end{proposition}

In Proposition \ref{prop:geometry}, the metric comparison follows from the elementary bounds on the arcsine function. Completeness follows from the completeness of the ambient COT space and the preservation of the moment constraints under fiberwise $W_2$ convergence. Later, we use the completeness to establish the existence of a minimizer.

\paragraph{Spherical interpolation.}
Next, we construct constant-speed geodesics in $(\cE, \dE)$. Fix $\rho^0,\rho^1\in\cE$. Choose Borel versions of their fibers
and a Borel family of optimal quadratic couplings
\begin{equation}\label{eq:borel-optimal-fiber-plans}
	\pi_s\in\Pi_o(\rho_s^0,\rho_s^1),
	\qquad s\in I.
\end{equation}
Such a Borel choice exists by the proof of \citet[Proposition~2.2]{BPV}. Using the independent coupling, we can show that $W_2(\rho_s^0,\rho_s^1)^2 \leq 2R_s^2$  for a.e. $s$. Define the angle
\begin{equation}\label{eq:conditional-geodesic-angle}
	\alpha_s
	:=
	2\arcsin\left(\frac{W_2(\rho_s^0,\rho_s^1)}{2R_s}\right)
	\qquad\text{for a.e. }s,
\end{equation}
and set $\alpha_s:=0$ on the remaining null set. Then, $0 \le \alpha_s \le \frac{\pi}{2}$.

For $r\in[0,1]$ and $\alpha\in[0,\pi/2]$, define the coefficient functions
\[
a_r(\alpha)
:=
\begin{cases}
	\dfrac{\sin((1-r)\alpha)}{\sin\alpha},
	&\alpha>0,\\[2mm]
	1-r,&\alpha=0,
\end{cases}
\qquad
b_r(\alpha)
:=
\begin{cases}
	\dfrac{\sin(r\alpha)}{\sin\alpha},
	&\alpha>0,\\[2mm]
	r,&\alpha=0.
\end{cases}
\]
The transport map is given by
\begin{equation}\label{eq:conditional-spherical-map}
	X_{r,s}(\theta,\vartheta)
	:=
	m_s
	+a_r(\alpha_s)(\theta-m_s)
	+b_r(\alpha_s)(\vartheta-m_s).
\end{equation}
Consider the push-forward measure
\begin{equation}\label{eq:conditional-spherical-geodesic}
	\rho_s^r:=(X_{r,s})_\#\pi_s.
\end{equation}

Proposition \ref{prop:spherical-geodesic} shows that $\rho^r$ is a constant-speed geodesic in $(\cE,\dE)$. An acceleration formula is also obtained in \eqref{eq:spherical-acceleration}. We will refer to $\rho^r$ as a {\it spherical conditional geodesic}. The proof views the centered endpoints as vectors on a sphere in $L^2(\pi_s)$ and uses the triangle inequality for $d_s$ to establish that the interpolated laws form a geodesic. The velocity and acceleration estimates, in particular \eqref{eq:conditional-geodesic-speed-L2} and \eqref{eq:spherical-acceleration-L1}, will be used to establish the geodesic semiconvexity of the risk functional.

\begin{proposition}\label{prop:spherical-geodesic}
	Let $\rho^0,\rho^1\in\cE$, and let $\rho^r$ be defined by \eqref{eq:borel-optimal-fiber-plans}--\eqref{eq:conditional-spherical-geodesic}. Then $(r,s)\mapsto\rho_s^r$ is a Borel probability kernel, $\rho^r\in\cE$ for every $r\in[0,1]$, and
	\begin{equation}\label{eq:conditional-constant-speed}
		\dE(\rho^r,\rho^u) = |r-u|\,\dE(\rho^0,\rho^1), \qquad r,u\in[0,1].
	\end{equation}
	Hence $r\mapsto\rho^r$ is a constant-speed geodesic in $(\cE, \dE)$.
	
	Let $\bar\gamma(\dd s,\dd\theta,\dd\vartheta) := \dd s\,\pi_s(\dd\theta,\dd\vartheta)$. Then, $\bar\gamma$-a.e.,
	\begin{align}
		\partial_rX_{r,s}(\theta,\vartheta) &=
		\frac{\alpha_s}{\sin\alpha_s}
		\left[ -\cos((1-r)\alpha_s)(\theta-m_s) +\cos(r\alpha_s)(\vartheta-m_s) \right], \label{eq:spherical-velocity}\\
		\partial_{rr}X_{r,s}(\theta,\vartheta)
		&= - \alpha_s^2 \bigl(X_{r,s}(\theta,\vartheta)-m_s\bigr), \label{eq:spherical-acceleration}
	\end{align}
	with the interpretation $0/\sin(0) = 1$ at $\alpha_s=0$. Moreover, for a.e. $s$,
	\begin{equation}
		\int_{\Theta\times\Theta} |\partial_rX_{r,s}(\theta,\vartheta)|^2 \dd\pi_s = R_s^2\alpha_s^2 = d_s(\rho_s^0,\rho_s^1)^2,
		\label{eq:fiber-geodesic-speed}
	\end{equation}
	and
	\begin{align}
		\norm{\partial_rX_r}_{L^2(\bar\gamma)}
		&=
		\dE(\rho^0,\rho^1),
		\label{eq:conditional-geodesic-speed-L2}\\
		\norm{X_r-X_u}_{L^2(\bar\gamma)}
		&\le
		|r-u|\,\dE(\rho^0,\rho^1),
		\label{eq:spherical-map-increment}\\
		\int
		|\partial_{rr}X_{r,s}(\theta,\vartheta)|
		\dd\bar\gamma
		&\le
		\frac{\dE(\rho^0,\rho^1)^2}{R_{\min}}.
		\label{eq:spherical-acceleration-L1}
	\end{align}
\end{proposition}

\subsection{Absolutely continuous constrained COT curves}

We want to derive a counterpart result like \citet[Proposition 2.4]{BPV}, on the relation between absolutely continuous (AC) curves and continuity equation when the Carlen--Gangbo constraints are imposed. 

\begin{definition}\label{def:tangent}
	For $\rho\in\cP_2^{\rm Leb}(I\times\Theta)$, the ambient conditional Wasserstein tangent space is
	\begin{equation}\label{eq:ambient-tangent}
		\cT_\rho:=\overline{\left\{\sum_{j=1}^N\eta_j(s)\nabla \varphi_j(\theta): N\in\mathbb N,
			\eta_j\in L^\infty(I),\ \varphi_j\in C_c^\infty(\Theta)\right\}}
		^{\,L^2(\rho)}.
	\end{equation}
	For $\rho\in\cE$, the moment-tangent subspace is
	\begin{equation}\label{eq:moment-tangent}
		\cK_\rho:=\left\{w\in L^2(\rho):
		\int w_s(\theta) \rho_s(\dd \theta) = 0,\quad
		\int(\theta-m_s)\cdot w_s(\theta) \rho_s(\dd \theta) = 0
		\text{ for a.e. }s\right\}.
	\end{equation}
\end{definition}
The space $\cT_\rho$ describes the ambient gradient directions, whereas the two conditions defining $\cK_\rho$ express the vanishing first-order variations of the prescribed mean and variance. Their intersection will be used to characterize the minimal velocity of constrained curves.

\begin{remark}\label{rem:tangent}
	For $\rho\in\cP_2^{\rm Leb}(I\times\Theta)$, the tangent space
	$\cT_\rho$ has the equivalent formulations
	\begin{equation}\label{eq:tangent-definitions-equal}
		\cT_\rho
		=
		\overline{
			\{\nabla_\theta\Phi:
			\Phi\in C_c^\infty(I\times\Theta)\}
		}^{L^2(\rho)}
		=
		\overline{
			\{\nabla_\theta\Phi:
			\Phi\in C_c^\infty((0,1)\times\Theta)\}
		}^{L^2(\rho)}.
	\end{equation}
	Here, $C_c^\infty(I\times\Theta)$ denotes functions that are smooth in
	$(s,\theta)$ up to the depth boundary $s=0,1$, with compact support
	relative to $I\times\Theta$. The proof follows from a standard density argument using product functions.
\end{remark}

Lemma \ref{lem:fiber-tangent} describes the relation between the conditional and fiberwise tangent spaces. The proof uses density and an orthogonality argument. Importantly, the countable generating family in \eqref{eq:countable-tangent-core} is independent of $\rho$. This allows us to choose a common full-measure set on which the identities against all these test fields hold, as needed in the subsequent minimal-velocity and chain rule arguments.

\begin{lemma}\label{lem:fiber-tangent}
	A field $w\in L^2(\rho)$ belongs to $\cT_\rho$ if and only if
	\[
	w_s\in
	\overline{\{\nabla\phi:\phi\in C_c^\infty(\Theta)\}}
	^{L^2(\rho_s)}
	\qquad\text{for a.e. }s.
	\]
	Moreover, one may choose once and for all a countable family $\{\phi_k\}_{k\ge1}\subset C_c^\infty(\Theta)$ which dense in \(C_c^\infty(\Theta)\) with respect to the $C^1$ norm \(\|\varphi\|_\infty+\|\nabla\varphi\|_\infty\), and let $\mathscr A$ be the countable family of intervals in $I$ with rational endpoints. Then, for every $\rho\in\cP_2^{\rm Leb}(I\times\Theta)$,
	\begin{equation}\label{eq:countable-tangent-core}
		\cT_\rho
		=
		\overline{
			\operatorname{span}
			\left\{
			\mathbf 1_A(s)\nabla\phi_k(\theta):
			A \in\mathscr A,\ k\in\mathbb N
			\right\}
		}^{L^2(\rho)}.
	\end{equation}
\end{lemma}

When the moment constraints are not imposed, \citet[Proposition 2.4]{BPV} characterizes the differential structure of the metric space $(\cP_2^{\rm Leb}(I\times\Theta), d)$.	We first recall the definition of weak solutions.

\begin{definition}\label{def:distributional-continuity}
	Consider the training time horizon $(0, T)$ for some $T>0$. Let $t \in (0, T)\mapsto\rho_t\in\cP_2^{\rm Leb}(I\times\Theta)$ be Borel for the narrow topology. Consider a Borel field $v: (0, T) \times I\times\Theta\longrightarrow v_t(s, \theta) \in \mathbb{R}^p$, with
	\begin{equation}\label{eq:L1-velocity}
		\int_0^T \int_{I\times\Theta}
		|v_t(s,\theta)|\,\rho_t(ds,d\theta)\,dt<\infty.
	\end{equation}
	We say that
	\begin{equation}\label{eq:conditional-continuity}
		\partial_t\rho_t + \operatorname{div}_{(s,\theta)} \bigl((0,v_t)\rho_t\bigr)=0
	\end{equation}
	holds weakly if
	\begin{equation}\label{eq:conditional-continuity-general}
	\int_0^T \int_{I\times\Theta}
	\eta(s)\left[
	\partial_t\varphi(t,\theta)
	+\nabla_\theta\varphi(t,\theta)\cdot v_t(s,\theta)
	\right]
	\,\rho_t(ds,d\theta)\,dt=0
	\end{equation}
	for every $\eta\in L^\infty(I)$ and	$\varphi\in C_c^1((0, T)\times\Theta)$.
\end{definition}

The zero depth component of the velocity in \eqref{eq:conditional-continuity} reflects that training does not move parameters across layers. The product tests in \eqref{eq:conditional-continuity-general} allow us to localize the continuity equation in depth.

\begin{remark}\label{rem:weaksol}
	Under \eqref{eq:L1-velocity}, equation \eqref{eq:conditional-continuity-general} is equivalent to
	\begin{equation}\label{eq:ac-joint-weak-form}
		\int_0^T \int_{I\times\Theta} \bigl(\partial_t\Psi(t,s,\theta)
		+\nabla_\theta\Psi(t,s,\theta)\cdot v_t(s, \theta)\bigr)
		\, \rho_t(\dd s, \dd \theta)\,\dd t=0
	\end{equation}
	for every joint test $\Psi\in C_c^1((0, T)\times I\times\Theta)$. Here, $C_c^1$ is understood in the usual sense of $C^1$ regularity up to the boundary in the depth variable, with compact support relative to $(0,T)\times[0,1]\times\Theta$. This is the test class used in \citet[Proposition~2.4]{BPV}.
\end{remark}

We recall the following results from Proposition~2.4 in \cite{BPV}:
\begin{enumerate}[label=(\alph*)]
	\item If $(\rho_t)_{t \in (0, T)}$ is \(d\)-absolutely continuous, then there exists
	a unique Borel velocity field $v : (t, s, \theta) \in (0, T) \times I \times \Theta \mapsto v_t(s, \theta)$ such that for a.e. $t \in (0, T)$:
	 \begin{equation*}
	 	v_t \in L^2(\rho_t), \quad \norm{v_t}_{L^2(\rho_t)} \leq \abs{\dot\rho_t}_d,
	 \end{equation*}
	and $\rho$ is a weak solution of the continuity equation
	\eqref{eq:conditional-continuity}. Moreover, Step 1 of Proposition~2.4 in \cite{BPV} has actually proved that $v_t \in \cT_{\rho_t}$ for a.e. $t$. 
		
	\item Conversely, if $(\rho_t)_{t \in (0, T)}$ is a narrowly continuous curve satisfying the continuity equation \eqref{eq:conditional-continuity} for some Borel field \(v\) with
	\begin{equation*}
	t\longmapsto\norm{v_t}_{L^2(\rho_t)}
	\in L^1(0, T),
	\end{equation*} 
	then \(\rho\) is $d$-absolutely continuous and $\abs{\dot\rho_t}_d \le \norm{v_t}_{L^2(\rho_t)}$ for a.e. $t$.
\end{enumerate}

Since we usually work fiberwise, the following corollary on fiberwise AC representatives is useful. The fiberwise assertions follow from the proof of \citet[Proposition~2.4]{BPV}. Joint Borel measurability is obtained from measurability in depth and continuity in time. The common full-measure set $I_0$, independent of time, is important for handling the moment constraints and applying the fiberwise chain rules.
\begin{corollary}\label{cor:fiberwise-AC}
	Let $(\rho_t)_{t\in(0,T)}
	\subset\cP_2^{\rm Leb}(I\times\Theta)$ be narrowly continuous and solve
	\eqref{eq:conditional-continuity} in the sense of
	Definition~\ref{def:distributional-continuity} with a Borel field $v$
	satisfying
	\[
	\int_0^T\norm{v_t}_{L^2(\rho_t)}\dd t<\infty.
	\]
	Then there is a jointly Borel probability kernel $	(t,s)\longmapsto\rho_{t,s}\in\cP_2(\Theta)$
	such that
	\[
	\rho_t(\dd s,\dd\theta)
	=\dd s\,\rho_{t,s}(\dd\theta)
	\qquad\text{for every }t\in(0,T).
	\]
	Moreover, there is a Borel set $I_0\subset I$ of full Lebesgue measure
	such that, for every $s\in I_0$,
	$t\mapsto\rho_{t,s}$ is $W_2$-absolutely continuous, and it solves
	\[
	\partial_t\rho_{t,s}
	+\diver_\theta(\rho_{t,s}v_{t,s})=0,
	\]
	in the weak sense, where $v_{t,s}(\theta):=v_t(s,\theta)$. Moreover,
	\[
	\abs{\dot\rho_{t,s}}_{W_2}
	\le
	\norm{v_{t,s}}_{L^2(\rho_{t,s})}
	\qquad\text{for a.e. }t\in(0,T),
	\]
	where the exceptional null set in $t$ may depend on $s$. For every \(s\in I_0\), $\int_0^T \|v_{t,s}\|_{L^2(\rho_{t,s})}\,dt<\infty$.
\end{corollary}

We have the following counterpart result when the moment constraints are imposed. Note that the condition $v_t \in \cT_{\rho_t}$ does not necessarily hold in part (ii), which means minimal velocity is not imposed here. In the proof, we first use fiberwise continuity and a countable dense set of times to obtain the constraints simultaneously in time, and then test the equation against truncated linear and quadratic functions. For part (ii), the local agreement of the intrinsic and ambient fiberwise metric derivatives, which follows from \eqref{eq:fiber-distance}, yields the sharper estimate \eqref{eq:intrinsic-upper} without the factor $\pi/2$ in \eqref{eq:metric-comparison}.
\begin{proposition}\label{prop:AC-COT}
	Let $(0, T)$ with $T > 0$ be the training time horizon. Consider a curve $(\rho_t)_{t \in (0, T)} \subset \cE$.
	\begin{enumerate}[label=(\roman*)]
		\item If \(\rho\) is absolutely continuous for
		\(d_{\cE}\), then it is absolutely continuous for
		\(d\). There exists a unique Borel velocity field $v : (t, s, \theta) \in (0, T) \times I \times \Theta \mapsto v_t(s, \theta)$ such that for a.e. $t \in (0, T)$:
		\begin{equation}\label{eq:minimal-velocity-action}
			v_t \in L^2(\rho_t), \quad \norm{v_t}_{L^2(\rho_t)} \leq \abs{\dot\rho_t}_d \leq \abs{\dot\rho_t}_{d_{\cE}}.
		\end{equation}
		 Moreover, $v_t \in \cT_{\rho_t}\cap\cK_{\rho_t}$ for a.e. $t$, and $\rho$ is a weak solution of the continuity equation \eqref{eq:conditional-continuity}.
		
		\item Conversely, if $(\rho_t)_{t \in (0, T)}$ is a narrowly continuous curve satisfying the continuity equation \eqref{eq:conditional-continuity} for some Borel field $v$ with
		\begin{equation}\label{eq:finite-action}
			\int_0^T \int_{I \times \Theta}
			\abs{v_t(s, \theta)}^2
			\rho_t(\dd s, \dd\theta) \dd t<\infty.
		\end{equation}
		Then the tangent condition $v_t\in\cK_{\rho_t}$  holds for a.e. $t$. The curve satisfies $\rho \in AC^2((0,T);(\cE,\dE))$ and
		\begin{equation}\label{eq:intrinsic-upper}
			\abs{\dot\rho_t}_{d_{\cE}}
			\le \norm{v_t}_{L^2(\rho_t)}
			\qquad\text{for a.e. }t.
		\end{equation}
	\end{enumerate}
\end{proposition}

\section{The linear functional derivative of the risk}\label{sec:forwardbackward}

To construct the constrained gradient flow of the risk functional \eqref{eq:controlled-risk} and use results in Section \ref{sec:setting}, we need to identify the linear functional derivative and quantify its dependence on the conditional parameter law.

Our analysis relies on the adjoint sensitivity method from optimal control theory, which can be viewed as the continuous-depth counterpart of backpropagation in neural networks; see \citet[Section~3.1]{BPV}. While the forward equation \eqref{eq:controlled-ode} describes the propagation of the input through the network, the adjoint equation in Definition \ref{def:adjoint} propagates the sensitivity of the terminal loss backward across depths. More precisely, the adjoint variable $P_s^{j,\rho}$ measures the first-order variation of the terminal loss $\ell_j(Z_1^{j,\rho})$ with respect to a perturbation of the state $Z_s^{j,\rho}$ at depth $s$, with the parameter law $\rho$ fixed. The adjoint formulation allows us to compute the derivative of the risk with respect to the parameter law.

\begin{definition}\label{def:adjoint}
	The adjoint equation associated with sample $j$ is given by
	\begin{equation}\label{eq:controlled_adjoint}
		-\dot P_s^{j,\rho}
		=\left(\int_\Theta D_zF_s(Z_s^{j,\rho},\theta)
		\rho_s(\dd\theta)\right)^\top P_s^{j,\rho},
		\qquad
		P_1^{j,\rho}=\nabla\ell_j(Z_1^{j,\rho}).
	\end{equation}
	Its integral form is
	\begin{equation}\label{eq:adjoint-integral-coupling}
		P_s^{j,\rho}=\nabla\ell_j(Z_1^{j,\rho})
		+\int_s^1
		\left(\int_\Theta D_zF_r(Z_r^{j,\rho},\theta)
		\rho_r(\dd\theta)\right)^\top P_r^{j,\rho}\dd r.
	\end{equation}
\end{definition}

We impose the following Assumption \ref{ass:controlled-derivatives} to prove the regularity of the forward and adjoint equations. It imposes merely measurable dependence on depth and at most quadratic growth in the parameters, while assuming linear growth in the state variable. As a side remark, whenever several assumptions below are used simultaneously, their a.e.-in-$s$ assertions are understood on a common Borel full-measure set, independent of the state and parameter variables $(z,\theta)$. The fields may be redefined arbitrarily on the complementary null set.

\begin{assumption}\label{ass:controlled-derivatives}
	The following conditions hold.	
	\begin{enumerate}[label=(\roman*)]
		\item
		The maps
		\[ (s,z,\theta)\longmapsto F_s(z,\theta),\qquad (s,z,\theta)\longmapsto D_zF_s(z,\theta),\qquad (s,z,\theta)\longmapsto D_\theta F_s(z,\theta) \]
		are jointly Borel. There is a measurable null set $N_F\subset I$, independent of $(z,\theta)$, such that for every $s \in I \setminus N_F$,
		\[ F_s(\cdot,\theta)\in C^1(E; E) \quad \text{for every }\theta\in\Theta,\]
		with derivative $D_zF_s$, and
		\[
		F_s(z,\cdot)\in C^1(\Theta;E) \quad\text{for every }z\in E,
		\]
		with derivative $D_\theta F_s$. On $N_F$, the three fields may be redefined to be zero.
		
		\item There are nonnegative functions $\alpha_0,\alpha_1\in L^1(I)$ such that, for every $s\in I\setminus N_F$ and all $(z,\theta)\in E\times\Theta$,
		\begin{equation}\label{eq:F-global-growth}
		    |F_s(z,\theta)| \le (1+|\theta|^2) \bigl(\alpha_0(s)+\alpha_1(s)|z|\bigr).
		\end{equation}
		
		\item For every $K \geq 0$, there is a nonnegative function $\lambda_K\in L^1(I)$ such that, for every $s\in I\setminus N_F$, all $|z|\le K$, and all $\theta\in\Theta$,
		\begin{equation}\label{eq:DzF-local-growth}
		\|D_zF_s(z,\theta)\| \le \lambda_K(s)(1+|\theta|^2).
		\end{equation}
		
		\item Each terminal loss satisfies $\ell_j\in C^1(E)$.
	\end{enumerate}
\end{assumption}

In this section, we work with moment balls rather than equality constraints in $\cE$, since the subsequent fixed-point argument also involves laws outside $\cE$. For a given radius $R>0$, introduce the moment ball
\begin{equation}\label{eq:moment-ball}
	\cB_R = \left\{\rho \in \cP_2^{\rm Leb}(I\times\Theta) :\esssup_{s\in I} \int\abs{\theta-m_s}^2\dd\rho_s\le R^2\right\}.
\end{equation}
A convex combination $(1-r)\rho+r\nu$ of two elements of $\cB_R$ stays in $\cB_R$. Besides, every $\rho\in\cB_R$ satisfies, outside a
$\rho$-dependent null set,
\begin{equation}\label{eq:second-moment-envelope}
	\int_\Theta(1+\abs\theta^2)\rho_s(\dd\theta)\le\eta_R,
\end{equation}
where $$\eta_R:=1 + 2\norm{m}_{L^\infty}^2+2R^2.$$
This bound controls the quadratic parameter growth in \eqref{eq:F-global-growth} and \eqref{eq:DzF-local-growth}. In particular, $\cE\subset\cB_{R_{\max}}$.

When $\rho\in\cB_R$, Theorem \ref{thm:forward-adjoint-wellposedness} establishes well-posedness and uniform bounds for both the forward and backward equations. The proof relies on the Carath\'eodory theory of ODEs. Crucially, the state radius $\mathcal R_R$ and adjoint bound $P_R$ depend on $\rho$ only through the moment-ball radius $R$. This confines all trajectories to a single compact state ball, allowing the local-in-state derivative hypotheses in Assumptions~\ref{ass:stability} and \ref{ass:force} to be used in Theorem~\ref{thm:forward-adjoint-stability} and Proposition~\ref{prop:controlled-force-regularity}. It also ensures the finiteness of the risk $\cU$ on $\cB_R$.

\begin{theorem}\label{thm:forward-adjoint-wellposedness}
	Suppose Assumption \ref{ass:controlled-derivatives} holds. Let $R_0:=\max_{1\le j\le n} |z_0^j|$ be the finite constant bound on initial states.  Then for every $\rho\in\cB_R$ and every $j=1,\ldots,n$:
	\begin{enumerate}[label=(\roman*)]
		\item the forward equation \eqref{eq:controlled-ode} has a unique solution
		$Z^{j,\rho}\in AC([0,1];E)$ and
		\begin{equation}\label{eq:forward-derived-bound}
			\sup_{s\in I}\abs{Z_s^{j,\rho}}
			\le \mathcal R_R,
		\end{equation}
		where
		\begin{equation}\label{eq:derived-state-radius}
			\mathcal R_R
			:=\left(R_0+\eta_R\norm{\alpha_0}_{L^1(I)}\right)
			\exp\left(\eta_R\norm{\alpha_1}_{L^1(I)}\right);
		\end{equation}		
		\item the adjoint equation \eqref{eq:controlled_adjoint} has a unique
		solution $P^{j,\rho}\in AC([0,1];E)$ and
		\begin{equation}\label{eq:adjoint-uniform-bound}
			\sup_{s\in I}\abs{P_s^{j,\rho}}
			\le P_R,
		\end{equation}
		where $P_R := L_{\ell,R}e^{\Lambda_R} < \infty$ with
		\begin{equation}
			L_{\ell,R}
			:=\max_{1\le j\le n}
			\sup_{\abs z\le\mathcal R_R}\abs{\nabla\ell_j(z)} \quad \text{ and } \quad \Lambda_R
			:=\eta_R\norm{\lambda_{\mathcal R_R}}_{L^1(I)};
		\end{equation}
		
		\item consider the matrix equation
		\begin{equation}\label{eq:fundamental-matrix}
			\Phi_s^{j,\rho}
			=\Id+\int_0^s A_r^{j,\rho}\Phi_r^{j,\rho}\dd r,
			\qquad \text{where} \qquad
			A_s^{j,\rho}
			:=\int_\Theta D_zF_s(Z_s^{j,\rho},\theta)\rho_s(\dd\theta).
		\end{equation}
		Then $\Phi_s^{j,\rho}$ is invertible for every $s$ and
		\begin{equation}\label{eq:adjoint-fundamental-representation}
			P_s^{j,\rho}
			=(\Phi_s^{j,\rho})^{-\top}(\Phi_1^{j,\rho})^\top
			\nabla\ell_j(Z_1^{j,\rho}).
		\end{equation}
		Moreover,
		\begin{equation}\label{eq:fundamental-matrix-bound}
			\sup_{s\in I}
			\left(\norm{\Phi_s^{j,\rho}}+
			\norm{(\Phi_s^{j,\rho})^{-1}}\right)
			\le 2e^{\Lambda_R}.
		\end{equation}
	\end{enumerate}
\end{theorem}

To establish stability with respect to the conditional law, we impose additional regularity conditions in Assumption \ref{ass:stability}.
\begin{assumption}\label{ass:stability}
For every $K \geq 0$, assume that there are nonnegative functions
\[
\gamma_K\in L^2(I),
\qquad
\chi_K\in L^1(I),
\qquad
\zeta_K\in L^2(I),
\]
and a finite constant $H_{\ell,K}$ such that, for every $s\in I\setminus N_F$, all $\abs z,\abs{z'}\le K$, all $\theta,\vartheta\in\Theta$, and every
$j=1,\ldots,n$,
\begin{align}
	\abs{F_s(z,\theta)-F_s(z,\vartheta)}
	&\le\gamma_K(s)
	(1+\abs\theta+\abs\vartheta)\abs{\theta-\vartheta},
	\label{eq:F-parameter-Lipschitz}\\
	\norm{D_zF_s(z,\theta)-D_zF_s(z',\theta)}
	&\le\chi_K(s)(1+\abs\theta^2)\abs{z-z'},
	\label{eq:DzF-state-Lipschitz}\\
	\norm{D_zF_s(z,\theta)-D_zF_s(z,\vartheta)}
	&\le\zeta_K(s)
	(1+\abs\theta+\abs\vartheta)\abs{\theta-\vartheta},
	\label{eq:DzF-parameter-Lipschitz}\\
	\abs{\nabla\ell_j(z)-\nabla\ell_j(z')}
	&\le H_{\ell,K}\abs{z-z'}.
	\label{eq:loss-gradient-Lipschitz}
\end{align}
\end{assumption}

Theorem \ref{thm:forward-adjoint-stability} establishes Lipschitz dependence of the forward and adjoint trajectories on the conditional law $\rho$. The proof combines fiberwise optimal couplings with successive applications of Gronwall's inequality to the forward and backward equations.

\begin{theorem}\label{thm:forward-adjoint-stability}
	Suppose Assumption \ref{ass:controlled-derivatives} and \ref{ass:stability} hold.
	For every $\rho,\nu\in\cB_R$ and every $j$,
	\begin{align}
		\sup_{s\in I}\abs{Z_s^{j,\rho}-Z_s^{j,\nu}}
		&\le C_{Z,R}d(\rho,\nu),
		\label{eq:forward-stability}\\
		\sup_{s\in I}\abs{P_s^{j,\rho}-P_s^{j,\nu}}
		&\le C_{P,R}d(\rho,\nu),
		\label{eq:adjoint-stability}
	\end{align}
	where 
	\begin{align*}
		C_{Z,R}
		&:=e^{\Lambda_R}\Upsilon_R
		\norm{\gamma_{\mathcal R_R}}_{L^2(I)}, \qquad \Upsilon_R:=\sqrt{3(1+ 4\norm{m}_{L^\infty}^2 + 4R^2)}, \\
		C_{A,R}
		&:=\eta_R
		\norm{\chi_{\mathcal R_R}}_{L^1(I)}C_{Z,R}
		+\Upsilon_R\norm{\zeta_{\mathcal R_R}}_{L^2(I)}, \qquad C_{P,R} :=e^{\Lambda_R}
		\left(H_{\ell,\mathcal R_R}C_{Z,R}
		+P_RC_{A,R}\right).
	\end{align*}
\end{theorem}

The forward and adjoint variables together determine the sensitivity of the risk to variations of the network parameters. Motivated by the adjoint sensitivity method, we introduce the gradient field associated with the risk functional \eqref{eq:controlled-risk}:
\begin{equation}\label{eq:controlled-gradient}
	G_s^\rho(\theta)
	:=\frac1n\sum_{j=1}^n
	D_\theta F_s(Z_s^{j,\rho},\theta)^\top P_s^{j,\rho}.
\end{equation}
We will show in Proposition~\ref{prop:controlled-first-variation} that $G_s^\rho$ is the gradient with respect to $\theta$ of the linear functional derivative of $\cU$. Its regularity properties are essential for the construction of the projected drift and the subsequent convergence analysis. Assumption \ref{ass:force} provides the additional derivative bounds needed to control $G_s^\rho(\theta)$.

\begin{assumption}\label{ass:force}
	For every $K \geq 0$, there are finite constants
	$A_{0,K},A_{1,K},D_{0,K},D_{1,K}$ such that, for every $s\in I\setminus N_F$,
	all $|z|,|z'|\le K$, and all $\theta,\vartheta\in\Theta$,
	\begin{align}
		\|D_\theta F_s(z,\theta)\|
		&\le A_{0,K},
		\label{eq:DthetaF-bound-minimal}\\
		\|D_\theta F_s(z,\theta)-D_\theta F_s(z,\vartheta)\|
		&\le A_{1,K}|\theta-\vartheta|,
		\label{eq:DthetaF-theta-Lipschitz}\\
		\|D_\theta F_s(z,\theta)-D_\theta F_s(z',\theta)\|
		&\le
		(D_{0,K}+D_{1,K}|\theta|)|z-z'|.
		\label{eq:DthetaF-state-Lipschitz}
	\end{align}
\end{assumption}

With the constants evaluated at $K=\mathcal R_R$, define
\begin{equation}\label{eq:CG-force-constant}
	C_{G,R}
	:=(D_{0,\mathcal R_R}+D_{1,\mathcal R_R})
	P_RC_{Z,R}
	+A_{0,\mathcal R_R}C_{P,R}.
\end{equation}
Set
\begin{equation}\label{eq:controlled-force-constants}
	M_R:=A_{0,\mathcal R_R}P_R,
	\qquad
	L_{\theta,R}:=A_{1,\mathcal R_R}P_R,
	\qquad
	L_{\rho,R}:=
	\bigl(1+\norm{m}_{L^\infty}\bigr)C_{G,R}.
\end{equation}

Proposition \ref{prop:controlled-force-regularity} establishes boundedness and joint regularity of the gradient field $G_s^\rho(\theta)$ with respect to both the parameter $\theta$ and the conditional law $\rho$. In the proof, the bounds follow by combining Assumption \ref{ass:force} with the trajectory and stability estimates in Theorems \ref{thm:forward-adjoint-wellposedness} and \ref{thm:forward-adjoint-stability}. A subtle point is establishing joint Borel measurability in $(s, \rho, \theta)$, which is proved by partitioning the separable space $\cB_R$ around a countable dense subset and passing to the uniform limit via \eqref{eq:forward-stability}--\eqref{eq:adjoint-stability}. These properties are essential for constructing the projected drift, proving the chain rules, and establishing the convergence analysis.

\begin{proposition}\label{prop:controlled-force-regularity}
	Suppose Assumptions~\ref{ass:controlled-derivatives}, \ref{ass:stability}, and \ref{ass:force} hold. Then the constants in \eqref{eq:controlled-force-constants} satisfy $M_R,L_{\theta,R},L_{\rho,R}<\infty$. For every
	$s\in I\setminus N_F$, for all
	$\rho,\nu\in\cB_R$ and all $\theta,\vartheta\in\Theta$,
	\begin{align}
		\abs{G_s^\rho(\theta)}
		&\le M_R,
		\label{eq:controlled-force-bound}\\
		\abs{G_s^\rho(\theta)-G_s^\nu(\vartheta)}
		&\le
		L_{\theta,R}\abs{\theta-\vartheta}
		+
		L_{\rho,R}
		\bigl(
		1+\abs{\theta-m_s}+\abs{\vartheta-m_s}
		\bigr)
		d(\rho,\nu).
		\label{eq:controlled-force-law-lip}
	\end{align}
	In particular, at fixed $\theta$,
	\begin{equation}\label{eq:controlled-force-law-lip-raw}
		\abs{G_s^\rho(\theta)-G_s^\nu(\theta)}
		\le
		C_{G,R}(1+\abs\theta)d(\rho,\nu).
	\end{equation}
	Moreover, the map $(s,\rho,\theta)\longmapsto G_s^\rho(\theta)$ has a jointly Borel version on $I\times\cB_R\times\Theta$.
\end{proposition}

Proposition \ref{prop:controlled-first-variation} identifies the linear functional derivative $U^{(1)}(\rho; s, \theta)$ of the risk $\cU$, as in \citet[Definition~5.43]{CarmonaDelarue2018I}. Its spatial gradient is precisely $G_s^\rho(\theta)$, satisfying a linear growth bound after centering at $m_s$. The proof differentiates the forward equation \eqref{eq:controlled-ode} along convex combinations $\rho^r = (1-r)\rho + r\nu$. The main technical step is showing that the difference quotients of $Z^{j,\rho^r}$ converge uniformly to the solution of a linearized ODE. Pairing this linearized ODE solution with the adjoint $P^{j,\rho^r}$ eliminates the state variation and yields the explicit first-variation formula \eqref{eq:controlled-fundamental-variation}.

\begin{proposition}\label{prop:controlled-first-variation}
	Suppose Assumptions~\ref{ass:controlled-derivatives},
	\ref{ass:stability}, and \ref{ass:force} hold. Then the risk functional $\cU$ is finite on $\cB_R$. Given $\rho, \nu \in \cB_R$, let $\rho^r=(1-r)\rho+r\nu$. Then a linear functional derivative of $\cU(\rho)$ is
	\begin{equation}\label{eq:controlled-linear-derivative}
		U^{(1)}(\rho;s,\theta)
		=\frac1n\sum_{j=1}^n
		\ip{P_s^{j,\rho}}{F_s(Z_s^{j,\rho},\theta)},
	\end{equation}
	up to the addition of a function of $(\rho,s)$ independent of $\theta$. More precisely,
	\begin{equation}\label{eq:controlled-fundamental-variation}
		\cU(\nu)-\cU(\rho)
		=\int_0^1\int_0^1\int_\Theta
		U^{(1)}(\rho^r;s,\theta)
		(\nu_s-\rho_s)(\dd\theta)\dd s\dd r.
	\end{equation}
	For $s \in I \setminus N_F$, the gradient of $U^{(1)}$ is
	\begin{equation}\label{eq:controlled-gradient-identity}
		\nabla_\theta U^{(1)}(\rho;s,\theta)=G_s^\rho(\theta).
	\end{equation}
	After the normalization $U^{(1)}(\rho;s,m_s)=0$, the following growth rate holds for $s \in I \setminus N_F$:
	\begin{equation}\label{eq:controlled-potential-growth}
		\abs{U^{(1)}(\rho;s,\theta)}
		\le M_R\abs{\theta-m_s}.
	\end{equation}
\end{proposition}

The first-variation formula \eqref{eq:controlled-fundamental-variation} is the starting point for the quadratic coupling expansion of the risk in Lemma \ref{lem:coupling-Taylor}. Moreover, the linear growth bound \eqref{eq:controlled-potential-growth}, together with the bound \eqref{eq:controlled-force-bound}, permits truncation by compactly supported smooth potentials to verify that $G^\rho$ belongs to the ambient tangent space $\cT_\rho$. We suppose Assumptions~\ref{ass:controlled-derivatives}, \ref{ass:stability}, and \ref{ass:force} hold throughout the rest of the paper.

\section{The projected drift}\label{sec:projdrfit}

To keep the parameter distributions on the constraint manifold $\cE$ during training, the unconstrained risk gradient $G^\rho$ must be projected onto directions that preserve the layerwise mean and variance. Definition~\ref{def:projection} introduces the operator $\Pi_\rho$ that removes the components responsible for shifting the mean and dilating the variance.
\begin{definition}\label{def:projection}
	For $\rho\in\cE$ and $H\in L^2(\rho;\R^p)$, define, for a.e. $s\in I$,
	\begin{equation}\label{eq:conditional-projection}
		(\Pi_\rho H)_s(\theta):=H_s(\theta)-\int_\Theta H_s(\vartheta)\rho_s(\dd\vartheta)-\frac{\theta-m_s}{R_s^2}\int_\Theta(\vartheta-m_s)\cdot H_s(\vartheta)\rho_s(\dd\vartheta).
	\end{equation}
\end{definition}
Intuitively, the first correction term in \eqref{eq:conditional-projection} removes the component of $H_s$ that changes the mean of the parameter distribution, while the second removes the component that changes its centered second moment. The factor $1/R_s^2$ arises from the normalization of the radial direction $\theta-m_s$, whose squared $L^2(\rho_s)$-norm is $R_s^2$ on $\cE$. The resulting field therefore preserves both prescribed moments to first order.

Lemma~\ref{lem:projection} verifies that $\Pi_\rho$ is the orthogonal projection onto the moment-tangent subspace $\cK_\rho$. The projection and Pythagorean identities follow from direct substitution of the moment constraints. 
\begin{lemma}\label{lem:projection}
	Under Definition \ref{def:projection}, $\Pi_\rho$ is the orthogonal projection of $L^2(\rho;\R^p)$ onto $\cK_\rho$. In particular, it is self-adjoint and contractive, and
	\begin{align}\label{eq:orthogonal-decomposition}
		\norm{H}_\rho^2&=\norm{\Pi_\rho H}_\rho^2+\int_I\left|\int_\Theta H_s(\theta)\rho_s(\dd\theta)\right|^2\dd s + \int_I\frac1{R_s^2}\left|\int_\Theta(\theta-m_s)\cdot H_s(\theta)\rho_s(\dd\theta)\right|^2\dd s.
	\end{align}
	Moreover, $\Pi_\rho(\cT_\rho)=\cT_\rho\cap\cK_\rho$.
\end{lemma}

Because the fixed-point construction in Section~\ref{sec:conditional-FP} also iterates over laws outside $\cE$, we extend the projected risk gradient to any $\mu \in \cB_R$, which need not yet satisfy the moment constraints. First, define two averaged values as
\begin{align}
	\overline G_s^\mu &:=\int_\Theta G_s^\mu(\theta)\mu_s(\dd\theta),
	\label{eq:conditional-Gbar}\\
	c_s^\mu &:=\frac{1}{p e_s}\int_\Theta \ip{\theta-m_s}{G_s^\mu(\theta)-\overline G_s^\mu} \mu_s(\dd\theta).
	\label{eq:conditional-c}
\end{align}
Given the entropy regularization coefficient $\beta > 0$, we introduce the projected drift as
\begin{equation}\label{eq:conditional-drift}
	b_s(\mu,\theta) := - G_s^\mu(\theta) + \overline G_s^\mu + c_s^\mu(\theta - m_s) - \frac\beta{e_s}(\theta - m_s).
\end{equation}
The last term is to balance the entropic diffusion. It counteracts the diffusive expansion induced by the Brownian noise so that the centered second moment remains fixed at $pe_s$. As shown later in Theorem~\ref{thm:fp_wellposedness}, it also combines with the weak score $-\beta\xi_t$ to form the projected entropic force, denoted as $-\beta\Pi_{\rho_t}\xi_t$.

Moreover, if $\mu \in \cE$, then we can write $b_s(\mu,\theta)$ in a more compact form:
\begin{equation}\label{eq:drift-projected-form}
	b_s(\mu,\theta)	= -(\Pi_\mu G^\mu)_s(\theta)-\frac\beta{e_s}(\theta-m_s),
\end{equation}
where $\Pi_\mu$ is given by Definition \ref{def:projection}. Indeed, when $\mu\in\cE$, the projection gives $$(\Pi_\mu G^\mu)_s(\theta) = G_s^\mu(\theta)-\overline G_s^\mu - c_s^\mu(\theta - m_s).$$

Before bounding the projected drift $b_s$, Lemma~\ref{lem:conditional-projection-coefficients} establishes uniform bounds and stability for the projection coefficients $\overline G_s^\mu$ and $c_s^\mu$ on $\cB_R$. The proof mainly uses the regularity results of $G^\mu$ in Proposition~\ref{prop:controlled-force-regularity}. A technical point is, we should state the exceptional null sets $N_\mu^R$ and $N_\nu^R$ explicitly. It allows these layerwise estimates to be applied when the curves $\rho_{t, s}$ is considered.
\begin{lemma}\label{lem:conditional-projection-coefficients}
	Given a radius $R>0$, consider $\mu, \nu \in \cB_R$. Define the Borel null set
	\[
	N_\mu^R:=
	\left\{s\in I:
	\int_\Theta|\theta-m_s|^2\mu_s(\dd\theta)>R^2
	\right\},
	\]
	and $N_\nu^R$ similarly. Then the following estimates hold:
	\begin{align}
		\abs{\overline G_s^\mu}
		&\le M_R,  \qquad s \in I \setminus N_F,
		\label{eq:Gbar-bound-layer}\\
		\abs{c_s^\mu}
		&\le\frac{M_R R}{p e_{\min}}, \qquad s\in I\setminus(N_F\cup N_\mu^R), 
		\label{eq:c-bound-layer}\\
		\abs{\overline G_s^\mu-\overline G_s^\nu}
		&\le
		L_{\theta,R}\Wtwo(\mu_s,\nu_s)
		+L_{\rho,R}(1+2R)d(\mu,\nu),   \qquad s\in I\setminus(N_F\cup N_\mu^R\cup N_\nu^R),
		\label{eq:Gbar-diff-layer}\\
		\abs{c_s^\mu-c_s^\nu}
		&\le
		C_c(R)
		\bigl(\Wtwo(\mu_s,\nu_s)+d(\mu,\nu)\bigr), \qquad s\in I\setminus(N_F\cup N_\mu^R\cup N_\nu^R),
		\label{eq:c-diff-layer}
	\end{align}
	where
	\begin{equation}\label{eq:Cc-layer}
		C_c(R) := \frac{\max \left\{M_R+R L_{\theta,R}, \ R(1+2R)L_{\rho,R}\right\}}{pe_{\min}}.
	\end{equation}
\end{lemma}

Proposition~\ref{prop:conditional-drift-estimates} combines the estimates in Proposition~\ref{prop:controlled-force-regularity} and Lemma~\ref{lem:conditional-projection-coefficients} to establish the regularity of the projected drift $b_s$ with respect to both the parameter and the conditional law.  Part~(i) ensures the well-posedness of the SDEs with a fixed law curve in the proof of Theorem \ref{thm:wellposedness}. The linear growth estimate \eqref{eq:drift-linear-growth} is also used to establish the $L^q$ density estimates in Theorem~\ref{thm:fp_wellposedness}. Part~(ii) is used in the fixed-point and synchronous coupling arguments in Theorems~\ref{thm:wellposedness} and \ref{thm:fp_wellposedness}, while Part~(iii) expresses the stability of the projected drift directly in terms of the COT distance. Importantly, these estimates do not require the parameter distributions to have bounded support.

\begin{proposition}\label{prop:conditional-drift-estimates}
	Suppose Assumptions~\ref{ass:controlled-derivatives},
	\ref{ass:stability}, and \ref{ass:force} hold. For every $R>0$, set
	\begin{equation}\label{eq:projected-drift-constants}
		\begin{aligned}
			K_R
			&:=\max\left\{
			2M_R,\,
			L_{\theta,R}+\frac{M_RR}{p e_{\min}}+\frac{\beta}{e_{\min}}
			\right\},\\
			A_R
			&:=L_{\theta,R}+2RL_{\rho,R}
			+\frac{M_RR}{p e_{\min}}+\frac{\beta}{e_{\min}},\\
			B_R
			&:=2L_{\rho,R}+L_{\theta,R}
			+L_{\rho,R}(1+2R)+C_c(R).
		\end{aligned}
	\end{equation}
	These constants are finite. Define Borel null sets $N_\mu^R$
	and $N_\nu^R$ as in Lemma \ref{lem:conditional-projection-coefficients}. The following estimates hold:
	\begin{enumerate}[label=(\roman*)]
		\item For every $\mu\in\cB_R$ and $s\in I\setminus(N_F\cup N_\mu^R)$,
		\begin{align}
			\abs{b_s(\mu,\theta)-b_s(\mu,\vartheta)}
			&\le K_R\abs{\theta-\vartheta},  
			\label{eq:drift-space-lip}\\
			\abs{b_s(\mu,\theta)}
			&\le K_R(1+\abs{\theta-m_s}).
			\label{eq:drift-linear-growth}
		\end{align}
		\item If $\mu,\nu\in\cB_R$, then for $s\in I\setminus(N_F\cup N_\mu^R\cup N_\nu^R)$,
		\begin{equation}\label{eq:drift-weighted-law}
			\abs{b_s(\mu,\theta)-b_s(\nu,\vartheta)}
			\le A_R\abs{\theta-\vartheta}
			+B_R(1+\abs{\vartheta-m_s})
			\bigl(\Wtwo(\mu_s,\nu_s)+d(\mu,\nu)\bigr).
		\end{equation}
		\item If $\mu,\nu\in\cE$ and
		$\pi_s\in\Pi_o(\mu_s,\nu_s)$ is a measurable family of optimal
		couplings, then
		\begin{equation}\label{eq:conditional-integrated-drift-lip}
			\int_0^1\int_{\Theta\times\Theta}
			\abs{b_s(\mu,\theta)-b_s(\nu,\vartheta)}^2
			\pi_s(\dd\theta,\dd\vartheta)\dd s
			\le C_{\cE}d^2(\mu,\nu),
		\end{equation}
		where one may take
		\begin{equation}\label{eq:projected-drift-integrated-constant}
			C_{\cE}
			:=2A_{\sqrt{p e_{\max}}}^{\,2}
			+16(1+p e_{\max})B_{\sqrt{p e_{\max}}}^{\,2}.
		\end{equation}
	 In particular, $C_{\cE}$ depends only on $\beta$, the parameter dimension $p$, the variance bounds $e_{\min}$ and $e_{\max}$, and the risk gradient constants $M_{R_{\max}}$, $L_{\theta,R_{\max}}$, and $L_{\rho,R_{\max}}$ defined in \eqref{eq:controlled-force-constants}.
	\end{enumerate}
\end{proposition}

\section{The conditional Fokker–Planck equation}\label{sec:conditional-FP}

With the risk gradient and established properties of the projected drift, we now study the evolution of the conditional parameter law during training. In addition to minimizing the risk functional, we introduce entropy regularization with coefficient $\beta>0$ to encourage exploration of the parameter space and exploit the strong geodesic convexity of entropy on $\cE$. At the level of the parameter distribution, entropy regularization gives rise to a diffusion term $\beta\Delta_\theta\rho_{t,s}$. However, diffusion alone increases the centered second moment, violating the variance constraint. This explains the additional linear drift $-\beta(\theta-m_s)/e_s$ in \eqref{eq:drift-projected-form}, which exactly compensates for this increase when the moment constraints are satisfied. Combining this correction with the projected negative risk gradient leads to the following nonlinear Fokker--Planck equation for a.e. depth $s$:
\begin{equation}\label{eq:conditional-FP}
	\partial_t\rho_{t,s} = -\diver_\theta\bigl(b_s(\rho_t,\cdot)\rho_{t,s}\bigr) +\beta\Delta_\theta\rho_{t,s}.
\end{equation}
The equations at different depths are coupled through the kernel $\rho_t$ appearing in $b_s(\rho_t,\cdot)$.

\citet[Definition~3.2]{BPV} defines the gradient flow of the risk through a continuity equation and requires local absolute continuity of the curve. Instead, we start directly from the weak formulation of the Fokker--Planck equation in Definition \ref{def:weak-FP}. It allows singular initial distributions and does not require the existence of densities or their spatial derivatives in advance. Moreover, we impose a uniform second-moment bound rather than assuming the curve to remain in $\cE$. The preservation of the prescribed moments can be established from the equation itself. The use of product test functions with arbitrary $\eta\in L^\infty(I)$ allows us to recover the weak equation at almost every depth. The absolute continuity of the curve and its gradient flow interpretation will be established subsequently. In Definition \ref{def:weak-FP}, we write $C_c^{1,2}((0,T)\times\Theta)$ for functions compactly supported in $(0,T)\times\Theta$, continuously differentiable in $t$, and twice continuously differentiable in $\theta$.

\begin{definition}[Weak conditional Fokker--Planck solution]
	\label{def:weak-FP}
	Let $T>0$.  A curve
	\[
	\rho\in C\bigl([0,T]; (\cP_2^{\rm Leb}(I\times\Theta), d)\bigr)
	\]
	with prescribed initial value $\rho_0$ is a weak solution of
	\eqref{eq:conditional-FP} if it admits a jointly Borel disintegration
	$(t,s)\mapsto\rho_{t,s}$ and the following conditions hold.
	\begin{enumerate}[label=(\roman*)]
		\item Its centered second moments are essentially bounded:
		\[
		\esssup_{(t,s)\in(0,T)\times I}
		\int_\Theta\abs{\theta-m_s}^2\rho_{t,s}(\dd\theta)<\infty.
		\]
		\item The drift is integrable along the curve:
		\[
		\int_0^T\int_0^1\int_\Theta
		\abs{b_s(\rho_t,\theta)}
		\rho_{t,s}(\dd\theta)\dd s\dd t<\infty.
		\]
		\item For every $\eta\in L^\infty(I)$ and every
		$\varphi\in C_c^{1,2}((0,T)\times\Theta)$,
		\begin{align}\label{eq:weak-FP-formulation}
			\int_0^T\int_0^1\int_\Theta
			\eta(s)\bigl(&\partial_t\varphi(t,\theta)
			+b_s(\rho_t,\theta)\cdot\nabla_\theta\varphi(t,\theta) + \beta\Delta_\theta\varphi(t,\theta)\bigr) \rho_{t,s}(\dd\theta)\dd s\dd t=0.
		\end{align}
	\end{enumerate}
\end{definition}

Although Definition \ref{def:weak-FP} describes the evolution of the joint law $\rho_t$, much of our subsequent analysis relies on the classical theory of Fokker--Planck equations at individual depths. We therefore need to select conditional laws that are continuous in training time and solve the fiberwise equation on a common full-measure set of depths. Lemma \ref{lem:weak-FP-moments} establishes these properties and derives the evolution equations for the first and centered second moments, which in particular ensure that the moment constraints are preserved throughout training.

\begin{lemma}[Fiberwise weak equation and moment identities]\label{lem:weak-FP-moments}
	Let $\rho$ be a weak solution in the sense of Definition~\ref{def:weak-FP}. There exist a Borel set $I_{\rm FP}\subset I$ of full Lebesgue measure and a jointly Borel version of $(t,s)\mapsto\rho_{t,s}$ such that, for every $s\in I_{\rm FP}$, the curve $t\mapsto\rho_{t,s}$ is \(W_2\)-continuous on $[0,T]$ and solves \eqref{eq:conditional-FP} in the usual fiberwise weak sense. Moreover, for every $0\le a\le b\le T$ and $\psi\in C^{1,2}([a,b]\times\Theta)$ whose spatial support is contained in one compact set independent of time,
	\begin{equation}\label{eq:fiberwise-time-dependent-endpoint}
		\begin{aligned}
			&\int_\Theta\psi(b,\theta)\rho_{b,s}(\dd\theta) -\int_\Theta\psi(a,\theta)\rho_{a,s}(\dd\theta)\\
			&\qquad=\int_a^b\int_\Theta \bigl(\partial_r\psi(r,\theta) + b_s(\rho_r,\theta)\cdot\nabla_\theta\psi(r,\theta) + \beta\Delta_\theta\psi(r,\theta)\bigr) \rho_{r,s}(\dd\theta)\dd r.
		\end{aligned}
	\end{equation}
	The identity also holds for noncompact tests when $\psi$ and the three derivatives in the integrand are bounded on $[a,b]\times\Theta$.
	
	For every $s\in I_{\rm FP}$, define the centered moments
	\begin{equation}\label{eq:qtsHts}
	q_{t, s} := \int_\Theta(\theta-m_s)\rho_{t,s}(\dd\theta), \qquad H_{t, s} := \int_\Theta|\theta-m_s|^2\rho_{t,s}(\dd\theta).
	\end{equation}
	Both are absolutely continuous on $[0,T]$, and
	\begin{align}
		\frac{\dd}{\dd t}q_{t,s} &=\left(c_s^{\rho_t}-\frac\beta{e_s}\right)q_{t,s}, \label{eq:conditional-mean-ODE}\\
		\frac{\dd}{\dd t} H_{t,s} &=2\left(c_s^{\rho_t}-\frac\beta{e_s}\right) (H_{t,s} - p e_s) \label{eq:conditional-variance-ODE}
	\end{align}
	for a.e. $t\in(0,T)$. In particular, if $\rho_0\in\cE$, then $\rho_t\in\cE$ for every $t\in[0,T]$.
\end{lemma}

To prove Lemma \ref{lem:weak-FP-moments}, the main difficulty is that the exceptional null set of depths in a disintegration may depend on $t$. A direct application of the disintegration theorem is therefore insufficient to obtain a continuous solution at almost every fixed depth. Therefore, we first work with countable families of test functions and a countable dense set of training times. The uniform moment bound provides narrow relative compactness, allowing us to construct a jointly Borel representative that is narrowly continuous in time. We then approximate linear and quadratic test functions by compactly supported ones to derive the moment identities \eqref{eq:conditional-mean-ODE}--\eqref{eq:conditional-variance-ODE}. The continuity of the second moment further strengthens narrow continuity to $W_2$-continuity. These fiberwise properties are essential for the subsequent uniqueness proof and the application of classical density and Fisher information estimates.

\subsection{The McKean--Vlasov SDE}

To establish the well-posedness of the nonlinear Fokker--Planck equation \eqref{eq:conditional-FP}, we adopt a probabilistic approach by first studying the associated McKean--Vlasov SDE. Informally, It\^o's formula shows that the marginal laws of an SDE solve the corresponding Fokker--Planck equation, while the superposition principle provides a probabilistic representation of weak solutions to Fokker--Planck equations; see \citet{Trevisan}. The existence and uniqueness of solutions can be studied through fixed-point and coupling arguments. In our setting, the main additional difficulties arise from the conditional structure across depths and the preservation of the moment constraints.

We realize the initial measure $\rho_0(\dd s,\dd\theta)=\dd s\,\rho_{0,s}(\dd\theta)$ on a probability space. Let
\((\Omega,\mathcal F,(\mathcal F_t)_{t\ge0},\mathbb P)\) be a filtered
probability space carrying an $\mathcal F_0$-measurable pair
$(S,V_0)$ with values in $I\times\Theta$ and joint law
\[
\Law(S,V_0)=\rho_0.
\]
Thus, $S$ is uniform on $I=[0,1]$ and
$\Law(V_0\mid S=s)=\rho_{0,s}$ for almost every $s$. The variable
$S$ is sampled at time zero and held fixed as training time $t$ evolves.
Let $W$ be a $p$-dimensional Brownian motion with respect to
$(\mathcal F_t)_{t\ge0}$. In particular, $W$ is independent of
$\sigma(S,V_0)$.

We consider the conditional McKean--Vlasov equation
\begin{equation}\label{eq:conditional-MKV-SDE}
	\dd V_t=b_S(\rho_t, V_t)\dd t+\sqrt{2\beta}\,\dd W_t,
	\qquad
	\rho_t:=\Law(S,V_t)
	=\dd s\,\rho_{t,s}(\dd\theta),
\end{equation}
where $\rho_{t,s}$ is a version of $\Law(V_t\mid S=s)$. Jointly Borel versions can be selected by Lemma \ref{lem:jointly-Borel-time-depth-law}. Here, $V_t$ represents the parameter process at depth $S$. Although the noise $W_t$ acts within each layer, the drift couples different depths through the law $\rho_t$ appearing in $G^{\rho_t}$.

To establish the correspondence between the McKean--Vlasov SDE and the conditional Fokker--Planck equation, we need a suitable version of the conditional laws $\rho_{t,s}$ that is jointly Borel in $(t,s)$ and continuous in $t$ at each depth. The key idea of Lemma~\ref{lem:jointly-Borel-time-depth-law} is to disintegrate the law of the entire trajectory $V_\cdot$ with respect to $S$, rather than disintegrating the law of $V_t$ separately at each time. This allows us to select conditional laws consistently across all training times. The continuity of the sample paths and the integrability of their maximal squared norm then yield the $W_2$-continuity of the conditional laws and the $d$-continuity of the joint law.

\begin{lemma}\label{lem:jointly-Borel-time-depth-law}
	Under the probability space \((\Omega,\mathcal F,(\mathcal F_t)_{t\ge0},\mathbb P)\), consider the random variable $S$ uniform on $I=[0,1]$ and let $ V = (V_t)_{0\le t\le T}$ be a continuous $\Theta$-valued process with
	\begin{equation}\label{eq:path-disintegration-maximal-moment}
		\E\left[\sup_{0\le t\le T}|V_t|^2\right]<\infty.
	\end{equation}
	Then there is a jointly Borel probability kernel $[0, T] \times I \ni(t, s) \longmapsto \rho_{t,s} \in \cP_2(\Theta)$ such that, for every $t\in[0,T]$,
	\begin{equation}\label{eq:path-disintegration-time-marginal}
		\Law(S, V_t)(\dd s,\dd\theta) = \dd s\,\rho_{t,s}(\dd\theta).
	\end{equation}
	For every $s\in I$, the curve $t\mapsto\rho_{t, s}$ is $W_2$-continuous on $[0,T]$. Moreover,
	\begin{equation}\label{eq:path-disintegration-COT-continuity}
	d^2(\rho_t, \rho_u) \le \E[|V_t - V_u|^2] \longrightarrow 0 \qquad \text{ when } u \to t.
	\end{equation}
\end{lemma}

We will construct the SDE solution using Banach's fixed-point theorem. Since solving the SDE with a prescribed law curve does not necessarily preserve the exact moment constraints, we work on the larger space $\mathscr X_{T,R}$, which requires only a uniform bound on the layerwise second moments. Lemma~\ref{lem:fixed-point-space-complete} establishes the completeness of this space. The main point is that convergence in the COT distance implies fiberwise $W_2$-convergence along a subsequence at each fixed time, so that the layerwise moment bound is preserved in the limit.

\begin{lemma}\label{lem:fixed-point-space-complete}
	Let $T,R>0$ and $\rho_0\in\cB_R$. Define
	\begin{align*}
		\mathscr X_{T,R}:=\biggl\{\mu\in
		C\bigl([0,T];(\cP_2^{\rm Leb}(I\times\Theta),d)\bigr):\;&
		\mu_0=\rho_0,\\[-1mm]
		&\esssup_{s\in I}\int_\Theta|\theta-m_s|^2
		\mu_{t,s}(\dd\theta)\le R^2
		\quad\text{for every }t\in[0,T]\biggr\}
	\end{align*}
	and $d_T(\mu,\nu):= \sup_{0 \le t \le T}d(\mu_t, \nu_t)$. Then $(\mathscr X_{T, R}, d_T)$ is a nonempty complete metric space.
\end{lemma}

Theorem~\ref{thm:wellposedness} establishes the existence and pathwise uniqueness of a strong solution to the  McKean--Vlasov SDE, within the specified moment-bounded class. The proof proceeds by first prescribing a law curve $\mu$ in the drift and solving the resulting classical SDE. We then define a map that sends $\mu$ to the law curve of this solution. The spatial Lipschitz and linear growth estimates in Proposition~\ref{prop:conditional-drift-estimates} ensure that this map is well defined and maps $\mathscr X_{T,R}$ into itself for a sufficiently short time horizon and a suitable radius. The stability estimates of the drift, together with the uniform layerwise moment bound, allow us to prove that the map is a contraction. The crucial step in extending the local solution to an arbitrary training horizon is the preservation of the prescribed moments. Applying It\^o's formula and conditioning on $S$, we recover the moment identities \eqref{eq:conditional-mean-ODE}--\eqref{eq:conditional-variance-ODE} in Lemma~\ref{lem:weak-FP-moments}. Consequently, the law of the solution remains in $\cE$, and the same radius and length of the local existence interval can be used repeatedly. Finally, a similar coupling argument yields pathwise uniqueness. The resulting strong solution provides the probabilistic construction of a weak solution to the nonlinear Fokker--Planck equation in Theorem~\ref{thm:fp_wellposedness}.

\begin{theorem}\label{thm:wellposedness}
Suppose Assumptions~\ref{ass:controlled-derivatives}, \ref{ass:stability}, and \ref{ass:force} hold. Let $\rho_0 \in \cE$ and $T > 0$. Fix the filtered probability space $(\Omega,\mathcal F,(\mathcal F_t)_{t\ge0}, \mathbb P)$ as above. The McKean--Vlasov SDE \eqref{eq:conditional-MKV-SDE} admits a continuous $\mathcal F_t$-adapted strong solution $(V_{t})_{t \in [0, T]}$. It satisfies
\begin{equation}\label{eq:conditional-maximal-moment}
	\E\left[\sup_{0\le t\le T}|V_t|^2\right] < \infty,
\end{equation}
and its marginal law $\rho_t \in \cE$ for every $t \in [0, T]$. The solution $(V_{t})_{t \in [0, T]}$ is pathwise unique among strong solutions whose law satisfies $\rho|_{[0,T]}\in\mathscr X_{T, R_T}$ for some $R_T < \infty$. Here, $R_T$ may also depend on the solution $(V_{t})_{t \in [0, T]}$.
\end{theorem}

\subsection{Well-posedness of the Fokker--Planck equation}

Theorem~\ref{thm:fp_wellposedness} establishes the well-posedness of the nonlinear Fokker--Planck equation and the regularity properties needed for its gradient flow interpretation. The existence of a weak solution follows from the SDE solution in Theorem~\ref{thm:wellposedness}. To prove uniqueness, we use the superposition principle to represent two weak solutions as marginal laws of SDEs. A synchronous coupling argument, together with the stability estimates of the projected drift, then establishes uniqueness.

The next part of the proof concerns the regularizing effect of diffusion. Using the heat kernel representation of the fiberwise Fokker--Planck equations and the uniform bounds on the drift, we show that the conditional laws admit $L^q$ densities for some $q>1$ at every positive training time, even when the initial distribution is singular. This also ensures the finiteness of the integrated entropy. We then apply Fisher information estimates to obtain the spatial regularity of the densities. An additional technical difficulty is that the densities, Fisher information, and weak score functions must be jointly measurable in their respective variables. We address this difficulty through measurable selections of densities and spatial mollification.

Finally, the weak score allows us to rewrite the diffusion term in the Fokker--Planck equation as part of a continuity-equation velocity field. We identify this velocity as the negative projection of the gradient field associated with the free energy. We further establish its minimality and show that the metric derivatives with respect to the ambient and intrinsic distances coincide with its $L^2(\rho_t)$-norm. These properties connect the probabilistic construction of the solution with the constrained Wasserstein geometry developed in Section~\ref{sec:setting}, and provide the foundation for the energy-dissipation and convergence analysis in the subsequent sections.

For a probability density $f$ on $\Theta$, define its Fisher information by
\begin{equation}\label{eq:fisher-sqrt}
	\Ical(f):=\begin{cases}
		4\displaystyle\int_\Theta|\nabla\sqrt f|^2\dd\theta,&\sqrt f\in W^{1,2}(\Theta),\\
		+\infty,&\text{otherwise}.
	\end{cases}
\end{equation}
Here, $\nabla\sqrt f$ is the spatial weak gradient. In particular, finite Fisher information does not require classical differentiability of $f$ or $\log f$.

\begin{theorem}\label{thm:fp_wellposedness}
	Suppose Assumptions~\ref{ass:controlled-derivatives}, \ref{ass:stability}, and \ref{ass:force} hold. Let $\rho_0 \in \cE$ and $T > 0$. The following results hold.
	
	\begin{enumerate}
		\item The law of the strong solution to the McKean--Vlasov SDE \eqref{eq:conditional-MKV-SDE} is the unique weak solution of \eqref{eq:conditional-FP} in the class of Definition~\ref{def:weak-FP} on every finite interval. For every $T < \infty$, it admits one jointly Borel version $(t, s) \mapsto \rho_{t,s}\in\cP_2(\Theta)$, $(t, s) \in [0, T] \times I$.
		\item  There exist $q>1$, depending only on $p$, and a Borel set $I_T\subset I$ of full Lebesgue measure such that, for every $s\in I_T$ and every $t \in (0,T]$,
		\begin{equation}\label{eq:FP-joint-density}
			\rho_{t,s}=f_{t,s}\dd\theta, \qquad f_{t,s}\in L^q(\Theta).
		\end{equation}
		We can choose $I_T := I_{\rm FP} \cap \{s\in I:q_{0,s}=0,\ H_{0,s}=pe_s\}$, where functions $q_{0, s}$ and $H_{0, s}$ are defined in \eqref{eq:qtsHts}. 
		
		The density $f_{t,s}(\theta)\ge0$ can be selected jointly Borel in $(t,s,\theta)$. Moreover,
		\begin{equation}\label{eq:positive-time-Lq}
			\esssup_{s\in I} \|f_{t,s}\|_{L^q(\Theta)}<\infty \qquad\text{for every } t \in (0, T],
		\end{equation}
		and
		\begin{equation}\label{eq:positive-time-entropy}
			\int_I\Ent(\rho_{t,s})\dd s\in \R \qquad\text{for every } t \in (0, T].
		\end{equation}
	
		\item The Fisher information $\Ical(f_{t,s})$ is Borel in $(t, s)$. If the integrated entropy $\int_I \Ent(\rho_{t_0, s})\dd s$ is finite at some $t_0 \ge 0$, then for every $T > t_0$,
		\begin{equation}\label{eq:conditional-Fisher-bound}
			\int_{t_0}^T\int_I\Ical(f_{t,s})\dd s\dd t<\infty.
		\end{equation}
		\eqref{eq:positive-time-entropy} and \eqref{eq:conditional-Fisher-bound} ensure that $ \Ical(f_{t,s}) < \infty $ for a.e. $(t, s) \in (0, T) \times I$. On such $(t, s)$ with $ \Ical(f_{t, s}) < \infty$, we have
		\begin{align}
			\sqrt{f_{t,s}}&\in W^{1,2}(\Theta),\label{eq:FP-joint-sqrt-gradient}\\
			\Ical(f_{t,s})&=4\int_\Theta|\nabla\sqrt{f_{t,s}}|^2\dd\theta<\infty.\label{eq:FP-joint-Fisher}
		\end{align}
		\item There exists a jointly Borel weak score function $(t,s,\theta)\mapsto\xi_{t,s}(\theta)\in\R^p$ on $(0,T]\times I\times\Theta$, with $\xi_{t,s}=0$ on $\{f_{t,s}=0\}$. For $(t, s)$ with $\Ical(f_{t,s}) < \infty$, it satisfies
		\begin{align}
			\sqrt{f_{t,s}}\,\xi_{t,s}&=2\nabla\sqrt{f_{t,s}}\quad\text{in }L^2(\Theta;\R^p),\label{eq:FP-joint-score}\\
			\nabla f_{t,s}&=f_{t,s}\xi_{t,s}\quad\text{in }\mathcal D'(\Theta),\qquad \int_\Theta|\xi_{t,s}|^2f_{t,s}\dd\theta=\Ical(f_{t,s}).\label{eq:FP-joint-score-properties}
		\end{align}

		\item The jointly Borel field $v_{t,s}:=b_s(\rho_t,\cdot)-\beta\xi_{t,s}$ has finite local quadratic action: for every $0<a<b\le T$,
		\begin{equation}\label{eq:FP-local-quadratic-action}
			\int_a^b\norm{v_t}_{L^2(\rho_t)}^2 \dd t = \int_a^b\int_I\int_\Theta|v_{t,s}(\theta)|^2\rho_{t,s}(\dd\theta)\dd s\dd t<\infty.
		\end{equation}
		If $\int_I\Ent(\rho_{t_0,s})\dd s\in\R$ for some $t_0\in[0,T)$, the same bound holds on $[t_0,T]$. The curve is locally $AC^2$ in both $(\cE,d)$ and $(\cE,\dE)$ for positive times, and $v$ is its unique minimal conditional continuity-equation velocity, up to $\dd t\,\rho_t$-null sets. Moreover,
		\begin{align}
			v_t&=-\Pi_{\rho_t}(G^{\rho_t}+\beta\xi_t) \in \cT_{\rho_t}\cap\cK_{\rho_t} \quad \text{for a.e. } t \in(0, T), \label{eq:negative-projected-gradient-velocity}\\
			|\dot\rho_t|_d & = |\dot\rho_t|_{\dE} = \norm{v_t}_{L^2(\rho_t)} \quad \text{for a.e. }t\in(0,T).\label{eq:FP-speed-identity}
		\end{align}
\end{enumerate}
	
\end{theorem}

For $(t, s)$ with finite Fisher information $\Ical(f_{t, s}) < \infty$, the weak score in \eqref{eq:FP-joint-score} can also be written as
\begin{equation}\label{eq:weak-score}
	\xi_{t, s}(\theta) = 
	\begin{cases} 
		\frac{2 \nabla \sqrt{f_{t, s}(\theta)}}{\sqrt{f_{t, s}(\theta)}}, & f_{t, s}(\theta) > 0, \\
		0, & f_{t, s}(\theta) = 0.
	\end{cases}
\end{equation}
We use $\xi_{t, s}$ rather than $\nabla \log f_{t, s}$, since no Sobolev regularity of $\log f_{t, s}$ is required.

\section{Chain rules}\label{sec:flowdynamics} 

In Section~\ref{sec:forwardbackward}, we identified the linear functional derivative of the risk and its gradient. We now study how the risk and entropy evolve along $AC^2$ curves. The main objective is to establish the corresponding chain rules and combine them with the velocity representation in Theorem~\ref{thm:fp_wellposedness} to derive the free-energy dissipation identity. It will play a central role in the convergence analysis in Section~\ref{sec:convergence}.

\subsection{Chain rule for the risk functional}\label{sec:chain}

To establish the chain rule for the risk functional, we first need a quantitative first-order expansion in terms of parameter displacements. Lemma~\ref{lem:coupling-Taylor} provides such an expansion with a quadratic remainder. The proof uses the linear functional derivative to express the risk difference along a linear interpolation of probability measures. By introducing a coupling of the endpoint laws, we can rewrite this difference in terms of the risk gradient and control the remainder using the Lipschitz estimates in Proposition~\ref{prop:controlled-force-regularity}. Importantly, the expansion holds for arbitrary conditional couplings, not necessarily optimal ones.

\begin{lemma}\label{lem:coupling-Taylor}
	Suppose Assumptions~\ref{ass:controlled-derivatives}, \ref{ass:stability}, and \ref{ass:force} hold. Let $\rho,\nu\in\cB_R$, and let $\gamma(\dd s,\dd\theta,\dd\vartheta)=\dd s\,\pi_s(\dd\theta,\dd\vartheta)$ be any conditional coupling of $\rho$ and $\nu$, with $\pi_s\in\Pi(\rho_s,\nu_s)$ for a.e. $s\in I$. Then
	\begin{align}
		|\cU(\nu)-\cU(\rho)|&\le M_Rd(\rho,\nu),\label{eq:U-Lipschitz}\\
		\left|\cU(\nu)-\cU(\rho)-\int G_s^\rho(\theta)\cdot(\vartheta-\theta)\dd\gamma\right|&\le C_R\int|\vartheta-\theta|^2\dd\gamma,\label{eq:U-Taylor}
	\end{align}
	where
	\begin{equation}\label{eq:Taylor-constant}
		C_R := \frac12L_{\theta,R}+\frac23L_{\rho,R}(1+2R).
	\end{equation}
	The coupling in \eqref{eq:U-Taylor} need not be optimal.
\end{lemma}

Lemma \ref{lem:tangent-approx} describes the local behavior of an $AC^2$ curve in the conditional Wasserstein space. Intuitively, over a short training time interval, the displacement of parameters under an optimal coupling should be approximated by the minimal velocity field multiplied by the length of the time interval. To make this intuition rigorous, the proof first establishes convergence of the normalized displacements when paired with the countable family of gradient fields in Lemma~\ref{lem:fiber-tangent}. The density of this family and the equality between the metric derivative and the norm of the minimal velocity then yield convergence.

\begin{lemma}\label{lem:tangent-approx}
	Let $\rho \in AC^2([a, b]; (\cP_2^{\rm Leb}(I \times \Theta), d))$, and let $v$ be its minimal conditional continuity-equation velocity. For a.e. $t \in (a, b)$ and every $h \ne 0$ with $t + h \in [a, b]$, choose any conditional optimal coupling $\gamma_h(\dd s,\dd\theta,\dd\vartheta)=\dd s\,\pi_{h,s}(\dd\theta,\dd\vartheta)$, where $\pi_{h, s}\in\Pi_o(\rho_{t,s},\rho_{t+h,s})$ for a.e. $s$. Then
	\begin{equation}\label{eq:strong-displacement}
		\lim_{h\to0}\int\left|\frac{\vartheta-\theta}{h}-v_{t,s}(\theta)\right|^2\dd\gamma_h=0.
	\end{equation}
	In particular,
	\begin{equation}\label{eq:tangent-pushforward}
		\frac{d\bigl(\rho_{t+h},(s,\theta+hv_{t,s}(\theta))_\#\rho_t\bigr)}{|h|}\longrightarrow0.
	\end{equation}
\end{lemma}

Combining these two lemmas, Theorem \ref{thm:conditional-chain-rule} obtains the chain rule for the risk functional along $AC^2$ curves. The Lipschitz continuity of the risk in Lemma~\ref{lem:coupling-Taylor} first ensures its absolute continuity along the curve. To identify its derivative, we apply the coupling expansion to the laws at two nearby training times. After dividing by the time increment, the quadratic remainder vanishes at times where the metric derivative exists, while Lemma~\ref{lem:tangent-approx} allows us to replace the normalized parameter displacements by the minimal velocity field. The resulting chain rule applies to general $AC^2$ curves in $\cB_R$, rather than only to solutions of our Fokker--Planck equation.

\begin{theorem}[Chain rule for the risk]\label{thm:conditional-chain-rule}
	Suppose Assumptions~\ref{ass:controlled-derivatives}, \ref{ass:stability}, and \ref{ass:force} hold. Let $\rho\in AC^2([a,b];(\cP_2^{\rm Leb}(I\times\Theta),d))$ take its values in $\cB_R$, and let $v$ be its minimal conditional continuity-equation velocity. Then $\cU\circ\rho$ is absolutely continuous on $[a,b]$ and
	\begin{equation}\label{eq:conditional-U-chain-rule}
		\frac{\dd}{\dd t}\cU(\rho_t)=\int_I\int_\Theta G_s^{\rho_t}(\theta)\cdot v_{t,s}(\theta)\rho_{t,s}(\dd\theta)\dd s\quad\text{for a.e. }t\in(a,b).
	\end{equation}
	Consequently,
	\begin{align}
		\cU(\rho_t)-\cU(\rho_r)&=\int_r^t\ip{G^{\rho_\tau}}{v_\tau}_{\rho_\tau}\dd\tau\quad\text{for every }a\le r\le t\le b,\label{eq:U-endpoint-chain}\\
		\abs{(\cU\circ\rho)'(t)}&\le M_R\norm{v_t}_{L^2(\rho_t)}\quad\text{for a.e. }t\in(a,b).\notag
	\end{align}
\end{theorem}

\subsection{Chain rule for the entropy functional}

Unlike the risk functional, entropy is not finite on the entire parameter space and its gradient is not necessarily bounded. Nevertheless, Theorem~\ref{thm:fp_wellposedness} allows us to establish a chain rule along the solution to the Fokker--Planck equation. The proof first applies the classical Wasserstein chain rule for entropy at almost every depth. A technical difficulty is to show that the one-sided limits of entropy at the endpoints of a time interval coincide with its actual values there. This is achieved by combining the entropy subgradient inequality with lower semicontinuity. Finally, the joint measurability and integrability of the weak score and velocity allow us to integrate the fiberwise chain rule over the depth.

\begin{proposition}[Chain rule for entropy]\label{prop:conditional-entropy-chain}
	Suppose Assumptions~\ref{ass:controlled-derivatives}, \ref{ass:stability}, and \ref{ass:force} hold. Let $\rho_0\in\cE$, let $\rho$ be the unique solution in Theorem~\ref{thm:fp_wellposedness}, and use its jointly Borel density $f_{t,s}$, weak score $\xi_{t,s}$, and minimal velocity $v_{t,s}$. Then $t\mapsto\Hcal(\rho_t)$ is finite and locally absolutely continuous on $(0,T]$, and for every $0<r\le t\le T$,
	\begin{equation}\label{eq:conditional-entropy-chain}
		\Hcal(\rho_t)-\Hcal(\rho_r)=\int_r^t\int_I\int_\Theta\xi_{\tau,s}(\theta)\cdot v_{\tau,s}(\theta)\,\rho_{\tau,s}(\dd\theta)\dd s\dd\tau.
	\end{equation}
	In particular,
	\begin{equation}\label{eq:conditional-entropy-derivative}
		\frac\dd{\dd t}\Hcal(\rho_t)=\int_I\int_\Theta\xi_{t,s}(\theta)\cdot v_{t,s}(\theta)\,\rho_{t,s}(\dd\theta)\dd s\quad\text{for a.e. }t>0.
	\end{equation}
	If $\Hcal(\rho_0)\in\R$, then $t\mapsto\Hcal(\rho_t)$ is absolutely continuous on $[0,T]$, and \eqref{eq:conditional-entropy-chain} also holds with $r=0$.
\end{proposition}

Combining Theorem~\ref{thm:conditional-chain-rule} and Proposition~\ref{prop:conditional-entropy-chain}, we can express the time derivative of the free energy as the inner product of $G^{\rho_t}+\beta\xi_t$ with the velocity field $v_t$. By Theorem~\ref{thm:fp_wellposedness}, this velocity is the negative projection of $G^{\rho_t}+\beta\xi_t$ onto the moment-tangent subspace. Then Theorem \ref{thm:energy-dissipation} establishes the free-energy dissipation identity.

\begin{theorem}[Free-energy dissipation]\label{thm:energy-dissipation}
	Suppose Assumptions~\ref{ass:controlled-derivatives}, \ref{ass:stability}, and \ref{ass:force} hold. Let $\rho_0\in\cE$ and let $\rho$ be the unique weak conditional Fokker--Planck solution of Theorem~\ref{thm:fp_wellposedness}. For every $0\le t_0<T$ with $\cJ_\beta(\rho_{t_0})<\infty$, the map $t\mapsto\cJ_\beta(\rho_t)$ is absolutely continuous on $[t_0,T]$, and
	\begin{align}
		\frac\dd{\dd t}\cJ_\beta(\rho_t)&=-\norm{\Pi_{\rho_t}(G^{\rho_t}+\beta\xi_t)}_{\rho_t}^2\quad\text{for a.e. }t\in(t_0,T),\label{eq:conditional-energy-identity}\\
		\cJ_\beta(\rho_T)-\cJ_\beta(\rho_{t_0})&=-\int_{t_0}^T\norm{\Pi_{\rho_t}(G^{\rho_t}+\beta\xi_t)}_{\rho_t}^2\dd t.\label{eq:energy-endpoints}
	\end{align}
	In particular, both conclusions hold for every $t_0>0$.
\end{theorem}

\section{Convergence analysis}\label{sec:convergence}

Convergence analysis for optimization in Euclidean spaces often relies on inequalities relating the gradient norm to the objective gap. In general metric spaces, the descending local slope serves as the counterpart of the gradient norm. In the conditional Wasserstein setting, \citet[Proposition~3.4]{BPV} establishes such an identification for the risk functional. We extend this analysis to the entropy-regularized objective under the moment constraints. The resulting characterization, together with the geodesic convexity properties of the free energy, will enable us to establish the Polyak--{\L}ojasiewicz inequality and exponential convergence.

\subsection{Local slope of the free energy}\label{sec:slope}

\begin{definition}[Descending local slope]\label{def:slope}
	For $\rho\in\Dom(\cJ_\beta):=\{\rho\in\cE:\cJ_\beta(\rho)<\infty\}$, the descending local slope of $\cJ_\beta$ with respect to $\dE$ is, as in \citet[Definition~1.2.4]{AGS},
	\begin{equation}\label{eq:local-slope-definition}
		\Slope(\rho):=\limsup_{\substack{\nu\to\rho\text{ in }\dE\\\nu\ne\rho}}\frac{(\cJ_\beta(\rho)-\cJ_\beta(\nu))_+}{\dE(\rho,\nu)}.
	\end{equation}
	We set $\Slope(\rho)=+\infty$ outside $\Dom(\cJ_\beta)$.
\end{definition}

For the results related to the local-slope property, including Theorem \ref{thm:local-slope} and its helper lemmas in the Appendix, we always consider a fixed $\rho\in\Dom(\cJ_\beta)$ and choose a Borel disintegration $s\mapsto\rho_s$. Since $\cU(\rho)<\infty$ and $\Hcal(\rho)<\infty$, the same arguments in Step~2 of Theorem~\ref{thm:fp_wellposedness} show that $\rho_s\ll\dd\theta$ with finite entropy for a.e. $s$. Moreover, we can apply \citet[Theorem~4.44]{cinlar2011probability} to obtain a jointly Borel density $(s,\theta)\mapsto f_s(\theta)$ with $\rho_s=f_s\dd\theta$ for every $s \in I$. The same arguments in Steps~3--4 of Theorem~\ref{thm:fp_wellposedness}, with $s$ as the only parameter, also show that $s\mapsto\Ical(f_s)$ is Borel and, whenever $\int_I\Ical(f_s)\dd s<\infty$, provide a jointly Borel weak score $(s,\theta)\mapsto\xi_s(\theta)$ satisfying
\[
\nabla f_s=f_s\xi_s\quad\text{in }\mathcal D'(\Theta),\qquad \int_\Theta|\xi_s|^2\dd\rho_s=\Ical(f_s)\quad\text{for a.e. }s.
\]
We use these selected $f_s$ and $\xi_s$ in this section.

Geometrically, the descending local slope measures the largest infinitesimal rate of decrease of the free energy per unit distance when the parameter law is perturbed within $\cE$. In Euclidean optimization with smooth equality constraints, the corresponding quantity is the norm of the gradient projected onto the tangent space. Theorem~\ref{thm:local-slope} establishes an analogous result in our constrained Wasserstein setting. Moreover, it shows that the finiteness of the local slope is equivalent to the finiteness of the integrated Fisher information.

\begin{theorem}\label{thm:local-slope}
	Suppose Assumptions~\ref{ass:controlled-derivatives}, \ref{ass:stability}, and \ref{ass:force} hold, and let $\rho\in\Dom(\cJ_\beta)$. If $\rho_s = f_s\dd\theta$ and the integrated Fisher information satisfies $\int_I\Ical(f_s)\dd s<\infty$, then
	\begin{equation}\label{eq:local-slope-equality}
		\Slope(\rho)=\left\|\Pi_\rho\bigl(G^\rho+\beta\xi\bigr)\right\|_\rho=\left(\int_I\int_\Theta\left|\bigl(\Pi_\rho(G^\rho+\beta\xi)\bigr)_s(\theta)\right|^2\rho_s(\dd\theta)\dd s\right)^{1/2},
	\end{equation}
	where $\xi$ is the jointly Borel weak score fixed above. Conversely, if $\Slope(\rho)<\infty$, then $\int_I\Ical(f_s)\dd s<\infty$. Therefore, for $\rho\in\Dom(\cJ_\beta)$, we have 
	\begin{equation}\label{eq:extendedslope}
		|\partial\mathcal J_\beta|(\rho)=
		\begin{cases}
			\|\Pi_\rho(G^\rho+\beta\xi)\|_\rho, & \int_I\mathcal I(f_s)\,ds<\infty, \\[5pt]
			+\infty,
			&\int_I\mathcal I(f_s)\,ds=\infty.
		\end{cases}
	\end{equation}
\end{theorem}

For the proof of Theorem \ref{thm:local-slope}, the main difficulty is that perturbations along moment-tangent directions need not preserve the exact moment constraints. We therefore construct admissible perturbations by moving the parameters along suitable directions and rescaling them to recover the prescribed variance. Besides, to prove that finite local slope implies finite integrated Fisher information, we use the Riesz representation theorem to recover a square-integrable weak score from the directional derivatives of the free energy.

\subsection{Exponential convergence}

To establish global convergence, we investigate the geodesic convexity of the free energy on $\cE$. Lemma~\ref{lem:energy-basic} first establishes the basic properties of the free energy. While the strong geodesic convexity of entropy follows essentially from the geometry of the Carlen--Gangbo constraints, the main difficulty is to quantify the possible nonconvexity of the risk functional. We use Lemma~\ref{lem:coupling-Taylor} to differentiate the risk along spherical conditional geodesics. The regularity estimates of the risk gradient, together with the velocity and acceleration estimates in Proposition~\ref{prop:spherical-geodesic}, allow us to control the variation of this derivative and obtain an explicit geodesic semiconvexity constant. Combining the two convexity estimates provides a sufficient condition for the free energy to be strongly geodesically convex.

\begin{lemma}\label{lem:energy-basic}
	Suppose Assumptions~\ref{ass:controlled-derivatives}, \ref{ass:stability}, and \ref{ass:force} hold. Let $\beta>0$. The following assertions hold.
	\begin{enumerate}[label=\textup{(\roman*)}]
		\item The free energy $\cJ_\beta$ is proper, bounded below, and lower semicontinuous on $(\cE,\dE)$. In particular, its infimum is finite.
		\item For every $\rho^0,\rho^1\in\cE$, let $(\rho^r)_{r\in[0,1]}$ be a spherical conditional geodesic constructed as in Proposition~\ref{prop:spherical-geodesic}. Then, for $0<r<1$,
		\begin{equation}\label{eq:conditional-entropy-convexity}
			\Hcal(\rho^r)\le(1-r)\Hcal(\rho^0)+r\Hcal(\rho^1)
			-\frac{r(1-r)}{2e_{\max}}\dE(\rho^0,\rho^1)^2,
		\end{equation}
		with the usual extended-real interpretation if either endpoint has infinite entropy.
		\item Along every such geodesic and for $r\in[0,1]$,
		\begin{equation}\label{eq:risk-geodesic-convexity}
			\cU(\rho^r)\le(1-r)\cU(\rho^0)+r\cU(\rho^1)
			+\frac{\kappa}{2}r(1-r)\dE(\rho^0,\rho^1)^2,
		\end{equation}
		where
		\begin{equation}\label{eq:kappa-from-force}
			\kappa := L_{\theta,R_{\max}}
			+L_{\rho,R_{\max}}(1+2R_{\max})
			+\frac{M_{R_{\max}}}{R_{\min}}.
		\end{equation}
		The constants $M_{R_{\max}},L_{\theta,R_{\max}}$, and $L_{\rho,R_{\max}}$ are given in \eqref{eq:controlled-force-constants}.
	\end{enumerate}
\end{lemma}

Theorem~\ref{thm:minimizer} is the main convergence result of this paper. Under the condition $\lambda:=\beta/e_{\max}-\kappa>0$, the strong geodesic convexity of entropy dominates the possible nonconvexity of the risk. The resulting convexity inequality ensures that any minimizing sequence is Cauchy, and hence the existence of a minimizer follows from the completeness of $(\cE,\dE)$ without requiring compactness. The same inequality yields uniqueness and a quadratic lower bound on the objective gap. By considering a geodesic joining an arbitrary parameter law to the minimizer, we further obtain the Polyak--{\L}ojasiewicz inequality on $\Dom(\cJ_\beta)$. Finally, combining this inequality with the local slope characterization and the free-energy dissipation identity yields exponential convergence in both the objective value and the intrinsic distance. The energy dissipation equality also identifies the Fokker--Planck solution as a curve of maximal slope.

\begin{theorem}\label{thm:minimizer}
	Suppose Assumptions~\ref{ass:controlled-derivatives}, \ref{ass:stability}, and \ref{ass:force} hold. Let $\beta>0$ and let $\kappa \ge 0$ be a constant such that \eqref{eq:risk-geodesic-convexity} holds for every spherical conditional geodesic in Proposition \ref{prop:spherical-geodesic} (for instance, the constant in \eqref{eq:kappa-from-force}). Assume
	\begin{equation}\label{eq:lambda-positive}
		\lambda:=\frac{\beta}{e_{\max}}-\kappa>0.
	\end{equation}
	Then the following assertions hold.
	\begin{enumerate}[label=\textup{(\roman*)}]
		\item The free energy $\cJ_\beta$ admits a unique minimizer $\rho_*\in\cE$, with $\Hcal(\rho_*)\in\R$. Denote $J_*:=\cJ_\beta(\rho_*)=\inf_{\rho\in\cE}\cJ_\beta(\rho)$. For every $\rho\in\cE$,
		\begin{equation}\label{eq:energy-distance-bound}
			\cJ_\beta(\rho)-J_*\ge\frac\lambda2\dE(\rho,\rho_*)^2.
		\end{equation}
		\item For every $\rho\in\Dom(\cJ_\beta)$, the Polyak--\L{}ojasiewicz inequality holds:
		\begin{equation}\label{eq:metric-PL}
			\cJ_\beta(\rho)-J_*\le\frac{\Slope(\rho)^2}{2\lambda}.
		\end{equation}
		If $\rho_s=f_s\dd\theta$ with $\int_I\Ical(f_s)\dd s<\infty$, then the right-hand side is given by
		\[
		\frac{\Slope(\rho)^2}{2\lambda}
		=\frac{\norm{\Pi_\rho(G^\rho+\beta\xi)}_\rho^2}{2\lambda},
		\]
		where $\xi$ is the jointly Borel weak score in Theorem~\ref{thm:local-slope}. Moreover, $\Slope$ is a strong upper gradient of $\cJ_\beta$ on $(\cE,\dE)$.
		\item For any $\rho_0\in\cE$, let $(\rho_t)_{t\ge0}$ be the unique weak conditional Fokker--Planck solution of \eqref{eq:conditional-FP} given by Theorem~\ref{thm:fp_wellposedness}. For every $t_0\ge0$ such that $\cJ_\beta(\rho_{t_0})<\infty$, the following estimates hold for every $t\ge t_0$:
		\begin{align}
			\cJ_\beta(\rho_t)-J_*
			&\le e^{-2\lambda(t-t_0)}
			\bigl(\cJ_\beta(\rho_{t_0})-J_*\bigr),
			\label{eq:limit_energy_decay}\\
			\dE(\rho_t,\rho_*)
			&\le\left(\frac2\lambda[\cJ_\beta(\rho_{t_0})-J_*]\right)^{1/2}
			e^{-\lambda(t-t_0)}.
			\label{eq:limit_distance_decay}
		\end{align}
		Moreover, the energy-dissipation equality holds for every $t_0\le a\le b<\infty$:
		\begin{equation}\label{eq:metric-EDE}
			\cJ_\beta(\rho_b)
			+\frac12\int_a^b|\dot\rho_t|_{\dE}^2\dd t
			+\frac12\int_a^b\Slope(\rho_t)^2\dd t
			=\cJ_\beta(\rho_a).
		\end{equation}
		By Theorem~\ref{thm:fp_wellposedness}, these conclusions hold for every $t_0>0$, even if $\cJ_\beta(\rho_0)=+\infty$. They hold with $t_0=0$ when $\cJ_\beta(\rho_0)<\infty$.
	\end{enumerate}
\end{theorem}

The condition \eqref{eq:lambda-positive} reflects a balance between entropy regularization, the prescribed variance, and the nonconvexity of the risk functional. It can be satisfied not only by increasing $\beta$, but also by choosing suitably small prescribed variances. Indeed, consider the rescaled variances $\varepsilon e_s$ for $\varepsilon\in(0,1]$, while keeping $m_s$ and $\beta$ fixed. The corresponding radii become $\sqrt{\varepsilon}R_{\min}$ and $\sqrt{\varepsilon}R_{\max}$. Since $\cB_{\sqrt{\varepsilon}R_{\max}}\subseteq\cB_{R_{\max}}$, the risk gradient estimates in Proposition~\ref{prop:controlled-force-regularity} remain valid with the original constants $M_{R_{\max}}$, $L_{\theta,R_{\max}}$, and $L_{\rho,R_{\max}}$, independently of $\varepsilon$. Hence, by the same argument leading to \eqref{eq:kappa-from-force}, we may choose
\[
\kappa=L_{\theta,R_{\max}}
+L_{\rho,R_{\max}}(1+2\sqrt{\varepsilon}R_{\max})
+\frac{M_{R_{\max}}}{\sqrt{\varepsilon}R_{\min}}.
\]
Consequently,
\[
\varepsilon\left(\frac{\beta}{\varepsilon e_{\max}}-\kappa\right)
=\frac{\beta}{e_{\max}}
-\varepsilon L_{\theta,R_{\max}}
-\varepsilon L_{\rho,R_{\max}}(1+2\sqrt{\varepsilon}R_{\max})
-\frac{\sqrt{\varepsilon}M_{R_{\max}}}{R_{\min}}
\longrightarrow \frac{\beta}{e_{\max}}>0
\]
as $\varepsilon\downarrow0$. Therefore, for any fixed $\beta>0$, the condition \eqref{eq:lambda-positive} is satisfied when the prescribed variances are proportionally reduced by a sufficiently small factor $\varepsilon$.

 Intuitively, when we have greater confidence in the prescribed means, we may restrict the parameter distributions to be more concentrated around them. This reduces the region over which optimization is performed and allows convergence to be established with weaker entropy regularization.

Our convergence result is closely related to that of \citet[Theorems~4.1--4.2]{BPV}, who establish convergence to a global minimizer of the original risk by deriving a local Polyak--{\L}ojasiewicz inequality around suitable initializations and requiring the initial risk to be sufficiently small. In contrast, we obtain the Polyak--{\L}ojasiewicz inequality on $\Dom(\cJ_\beta) \subset \cE$ without imposing a small initial risk condition. When a good approximation to an optimal parameterization is available, prescribing suitable means and small variances provides another way to restrict training to a region of low risk, which is similar in spirit to their initialization strategy. Our framework also accommodates other choices of prescribed moments, provided that \eqref{eq:lambda-positive} is satisfied. The trade-off is that we establish convergence to the unique minimizer of the constrained and entropy-regularized objective, which need not be a global minimizer of the original risk.

\section{Neural network examples}\label{sec:NNs}

We now illustrate the applicability of our theoretical results through three neural network examples: softmax attention with a bounded value matrix, an additive model with a smooth activation, and a mean-field neural network with a smooth ReLU-type activation. The purpose of these examples is to demonstrate that Assumptions~\ref{ass:controlled-derivatives}, \ref{ass:stability}, and \ref{ass:force} can be verified through elementary estimates. In particular, we do not require the parameters or activation functions to be bounded. Once these assumptions are verified, Lemma~\ref{lem:energy-basic} provides an explicit geodesic semiconvexity constant $\kappa$ for the risk functional, and Theorem~\ref{thm:minimizer} guarantees global exponential convergence whenever $\beta>\kappa e_{\max}$.

\subsection{Bounded-value softmax attention}

The attention mechanism is a fundamental component of Transformer architectures, allowing each token to aggregate information from other tokens according to their relevance. In standard self-attention, three learnable matrices, known as the query, key, and value matrices, are used to transform the token representations. The query and key vectors determine the relevance between tokens through their inner products, while the value vectors determine the information to be aggregated. Since the interaction between the query and key projections can be expressed through a single bilinear form, we incorporate these two matrices into one matrix $Q$ and allow an additional bias vector $q$. The usual scaling factor in the attention scores can also be absorbed into these parameters.

Let $N\ge1$ be the number of tokens and $E=(\R^d)^N$, with $Z=(z_1,\ldots,z_N)$. Consider the parameter $\theta=(Q,q,r)\in\R^{d\times d}\times\R^d\times\R^{d\times d}$, identified with $\Theta=\R^p$, $p=2d^2+d$, and the residual field $F_s(Z,\theta)=F(Z,\theta)$ whose components are
\begin{align*}
	u_{ik}(Z,Q,q)&=\ip{Qz_i+q}{z_k}, & \alpha_{ik}(Z,Q,q)&=\frac{e^{u_{ik}}}{\sum_{\ell=1}^N e^{u_{i\ell}}},\\
	c_i(Z,Q,q)&=\sum_{k=1}^N\alpha_{ik}z_k, & F_i(Z,\theta)&=V(r)c_i(Z,Q,q),\qquad i=1,\ldots,N.
\end{align*}
Here, $u_{ik}$ measures the relevance of token $k$ to token $i$, and the softmax function converts these scores into nonnegative attention weights $\alpha_{ik}$ summing to one over $k$. The vector $c_i$ is therefore a weighted average of the token representations, and the value matrix $V(r)$ transforms the aggregated information to produce the residual increment of token $i$.

Unlike standard attention, where the value matrix is directly parameterized by an unconstrained matrix, we consider a smooth and bounded matrix-valued function $V(r)$. This choice controls the magnitude of the residual increment and its derivatives while leaving the underlying parameter $r$ unconstrained. For example, $V(r)$ may be obtained by applying a bounded smooth activation function, such as the hyperbolic tangent, componentwise to $r$.

\begin{proposition}\label{prop:model-attention}
	Assume that $V:\R^{d\times d}\to\R^{d\times d}$ is $C^2$ and that, for some finite nonnegative constants $v_0,v_1,v_2$,
	\begin{equation}\label{eq:section2-bounded-value-map}
		\sup_r\norm{V(r)}_{\mathrm{op}}\le v_0,\qquad \sup_r\norm{DV(r)}_{\mathrm{op}}\le v_1,\qquad \sup_r\norm{D^2V(r)}_{\mathrm{op}}\le v_2,
	\end{equation}
	where the derivative norms use the Frobenius norm on parameter directions and the matrix operator norm on the output. Let $z_0^j\in E$ be arbitrary initial token configurations and suppose that each terminal loss $\ell_j\in C^1(E)$ has locally Lipschitz gradient. Then Assumptions~\ref{ass:controlled-derivatives}, \ref{ass:stability}, and \ref{ass:force} hold.
\end{proposition}

Recently, \citet{BarboniEtAl2026} extend the conditional Wasserstein gradient flow framework to infinitely deep and wide Transformers. They establish convergence to global minimizers under an injectivity condition on the neural tangent kernel and a sufficiently small initial risk. Our approach instead exploits the geometry induced by moment constraints and entropy regularization to establish convergence, without requiring the initial risk to be sufficiently small.

\subsection{Additive model with a smooth activation}

In the second example, we consider an additive model. Let $E=\R^{d_x}\times\R$, $Z=(x,y)$, and $\Theta=\R^p$. Given a depth-dependent feature map $\psi_s:\R^{d_x}\to\R^p$, we define the residual field
\begin{equation}\label{eq:section2-additive-F}
	F_s((x,y),a)=\bigl(0,\phi(a\cdot\psi_s(x))\bigr),\qquad a\in\Theta.
\end{equation}
To see how this formulation reproduces the additive model, consider a training data set $\{(x_j,y_j)\}_{j=1}^n$, where $x_j\in\R^{d_x}$ is the input and $y_j\in\R$ is the observed response. We take the terminal loss $\ell_j(x,y)=\frac12|y-y_j|^2$ and the initial state $z_0^j=(x_j,0)$. Given $\rho$, the forward equation with the residual field \eqref{eq:section2-additive-F} yields
\[
Z_s^{j,\rho}=\left(x_j,\int_0^s\int_\Theta\phi(a\cdot\psi_r(x_j))\rho_r(\dd a)\dd r\right).
\]
In particular, the first component remains equal to $x_j$ at every depth, while the second component accumulates the contributions from the preceding layers. Consequently, the risk functional in \eqref{eq:controlled-risk} becomes
\[
\cU(\rho)=\frac1n\sum_{j=1}^n\ell_j(Z_1^{j,\rho})
=\frac{1}{2n}\sum_{j=1}^n\left|\int_0^1\int_\Theta\phi(a\cdot\psi_s(x_j))\rho_s(\dd a)\dd s-y_j\right|^2,
\]
which is precisely the empirical squared-error risk of the additive model.

\begin{proposition}\label{prop:model-additive}
	Suppose that $\phi\in C^2(\R)$ satisfies $\norm{\phi'}_\infty\le L_\phi$ and $\norm{\phi''}_\infty\le H_\phi$ for finite constants $L_\phi,H_\phi$. Assume that $s\mapsto\psi_s(x)$ is Borel for every $x$, and that $\psi_s\in C^2(\R^{d_x};\R^p)$ outside a common Borel null set of depths. Moreover, suppose that, for every $K>0$,
	\begin{equation}\label{eq:section2-psi-local-C2}
		\esssup_{s\in I}\sup_{|x|\le K}\bigl(|\psi_s(x)|+\norm{D\psi_s(x)}+\norm{D^2\psi_s(x)}\bigr)<\infty,
	\end{equation}
	and that there are nonnegative functions $\beta_0,\beta_1\in L^1(I)$ such that, for a.e. $s\in I$ and all $x\in\R^{d_x}$,
	\begin{equation}\label{eq:section2-psi-global-growth}
		|\psi_s(x)|\le\beta_0(s)+\beta_1(s)|x|.
	\end{equation}
	 Then Assumptions~\ref{ass:controlled-derivatives}, \ref{ass:stability}, and \ref{ass:force} hold.
\end{proposition}

\subsection{Smooth-ReLU mean-field neural network}

In the third example, we consider a residual field given by a neural network with one hidden layer. Let $E=\R^d$ and let $h$ be the hidden width. Consider the parameter $(W,b)\in\R^{h\times d}\times\R^h$, where $W$ and $b$ are the weight matrix and bias vector, respectively. For notational simplicity, denote the matrix $A=[W\ b]\in\R^{h\times(d+1)}$, so that $\Theta=\R^p$ with $p=h(d+1)$. The parameter norm is the Frobenius norm. We further introduce a prescribed depth-dependent output weight matrix $s \mapsto O_s\in\R^{d\times h}$. For $x\in\R^d$, let $\bar x=(x,1)$ and define
\begin{equation}\label{eq:section2-relu-F}
	F_s(x,A)=O_s\phi(A\bar x).
\end{equation}
Here, the activation function $\phi\in C^2(\R)$ acts componentwise and need not be bounded. Instead, we require its first and second derivatives to be bounded, allowing for smooth approximations of the ReLU activation, such as the softplus function.

\begin{proposition}\label{prop:model-smooth-relu}
	Suppose that $s\mapsto O_s\in\R^{d\times h}$ is Borel with $\esssup_{s\in I}\norm{O_s}_{\mathrm{op}}\le O_*<\infty$, and that $\phi$ satisfies, for finite nonnegative constants $c_\phi,L_\phi,H_\phi$,
	\begin{equation}\label{eq:section2-relu-activation}
		|\phi(0)|\le c_\phi,\qquad \norm{\phi'}_\infty\le L_\phi,\qquad \norm{\phi''}_\infty\le H_\phi.
	\end{equation}
	Suppose that the terminal losses $\ell_j\in C^1(E)$ have locally Lipschitz gradients and that the initial states $z_0^j\in E$ are arbitrary. Then Assumptions~\ref{ass:controlled-derivatives}, \ref{ass:stability}, and \ref{ass:force} hold.
\end{proposition}

\section*{Statement on AI use}
The author proposed the research idea and directed the study. ChatGPT (OpenAI) and Gemini (Google) were used extensively to develop and refine technical proofs, organize the literature, improve the writing, and prepare the \LaTeX{} manuscript. The author has revised and independently verified all proofs and cited references, with particular care taken to clarify the proof ideas, improve readability, and avoid gaps in the proofs. The author takes full responsibility for the correctness, originality, and presentation of the work.

\bibliographystyle{apalike}
\bibliography{ref.bib}

\clearpage
\appendix
\phantomsection
\addcontentsline{toc}{section}{Appendix}
\addtocontents{toc}{\protect\setcounter{tocdepth}{0}}

\section{Proofs of Section \ref{sec:setting}}

\begin{proof}[{\bf Proof of Proposition \ref{prop:geometry}}]
	For each $\rho\in\cE$, choose a Borel representative $s\mapsto\rho_s$. Since the moment constraints hold for a.e. $s$, the exceptional set $N_\rho := \left\{ s\in I: \rho_s\notin\cE_s \right\}$ has Lebesgue measure zero. For $\rho,\nu\in\cE$, the set $I_{\rho,\nu} := I\setminus(N_\rho\cup N_\nu)$ has full Lebesgue measure, and $\rho_s,\nu_s\in\cE_s$ for every $s\in I_{\rho,\nu}$. On this set, $d_s(\rho_s, \nu_s)$ satisfies the formula \eqref{eq:fiber-distance}. Since $s\mapsto R_s$ and $s\mapsto W_2(\rho_s,\nu_s)$ are Borel, the integrand has a Borel version on $I$. Hence the integral in \eqref{eq:intrinsic-dist} is well-defined.
	
	By \citet[Theorem~3.5]{CG}, $d_s$ is a metric on $\cE_s$. Nonnegativity and symmetry of $\dE$ follow immediately. If $\dE(\rho,\nu)=0$, then $d_s(\rho_s, \nu_s) = 0$ for a.e. $s$. Restricting to the full-measure set $I_{\rho,\nu}$ gives $\rho_s=\nu_s$ for a.e. $s$. Thus, $\rho=\nu$ as probability measures on $I\times\Theta$.
	
	For $\rho,\nu,\sigma\in\cE$, define $I_{\rho,\nu,\sigma} := I\setminus (N_\rho\cup N_\nu\cup N_\sigma)$. This set has full Lebesgue measure, and for every $s\in I_{\rho,\nu,\sigma}$ all three fibers belong to $\cE_s$. Hence
	$ d_s(\rho_s, \sigma_s) \le d_s(\rho_s, \nu_s) + d_s(\nu_s, \sigma_s)$ for a.e. $s$. Minkowski's inequality then gives
	\begin{align*}
		\dE(\rho,\sigma)
		&=
		\left( \int_I d_s(\rho_s, \sigma_s)^2\dd s \right)^{1/2} \le \left( \int_I \bigl[ d_s(\rho_s, \nu_s) + d_s(\nu_s, \sigma_s) \bigr]^2 \dd s \right)^{1/2} \le \dE(\rho, \nu) + \dE(\nu, \sigma).
	\end{align*}
	Therefore, $\dE$ is a metric.
	
	Next, for $z\in[0,1]$, we have $z\le\arcsin z\le\frac{\pi}{2}z$. Thus, for a.e. $s$,
	\[
	W_2(\rho_s,\nu_s) \le d_s(\rho_s, \nu_s) \le \frac{\pi}{2} W_2(\rho_s,\nu_s).
	\]
	Squaring and integrating over $I$ yields
	\eqref{eq:metric-comparison}.
	
	It remains to prove completeness. Let $(\rho^n)$ be a
	$\dE$-Cauchy sequence in $\cE$. By
	\eqref{eq:metric-comparison}, it is $d$-Cauchy. The space
	$(\cP_2^{\rm Leb}(I\times\Theta),d)$ is complete by
	\citet[Proposition~2.3]{BPV}; hence there exists
	$\rho\in\cP_2^{\rm Leb}(I\times\Theta)$ such that $d(\rho^n,\rho)\longrightarrow0$. After extracting a subsequence $(\rho^{n_k})$, we may assume that $W_2(\rho_s^{n_k},\rho_s)\longrightarrow0$ for a.e. $s$.
	
	For each $n$, let $N_n$ be a null set outside which $\rho_s^n\in\cE_s$, and define $N_*:=\bigcup_{n=1}^\infty N_n$, which still has Lebesgue measure zero. Let $N_{\rm conv}$ denote the null set outside which the preceding
	fiberwise $W_2$ convergence holds. Then, for every $s\in I\setminus(N_*\cup N_{\rm conv})$, we have $\rho_s^{n_k}\in\cE_s$ for every $k$ and $W_2(\rho_s^{n_k},\rho_s) \longrightarrow 0$. Wasserstein-$2$ convergence preserves first and second moments. Consequently,
	\begin{align*}
		\int_\Theta\theta\,\rho_s(\dd\theta)
		&=
		\lim_{k\to\infty}
		\int_\Theta\theta\,\rho_s^{n_k}(\dd\theta)
		=
		m_s,\\
		\int_\Theta|\theta-m_s|^2\rho_s(\dd\theta)
		&=
		\lim_{k\to\infty}
		\int_\Theta|\theta-m_s|^2
		\rho_s^{n_k}(\dd\theta)
		=
		R_s^2.
	\end{align*}
	Hence, $\rho_s\in\cE_s$ for a.e. $s$, and $\rho\in\cE$ follows.	Finally,
	\[
	\dE(\rho^n,\rho) \le\frac{\pi}{2}d(\rho^n,\rho) \longrightarrow 0.
	\]
	Then $(\cE,\dE)$ is complete.
\end{proof}

\begin{proof}[{\bf Proof of Proposition \ref{prop:spherical-geodesic}}]
	The Borel measurability of $s\mapsto\pi_s$ follows from the proof of \citet[Proposition~2.2]{BPV}. Since $(r,s,\theta,\vartheta)\mapsto X_{r,s}(\theta,\vartheta)$ is Borel, the map $(r,s)\longmapsto(X_{r,s})_\#\pi_s$ is also Borel.
	
	For a.e. $s$, the moment constraints give
	\begin{align}
		\int_{\Theta\times\Theta}
		|\theta-m_s|^2\dd\pi_s
		&=
		\int_{\Theta\times\Theta}
		|\vartheta-m_s|^2\dd\pi_s
		=R_s^2,
		\label{eq:geodesic-endpoint-second-moments}\\
		W_2(\rho_s^0,\rho_s^1)^2
		&=
		\int_{\Theta\times\Theta}
		|\theta-\vartheta|^2\dd\pi_s =
		2R_s^2
		-2
		\int_{\Theta\times\Theta}
		(\theta-m_s)\cdot(\vartheta-m_s)\dd\pi_s. \nonumber
	\end{align}
	By \eqref{eq:conditional-geodesic-angle}, we have $W_2(\rho_s^0,\rho_s^1) = 2R_s\sin\frac{\alpha_s}{2}$ and
	\begin{equation}\label{eq:geodesic-inner-product}
		\int_{\Theta\times\Theta}
		(\theta-m_s)\cdot(\vartheta-m_s)\dd\pi_s
		=
		R_s^2\cos\alpha_s
		\qquad\text{for a.e. }s.
	\end{equation}
	
	The map $X_{r,s}$ satisfies moment constraints for a.e. $s$:
	\begin{align*}
		& \int_{\Theta\times\Theta} \bigl(X_{r,s}(\theta,\vartheta)-m_s\bigr) \dd\pi_s = 0, \\
		&\int_{\Theta\times\Theta}
		|X_{r,s}(\theta,\vartheta)-m_s|^2\dd\pi_s =
		R_s^2
		\left[
		a_r(\alpha_s)^2+b_r(\alpha_s)^2
		+2a_r(\alpha_s)b_r(\alpha_s)\cos\alpha_s
		\right] =R_s^2,
	\end{align*}
	where \eqref{eq:geodesic-inner-product} is used. It indicates $\rho_s^r\in\cE_s$ for a.e. $s$ and for every $r$. Then $\rho^r\in\cE$.
	
	Next, we prove the geodesic property. If $\alpha_s=0$, then $\rho_s^0=\rho_s^1$ and the curve $\rho^r_s$ is constant. Assume $\alpha_s>0$ and define
	\begin{equation}\label{eq:geodesic-orthogonal-coordinate}
		Q_s(\theta,\vartheta)
		:=
		\frac{
			(\vartheta-m_s)
			-\cos\alpha_s\,(\theta-m_s)
		}{
			\sin\alpha_s
		}.
	\end{equation}
	Equations
	\eqref{eq:geodesic-endpoint-second-moments} and
	\eqref{eq:geodesic-inner-product} give
	\[
	\int_{\Theta\times\Theta}
	|Q_s(\theta,\vartheta)|^2\dd\pi_s
	=R_s^2,
	\qquad
	\int_{\Theta\times\Theta}
	(\theta-m_s)\cdot
	Q_s(\theta,\vartheta)\dd\pi_s
	=0.
	\]
	The interpolation can therefore be written as
	\begin{equation}\label{eq:great-circle-representation}
		X_{r,s}(\theta,\vartheta)-m_s
		=
		\cos(r\alpha_s)(\theta-m_s)
		+\sin(r\alpha_s)Q_s(\theta,\vartheta).
	\end{equation}
	For $r,u\in[0,1]$,
	\begin{align*}
		\int_{\Theta\times\Theta}
		\bigl(X_{r,s}(\theta,\vartheta)-m_s\bigr)
		\cdot
		\bigl(X_{u,s}(\theta,\vartheta)-m_s\bigr)
		\dd\pi_s &=
		R_s^2\cos((r-u)\alpha_s),\\
		\int_{\Theta\times\Theta}
		|X_{r,s}(\theta,\vartheta)
		-X_{u,s}(\theta,\vartheta)|^2
		\dd\pi_s & =
		4R_s^2
		\sin^2\left(
		\frac{|r-u|\alpha_s}{2}
		\right).
	\end{align*}
	Since $(X_{r,s},X_{u,s})_\#\pi_s$
	is a coupling of $\rho_s^r$ and $\rho_s^u$,
	\[
	W_2(\rho_s^r,\rho_s^u)
	\le
	2R_s
	\sin\left(
	\frac{|r-u|\alpha_s}{2}
	\right).
	\]
	Using \eqref{eq:fiber-distance} and
	$0\le\alpha_s\le\pi/2$, we obtain
	\begin{align}
		d_s(\rho_s^r,\rho_s^u)
		&\le
		2R_s
		\arcsin\left[
		\sin\left(
		\frac{|r-u|\alpha_s}{2}
		\right)
		\right] =
		R_s|r-u|\alpha_s.
		\label{eq:fiber-geodesic-upper}
	\end{align}
	For $0\le u\le r\le1$, the triangle inequality for
	$d_s$ and \eqref{eq:fiber-geodesic-upper} give
	\begin{align*}
		R_s\alpha_s
		&=
		d_s(\rho_s^0,\rho_s^1) \le
		d_s(\rho_s^0,\rho_s^u)
		+d_s(\rho_s^u,\rho_s^r)
		+d_s(\rho_s^r,\rho_s^1) \\
		& \le
		R_s\alpha_s
		\bigl[u+(r-u)+(1-r)\bigr] =
		R_s\alpha_s.
	\end{align*}
	Thus all inequalities are equalities, and, for a.e. $s$,
	\begin{equation}\label{eq:fiber-constant-speed}
		d_s(\rho_s^r,\rho_s^u)
		=
		|r-u|R_s\alpha_s
		=
		|r-u|
		d_s(\rho_s^0,\rho_s^1).
	\end{equation}
	It yields
	\[\dE(\rho^r,\rho^u)^2
	=
	|r-u|^2\dE(\rho^0,\rho^1)^2,
	\]
	and proves \eqref{eq:conditional-constant-speed}.
	
	Finally, we prove the kinematic identities. Differentiating \eqref{eq:conditional-spherical-map} in $r$ gives \eqref{eq:spherical-velocity}, and a second differentiation gives \eqref{eq:spherical-acceleration}. For a.e. $s$, since $\int_{\Theta\times\Theta} |X_{r,s}(\theta,\vartheta)-m_s|^2 \dd\pi_s =R_s^2$, we have
	\begin{align*}
		\frac{\dd}{\dd r}
		\int_{\Theta\times\Theta}
		|\partial_rX_{r,s}(\theta,\vartheta)|^2
		\dd\pi_s
		&=
		2
		\int_{\Theta\times\Theta}
		\partial_rX_{r,s}(\theta,\vartheta)
		\cdot
		\partial_{rr}X_{r,s}(\theta,\vartheta)
		\dd\pi_s\\
		&=
		-\alpha_s^2
		\frac{\dd}{\dd r}
		\int_{\Theta\times\Theta}
		|X_{r,s}(\theta,\vartheta)-m_s|^2
		\dd\pi_s\\
		&=0.
	\end{align*}
	At $r=0$,
	\[
	\partial_rX_{0,s}(\theta,\vartheta)
	=
	\frac{\alpha_s}{\sin\alpha_s}
	\left[
	(\vartheta-m_s)
	-\cos\alpha_s(\theta-m_s)
	\right],
	\]
	and hence, using \eqref{eq:geodesic-inner-product},
	\[
	\int_{\Theta\times\Theta}
	|\partial_rX_{0,s}(\theta,\vartheta)|^2
	\dd\pi_s
	=
	R_s^2\alpha_s^2.
	\]
	This proves \eqref{eq:fiber-geodesic-speed}. Since, for a.e. $s$, $R_s\alpha_s = d_s(\rho_s^0,\rho_s^1)$, integration gives
	\[
	\norm{\partial_rX_r}_{L^2(\bar\gamma)}^2
	=
	\int_I R_s^2\alpha_s^2\dd s
	=
	\dE(\rho^0,\rho^1)^2,
	\]
	which proves \eqref{eq:conditional-geodesic-speed-L2}. Moreover,
	\[
	X_{r,s}(\theta,\vartheta)
	-X_{u,s}(\theta,\vartheta)
	=
	\int_u^r
	\partial_aX_{a,s}(\theta,\vartheta)\dd a,
	\]
	so Minkowski's inequality yields
	\begin{align*}
		\norm{X_r-X_u}_{L^2(\bar\gamma)}
		&\le
		\int_{\min\{r,u\}}^{\max\{r,u\}}
		\norm{\partial_aX_a}_{L^2(\bar\gamma)}
		\dd a =
		|r-u|\,\dE(\rho^0,\rho^1).
	\end{align*}
	This proves \eqref{eq:spherical-map-increment}. Finally, by \eqref{eq:spherical-acceleration}, Cauchy--Schwarz, and the constraint,
	\begin{align*}
		\int
		|\partial_{rr}X_{r,s}(\theta,\vartheta)|
		\dd\bar\gamma
		&=
		\int_I
		\alpha_s^2
		\int_{\Theta\times\Theta}
		|X_{r,s}(\theta,\vartheta)-m_s|
		\dd\pi_s
		\dd s \le
		\int_I\alpha_s^2R_s\dd s =
		\int_I
		\frac{
			d_s(\rho_s^0,\rho_s^1)^2
		}{R_s}\dd s\\
		&\le
		\frac{1}{R_{\min}}
		\int_I
		d_s(\rho_s^0,\rho_s^1)^2\dd s =
		\frac{
			\dE(\rho^0,\rho^1)^2
		}{R_{\min}}.
	\end{align*}
	This proves \eqref{eq:spherical-acceleration-L1}.
\end{proof}

\begin{proof}[{\bf Proof of \eqref{eq:tangent-definitions-equal} in Remark \ref{rem:tangent}}]
	We prove the three inclusions
	\[
	\overline{
		\{\nabla_\theta\Phi:
		\Phi\in C_c^\infty((0,1)\times\Theta)\}
	}^{L^2(\rho)}
	\subset
	\overline{
		\{\nabla_\theta\Phi:
		\Phi\in C_c^\infty(I\times\Theta)\}
	}^{L^2(\rho)}
	\subset
	\cT_\rho
	\]
	and
	\[
	\cT_\rho
	\subset
	\overline{
		\{\nabla_\theta\Phi:
		\Phi\in C_c^\infty((0,1)\times\Theta)\}
	}^{L^2(\rho)}.
	\]
	
	We begin with the middle inclusion.  Let
	$\Phi\in C_c^\infty(I\times\Theta)$.  There is a compact set
	$K\Subset\Theta$ such that
	\[
	\Phi(s,\theta)=0
	\qquad
	\text{for }s\in I,\ \theta\notin K.
	\]
	In particular,
	$\nabla_\theta\Phi$ is uniformly continuous on $I\times\Theta$:
	for every $\varepsilon>0$ there exists $\delta>0$ such that
	\begin{equation}\label{eq:joint-potential-uniform-continuity}
		|s-r|<\delta
		\quad\Longrightarrow\quad
		\sup_{\theta\in\Theta}
		\abs{
			\nabla_\theta\Phi(s,\theta)
			-\nabla_\theta\Phi(r,\theta)
		}
		<\varepsilon.
	\end{equation}
	Indeed, it is enough to use uniform continuity on the compact set
	$I\times K$, since both gradients vanish outside $K$.
	
	Choose a partition $0 = r_0<r_1<\cdots<r_N=1$, $\max_{1\le j\le N}(r_j-r_{j-1})<\delta$, and choose $s_j\in[r_{j-1},r_j]$.  Let
	\[
	I_j=
	\begin{cases}
		[r_{j-1},r_j),&1\le j<N,\\
		[r_{N-1},r_N],&j=N,
	\end{cases}
	\]
	and define
	\[
	W_\varepsilon(s,\theta)
	:=
	\sum_{j=1}^N
	\mathbf 1_{I_j}(s)
	\nabla_\theta\Phi(s_j,\theta).
	\]
	For each $j$,
	\[
	\phi_j(\theta):=\Phi(s_j,\theta)
	\in C_c^\infty(\Theta),
	\]
	while $\mathbf 1_{I_j}\in L^\infty(I)$.  Hence, $W_\varepsilon$ belongs to the generating class in \eqref{eq:ambient-tangent}.  Moreover, if $s\in I_j$, then $|s-s_j|<\delta$, and therefore $\abs{W_\varepsilon(s,\theta)-\nabla_\theta\Phi(s,\theta)} < \varepsilon$ for every $\theta \in \Theta$.
	
	Since $\rho$ is a probability measure,
	\begin{align}
		\norm{ W_\varepsilon-\nabla_\theta\Phi }_{L^2(\rho)}^2 &= \int_{I\times\Theta} \abs{W_\varepsilon(s,\theta) -\nabla_\theta\Phi(s,\theta)}^2 \dd\rho \le \varepsilon^2. \label{eq:joint-potential-product-approx}
	\end{align}
	Thus, $\nabla_\theta\Phi\in\cT_\rho$.  Taking the
	$L^2(\rho)$ closure gives
	\begin{equation}\label{eq:smooth-up-to-boundary-in-T}
		\overline{\{\nabla_\theta\Phi: \Phi\in C_c^\infty(I\times\Theta)\} }^{L^2(\rho)} \subset \cT_\rho.
	\end{equation}
	
	We next prove the reverse inclusion using potentials supported away
	from the depth endpoints.  It is enough to consider one elementary
	generator
	\[
	W(s,\theta)
	=
	\eta(s)\nabla\phi(\theta),
	\qquad
	\eta\in L^\infty(I),\quad
	\phi\in C_c^\infty(\Theta).
	\]
	We first construct
	$\eta_n\in C_c^\infty((0,1))$ such that
	\begin{equation}\label{eq:eta-smooth-interior-approx}
		\norm{\eta_n-\eta}_{L^2(I)}
		\longrightarrow0.
	\end{equation}
	For completeness, extend $\eta$ by zero to a function
	$\widetilde\eta\in L^2(\R)$.  Choose
	$\chi_n\in C_c^\infty((0,1))$, $n\ge4$, such that
	\[
	0\le\chi_n\le1,\qquad
	\chi_n=1
	\ \text{on }\left[\frac2n,1-\frac2n\right],
	\qquad
	\supp\chi_n
	\subset
	\left[\frac1n,1-\frac1n\right].
	\]
	Then, by dominated convergence,
	\begin{equation}\label{eq:depth-cutoff-convergence}
		\norm{\chi_n\eta-\eta}_{L^2(I)}
		\longrightarrow0.
	\end{equation}
	Let $\varphi_\varepsilon$ be a standard mollifier on $\R$.
	For every $n$, choose $0 < \varepsilon_n < \frac1{2n}$ sufficiently small that
	\[
	\norm{ \varphi_{\varepsilon_n}*(\chi_n\widetilde\eta)-\chi_n\widetilde\eta}_{L^2(\R)} < \frac1n.
	\]
	Set $\eta_n := \varphi_{\varepsilon_n} * (\chi_n \widetilde\eta).$ Since $\supp(\chi_n\widetilde\eta) \subset \left[\frac1n,1-\frac1n\right]$ and $\varepsilon_n<1/(2n)$, we have $\supp\eta_n \subset	\left[\frac1{2n},1-\frac1{2n}\right]$. Hence, $\eta_n\in C_c^\infty((0,1))$. Equations \eqref{eq:depth-cutoff-convergence} and the preceding mollification estimate give
	\[
	\norm{\eta_n-\eta}_{L^2(I)}
	\le
	\norm{\eta_n-\chi_n\eta}_{L^2(I)}
	+\norm{\chi_n\eta-\eta}_{L^2(I)}
	\longrightarrow0,
	\]
	which proves \eqref{eq:eta-smooth-interior-approx}.
	
	Now define $\Phi_n(s,\theta) := \eta_n(s)\phi(\theta)$. Then
	\[
	\Phi_n\in C_c^\infty((0,1)\times\Theta),
	\qquad
	\nabla_\theta\Phi_n(s,\theta)
	=
	\eta_n(s)\nabla\phi(\theta).
	\]
	Since the first marginal of $\rho$ is Lebesgue measure,
	\begin{align}
		\norm{
			\nabla_\theta\Phi_n
			-\eta\nabla\phi
		}_{L^2(\rho)}^2
		& = 
		\int_I
		|\eta_n(s)-\eta(s)|^2
		\left(
		\int_\Theta
		|\nabla\phi(\theta)|^2
		\rho_s(\dd\theta)
		\right)\dd s
		\nonumber\\
		& \le \norm{\nabla\phi}_{L^\infty(\Theta)}^2 \norm{\eta_n-\eta}_{L^2(I)}^2 \longrightarrow 0.
		\label{eq:product-generator-interior-approx}
	\end{align}
	Thus, every elementary generator of $\cT_\rho$ lies in $\overline{ \{\nabla_\theta\Phi: \Phi\in C_c^\infty((0,1)\times\Theta)\} }^{L^2(\rho)}$. The same is true for every finite sum of such generators. Taking the $L^2(\rho)$ closure in the definition of $\cT_\rho$ yields
	\begin{equation}\label{eq:T-in-interior-smooth}
		\cT_\rho
		\subset
		\overline{
			\{\nabla_\theta\Phi:
			\Phi\in C_c^\infty((0,1)\times\Theta)\}
		}^{L^2(\rho)}.
	\end{equation}
	
	It remains only to compare the two smooth test classes.  If
	$\Phi\in C_c^\infty((0,1)\times\Theta)$, then $\supp \Phi \Subset(0,1)\times\Theta$. Hence, there exist $\delta>0$ and a compact $K\Subset\Theta$ such that $\supp \Phi \subset [\delta, 1 - \delta]\times K$.
	
	Therefore, $\Phi$ vanishes on neighborhoods of $s=0$ and $s=1$.
	Extending $\Phi$ by zero in the depth variable gives a smooth function
	on a neighborhood of $I\times\Theta$.  Consequently, $C_c^\infty((0,1)\times\Theta) \subset C_c^\infty(I\times\Theta)$, and hence
	\begin{equation}\label{eq:interior-smooth-in-boundary-smooth}
		\overline{
			\{\nabla_\theta\Phi:
			\Phi\in C_c^\infty((0,1)\times\Theta)\}
		}^{L^2(\rho)}
		\subset
		\overline{
			\{\nabla_\theta\Phi:
			\Phi\in C_c^\infty(I\times\Theta)\}
		}^{L^2(\rho)}.
	\end{equation}
	
	Combining \eqref{eq:smooth-up-to-boundary-in-T}, \eqref{eq:T-in-interior-smooth}, and \eqref{eq:interior-smooth-in-boundary-smooth} proves \eqref{eq:tangent-definitions-equal}.
\end{proof}

\begin{proof}[{\bf Proof of Lemma \ref{lem:fiber-tangent}}]
	We first prove \eqref{eq:countable-tangent-core}.  Choose the family
	$\{\phi_k\}_{k\ge1}$ so that, for every
	$\phi\in C_c^\infty(\Theta)$, there is a sequence
	$(\phi_{k_n})_{n\ge1}$ satisfying
	\begin{equation}\label{eq:spatial-C1-dense}
		\norm{\phi_{k_n}-\phi}_{C^1(\Theta)}
		\longrightarrow0.
	\end{equation}
	Let
	\[
	\mathscr S
	:=
	\operatorname{span}
	\{\mathbf 1_A:A\in\mathscr A\}.
	\]
	Since $\mathscr A$ consists of intervals with rational endpoints,
	$\mathscr S$ is dense in $L^2(I)$.
	
	Set
	\[
	\mathscr C
	:=
	\operatorname{span}
	\left\{
	\mathbf 1_A(s)\nabla\phi_k(\theta):
	A\in\mathscr A,\ k\in\mathbb N
	\right\}.
	\]
	Every element of $\mathscr C$ belongs to the generating class in \eqref{eq:ambient-tangent}; hence $\overline{\mathscr C}^{L^2(\rho)} \subset \cT_\rho$.
	
	For the reverse inclusion, it is enough to approximate one generator $\eta(s)\nabla\phi(\theta)$, with $\eta\in L^\infty(I)$ and $\phi\in C_c^\infty(\Theta)$. Choose $\eta_n\in\mathscr S$ such that $\norm{\eta_n-\eta}_{L^2(I)}
	\longrightarrow0$. 	For fixed $n$, write
	\[
	\eta_n(s)
	=
	\sum_{\ell=1}^{N_n}
	a_{\ell,n}\mathbf 1_{A_{\ell,n}}(s),
	\qquad
	A_{\ell,n}\in\mathscr A.
	\]

	For every $\ell$, choose $\phi_{k_{\ell,m}}$ as in
	\eqref{eq:spatial-C1-dense}. Then
	\begin{align*}
		\norm{
			\mathbf 1_{A_{\ell,n}}
			\bigl(
			\nabla\phi_{k_{\ell,m}}
			-\nabla\phi
			\bigr)
		}_{L^2(\rho)}^2 & =
		\int_{A_{\ell,n}}
		\int_\Theta
		\left|
		\nabla\phi_{k_{\ell,m}}(\theta)
		-\nabla\phi(\theta)
		\right|^2
		\rho_s(\dd\theta)\dd s\\
		& \le
		\norm{
			\nabla\phi_{k_{\ell,m}}
			-\nabla\phi
		}_{L^\infty(\Theta)}^2
		\longrightarrow0.
	\end{align*}
	Thus $\eta_n\nabla\phi\in
	\overline{\mathscr C}^{L^2(\rho)}$ for every $n$. Furthermore, since the first marginal of $\rho$ is Lebesgue measure,
	\begin{align*}
		\norm{
			(\eta_n-\eta)\nabla\phi
		}_{L^2(\rho)}^2 & =
		\int_I
		|\eta_n(s)-\eta(s)|^2
		\left(
		\int_\Theta
		|\nabla\phi(\theta)|^2
		\rho_s(\dd\theta)
		\right)\dd s
		\notag\\
		&\le
		\norm{\nabla\phi}_{L^\infty(\Theta)}^2
		\norm{\eta_n-\eta}_{L^2(I)}^2
		\longrightarrow0.
	\end{align*}
	This gives $\eta(s)\nabla\phi(\theta) \in\overline{\mathscr C}^{L^2(\rho)}$ and $\cT_\rho \subset\overline{\mathscr C}^{L^2(\rho)}$. Notice that the family $\mathscr C$ is independent of $\rho$.
	
	We now prove the fiberwise characterization.  Suppose first that
	$w\in\cT_\rho$.  By \eqref{eq:countable-tangent-core}, there are
	$w^n\in\mathscr C$ such that $\norm{w^n-w}_{L^2(\rho)} \longrightarrow 0$.  Define
	\[
	a_n(s)
	:=
	\int_\Theta
	|w_s^n(\theta)-w_s(\theta)|^2
	\rho_s(\dd\theta).
	\]
	Then
	\[
	\int_I a_n(s)\dd s
	=
	\norm{w^n-w}_{L^2(\rho)}^2
	\longrightarrow0.
	\]
	After passing to a subsequence, still denoted by $n$, we have $a_n(s) \longrightarrow 0$ for a.e. $s$.
	
	For every $n$ and every $s$, the field $w_s^n$ is a finite linear
	combination of gradients $\nabla\phi_k$. Hence, for a.e. $s$,
	\[
	w_s^n
	\in
	\overline{
		\{\nabla\phi:\phi\in C_c^\infty(\Theta)\}
	}^{L^2(\rho_s)}
	\qquad\text{for every }n.
	\]
	Since this fiber space is closed in $L^2(\rho_s)$ and
	$w_s^n\to w_s$ there, we conclude that
	\[
	w_s\in
	\overline{
		\{\nabla\phi:\phi\in C_c^\infty(\Theta)\}
	}^{L^2(\rho_s)}
	\qquad\text{for a.e. }s.
	\]
	
	Conversely, suppose that
	\begin{equation}\label{eq:fiber-tangent-assumption}
		w_s\in
		\overline{
			\{\nabla\phi:\phi\in C_c^\infty(\Theta)\}
		}^{L^2(\rho_s)}
		\qquad\text{for a.e. }s.
	\end{equation}
	Let $z\in\cT_\rho^\perp$.  For every
	$A\in\mathscr A$ and $k\in\mathbb N$,
	\begin{equation}\label{eq:orthogonality-rational-interval}
		0
		=
		\ip{
			z
		}{
			\mathbf 1_A\nabla\phi_k
		}_{L^2(\rho)}
		=
		\int_A
		\left(
		\int_\Theta
		z_s(\theta)\cdot\nabla\phi_k(\theta)
		\rho_s(\dd\theta)
		\right)\dd s.
	\end{equation}
	Set
	\[
	g_k(s)
	:=
	\int_\Theta
	z_s(\theta)\cdot\nabla\phi_k(\theta)
	\rho_s(\dd\theta).
	\]
	By Cauchy--Schwarz,
	\begin{align*}
		\int_I|g_k(s)|\dd s
		&\le
		\norm{\nabla\phi_k}_{L^\infty}
		\int_I
		\left(
		\int_\Theta|z_s|^2\dd\rho_s
		\right)^{1/2}\dd s \le
		\norm{\nabla\phi_k}_{L^\infty}
		\norm{z}_{L^2(\rho)}
		<\infty.
	\end{align*}
	Thus $g_k\in L^1(I)$.  Since
	\eqref{eq:orthogonality-rational-interval} holds for every interval with rational endpoints, it follows that $g_k(s)=0$, for a.e. $s$.
	
	Because $k\in\mathbb N$ is countable, there exists a single
	full-measure set $I_0\subset I$ such that, for every $s\in I_0$,
	\begin{equation}\label{eq:orthogonality-countable-core-fiber}
		\int_\Theta
		z_s(\theta)\cdot\nabla\phi_k(\theta)
		\rho_s(\dd\theta)
		=0
		\qquad\text{for every }k\in\mathbb N.
	\end{equation}
	
	Fix $s\in I_0$ such that $z_s\in L^2(\rho_s)$.  For any
	$\phi\in C_c^\infty(\Theta)$, choose $\phi_{k_n}$ as in
	\eqref{eq:spatial-C1-dense}.  Then
	\begin{align*}
		&\left|
		\int_\Theta
		z_s\cdot
		\bigl(
		\nabla\phi-\nabla\phi_{k_n}
		\bigr)
		\dd\rho_s
		\right|  \le
		\norm{z_s}_{L^2(\rho_s)}
		\norm{
			\nabla\phi-\nabla\phi_{k_n}
		}_{L^2(\rho_s)}
		\le
		\norm{z_s}_{L^2(\rho_s)}
		\norm{
			\nabla\phi-\nabla\phi_{k_n}
		}_{L^\infty}
		\longrightarrow0.
	\end{align*}
	Using \eqref{eq:orthogonality-countable-core-fiber}, we obtain
	\[
	\int_\Theta
	z_s(\theta)\cdot\nabla\phi(\theta)
	\rho_s(\dd\theta)
	=0
	\qquad
	\text{for every }\phi\in C_c^\infty(\Theta).
	\]
	Hence
	\[
	z_s\perp
	\overline{
		\{\nabla\phi:\phi\in C_c^\infty(\Theta)\}
	}^{L^2(\rho_s)}
	\qquad\text{for a.e. }s.
	\]
	Combining this with \eqref{eq:fiber-tangent-assumption} gives
	\[
	\int_\Theta
	w_s(\theta)\cdot z_s(\theta)
	\rho_s(\dd\theta)
	=0
	\qquad\text{for a.e. }s.
	\]
	The integrand is integrable in $s$ by Cauchy--Schwarz, and therefore $\ip wz_{L^2(\rho)} = 0$. Since this holds for every $z\in\cT_\rho^\perp$,
	\[
	w\in(\cT_\rho^\perp)^\perp=\cT_\rho,
	\]
	because $\cT_\rho$ is closed by definition.  This proves the converse
	implication and completes the proof.
\end{proof}

\begin{proof}[{\bf Proof of Remark \ref{rem:weaksol}}]
	We first assume \eqref{eq:conditional-continuity-general} and prove
	\eqref{eq:ac-joint-weak-form}. Let
	\[
	\Psi\in C_c^1((0,T)\times I\times\Theta).
	\]
	Since $\Psi$ has compact support relative to
	$(0,T)\times I\times\Theta$ and $I$ is compact, there is a compact set $K \Subset (0,T) \times \Theta$ such that
	\[
	\Psi(t,s,\theta)=0
	\qquad
	\text{whenever }(t,\theta)\notin K,
	\quad s\in I.
	\]

	The maps
	\[
	(t,s,\theta)\longmapsto\partial_t\Psi(t,s,\theta),
	\qquad
	(t,s,\theta)\longmapsto\nabla_\theta\Psi(t,s,\theta)
	\]
	are continuous on the compact set $K\times I$ and hence uniformly
	continuous. Therefore, for every $\varepsilon>0$, there exists
	$\delta>0$ such that
	\begin{equation}\label{eq:joint-test-uniform-depth-continuity}
		|s-r|<\delta
		\quad\Longrightarrow\quad
		\begin{cases}
			\displaystyle
			\sup_{(t,\theta)}
			\abs{
				\partial_t\Psi(t,s,\theta)
				-\partial_t\Psi(t,r,\theta)
			}<\varepsilon,\\[1ex]
			\displaystyle
			\sup_{(t,\theta)}
			\abs{
				\nabla_\theta\Psi(t,s,\theta)
				-\nabla_\theta\Psi(t,r,\theta)
			}<\varepsilon.
		\end{cases}
	\end{equation}
	
	Choose a partition
	\[
	0=r_0<r_1<\cdots<r_N=1,
	\qquad
	\max_{1\le j\le N}(r_j-r_{j-1})<\delta,
	\]
	and choose $s_j\in[r_{j-1},r_j]$. Put
	\[
	I_j=
	\begin{cases}
		[r_{j-1},r_j),&1\le j<N,\\
		[r_{N-1},r_N],&j=N,
	\end{cases}
	\]
	and define
	\[
	\varphi_j(t,\theta):=\Psi(t,s_j,\theta).
	\]
	Then
	\[
	\varphi_j\in C_c^1((0,T)\times\Theta).
	\]
	Using \eqref{eq:conditional-continuity-general} with
	$\eta=\mathbf 1_{I_j}$ and $\varphi=\varphi_j$, and summing over
	$j$, gives
	\begin{align}
		0
		&=
		\sum_{j=1}^N
		\int_0^T\int_{I_j\times\Theta}
		\bigl(
		\partial_t\Psi(t,s_j,\theta)
		+\nabla_\theta\Psi(t,s_j,\theta)\cdot
		v_t(s,\theta)
		\bigr)
		\,\rho_t(\dd s,\dd\theta)\,\dd t.
		\label{eq:joint-test-step-identity}
	\end{align}
	
	Subtracting \eqref{eq:joint-test-step-identity} from the left-hand
	side of \eqref{eq:ac-joint-weak-form}, and using
	\eqref{eq:joint-test-uniform-depth-continuity}, we obtain
	\begin{align*}
		&\left|
		\int_0^T\int_{I\times\Theta}
		\bigl(
		\partial_t\Psi(t,s,\theta)
		+\nabla_\theta\Psi(t,s,\theta)\cdot v_t(s,\theta)
		\bigr)
		\,\rho_t(\dd s,\dd\theta)\,\dd t
		\right|\\
		&\qquad\le
		\sum_{j=1}^N
		\int_0^T\int_{I_j\times\Theta}
		\abs{
			\partial_t\Psi(t,s,\theta)
			-\partial_t\Psi(t,s_j,\theta)
		}
		\,\rho_t(\dd s,\dd\theta)\,\dd t\\
		&\qquad\quad+
		\sum_{j=1}^N
		\int_0^T\int_{I_j\times\Theta}
		\abs{
			\nabla_\theta\Psi(t,s,\theta)
			-\nabla_\theta\Psi(t,s_j,\theta)
		}
		\abs{v_t(s,\theta)}
		\,\rho_t(\dd s,\dd\theta)\,\dd t\\
		&\qquad\le
		\varepsilon
		\int_0^T\rho_t(I\times\Theta)\,\dd t
		+
		\varepsilon
		\int_0^T\int_{I\times\Theta}
		\abs{v_t(s,\theta)}
		\,\rho_t(\dd s,\dd\theta)\,\dd t\\
		&\qquad=
		\varepsilon T
		+
		\varepsilon
		\int_0^T\int_{I\times\Theta}
		\abs{v_t(s,\theta)}
		\,\rho_t(\dd s,\dd\theta)\,\dd t.
	\end{align*}
	The last quantity tends to zero as $\varepsilon\downarrow0$ by
	\eqref{eq:L1-velocity}. Hence \eqref{eq:ac-joint-weak-form} holds
	for every joint test $\Psi$.
	
	We now prove the converse. Assume
	\eqref{eq:ac-joint-weak-form} for every
	$\Psi\in C_c^1((0,T)\times I\times\Theta)$. Fix
	\[
	\eta\in L^\infty(I),
	\qquad
	\varphi\in C_c^1((0,T)\times\Theta).
	\]
	Choose a Lebesgue-measurable representative of $\eta$, extend it by
	zero outside $I$, and denote the extension by
	$\widetilde\eta\in L^\infty(\R)$. Let $\kappa$ be a nonnegative
	standard mollifier with
	\[
	\kappa\in C_c^\infty(\R),
	\qquad
	\int_\R\kappa(r)\,\dd r=1,
	\]
	and set
	\[
	\kappa_n(r):=n\kappa(nr),
	\qquad
	\eta_n:=\kappa_n*\widetilde\eta.
	\]
	Then
	\[
	\eta_n\in C^\infty(\R),
	\qquad
	\norm{\eta_n}_{L^\infty(\R)}
	\le\norm{\eta}_{L^\infty(I)},
	\]
	and, by the Lebesgue differentiation theorem,
	\begin{equation}\label{eq:eta-ae-mollification}
		\eta_n(s)\longrightarrow\eta(s)
		\qquad\text{for a.e. }s\in I.
	\end{equation}
	
	Define
	\[
	\Psi_n(t,s,\theta)
	:=
	\eta_n(s)\varphi(t,\theta).
	\]
	Since $I$ is compact and $\varphi$ is compactly supported in
	$(0,T)\times\Theta$,
	\[
	\Psi_n\in C_c^1((0,T)\times I\times\Theta).
	\]
	Moreover,
	\[
	\partial_t\Psi_n
	=
	\eta_n(s)\partial_t\varphi(t,\theta),
	\qquad
	\nabla_\theta\Psi_n
	=
	\eta_n(s)\nabla_\theta\varphi(t,\theta).
	\]
	Thus \eqref{eq:ac-joint-weak-form} gives
	\begin{equation}\label{eq:smooth-depth-test-identity}
		\int_0^T\int_{I\times\Theta}
		\eta_n(s)
		\left[
		\partial_t\varphi(t,\theta)
		+\nabla_\theta\varphi(t,\theta)\cdot
		v_t(s,\theta)
		\right]
		\,\rho_t(\dd s,\dd\theta)\,\dd t
		=0.
	\end{equation}
	
	Let
	\[
	N:=
	\left\{
	s\in I:
	\eta_n(s)\not\longrightarrow\eta(s)
	\right\}.
	\]
	By \eqref{eq:eta-ae-mollification},
	$\mathcal L^1(N)=0$. Since every $\rho_t$ has Lebesgue first
	marginal,
	\[
	\rho_t(N\times\Theta)=\mathcal L^1(N)=0
	\qquad\text{for every }t,
	\]
	and consequently
	\[
	\int_0^T\rho_t(N\times\Theta)\,\dd t=0.
	\]
	Hence
	\[
	\eta_n(s)\longrightarrow\eta(s)
	\]
	for $\dd t\,\rho_t(\dd s,\dd\theta)$-a.e.
	$(t,s,\theta)$.
	
	Furthermore,
	\begin{align*}
		&\abs{
			(\eta_n(s)-\eta(s))
			\left[
			\partial_t\varphi(t,\theta)
			+\nabla_\theta\varphi(t,\theta)\cdot
			v_t(s,\theta)
			\right]
		}\\
		&\qquad\le
		2\norm{\eta}_{L^\infty(I)}
		\left(
		\norm{\partial_t\varphi}_{L^\infty}
		+
		\norm{\nabla_\theta\varphi}_{L^\infty}
		\abs{v_t(s,\theta)}
		\right).
	\end{align*}
	The right-hand side is integrable because
	\begin{align*}
		&\int_0^T\int_{I\times\Theta}
		\left(
		\norm{\partial_t\varphi}_{L^\infty}
		+
		\norm{\nabla_\theta\varphi}_{L^\infty}
		\abs{v_t(s,\theta)}
		\right)
		\,\rho_t(\dd s,\dd\theta)\,\dd t\\
		&\qquad=
		T\norm{\partial_t\varphi}_{L^\infty}
		+
		\norm{\nabla_\theta\varphi}_{L^\infty}
		\int_0^T\int_{I\times\Theta}
		\abs{v_t(s,\theta)}
		\,\rho_t(\dd s,\dd\theta)\,\dd t
		<\infty.
	\end{align*}
	Therefore, dominated convergence applied to
	\eqref{eq:smooth-depth-test-identity} gives
	\[
	\int_0^T\int_{I\times\Theta}
	\eta(s)
	\left[
	\partial_t\varphi(t,\theta)
	+\nabla_\theta\varphi(t,\theta)\cdot
	v_t(s,\theta)
	\right]
	\,\rho_t(\dd s,\dd\theta)\,\dd t
	=0.
	\]
	This is exactly \eqref{eq:conditional-continuity-general}. Hence the
	two weak formulations are equivalent.
\end{proof}

\begin{proof}[{\bf Proof of Corollary \ref{cor:fiberwise-AC}}]
	The claims follow from Part~2 of the proof of \citet[Proposition~2.4]{BPV}. We explain the joint Borel measurability only. The cited proof shows that $s\mapsto\rho_{t,s}$ is Borel for every fixed $t$, while $t\mapsto\rho_{t,s}$ is continuous for every $s\in I_0$. Since $\cP(\Theta)$ endowed with the narrow topology is Polish, $(t,s)\mapsto\rho_{t,s}$ is jointly Borel on $(0,T)\times I_0$. It follows from the property of Carath\'eodory functions, see \citet[Lemma 4.51]{charalambos2013infinite}. Then, defining, for example, $\rho_{t,s}:=\delta_0$ on $I\setminus I_0$ gives a jointly Borel kernel on $(0,T)\times I$.
\end{proof}

\begin{proof}[{\bf Proof of Proposition \ref{prop:AC-COT}}]
	{\bf Step 1: Tangent property}. We first prove a result that will be used in both directions.	Let $(\rho_t)_{t\in(0,T)}\subset\cE$ be narrowly continuous and satisfy the continuity equation \eqref{eq:conditional-continuity} for some Borel field $w$ such that
	\begin{equation}\label{eq:prop28-L1-action}
		g(t):=\norm{w_t}_{L^2(\rho_t)}\in L^1(0,T).
	\end{equation}
	
	By Corollary~\ref{cor:fiberwise-AC}, there is a Borel kernel $\rho_{t, s}$ and a Borel set $I_0\subset I$ of full measure such that, for every $s\in I_0$, $t \longmapsto\rho_{t,s}$ is $W_2$-absolutely continuous and
	\begin{equation}\label{eq:prop28-fiber-speed}
		\abs{\dot\rho_{t,s}}_{W_2}
		\le
		\left(
		\int_\Theta\abs{w_{t,s}(\theta)}^2
		\rho_{t,s}(\dd\theta)
		\right)^{1/2} =:g_s(t)
	\end{equation}
	for a.e.\ $t$. Moreover,
	\begin{equation}\label{eq:prop28-g-disintegration}
		\int_I g_s(t)^2\dd s
		=
		\norm{w_t}_{L^2(\rho_t)}^2
		\qquad\text{for a.e.\ }t.
	\end{equation}
	
	We may also choose $I_0$ so that the moment constraints hold for every
	$t\in(0,T)$. Indeed, let $D\subset(0,T)$ be countable and dense.
	For every $t\in D$, the constraints hold outside a null set of depths.
	Intersecting these full-measure sets with $I_0$, and using
	$W_2$-continuity of $t\mapsto\rho_{t,s}$, gives, for every
	$s\in I_0$ and every $t\in(0,T)$,
	\begin{equation}\label{eq:prop28-fiber-constraints}
		\int_\Theta\theta\,\rho_{t,s}(\dd\theta)=m_s,
		\qquad
		\int_\Theta\abs{\theta-m_s}^2
		\rho_{t,s}(\dd\theta)=R_s^2.
	\end{equation}
	
	Next, we prove the moment tangency property by approximation.
	Fix $s\in I_0$ such that $g_s\in L^1(0,T)$.
	Let $\chi\in C_c^\infty(\R^p)$ satisfy
	\[
	0\le\chi\le1,\qquad
	\chi=1\ \text{on }B_1,\qquad
	\chi=0\ \text{outside }B_2,
	\]
	where $B_r$ denotes the ball with radius $r>0$. 
	
	Define $\chi_L(y)=\chi(y/L)$, where $y := \theta-m_s$. For $k=1,\ldots,p$, set $\psi_{L,k}(\theta)=y_k\chi_L(y)$. Then $\psi_{L,k}\to y_k$, $\nabla\psi_{L,k}\to e_k$, when $L \to \infty$, and $|\psi_{L,k}|\le |y|$, $\sup_{L,\theta}|\nabla\psi_{L,k}(\theta)|<\infty$.
	
	For $\zeta\in C_c^1(0,T)$, the fiberwise continuity equation with test function $\zeta(t) \psi_{L, k}(\theta)$ gives
	\[
	\int_0^T\zeta'(t)
	\int_\Theta\psi_{L,k}\dd\rho_{t,s}\dd t
	+
	\int_0^T\zeta(t)
	\int_\Theta\nabla\psi_{L,k}\cdot w_{t,s}
	\dd\rho_{t,s}\dd t
	=0.
	\]
	Since
	\[
	\int_\Theta |y|\dd\rho_{t,s}\le R_s,
	\qquad
	\int_\Theta |w_{t,s}|\dd\rho_{t,s}\le g_s(t),
	\]
	dominated convergence and \eqref{eq:prop28-fiber-constraints} yield
	\[
	\int_0^T\zeta(t)
	\int_\Theta w_{t,s}^k(\theta)
	\rho_{t,s}(\dd\theta)\dd t=0.
	\]
	Hence
	\begin{equation}\label{eq:prop28-zero-mean-velocity}
		\int_\Theta w_{t,s}(\theta)\rho_{t,s}(\dd\theta)=0
		\qquad\text{for a.e.\ }t.
	\end{equation}
	
	Next, we set $\psi_L(\theta)=\frac12|y|^2\chi_L(y)$. Then $\psi_L\to\frac12|y|^2$, $\nabla\psi_L\to y$, and $|\psi_L|\le\frac12|y|^2$, $|\nabla\psi_L|\le C|y|$. Moreover,
	\begin{equation}\label{eq:prop28-weighted-action}
		\int_\Theta |y|\,|w_{t,s}|
		\dd\rho_{t,s}
		\le
		R_s g_s(t).
	\end{equation}
	Passing to the limit in the fiberwise continuity equation gives
	\[
	\frac{R_s^2}{2}\int_0^T\zeta'(t)\dd t
	+
	\int_0^T\zeta(t)
	\int_\Theta
	(\theta-m_s)\cdot w_{t,s}(\theta)
	\rho_{t,s}(\dd\theta)\dd t
	=0.
	\]
	Therefore
	\begin{equation}\label{eq:prop28-zero-radial-velocity}
		\int_\Theta
		(\theta-m_s)\cdot w_{t,s}(\theta)
		\rho_{t,s}(\dd\theta)=0
		\qquad\text{for a.e.\ }t.
	\end{equation}
	Hence, $w_t\in\cK_{\rho_t}$ for a.e. $t$.
	
	We now prove the two assertions.
	
	\medskip
	\noindent {\bf Step 2: Part (i)}. Since $d\le\dE$, $\dE$-absolute continuity implies $d$-absolute continuity and the metric derivatives satisfy $\abs{\dot\rho_t}_d \le \abs{\dot\rho_t}_{\dE}$ for a.e. $t$. Let $v$ be the Borel velocity field obtained in Part 1 of
	\citet[Proposition~2.4]{BPV}. Then $\norm{v_t}_{L^2(\rho_t)} \le \abs{\dot\rho_t}_d \le \abs{\dot\rho_t}_{\dE}$ for a.e. $t$. Together with Remark \ref{rem:tangent}, we obtain $v_t\in\cT_{\rho_t}$ for a.e. $t$. Finally, Step 1 with $w=v$ yields $v_t\in \cK_{\rho_t}$ for a.e. $t$.
	
	\medskip
	\noindent {\bf Step 3: Part (ii)}. By \eqref{eq:finite-action}, $\norm{v_t}_{L^2(\rho_t)} \in L^2(0,T)\subset L^1(0,T)$. Then Step 1 can be used with $w=v$ to show that $v_t\in\cK_{\rho_t}$ for a.e. $t$. 
	
	For the absolute continuity and inequality \eqref{eq:intrinsic-upper}, we rely on fiberwise properties in Step 1. Recall the Borel set $I_0$. For each $s\in I_0$, by the $W_2$-absolute continuity of $t\mapsto\rho_{t,s}$ and the fact that $ d_s
	\le \frac{\pi}{2}W_2$,  we know $\abs{\dot\rho_{t,s}}_{d_s}$ exists for a.e. $t$. Define a helper function 
	\[
	\Phi_s(q):=
	2R_s\arcsin\left(\frac{q}{2R_s}\right),
	\]
	which satisfies $\lim_{q\downarrow0}\frac{\Phi_s(q)}q=1$. At every time $t$ at which the two metric derivatives exist,
	\begin{align*}
		\abs{\dot\rho_{t,s}}_{d_s}
		&=
		\lim_{h\to0}
		\frac{
			\Phi_s\!\left(W_2(\rho_{t+h,s},\rho_{t,s})\right)
		}{|h|} =
		\abs{\dot\rho_{t,s}}_{W_2}
		\le 	\left(
		\int_\Theta\abs{v_{t,s}(\theta)}^2
		\rho_{t,s}(\dd\theta)
		\right)^{1/2} =: h_s(t),
	\end{align*}
	where \eqref{eq:prop28-fiber-speed} is used. Consequently, for $0<u<v<T$, the definition of metric derivatives yields
	\[
	d_s(\rho_{u,s},\rho_{v,s})
	\le
	\int_u^v h_s(t) \dd t.
	\]
	By Minkowski's inequality,
	\begin{align*}
		\dE(\rho_u,\rho_v) &= \left( \int_I d_s^2(\rho_{u,s},\rho_{v,s})\dd s \right)^{1/2} \le \left( \int_I \left(\int_u^v h_s(t) \dd t\right)^2 \dd s \right)^{1/2} \\
		&\le \int_u^v \left(\int_I h_s(t)^2\dd s\right)^{1/2} \dd t = \int_u^v\norm{v_t}_{L^2(\rho_t)}\dd t.
	\end{align*}
	Hence, $\rho\in AC^2((0,T);(\cE,\dE))$ and the definition of metric derivatives gives $\abs{\dot\rho_t}_{\dE} \le \norm{v_t}_{L^2(\rho_t)}$ for a.e. $t$.
\end{proof}

\section{Proofs of Section \ref{sec:forwardbackward}}

\begin{proof}[{\bf Proof of Theorem \ref{thm:forward-adjoint-wellposedness}}]
	{\bf Property (i)}. Fix $j$ and $\rho\in\cB_R$.  Choose a Borel version of the kernel $s\mapsto\rho_s$.  Enlarge the common exceptional set $N_F$ by the null set on which \eqref{eq:second-moment-envelope} fails and call the union $N_{F,\rho}$.  Define, for every $s\in I$ and $z\in E$,
	\begin{equation}\label{eq:averaged-field-representative}
		B_s^\rho(z) :=
		\begin{cases}
			\displaystyle\int_\Theta F_s(z,\theta)\rho_s(\dd\theta),
			&s\in I\setminus N_{F,\rho},\\[2mm]
			0,&s\in N_{F,\rho}.
		\end{cases}
	\end{equation}
	For each fixed $z$, the map $s\mapsto B_s^\rho(z)$ is measurable.  For every fixed $s$, the
	map $z\mapsto B_s^\rho(z)$ is continuous. Indeed, outside $N_{F,\rho}$ this follows
	from the continuity of $F_s(\cdot,\theta)$ and dominated convergence using \eqref{eq:F-global-growth}; on $N_{F,\rho}$ it is the zero map.  Thus \eqref{eq:averaged-field-representative} satisfies the Carath\'eodory conditions in \citet[Section I.5]{hale2009ODE}.
	
	To use Assumption \ref{ass:controlled-derivatives} (iii), consider an arbitrary $K \geq 0$. If $\abs z,\abs{z'}\le K$, then the mean-value theorem, \eqref{eq:DzF-local-growth}, and \eqref{eq:second-moment-envelope} give
	\begin{equation}\label{eq:averaged-local-Lipschitz}
		\abs{B_s^\rho(z)-B_s^\rho(z')}
		\le \eta_R\lambda_K(s)\abs{z-z'}
	\end{equation}
	for every $s$, after setting $\lambda_K=0$ on the exceptional set.  Similarly,
	\eqref{eq:F-global-growth} gives
	\begin{equation}\label{eq:averaged-global-growth}
		\abs{B_s^\rho(z)}
		\le \eta_R\bigl(\alpha_0(s)+\alpha_1(s)\abs z\bigr).
	\end{equation}
	Extend $B^\rho$, $\alpha_0$, $\alpha_1$, and $\lambda_K$ by zero from $I$ to a slightly larger open interval, say $(-1,2)$.  This does not alter the integral equation on $I$. The Carath\'eodory existence theorem \cite[Theorem 5.1]{hale2009ODE} gives a local absolutely continuous solution through $(0,z_0^j)$, and the integrable local Lipschitz coefficient in \eqref{eq:averaged-local-Lipschitz} gives local uniqueness, thanks to \citet[Theorem 5.3]{hale2009ODE}.  Let
	$[0,\tau_{\max})$ be the right-maximal interval of this solution. For $s<\min\{\tau_{\max},1\}$, the integral equation and
	\eqref{eq:averaged-global-growth} imply
	\[
	\abs{Z_s^{j,\rho}}
	\le \abs{z_0^j}
	+\eta_R\int_0^s\alpha_0(r)\dd r
	+\eta_R\int_0^s\alpha_1(r)
	\abs{Z_r^{j,\rho}}\dd r.
	\]
	Gronwall's lemma yields
	\begin{align}\label{eq:forward-sharp-bound}
		\abs{Z_s^{j,\rho}}
		&\le
		\left(\abs{z_0^j}
		+\eta_R\int_0^s\alpha_0(r)
		e^{-\eta_R\int_0^r\alpha_1(q)\dd q}\dd r\right)
		e^{\eta_R\int_0^s\alpha_1(q)\dd q} \le\mathcal R_R.
	\end{align}
	
	Suppose that $\tau_{\max}\le1$.  By
	\eqref{eq:averaged-global-growth}--\eqref{eq:forward-sharp-bound}, for
	$0\le s<t<\tau_{\max}$,
	\[
	\abs{Z_t^{j,\rho}-Z_s^{j,\rho}}
	\le\eta_R\int_s^t
	\bigl(\alpha_0(r)
	+\mathcal R_R\alpha_1(r)\bigr)\dd r.
	\]
	The right-hand side tends to zero as $s,t\uparrow\tau_{\max}$ because the
	coefficient is integrable.  Hence $Z_s^{j,\rho}$ has a finite limit
	$z_{\max}\in E$ as $s\uparrow\tau_{\max}$.  Applying the local
	Carath\'eodory theorem at $(\tau_{\max},z_{\max})$ and concatenating the two
	solutions extends the solution past $\tau_{\max}$, contradicting maximality. Thus
	$\tau_{\max}>1$, which proves global existence and
	\eqref{eq:forward-derived-bound}.  If two global solutions are given, both
	lie in the ball of radius $\mathcal R_R$, and
	\eqref{eq:averaged-local-Lipschitz} followed by Gronwall proves uniqueness.
	This proves (i).
	
	\medskip
	\noindent {\bf Property (ii)}. We next justify the backward equation.  The map $(s,\theta)\longmapsto D_zF_s(Z_s^{j,\rho},\theta)$ is jointly measurable because $s\mapsto Z_s^{j,\rho}$ is continuous and $D_zF$ is jointly Borel. Then $s\mapsto A_s^{j,\rho}$ is measurable.  Let $K=\mathcal R_R$. With \eqref{eq:DzF-local-growth}, \eqref{eq:second-moment-envelope}, \eqref{eq:forward-derived-bound} and redefining $A_s^{j,\rho}=0, \lambda_{\mathcal R_R}=0$ on the null set if necessary, we have
	\begin{equation}\label{eq:A-L1-bound}
		\norm{A_s^{j,\rho}}
		\le \eta_R\lambda_{\mathcal R_R}(s)
		\quad\text{ for every } s \in I,
		\qquad
		\int_0^1\norm{A_s^{j,\rho}}\dd s\le\Lambda_R.
	\end{equation}
	
	Extend $A^{j,\rho}$ by zero from $[0,1]$ to $(-1,2)$. Set $Q_t=P_{1-t}^{j,\rho}$. Then it is equivalent to consider
	\begin{equation}\label{eq:time-reversed-adjoint}
		\dot Q_t=(A_{1-t}^{j,\rho})^\top Q_t,
		\qquad
		Q_0=\nabla\ell_j(Z_1^{j,\rho}).
	\end{equation}
	First, the Carath\'eodory existence theorem gives a unique local solution.  On the maximal
	interval,
	\[
	\abs{Q_t}
	\le L_{\ell,R}
	+\int_0^t\norm{A_{1-r}^{j,\rho}}\abs{Q_r}\dd r,
	\]
	and Gronwall gives
	\begin{equation}\label{eq:Q-bound}
		\abs{Q_t}
		\le L_{\ell,R}
		\exp\!\left(\int_0^t\norm{A_{1-r}^{j,\rho}}\dd r\right)
		\le P_R.
	\end{equation}
	Similarly, we can extend a local solution to a global one on $[0,1]$, and \eqref{eq:adjoint-uniform-bound} follows.  The same Gronwall argument proves uniqueness.
	
	\medskip 
	\noindent {\bf Property (iii)}. The coefficient in \eqref{eq:fundamental-matrix} is in $L^1$ by \eqref{eq:A-L1-bound}.  With the same arguments above, we can obtain a unique solution $\Phi^{j,\rho}\in AC([0,1];\mathcal L(E))$ satisfying
	\[
	\norm{\Phi_s^{j,\rho}}
	\le\exp\!\left(\int_0^s\norm{A_r^{j,\rho}}\dd r\right)
	\le e^{\Lambda_R}.
	\]
	Similarly, the equation
	\[
	\Psi_s=\Id-\int_0^s\Psi_rA_r^{j,\rho}\dd r
	\]
	has a unique global solution with $\norm{\Psi_s}\le e^{\Lambda_R}$.  By the product rule for absolutely continuous matrix-valued functions, we have $(\Psi_s\Phi_s^{j,\rho})'=0$ a.e. and hence $\Psi_s\Phi_s^{j,\rho}=\Id$. In finite dimensions, a square matrix with a left inverse is invertible, so $\Psi_s=(\Phi_s^{j,\rho})^{-1}$ and \eqref{eq:fundamental-matrix-bound} follows.  Differentiating the right-hand side of \eqref{eq:adjoint-fundamental-representation} shows that it solves \eqref{eq:controlled_adjoint} with the corresponding terminal value. Then \eqref{eq:adjoint-fundamental-representation} follows from uniqueness.
\end{proof}

\begin{proof}[{\bf Proof of Theorem \ref{thm:forward-adjoint-stability}}]
	By the proof of Proposition 2.2 in \cite{BPV}, we can select a Borel family $\pi_s\in\Pi_o(\rho_s,\nu_s)$ of optimal couplings. Let $\Delta Z_s^j=Z_s^{j,\rho}-Z_s^{j,\nu}$.  Both trajectories lie in the derived ball of radius $\mathcal R_R$.  Subtracting the two integral equations and integrating with $\pi_s$ gives
	\begin{align*}
		\abs{\Delta Z_s^j}
		&\le\int_0^s\int
		\abs{F_r(Z_r^{j,\rho},\theta)
			-F_r(Z_r^{j,\nu},\vartheta)}
		\pi_r(\dd\theta,\dd\vartheta)\dd r\\
		&\le\int_0^s
		\eta_R\lambda_{\mathcal R_R}(r)
		\abs{\Delta Z_r^j}\dd r + \int_0^s
		\gamma_{\mathcal R_R}(r)
		\int(1+\abs\theta+\abs\vartheta)
		\abs{\theta-\vartheta}\dd\pi_r\dd r\\
		&\le\int_0^s
		\eta_R\lambda_{\mathcal R_R}(r)
		\abs{\Delta Z_r^j}\dd r
		+\Upsilon_R\int_0^s
		\gamma_{\mathcal R_R}(r)\Wtwo(\rho_r, \nu_r)\dd r.
	\end{align*}
	The first term uses the state mean-value estimate
	\eqref{eq:DzF-local-growth}; the second uses
	\eqref{eq:F-parameter-Lipschitz} and
	\begin{equation*}
		\int_{\Theta\times\Theta}
		(1+\abs\theta+\abs\vartheta)\abs{\theta-\vartheta}
		\dd\pi_s \leq \sqrt{\int(1+\abs\theta+\abs\vartheta)^2\dd\pi_s} \Wtwo(\rho_s,\nu_s)  \leq \Upsilon_R\Wtwo(\rho_s,\nu_s).
	\end{equation*}
	
	Gronwall followed by Cauchy--Schwarz in $r$ gives
	\begin{align*}
		\sup_{s\in I}\abs{\Delta Z_s^j}
		&\le e^{\Lambda_R}\Upsilon_R
		\int_0^1\gamma_{\mathcal R_R}(r) \Wtwo(\rho_r, \nu_r) \dd r \le e^{\Lambda_R}\Upsilon_R
		\norm{\gamma_{\mathcal R_R}}_{L^2(I)}d(\rho, \nu)
		=C_{Z,R}d(\rho, \nu).
	\end{align*}
	This proves \eqref{eq:forward-stability}.
	
	Consider
	\[
	A_s^{j,\rho}
	=\int D_zF_s(Z_s^{j,\rho},\theta)\rho_s(\dd\theta),
	\qquad
	A_s^{j,\nu}
	=\int D_zF_s(Z_s^{j,\nu},\vartheta)\nu_s(\dd\vartheta).
	\]
	Integrate with the coupling $\pi_s$ and split the difference first in the state and
	then in the parameter:
	\begin{align*}
		\norm{A_s^{j,\rho}-A_s^{j,\nu}}
		&\le\int\norm{D_zF_s(Z_s^{j,\rho},\theta)
			-D_zF_s(Z_s^{j,\nu},\theta)}\dd\pi_s\\
		&\quad+\int\norm{D_zF_s(Z_s^{j,\nu},\theta)
			-D_zF_s(Z_s^{j,\nu},\vartheta)}\dd\pi_s\\
		&\le\eta_R\chi_{\mathcal R_R}(s)
		\abs{\Delta Z_s^j}
		+\Upsilon_R\zeta_{\mathcal R_R}(s)\Wtwo(\rho_s,\nu_s).
	\end{align*}
	Integrating in $s$, applying \eqref{eq:forward-stability}, and using
	Cauchy--Schwarz in the second term yields
	\begin{equation}\label{eq:A-difference-integrated}
		\int_0^1\norm{A_s^{j,\rho}-A_s^{j,\nu}}\dd s
		\le C_{A,R}d(\rho,\nu).
	\end{equation}
	
	Let $Q_s^j=P_s^{j,\rho}-P_s^{j,\nu}$.  Its terminal value satisfies
	\[
	\abs{Q_1^j}
	\le H_{\ell,\mathcal R_R}
	\abs{Z_1^{j,\rho}-Z_1^{j,\nu}}
	\le H_{\ell,\mathcal R_R}C_{Z,R}d(\rho,\nu).
	\]
	Subtracting the two backward equations gives
	\[
	-\dot Q_s^j
	=(A_s^{j,\rho})^\top Q_s^j
	+(A_s^{j,\rho}-A_s^{j,\nu})^\top P_s^{j,\nu}.
	\]
	Writing this equation in integral form, applying backward Gronwall, and then
	using \eqref{eq:A-L1-bound}, \eqref{eq:adjoint-uniform-bound}, and
	\eqref{eq:A-difference-integrated}, we obtain
	\begin{align*}
		\sup_{s\in I}\abs{Q_s^j}
		&\le e^{\Lambda_R}
		\left(H_{\ell,\mathcal R_R}C_{Z,R}
		+P_RC_{A,R}\right)d(\rho,\nu) = C_{P,R}d(\rho,\nu).
	\end{align*}
	This proves \eqref{eq:adjoint-stability}.
\end{proof}

\begin{proof}[{\bf Proof of Proposition \ref{prop:controlled-force-regularity}}]
	
	The bound \eqref{eq:controlled-force-bound} follows directly from \eqref{eq:DthetaF-bound-minimal} and \eqref{eq:adjoint-uniform-bound}: $\abs{G_s^\rho(\theta)} \le A_{0,\mathcal R_R}P_R = M_R$.
	
	At fixed $\rho$,
	\begin{equation}\label{eq:controlled-force-fixed-law}
		\abs{G_s^\rho(\theta)-G_s^\rho(\vartheta)}
		\le
		A_{1,\mathcal R_R}P_R
		\abs{\theta-\vartheta}
		=
		L_{\theta,R}\abs{\theta-\vartheta}.
	\end{equation}
	
	At fixed $\theta$, add and subtract
	$D_\theta F_s(Z_s^{j,\nu},\theta)^\top
	P_s^{j,\rho}$ in each summand of
	\eqref{eq:controlled-gradient}. Then
	\begin{align*}
		\abs{G_s^\rho(\theta)-G_s^\nu(\theta)}
		&\le
		\bigl(
		D_{0,\mathcal R_R}
		+D_{1,\mathcal R_R}\abs\theta
		\bigr)
		P_R
		\max_j
		\abs{Z_s^{j,\rho}-Z_s^{j,\nu}}
		+A_{0,\mathcal R_R}
		\max_j
		\abs{P_s^{j,\rho}-P_s^{j,\nu}}\\
		&\le
		\left[
		\bigl(
		D_{0,\mathcal R_R}
		+D_{1,\mathcal R_R}\abs\theta
		\bigr)
		P_RC_{Z,R}
		+A_{0,\mathcal R_R}C_{P,R}
		\right]
		d(\rho,\nu)\\
		&\le
		C_{G,R}(1+\abs\theta)d(\rho,\nu),
	\end{align*}
	where Theorem~\ref{thm:forward-adjoint-stability} is used in
	the second inequality. This proves
	\eqref{eq:controlled-force-law-lip-raw}.
	
	Combining
	\eqref{eq:controlled-force-fixed-law} and
	\eqref{eq:controlled-force-law-lip-raw} gives
	\[
	\abs{G_s^\rho(\theta)-G_s^\nu(\vartheta)}
	\le
	L_{\theta,R}\abs{\theta-\vartheta}
	+
	C_{G,R}(1+\abs\theta)d(\rho,\nu).
	\]
	Since
	\begin{align*}
		1+\abs\theta
		&\le
		1+\norm{m}_{L^\infty}
		+\abs{\theta-m_s} \le
		\bigl(1+\norm{m}_{L^\infty}\bigr)
		\bigl(
		1+\abs{\theta-m_s}
		+\abs{\vartheta-m_s}
		\bigr),
	\end{align*}
	the definition of $L_{\rho,R}$ in
	\eqref{eq:controlled-force-constants} proves
	\eqref{eq:controlled-force-law-lip}.
	
	It remains to justify joint Borel measurability.
	First, $(\cP_2(\Theta),W_2)$ is separable because $\Theta$ is
	Euclidean. The space
	$(\cP_2^{\rm Leb}(I\times\Theta),d)$ is also separable, hence so is
	its subspace $\cB_R$. Let $(\rho^k)_{k\ge1}$ be dense in $\cB_R$.
	For every integer $N\ge1$, define
	\begin{align*}
		B_{1,N}
		&:=\{\rho:d(\rho,\rho^1)<N^{-1}\},\\
		B_{k,N}
		&:=\{\rho:d(\rho,\rho^k)<N^{-1}\}
		\setminus\bigcup_{\ell<k} B_{\ell,N},
		\qquad k\ge2.
	\end{align*}
	They form a Borel partition of $\cB_R$. Set
	\[
	H_j(s,\rho)
	:=
	\bigl(Z_s^{j,\rho},P_s^{j,\rho}\bigr)
	\in E\times E
	\]
	and
	\[
	H_{j,N}(s,\rho)
	:=
	\sum_{k=1}^\infty
	\mathbf 1_{B_{k,N}}(\rho)
	H_j(s,\rho^k).
	\]
	For each fixed $k$, the map
	$s\mapsto H_j(s,\rho^k)$ is continuous by
	Theorem~\ref{thm:forward-adjoint-wellposedness}; hence
	$H_{j,N}$ is jointly Borel. If $\rho\in B_{k,N}$, then
	$d(\rho,\rho^k)<N^{-1}$, and
	\eqref{eq:forward-stability}--\eqref{eq:adjoint-stability} give
	\[
	\abs{H_{j,N}(s,\rho)-H_j(s,\rho)}
	\le
	(C_{Z,R}+C_{P,R})N^{-1}.
	\]
	Thus $H_{j,N}\to H_j$ pointwise, in fact uniformly in
	$(s,\rho)$, and $H_j$ is jointly Borel.
	
	Finally, $(s,\rho,\theta) \longmapsto \bigl(s, Z_s^{j,\rho},\theta,P_s^{j,\rho} \bigr)$ is Borel. As a composition, \eqref{eq:controlled-gradient} is therefore jointly Borel.
\end{proof}

\begin{proof}[{\bf Proof of Proposition \ref{prop:controlled-first-variation}}]
	By Theorem \ref{thm:forward-adjoint-wellposedness}, the state $Z^{j, \rho}$ is bounded by $\mathcal R_R$. Then Assumption \ref{ass:controlled-derivatives} (iv) ensures that the risk $\cU$ is finite. 
	
	Fix $r\in[0,1]$ and write $Z^{j,r}:=Z^{j,\rho^r}$.  Since the moment constraints are affine in the measure, $\rho^r\in\cB_R$ for every $r$.  Theorem \ref{thm:forward-adjoint-wellposedness} gives the common state bound $\mathcal R_R$, uniformly in $r$ and $j$. Define
	\begin{align}
		A_s^{j,r}
		&:=\int_\Theta D_zF_s(Z_s^{j,r},\theta)
		\rho_s^r(\dd\theta),
		\label{eq:linearized-A}\\
		H_s^{j,r}
		&:=\int_\Theta F_s(Z_s^{j,r},\theta)
		(\nu_s-\rho_s)(\dd\theta).
		\label{eq:linearized-H}
	\end{align}
	Recall that \eqref{eq:DzF-local-growth} yields $\norm{A_s^{j,r}} \le\eta_R\lambda_{\mathcal R_R}(s)$. So $A^{j,r}\in L^1(I)$ uniformly in $r$ and $j$.  Also, \eqref{eq:F-global-growth} gives
	\begin{align}
		\abs{H_s^{j,r}}
		&\le\int_\Theta \abs{F_s(Z_s^{j,r},\theta)} (\rho_s+\nu_s)(\dd\theta) \le 2\eta_R \bigl(\alpha_0(s)+\mathcal R_R\alpha_1(s)\bigr). \label{eq:H-L1-bound}
	\end{align}
	So, $H^{j,r}\in L^1(I)$ uniformly in $r$ and $j$. Then the linear equation
	\begin{equation}\label{eq:linearized-forward-r}
		\dot Y_s^{j,r}=A_s^{j,r}Y_s^{j,r}+H_s^{j,r},
		\qquad Y_0^{j,r}=0,
	\end{equation}
	has a unique solution on $[0,1]$ by the same argument in Theorem \ref{thm:forward-adjoint-wellposedness}.
	
	Next, we prove by definition that $Y^{j,r}$ is the derivative of $Z^{j,r}$ with respect to $r$. First, we claim that $r\mapsto Z^{j,r}$ is Lipschitz in $C(I;E)$.  Indeed, let $r,r'\in[0,1]$ and put $\Delta_s=Z_s^{j,r}-Z_s^{j,r'}$. By the triangle inequality, we have
	\begin{align*}
		\abs{\Delta_s}
		&\le\int_0^s\int
		\abs{F_q(Z_q^{j,r},\theta)-F_q(Z_q^{j,r'},\theta)}
		\rho_q^r(\dd\theta)\dd q + \abs{r-r'}\int_0^s\int
		\abs{F_q(Z_q^{j,r'},\theta)}
		(\rho_q+\nu_q)(\dd\theta)\dd q\\
		&\le\int_0^s
		\eta_R\lambda_{\mathcal R_R}(q)\abs{\Delta_q}\dd q +2\eta_R\abs{r-r'}\int_0^s
		\bigl(\alpha_0(q)+\mathcal R_R\alpha_1(q)\bigr)\dd q.
	\end{align*}
	Using Gronwall's inequality,
	\begin{equation}\label{eq:r-Lipschitz-forward}
		\sup_{s\in I}\abs{Z_s^{j,r}-Z_s^{j,r'}}
		\le \tilde{C}_R \abs{r-r'},
	\end{equation}
	where one may take $\tilde{C}_R := 2\eta_Re^{\Lambda_R} \norm{\alpha_0+\mathcal R_R\alpha_1}_{L^1(I)}$.
	
	For $h \ne 0$ with $r+h\in[0,1]$, define
	\[ Y_s^{j,r,h}:=\frac{Z_s^{j,r+h}-Z_s^{j,r}}{h}. \]
	Using $\rho^{r+h}=\rho^r+h(\nu-\rho)$ and the fundamental theorem of calculus gives
	\begin{equation}\label{eq:difference-quotient-linear-equation}
		Y_s^{j,r,h}
		=\int_0^s A_q^{j,r,h}Y_q^{j,r,h}\dd q
		+\int_0^sH_q^{j,r}\dd q,
	\end{equation}
	where
	\begin{equation}\label{eq:Ah-definition}
		A_q^{j,r,h}
		:=\int_0^1\int_\Theta
		D_zF_q\!\left(
		Z_q^{j,r}+u(Z_q^{j,r+h}-Z_q^{j,r}),\theta\right)
		\rho_q^{r+h}(\dd\theta)\dd u.
	\end{equation}
	The segment in \eqref{eq:Ah-definition} remains in the closed ball of radius $\mathcal R_R$ because that ball is convex.
	
	We claim that
	\begin{equation}\label{eq:Ah-to-A}
		\int_0^1\norm{A_q^{j,r,h}-A_q^{j,r}}\dd q
		\longrightarrow0
		\qquad \text{ when } \quad h \to 0.
	\end{equation}
	To prove this, decompose the difference into
	\begin{align*}
		I_h(q)&:=\int_0^1\int
		\bigl[D_zF_q(Z_q^{j,r}+u(Z_q^{j,r+h}-Z_q^{j,r}),\theta)
		-D_zF_q(Z_q^{j,r},\theta)\bigr]
		\rho_q^{r+h}(\dd\theta)\dd u,\\
		J_h(q)&:=\int D_zF_q(Z_q^{j,r},\theta)
		(\rho_q^{r+h}-\rho_q^r)(\dd\theta).
	\end{align*}
	By \eqref{eq:r-Lipschitz-forward}, the state $Z^{j,r} + u(Z^{j,r+h} - Z^{j,r})$ in $I_h$ converges uniformly to $Z^{j,r}$.  We can use dominated convergence theorem to show that
	\[
	\int_0^1\norm{I_h(q)}\dd q\longrightarrow0.
	\]
	For the measure term, with $\rho^{r+h}-\rho^r=h(\nu-\rho)$ and \eqref{eq:DzF-local-growth}, we obtain
	\begin{align*}
		\int_0^1\norm{J_h(q)}\dd q &\le\abs h\int_0^1\int \lambda_{\mathcal R_R}(q)(1+\abs\theta^2) (\rho_q+\nu_q)(\dd\theta)\dd q \le 2\eta_R\abs h\, \norm{\lambda_{\mathcal R_R}}_{L^1(I)} \longrightarrow 0.
	\end{align*}
	This proves \eqref{eq:Ah-to-A}.
	
	By \eqref{eq:H-L1-bound} and $\norm{A^{j,r}}_{L^1(I)}\le\Lambda_R$, Gronwall's inequality applied to \eqref{eq:linearized-forward-r} gives
	\begin{equation}\label{eq:Yjr-bound}
		\sup_{s\in I}|Y_s^{j,r}| \le 2\eta_R e^{\Lambda_R} \norm{\alpha_0+\mathcal R_R\alpha_1}_{L^1(I)} = \tilde{C}_R.
	\end{equation}
	Subtracting \eqref{eq:linearized-forward-r} from \eqref{eq:difference-quotient-linear-equation}, we obtain
	\begin{align*}
		\abs{Y_s^{j,r,h}-Y_s^{j,r}} & \le\int_0^s\norm{A_q^{j,r,h}} \abs{Y_q^{j,r,h}-Y_q^{j,r}}\dd q + \int_0^s\norm{A_q^{j,r,h}-A_q^{j,r}} \abs{Y_q^{j,r}}\dd q.
	\end{align*}
	Since $\| A^{j,r,h} \|_{L^1(I)}\le\Lambda_R$, Gronwall's inequality, \eqref{eq:Ah-to-A}, and \eqref{eq:Yjr-bound} show that, when $h \to 0$,
	\[ \sup_{s\in I}|Y_s^{j,r,h}-Y_s^{j,r}| \le e^{\Lambda_R} \tilde{C}_R \int_0^1 \norm{A_q^{j,r,h}-A_q^{j,r}}\dd q \longrightarrow 0.
	\]
	Thus, $r\mapsto Z^{j,r}$ is differentiable as a map into $C(I;E)$ for $r \in (0,1)$, with derivative given by \eqref{eq:linearized-forward-r}.  The one-sided versions hold at the endpoints. In particular, $r\mapsto Z^{j,r}$ is absolutely continuous.
	
	Let $P^{j,r}$ be the adjoint associated with $\rho^r$.  Since $-\dot P_s^{j,r}=(A_s^{j,r})^\top P_s^{j,r}$, the product rule for absolutely continuous functions gives, for a.e. $s$,
	\[ \frac\dd{\dd s}\ip{P_s^{j,r}}{Y_s^{j,r}} =\ip{P_s^{j,r}}{H_s^{j,r}}. \]
	Integrating from $0$ to $1$, using $Y_0^{j,r}=0$ and
	$P_1^{j,r}=\nabla\ell_j(Z_1^{j,r})$, gives
	\begin{align}\label{eq:loss-r-derivative}
		\frac\dd{\dd r}\ell_j(Z_1^{j,r})
		&=\int_0^1\int_\Theta
		\ip{P_s^{j,r}}{F_s(Z_s^{j,r},\theta)}
		(\nu_s-\rho_s)(\dd\theta)\dd s.
	\end{align}
	The estimate \eqref{eq:r-Lipschitz-forward} and boundedness of $\nabla\ell_j$ on the derived state ball show directly that $r\mapsto\ell_j(Z_1^{j,r})$ is Lipschitz and hence absolutely continuous. Integrating \eqref{eq:loss-r-derivative} over $r\in[0,1]$ proves \eqref{eq:controlled-fundamental-variation}. Differentiating \eqref{eq:controlled-linear-derivative} in $\theta$ gives $\nabla_\theta U^{(1)}(\rho;s,\theta)=G_s^\rho(\theta)$. We normalize $U^{(1)}$ such that $U^{(1)}(\rho;s,m_s)=0$. Then
	\begin{equation*}
		\begin{aligned}
			|U^{(1)}(\rho;s,\theta)|
			&=
			|U^{(1)}(\rho;s,\theta)-U^{(1)}(\rho;s,m_s)|\\
			&\le
			\int_0^1
			|G_s^\rho(m_s+r(\theta-m_s))|
			\,|\theta-m_s|\,dr \le M_R|\theta-m_s|.
		\end{aligned}
	\end{equation*}
	%	It is used in Corollary \ref{lem:entropy-projection-layerwise} when we prove $G^\rho\in\mathcal T_\rho$.
\end{proof}

\section{Proofs of Section \ref{sec:projdrfit}}

\begin{proof}[{\bf Proof of Lemma \ref{lem:projection}}]
	Fix $\rho\in\cE$ and $H\in L^2(\rho;\R^p)$. For a.e. $s$, the constraints give $\int_\Theta(\theta-m_s)\rho_s(\dd\theta)=0$ and $\int_\Theta|\theta-m_s|^2\rho_s(\dd\theta)=R_s^2>0$. By Cauchy--Schwarz inequality,
	\[
	\int_I\left|\int_\Theta H_s\dd\rho_s\right|^2\dd s\le\norm{H}_\rho^2,\qquad
	\int_I\frac1{R_s^2}\left|\int_\Theta(\theta-m_s)\cdot H_s\dd\rho_s\right|^2\dd s\le\norm{H}_\rho^2.
	\]
	Thus, \eqref{eq:conditional-projection} defines an element of $L^2(\rho;\R^p)$. Direct substitution using the two moment constraints shows that, for a.e. $s$,
	\[
	\int_\Theta(\Pi_\rho H)_s\dd\rho_s=0,\qquad
	\int_\Theta(\theta-m_s)\cdot(\Pi_\rho H)_s\dd\rho_s=0.
	\]
	Hence, $\Pi_\rho H\in\cK_\rho$. For every $w\in\cK_\rho$,
	\begin{align*}
		\ip{H-\Pi_\rho H}{w}_{L^2(\rho)}
		&=\int_I\left(\int_\Theta H_s\dd\rho_s\right)\cdot\left(\int_\Theta w_s\dd\rho_s\right)\dd s\\
		&\quad+\int_I\frac1{R_s^2}\left(\int_\Theta(\theta-m_s)\cdot H_s\dd\rho_s\right)\left(\int_\Theta(\theta-m_s)\cdot w_s\dd\rho_s\right)\dd s=0.
	\end{align*}
	The subspace $\cK_\rho$ is closed, since its defining moment maps are bounded linear maps on $L^2(\rho;\R^p)$. It follows that $\Pi_\rho$ is the orthogonal projection onto $\cK_\rho$, and hence is self-adjoint and contractive. The constant and centered-radial terms in $H-\Pi_\rho H$ are orthogonal because $\int_\Theta(\theta-m_s)\dd\rho_s = 0$. It yields \eqref{eq:orthogonal-decomposition}.
	
	It remains to show that $\Pi_\rho$ preserves $\cT_\rho$. Fix a depth $s$ for which the constraints hold and let $y:=\theta-m_s$. Choose $\chi\in C_c^\infty(\Theta)$ with $0\le\chi\le1$, $\chi=1$ on $B_1$, and $\chi=0$ outside $B_2$, and set $\chi_L(y):=\chi(y/L)$. For each $i=1,\ldots,p$, the potentials $y_i\chi_L(y)$ and $\frac12|y|^2\chi_L(y)$ belong to $C_c^\infty(\Theta)$ as functions of $\theta$. Since $|\nabla\chi_L|\le C/L$ and the derivatives of the cutoff terms are supported on $\{L\le|y|\le2L\}$, we have
	\begin{align*}
		\int_\Theta\left|\nabla_\theta(y_i\chi_L(y))-\mathbf e_i\right|^2\dd\rho_s
		&\le C\rho_s(\{|y|\ge L\})\longrightarrow0,\\
		\int_\Theta\left|\nabla_\theta\left(\tfrac12|y|^2\chi_L(y)\right)-y\right|^2\dd\rho_s
		&\le C\int_{\{|y|\ge L\}}|y|^2\dd\rho_s\longrightarrow0.
	\end{align*}
	Thus, all constant vector fields and $\theta-m_s$ belong to $\overline{\{\nabla\phi:\phi\in C_c^\infty(\Theta)\}}^{L^2(\rho_s)}$. By \eqref{eq:conditional-projection}, $(H-\Pi_\rho H)_s$ is a linear combination of these fields for a.e. $s$. It also belongs to $L^2(\rho)$ by the preceding estimates. Lemma~\ref{lem:fiber-tangent} therefore gives $H-\Pi_\rho H\in\cT_\rho$. If $H\in\cT_\rho$, then $\Pi_\rho H\in\cT_\rho\cap\cK_\rho$. Conversely, $\Pi_\rho w=w$ for every $w\in\cK_\rho$, so $\Pi_\rho(\cT_\rho)=\cT_\rho\cap\cK_\rho$.
\end{proof}

\begin{proof}[{\bf Proof of Lemma \ref{lem:conditional-projection-coefficients}}]
	For a.e. $s$, the first estimate \eqref{eq:Gbar-bound-layer} follows from \eqref{eq:controlled-force-bound}.
	
	For the coefficient $c_s^\mu$, we first note that for a.e. $s$,
	\begin{equation*}
		\int_\Theta |G_s^\mu(\theta) - \overline G_s^\mu|^2 \mu_s(\dd\theta) =\int_\Theta |G_s^\mu|^2\,d\mu_s-|\overline G_s^\mu|^2 \le M_R^2.
	\end{equation*}
	
	Therefore,
	\begin{align*}
		\abs{c_s^\mu}
		& \le\frac{1}{p e_s}
		\left(\int\abs{\theta-m_s}^2\dd\mu_s\right)^{1/2}
		\left(\int\abs{G_s^\mu-\overline G_s^\mu}^2\dd\mu_s\right)^{1/2} \le \frac{R M_R}{p e_{\min}},
	\end{align*}
	which proves \eqref{eq:c-bound-layer}.
	
	For a.e. $s$, consider an optimal coupling $\pi_s\in\Pi_o(\mu_s,\nu_s)$. By \eqref{eq:controlled-force-law-lip}, we have
	\begin{align*}
		\abs{\overline G_s^\mu-\overline G_s^\nu}
		&\le\int
		\abs{G_s^\mu(\theta)-G_s^\nu(\vartheta)}
		\pi_s(\dd\theta,\dd\vartheta)\\
		&\le
		L_{\theta,R}\int\abs{\theta-\vartheta}\dd\pi_s
		+L_{\rho,R}d(\mu,\nu)
		\int
		\bigl(1+\abs{\theta-m_s}+\abs{\vartheta-m_s}\bigr)\dd\pi_s\\
		&\le
		L_{\theta,R}\Wtwo(\mu_s,\nu_s)
		+L_{\rho,R}(1+2R)d(\mu,\nu).
	\end{align*}
	
	For the estimate \eqref{eq:c-diff-layer}, we note that
	\begin{align}
		p e_s\abs{c_s^\mu-c_s^\nu}
		&\le\int\abs{\theta-\vartheta}
		\abs{G_s^\mu(\theta)-\overline G_s^\mu}\dd\pi_s + \int\abs{\vartheta-m_s} \abs{G_s^\mu(\theta)-\overline G_s^\mu - G_s^\nu(\vartheta) + \overline G_s^\nu}\dd\pi_s.
		\label{eq:c-difference-decomposition}
	\end{align}
	The first term is at most $M_R \Wtwo(\mu_s,\nu_s)$. For the second term, we apply Cauchy--Schwarz inequality. Then, since $\overline{G}_s^\mu - \overline{G}_s^\nu$ is the mean of $G_s^\mu(\theta)-G_s^\nu(\vartheta)$ under the coupling $\pi_s$,
	\begin{align*}
		\int_{\Theta\times\Theta} \left|G_s^\mu(\theta)-G_s^\nu(\vartheta) - \overline G_s^\mu+\overline G_s^\nu\right|^2d\pi_s 	& = \int_{\Theta\times\Theta} |G_s^\mu(\theta)-G_s^\nu(\vartheta)|^2d\pi_s - |\overline G_s^\mu-\overline G_s^\nu|^2\\
		&\le \int_{\Theta\times\Theta} |G_s^\mu(\theta)-G_s^\nu(\vartheta)|^2d\pi_s.
	\end{align*}
	
	By \eqref{eq:controlled-force-law-lip} and Minkowski's inequality,
	\begin{align*}
		&\left(\int_{\Theta\times\Theta} |G_s^\mu(\theta)-G_s^\nu(\vartheta)|^2d\pi_s \right)^{1/2} \\
		& \le L_{\theta,R} \left(\int_{\Theta\times\Theta} |\theta-\vartheta|^2d\pi_s\right)^{1/2} + L_{\rho,R}d(\mu,\nu) \left(\int_{\Theta\times\Theta} (1+|\theta-m_s| + |\vartheta-m_s|)^2d\pi_s \right)^{1/2} \\
		& \leq L_{\theta,R}\Wtwo(\mu_s,\nu_s) + L_{\rho,R}(1+2R)d(\mu,\nu).
	\end{align*}
	
	Substituting these estimates into \eqref{eq:c-difference-decomposition} gives
	\[
	p e_s\abs{c_s^\mu-c_s^\nu} \le (M_R + L_{\theta,R}R)\Wtwo(\mu_s,\nu_s) +  R (1 + 2R) L_{\rho,R} d(\mu,\nu).
	\]
	Division by $p e_s\ge p e_{\min}$ proves \eqref{eq:c-diff-layer}--\eqref{eq:Cc-layer}.
\end{proof}

\begin{proof}[{\bf Proof of Proposition \ref{prop:conditional-drift-estimates}}]
	Fix $R>0$. All the fiberwise estimates below are made at depths
	where the moment bounds defining $\cB_R$ hold for the laws $\mu$ and $\nu$. Such depths form a full-measure set for given $\mu$ and $\nu$.
	
	\medskip 
	\noindent {\bf Property (i)}. For $\mu\in\cB_R$, subtracting two values of \eqref{eq:conditional-drift} gives
	\[
	b_s(\mu,\theta)-b_s(\mu,\vartheta)
	=-\bigl(G_s^\mu(\theta)-G_s^\mu(\vartheta)\bigr)
	+\left(c_s^\mu-\frac\beta{e_s}\right)
	(\theta-\vartheta).
	\]
	By Proposition~\ref{prop:controlled-force-regularity},
	\eqref{eq:c-bound-layer}, and $e_s\ge e_{\min}$,
	\begin{align*}
		\abs{b_s(\mu,\theta)-b_s(\mu,\vartheta)}
		&\le \abs{G_s^\mu(\theta)-G_s^\mu(\vartheta)}
		+\left(\abs{c_s^\mu}+\frac\beta{e_s}\right)
		\abs{\theta-\vartheta} \le\left(
		L_{\theta,R}
		+\frac{M_RR}{p e_{\min}}
		+\frac\beta{e_{\min}}\right)
		\abs{\theta-\vartheta}\\
		&\le K_R\abs{\theta-\vartheta}.
	\end{align*}
	Similarly, using $\abs{G_s^\mu(\theta)}\le M_R$ and
	$\abs{\overline G_s^\mu}\le M_R$,
	\begin{align*}
		\abs{b_s(\mu,\theta)}
		&\le \abs{G_s^\mu(\theta)}
		+\abs{\overline G_s^\mu}
		+\left(\abs{c_s^\mu}+\frac\beta{e_s}\right)
		\abs{\theta-m_s} \le 2M_R
		+\left(\frac{M_RR}{p e_{\min}}
		+\frac\beta{e_{\min}}\right)
		\abs{\theta-m_s}\\
		&\le K_R(1+\abs{\theta-m_s}).
	\end{align*}
	This proves \eqref{eq:drift-space-lip} and
	\eqref{eq:drift-linear-growth}.
	
	\medskip 
	\noindent {\bf Property (ii)}. Let $\mu,\nu\in\cB_R$. By the triangle inequality,
	\begin{align*}
		\Wtwo(\mu_s,\nu_s)
		&\le \Wtwo(\mu_s,\delta_{m_s})
		+\Wtwo(\delta_{m_s},\nu_s)\\
		&\le
		\left(\int_\Theta\abs{\theta-m_s}^2\mu_s(\dd\theta)\right)^{1/2}
		+\left(\int_\Theta\abs{\vartheta-m_s}^2
		\nu_s(\dd\vartheta)\right)^{1/2}
		\le 2R
	\end{align*}
	for a.e. $s$. This implies
	\begin{equation}\label{eq:drift-law-global-bound}
		d(\mu,\nu)\le 2R.
	\end{equation}
	Direct subtraction in \eqref{eq:conditional-drift} yields
	\begin{align}
		b_s(\mu,\theta)-b_s(\nu,\vartheta)
		={}&-\bigl(G_s^\mu(\theta)-G_s^\nu(\vartheta)\bigr)
		+(\overline G_s^\mu-\overline G_s^\nu)\notag\\
		&+\left(c_s^\mu-\frac\beta{e_s}\right)
		(\theta-\vartheta)
		+(c_s^\mu-c_s^\nu)(\vartheta-m_s).
		\label{eq:drift-difference-expanded}
	\end{align}
	Since $1+\abs{\theta-m_s}+\abs{\vartheta-m_s} \le 1+2\abs{\vartheta-m_s}+\abs{\theta-\vartheta}$, Proposition~\ref{prop:controlled-force-regularity} and
	\eqref{eq:drift-law-global-bound} give
	\begin{align}
		\abs{G_s^\mu(\theta)-G_s^\nu(\vartheta)}
		&\le L_{\theta,R}\abs{\theta-\vartheta}
		+L_{\rho,R}
		(1+\abs{\theta-m_s}+\abs{\vartheta-m_s})
		d(\mu,\nu)\notag\\
		&\le (L_{\theta,R}+2RL_{\rho,R})
		\abs{\theta-\vartheta}
		+2L_{\rho,R}(1+\abs{\vartheta-m_s})
		d(\mu,\nu).
		\label{eq:drift-force-difference-bound}
	\end{align}
	The remaining terms of \eqref{eq:drift-difference-expanded}
	satisfy, by \eqref{eq:Gbar-diff-layer}, \eqref{eq:c-bound-layer},
	and \eqref{eq:c-diff-layer},
	\begin{align*}
		\abs{\overline G_s^\mu-\overline G_s^\nu}
		&\le L_{\theta,R}\Wtwo(\mu_s,\nu_s)
		+L_{\rho,R}(1+2R)d(\mu,\nu),\\
		\left(\abs{c_s^\mu}+\frac\beta{e_s}\right)
		\abs{\theta-\vartheta}
		&\le\left(\frac{M_RR}{p e_{\min}}
		+\frac\beta{e_{\min}}\right)
		\abs{\theta-\vartheta},\\
		\abs{c_s^\mu-c_s^\nu}\abs{\vartheta-m_s}
		&\le C_c(R)\abs{\vartheta-m_s}
		\bigl(\Wtwo(\mu_s,\nu_s)+d(\mu,\nu)\bigr).
	\end{align*}
	Combining these estimates with
	\eqref{eq:drift-force-difference-bound} gives
	\begin{align*}
		& \abs{b_s(\mu,\theta)-b_s(\nu,\vartheta)} \\
		& \le \left(L_{\theta,R}+2RL_{\rho,R} + \frac{M_RR}{p e_{\min}}+\frac\beta{e_{\min}}\right) \abs{\theta - \vartheta} \\
		&\quad +\bigl(2L_{\rho,R}+L_{\theta,R} + L_{\rho,R}(1+2R)+C_c(R)\bigr) (1 + \abs{\vartheta-m_s}) \bigl(\Wtwo(\mu_s,\nu_s)+d(\mu,\nu)\bigr)\\
		&= A_R\abs{\theta-\vartheta}
		+B_R(1+\abs{\vartheta-m_s})
		\bigl(\Wtwo(\mu_s,\nu_s)+d(\mu,\nu)\bigr).
	\end{align*}
	This proves \eqref{eq:drift-weighted-law}.
	
	\medskip 
	\noindent {\bf Property (iii)}. Take $R=\sqrt{p e_{\max}}$. Then $\mu,\nu\in\cE \subset \cB_R$, and
	\begin{align*}
		\int_\Theta(1+\abs{\vartheta-m_s})^2
		\nu_s(\dd\vartheta)
		&\le 2\left(1+
		\int_\Theta\abs{\vartheta-m_s}^2
		\nu_s(\dd\vartheta)\right) =2(1+p e_s)\le2(1+p e_{\max})
	\end{align*}
	for a.e. $s$. Since $\pi_s$ is optimal,
	\[
	\int_{\Theta\times\Theta}\abs{\theta-\vartheta}^2
	\pi_s(\dd\theta,\dd\vartheta)
	=\Wtwo^2(\mu_s,\nu_s).
	\]
	Squaring \eqref{eq:drift-weighted-law} and integrating against $\pi_s$ gives
	\begin{align*}
		&\int_{\Theta\times\Theta}
		\abs{b_s(\mu,\theta)-b_s(\nu,\vartheta)}^2
		\pi_s(\dd\theta,\dd\vartheta)\\
		&\qquad\le
		2A_R^2\Wtwo^2(\mu_s,\nu_s)
		+2B_R^2
		\bigl(\Wtwo(\mu_s,\nu_s)+d(\mu,\nu)\bigr)^2
		\int_\Theta(1+\abs{\vartheta-m_s})^2
		\nu_s(\dd\vartheta)\\
		&\qquad\le
		2A_R^2\Wtwo^2(\mu_s,\nu_s)
		+4B_R^2(1+p e_{\max})
		\bigl(\Wtwo(\mu_s,\nu_s)+d(\mu,\nu)\bigr)^2.
	\end{align*}
	Moreover,
	\begin{align*}
		\int_I\bigl(\Wtwo(\mu_s,\nu_s)+d(\mu,\nu)\bigr)^2\dd s
		&\le 2\int_I\Wtwo^2(\mu_s,\nu_s)\dd s
		+2d^2(\mu,\nu) = 4d^2(\mu,\nu).
	\end{align*}
	Integrating the preceding fiberwise inequality in $s$ therefore yields
	\begin{align*}
		&\int_0^1\int_{\Theta\times\Theta}
		\abs{b_s(\mu,\theta)-b_s(\nu,\vartheta)}^2
		\pi_s(\dd\theta,\dd\vartheta)\dd s \le
		\bigl(2A_R^2+16B_R^2(1+p e_{\max})\bigr)d^2(\mu,\nu)
		=C_{\cE}d^2(\mu,\nu),
	\end{align*}
	where $R=\sqrt{p e_{\max}}$. This proves
	\eqref{eq:conditional-integrated-drift-lip}.
\end{proof}

\section{Proofs of Section \ref{sec:conditional-FP}}

\begin{proof}[{\bf Proof of Lemma \ref{lem:weak-FP-moments}}]
	\medskip 
	\noindent {\bf Step 1: integrability and the set of good depths}. Define the Borel function
	\[
	H_{t,s} := \int_\Theta|\theta-m_s|^2\rho_{t,s}(\dd\theta).
	\]
	Definition \ref{def:weak-FP} (i) ensures that
	$$ \qquad R_T^2:= \esssup_{(t,s)\in(0,T)\times I}  H_{t,s}
	<\infty. $$
	We apply Fubini's theorem with the indicator function $\mathbf{1}_{ \{H_{t,s} > R^2_T\}}$. It shows that there exists a Borel full-measure set $T_0 \subset (0, T)$, such that for $t \in T_0$, the constraint $H_{t,s} \leq R^2_T$ holds on $s \in I \setminus N_t$, where $N_t$ is a Borel null set of depths that may depend on time $t$. Hence, we can apply Proposition~\ref{prop:conditional-drift-estimates} and Lemma~\ref{lem:conditional-projection-coefficients} to obtain that,
	for $t \in T_0$, $s \in I \setminus (N_F \cup N_t)$, and all $\theta\in\Theta$,
	\begin{equation}\label{eq:FP-fiber-coefficient-bounds}
		|b_s(\rho_t,\theta)|\le K_{R_T}(1+|\theta-m_s|),
		\qquad
		|c_s^{\rho_t}|\le\frac{M_{R_T}R_T}{p e_{\min}}.
	\end{equation}
	In other words, \eqref{eq:FP-fiber-coefficient-bounds} holds on the following set:
	\[
	\mathcal G
	:=
	\left\{
	(t,s)\in(0,T)\times I:
	t\in T_0,\;
	s\notin N_F,\;
	H_{t,s} \le R_T^2
	\right\}.
	\]
	Clearly, \(\mathcal G\) is Borel and satisfies $(\mathcal L^1\otimes\mathcal L^1) \bigl(((0,T)\times I)\setminus\mathcal G\bigr)=0$.
	
	Instead, if we consider the depth first, Fubini's theorem and the results above ensure that there is a Borel set $I_0\subset I$ of full Lebesgue measure such that, for every $s\in I_0$, the constraint $H_{t,s} \le R_T^2$ and both estimates in \eqref{eq:FP-fiber-coefficient-bounds} hold for $t \in (0,T) \setminus Q_s$, where $Q_s$ is a Borel null set  of time $t$ that may depend on $s$.
	
	Define 
	$$ B(s) := \int_0^T\int_\Theta
	\bigl(1+|b_s(\rho_t,\theta)|
	+|\theta-m_s|\,|b_s(\rho_t,\theta)|\bigr)
	\rho_{t,s}(\dd\theta)\dd t. $$
	The function $B(s)$ is Borel. Moreover, for every $s\in I_0$,
	\[
	\begin{aligned}
		B(s)&\le\int_0^T
		\left[1+K_{R_T}
		\int_\Theta(1+|\theta-m_s|)^2
		\rho_{t,s}(\dd\theta)\right]\dd t\\
		&\le T\left[1+K_{R_T}
		(1+2R_T+R_T^2)\right]<\infty.
	\end{aligned}
	\]
	
	Next, choose a countable family $\{\phi_k\}_{k\ge1}\subset
	C_c^\infty(\Theta)$ dense in $C_c^2(\Theta)$ for the norm
	$\|\phi\|_\infty+\|\nabla\phi\|_\infty+
	\|\Delta\phi\|_\infty$, and a countable family
	$\{\zeta_\ell\}_{\ell\ge1}\subset C_c^\infty(0,T)$ dense
	in $C_c^1(0,T)$ for the $C^1$ norm. The spatial family is
	also convergence determining for probability measures on $\Theta$, that is,
	$$ \int_\Theta \phi_k \,d\mu_n \longrightarrow \int_\Theta \phi_k \,d\mu \text{ for all $k$ implies } \mu_n\rightharpoonup\mu.$$
	
	For $\phi\in C_c^2(\Theta)$, define
	\begin{align*}
		M_{\phi,s}(t)&:=\int_\Theta\phi(\theta)
		\rho_{t,s}(\dd\theta), \quad A_{\phi,s}(t) :=\int_\Theta
		\bigl(b_s(\rho_t,\theta)\cdot\nabla\phi(\theta)
		+\beta\Delta\phi(\theta)\bigr)
		\rho_{t,s}(\dd\theta).
	\end{align*}
	For each $k,\ell$, the weak formulation
	\eqref{eq:weak-FP-formulation}, applied to
	$\varphi(t,\theta)=\zeta_\ell(t)\phi_k(\theta)$, gives
	\begin{equation}\label{eq:ac-kl}
		\int_I\eta(s)\left[
		\int_0^T\bigl(\zeta_\ell'(t)M_{\phi_k,s}(t)
		+\zeta_\ell(t)A_{\phi_k,s}(t)\bigr)\dd t
		\right]\dd s=0,
		\qquad \eta\in L^\infty(I).
	\end{equation}
	Since the test function $\eta$ is arbitrary, the expression in square brackets vanishes for a.e. $s$. Here, the exceptional set of $s$ can depend on $k$ and $\ell$. But countability allows us to choose one common Borel full-measure set of depths denoted as $I'_0$. Combine with $I_0$ above and define $I_1 := I_0 \cap I'_0$. Then for any depth $s \in I_1$, we have $B(s) < \infty$, $H_{t,s} \le R_T^2$ for $t \in (0,T) \setminus Q_s$, and
	$$\int_0^T\bigl(\zeta_\ell'(t)M_{\phi_k,s}(t) +\zeta_\ell(t)A_{\phi_k,s}(t)\bigr)\dd t = 0$$
	for every $k,\ell$. Moreover, for $s \in I_1$, the estimates
	\[
	|M_{\phi,s}(t)|\le\|\phi\|_\infty,
	\qquad
	\int_0^T|A_{\phi,s}(t)|\dd t
	\le B(s)\bigl(\|\nabla\phi\|_\infty
	+\beta\|\Delta\phi\|_\infty\bigr)
	\]
	extend the identity \eqref{eq:ac-kl} by density, first in $\zeta$ and then in $\phi$. Thus, for every $\phi\in C_c^2(\Theta)$ and
	$\zeta\in C_c^1(0,T)$,
	\begin{equation}\label{eq:FP-fiber-separated-weak}
		\int_0^T\zeta'(t)M_{\phi,s}(t)\dd t
		+\int_0^T\zeta(t)A_{\phi,s}(t)\dd t=0.
	\end{equation}
	Consequently, $M_{\phi,s}\in W^{1,1}(0,T)$. In one dimension, $W^{1,1}(0,T)=AC([0,T])$. Then $M_{\phi,s}$ has an absolutely continuous representative on $[0,T]$, whose derivative equals $A_{\phi,s}$ for a.e. $t$, where the exceptional set can depend on both $\phi$ and $s$.
	
	\medskip 
	\noindent {\bf Step 2: a jointly Borel, narrowly continuous representative.}
	For each $k$, choose the absolutely continuous representative
	$\widetilde M_{k,s}$ of $M_{\phi_k,s}$. It can be selected
	jointly Borel in $(t,s)$ by the explicit formula
	\begin{align}\label{eq:FP-fiber-AC-representative}
		\widetilde M_{k,s}(t)
		&=\frac1T\int_0^T
		\left[M_{\phi_k,s}(u)
		-\int_0^u A_{\phi_k,s}(r)\dd r\right]\dd u
		+\int_0^t A_{\phi_k,s}(r)\dd r.
	\end{align}
	For every $s\in I_1$ and every $k\ge1$, we have
	\[
	M_{\phi_k,s}(t)=\widetilde M_{k,s}(t)
	\qquad\text{for a.e. }t\in(0,T).
	\]
	Since both sides are jointly Borel in $(t,s)$, the sets
	\[
	\mathcal N_k:=
	\left\{(t,s)\in(0,T)\times I_1:
	M_{\phi_k,s}(t)\ne\widetilde M_{k,s}(t)\right\}
	\]
	are Borel and have zero product measure. Consequently, the Borel set
	\[
	\mathcal N:= ((0,T)\times(I\setminus I_1)) \cup \Big( \bigcup_{k\ge1}\mathcal N_k \Big) \cup  \{(t,s): H_{t,s} >R_T^2 \}
	\]
	has zero product measure.
	
	By Fubini's theorem, there is a Borel full-measure set $T_1 \subset (0, T)$ such that, for every $t\in T_1$, the section $I'_t:=\{s\in I:(t,s)\notin\mathcal N\}$ has full Lebesgue measure. Choose a countable dense subset $D\subset T_1$ and define
	\[
	I_{\rm FP}:= I_1 \cap \bigcap_{t\in D} I'_t.
	\]
	Then $I_{\rm FP}$ is Borel and has full measure.
	Moreover, for every $s\in I_{\rm FP}$ and $t\in D$,
	\begin{equation}\label{eq:FP-good-dense-time}
		\int_\Theta\phi_k\dd\rho_{t,s}
		=\widetilde M_{k,s}(t)
		\quad(k\ge1),
		\qquad
		\int_\Theta|\theta-m_s|^2
		\rho_{t,s}(\dd\theta)\le R_T^2.
	\end{equation}

	Fix $s\in I_{\rm FP}$. The family $\{\rho_{t,s}:t\in D\}$ is narrowly relatively compact, by the second bound in \eqref{eq:FP-good-dense-time}. Consider $t\in[0,T]$ and let $t_n\in D$ satisfy $t_n\to t$. Every subsequence of $(\rho_{t_n,s})$ has a narrowly convergent further subsequence. If its limit is $\mu$, then, for every $k\ge1$,
	\[ \int_\Theta\phi_k\dd\mu =\lim_{j\to\infty} \widetilde M_{k,s}(t_{n_j}) =\widetilde M_{k,s}(t).
	\]
	Since $\{\phi_k\}$ determines probability measures, all subsequential limits coincide. Hence the entire sequence converges narrowly to a probability measure $\widetilde\rho_{t,s}$, independently of the chosen sequence $t_n$. Moreover,
	\[ \int_\Theta\phi_k\dd\widetilde\rho_{t,s} =\widetilde M_{k,s}(t) \qquad(k\ge1).
	\]
	By the Portmanteau theorem,
	\begin{equation}\label{eq:FP-fiber-uniform-moment-all-times}
		\int_\Theta|\theta-m_s|^2
		\widetilde\rho_{t,s}(\dd\theta)\le R_T^2
		\qquad(t\in[0,T]).
	\end{equation}
	Finally, let $t_n\to t$ be any sequence in $[0,T]$. The preceding uniform moment bound makes $(\widetilde\rho_{t_n,s})$ narrowly relatively compact. If a subsequence converges narrowly to $\nu$, then
	\[ \int_\Theta\phi_k\dd\nu =\lim_{j\to\infty}\widetilde M_{k,s}(t_{n_j}) =\widetilde M_{k,s}(t) =\int_\Theta\phi_k\dd\widetilde\rho_{t,s}
	\]
	for every $k$. Hence $\nu=\widetilde\rho_{t,s}$. Uniqueness of subsequential limits proves $\widetilde\rho_{t_n,s}\rightharpoonup \widetilde\rho_{t,s}$, and therefore $t\mapsto\widetilde\rho_{t,s}$ is narrowly continuous on $[0,T]$.

	Enumerate $D$ and choose Borel maps $d_n:[0,T]\to D$ such that
	$|d_n(t)-t|<1/n$ for all $t \in [0, T]$. The Borel map $d_n$ exists. Next, since
	\[
	\widetilde\rho_{t,s} =\lim_{n\to\infty}\rho_{d_n(t),s} \quad\text{narrowly},
	\]
	the new kernel is jointly Borel on $[0,T]\times I_{\rm FP}$.
	Extend it by $\delta_0$ on the remaining depths.

	Recall that the original curve satisfies $\rho\in C\bigl([0,T];(\mathcal P_2^{\rm Leb}(I\times\Theta),d)\bigr)$. Hence, given any $ t \in [0,T]$, $d(\rho_{d_n(t)},\rho_t)$ converges to zero when $n \to \infty$. It implies the ordinary \(W_2\)-convergence and then the narrow convergence, that is, $\rho_{d_n(t)} \rightharpoonup \rho_t$ as probability measures on $I\times\Theta$. Then, for every $f\in C_b(I\times\Theta)$, 
	\begin{align*}
		\int_{I\times\Theta}f\dd\rho_t
		&=  \lim_{n\to\infty}  \int_{I\times\Theta} f\dd \rho_{d_n(t)}  =   \lim_{n\to\infty}\int_I\int_\Theta f(s,\theta)\rho_{d_n(t),s}(\dd\theta)\dd s =\int_I\int_\Theta f(s,\theta)\widetilde\rho_{t,s}(\dd\theta)\dd s,
	\end{align*}
	where dominated convergence theorem is used in the last equality. Hence,
	$$ \rho_t(ds,d\theta)
	=
	ds\,\widetilde\rho_{t,s}(d\theta)
	\qquad\forall t\in[0,T].$$
	On the other hand, for every fixed \(s\in I_{\rm FP}\), $\rho_{t,s}=\widetilde\rho_{t,s}$ for a.e. $t$, where the exceptional time set may depend on \(s\).
	
	In summary, $\rho_{t,s}$ has a narrowly continuous fiber representative $\widetilde\rho_{t,s}$. It also solves the fiberwise continuity equation \eqref{eq:conditional-FP} in the weak sense, which follows from Step 3 below.
	
	\medskip
	\noindent {\bf Step 3: the time-dependent endpoint identity.}
	For every $s\in I_{\rm FP}$, the preceding construction and
	\eqref{eq:FP-fiber-separated-weak} give, for every
	$\phi\in C_c^2(\Theta)$ and $0\le a\le b\le T$,
	\begin{equation}\label{eq:FP-fiber-static-endpoint}
		\int_\Theta\phi\dd\rho_{b,s}
		-\int_\Theta\phi\dd\rho_{a,s}
		=\int_a^b\int_\Theta
		\bigl(b_s(\rho_r,\theta)\cdot\nabla\phi(\theta)
		+\beta\Delta\phi(\theta)\bigr)
		\rho_{r,s}(\dd\theta)\dd r.
	\end{equation}
	For $\phi=\phi_k$ this follows from
	\eqref{eq:FP-fiber-AC-representative}; the general case follows
	by $C^2$ approximation and the bound involving $B(s)$ in Step 1.

	Let $\psi\in C^{1,2}([a,b]\times\Theta)$ have spatial
	support contained in one compact set. Choose partitions
	$a=t_0<\cdots<t_N=b$ whose mesh tends to zero, and define,
	for $r\in[t_i,t_{i+1}]$, the linear interpolation $\psi^{(N)}$ as follows:
	\[
	\psi^{(N)}(r,\theta)
	:=\frac{t_{i+1}-r}{t_{i+1}-t_i}\psi(t_i,\theta)
	+\frac{r-t_i}{t_{i+1}-t_i}\psi(t_{i+1},\theta).
	\]
	Then
	\[
	\partial_r\psi^{(N)}(r,\theta)
	=\frac{\psi(t_{i+1},\theta)-\psi(t_i,\theta)}
	{t_{i+1}-t_i}, \qquad r \in (t_i, t_{i+1}).
	\]
	By \eqref{eq:FP-fiber-static-endpoint}, the pairings of
	$\psi(t_i,\cdot)$ and $\psi(t_{i+1},\cdot)$ with
	$\rho_{r,s}$ are absolutely continuous in $r$.
	The product rule therefore gives, for a.e.
	$r\in(t_i,t_{i+1})$,
	\[
	\begin{aligned}
		\frac{\dd}{\dd r}
		\int_\Theta\psi^{(N)}(r,\theta)\rho_{r,s}(\dd\theta)
		=\int_\Theta\bigl(
		\partial_r\psi^{(N)}
		+b_s(\rho_r,\theta)\cdot\nabla_\theta\psi^{(N)}
		+\beta\Delta_\theta\psi^{(N)}
		\bigr)\rho_{r,s}(\dd\theta).
	\end{aligned}
	\]
	Integrating over each subinterval and summing them up gives
	\begin{align*}
		&\int_\Theta\psi^{(N)}(b,\theta)\rho_{b,s}(\dd\theta)
		-\int_\Theta\psi^{(N)}(a,\theta)\rho_{a,s}(\dd\theta)\\
		&\qquad=\int_a^b\int_\Theta
		\bigl(\partial_r\psi^{(N)}
		+b_s(\rho_r,\theta)\cdot\nabla_\theta\psi^{(N)}
		+\beta\Delta_\theta\psi^{(N)}\bigr)
		\rho_{r,s}(\dd\theta)\dd r.
	\end{align*}
	As the mesh tends to zero, uniform continuity on the common
	compact spatial support gives
	\[
	\|\psi^{(N)}-\psi\|_\infty
	+\|\partial_r\psi^{(N)}-\partial_r\psi\|_\infty
	+\|\nabla_\theta\psi^{(N)}-\nabla_\theta\psi\|_\infty
	+\|\Delta_\theta\psi^{(N)}-\Delta_\theta\psi\|_\infty
	\longrightarrow 0.
	\]
	The integrability $B(s)<\infty$ permits passage to the limit and proves \eqref{eq:fiberwise-time-dependent-endpoint}. It also shows that, for every $s \in I_{\rm FP}$, $\rho_{t, s}$ solves the fiberwise continuity equation \eqref{eq:conditional-FP} in the weak sense.
	
	If $\psi$ and its three displayed derivatives are bounded,
	let $\chi_L(\theta-m_s)$ be a smooth spatial cutoff that equals
	one on $|\theta-m_s|\le L$ and vanishes for
	$|\theta-m_s|\ge2L$. The cutoff satisfies
	\[
	|\nabla\chi_L|\le C/L,
	\qquad |\Delta\chi_L|\le C/L^2.
	\]
	Applying the compactly supported identity to $\chi_L\psi$,
	the terms involving derivatives of $\chi_L$ are bounded in
	absolute value by
	\[
	\frac{C}{L}\int_a^b\int_\Theta|b_s(\rho_r,\theta)|
	\rho_{r,s}(\dd\theta)\dd r
	+C\beta(b-a)\left(\frac1L+\frac1{L^2}\right).
	\]
	They tend to zero, while all remaining terms converge by
	dominated convergence. This proves the stated extension to
	bounded noncompact tests.

	\medskip
	\noindent {\bf Step 4: the first and second centered moments.}
	Fix $s\in I_{\rm FP}$ and write $y=\theta-m_s$.
	Choose $\chi\in C_c^\infty(\R^p)$ with
	$0\le\chi\le1$, $\chi=1$ on $B_1$, and $\chi=0$ outside
	$B_2$, and put $\chi_L(y)=\chi(y/L)$.
	For $k=1,\ldots,p$, set
	$\phi_{L,k}(\theta):=y_k\chi_L(y)$. Then
	\begin{align*}
		\nabla\phi_{L,k} &= e_k\chi_L(y)+\frac{y_k}{L}\nabla\chi(y/L), \qquad \Delta\phi_{L,k} = \frac2L\partial_k\chi(y/L) +\frac{y_k}{L^2}\Delta\chi(y/L).
	\end{align*}
	Consequently, for $L\ge1$,
	\[
	|\phi_{L,k}|\le|y|,
	\quad |\nabla\phi_{L,k}|\le C,
	\quad |\Delta\phi_{L,k}|\le C/L,
	\]
	and $\nabla\phi_{L,k}\to e_k$,
	$\Delta\phi_{L,k}\to0$ pointwise. The uniform moment estimate
	\eqref{eq:FP-fiber-uniform-moment-all-times} gives
	$\int|y|\dd\rho_{t,s}\le R_T$ for every $t$.
	By \eqref{eq:FP-fiber-coefficient-bounds}, the drift terms
	are dominated in $\dd t\,\rho_{t,s}(\dd\theta)$ by
	$C K_{R_T}(1+|y|)$, which is integrable.
	Passing to the limit in \eqref{eq:FP-fiber-static-endpoint}, with
	$a=0$ and $b=t$, yields
	\begin{equation}\label{eq:weak-mean-integral}
		q_{t,s}-q_{0,s}
		=\int_0^t\int_\Theta
		b_s(\rho_r,\theta)\rho_{r,s}(\dd\theta)\dd r
		\qquad(t\in[0,T]).
	\end{equation}
	Using \eqref{eq:conditional-drift} and
	\eqref{eq:conditional-Gbar}, for a.e. $r$,
	\begin{align*}
		\int_\Theta b_s(\rho_r,\theta)\rho_{r,s}(\dd\theta)
		&=-\overline G_s^{\rho_r}+\overline G_s^{\rho_r} + \left(c_s^{\rho_r}-\frac\beta{e_s}\right)q_{r,s} = \left(c_s^{\rho_r}-\frac\beta{e_s}\right)q_{r,s}.
	\end{align*}
	The integrand on the right of \eqref{eq:weak-mean-integral}
	belongs to $L^1(0,T)$, proving the absolute continuity of
	$q_{\cdot,s}$ and \eqref{eq:conditional-mean-ODE}.
	
	For the centered second moment take
	$\phi_L(\theta)=|y|^2\chi_L(y)$. Direct differentiation gives
	\begin{align*}
		\nabla\phi_L
		&=2y\chi_L(y)+\frac{|y|^2}{L}\nabla\chi(y/L),\\
		\Delta\phi_L
		&=2p\chi_L(y)+\frac4L y\cdot\nabla\chi(y/L)
		+\frac{|y|^2}{L^2}\Delta\chi(y/L).
	\end{align*}
	For $L\ge1$,
	\[
	|\phi_L|\le|y|^2,
	\qquad |\nabla\phi_L|\le C|y|,
	\qquad |\Delta\phi_L|\le C,
	\]
	while $\nabla\phi_L\to2y$ and $\Delta\phi_L\to2p$
	pointwise. Moreover,
	\[
	|b_s(\rho_r,\theta)\cdot\nabla\phi_L(\theta)|
	\le C K_{R_T}(1+|y|)|y|
	\le C K_{R_T}(1+|y|^2)
	\]
	for a.e. $r$, and the right-hand side is integrable against
	$\dd r\,\rho_{r,s}(\dd\theta)$.
	The bound \eqref{eq:FP-fiber-uniform-moment-all-times} also
	allows dominated convergence at each endpoint. Thus
	\eqref{eq:FP-fiber-static-endpoint} gives
	\begin{equation}\label{eq:weak-variance-integral}
		H_{t,s} - H_{0, s}
		=\int_0^t\left[
		2\int_\Theta(\theta-m_s)\cdot b_s(\rho_r,\theta)
		\rho_{r,s}(\dd\theta)+2\beta p\right]\dd r.
	\end{equation}
	By \eqref{eq:conditional-c}, for a.e. $r$,
	\begin{align*}
		p e_s c_s^{\rho_r}
		&=\int_\Theta
		(\theta-m_s)\cdot G_s^{\rho_r}(\theta)
		\rho_{r,s}(\dd\theta)
		-q_{r,s}\cdot\overline G_s^{\rho_r},\\
		\int_\Theta(\theta-m_s)\cdot b_s(\rho_r,\theta)
		\rho_{r,s}(\dd\theta)
		&=-p e_s c_s^{\rho_r}
		+\left(c_s^{\rho_r}-\frac\beta{e_s}\right) H_{r,s}.
	\end{align*}
	Consequently,
	\begin{align*}
		2\int_\Theta(\theta-m_s)\cdot b_s(\rho_r,\theta)
		\rho_{r,s}(\dd\theta)+2\beta p
		&=2\left(c_s^{\rho_r}-\frac\beta{e_s}\right)
		(H_{r,s} - p e_s).
	\end{align*}
	This identifies the integrand in
	\eqref{eq:weak-variance-integral}; it belongs to $L^1(0,T)$ since $B(s) < \infty$. Thus $H_{\cdot,s}$ is absolutely continuous and satisfies \eqref{eq:conditional-variance-ODE}.
	
	The coefficient bound in \eqref{eq:FP-fiber-coefficient-bounds} implies $c_s^{\rho_\cdot}\in L^\infty(0,T)$ for every $s\in I_{\rm FP}$. The two linear equations have the solutions
	\begin{align*}
		q_{t,s}
		&=q_{0,s}\exp\left(\int_0^t
		\left(c_s^{\rho_r}-\frac\beta{e_s}\right)\dd r\right),\\
		H_{t,s} - p e_s
		&=(H_{0,s} - p e_s)\exp\left(2\int_0^t
		\left(c_s^{\rho_r}-\frac\beta{e_s}\right)\dd r\right).
	\end{align*}
	If $\rho_0\in\cE$, then $q_{0,s}=0$ and $H_{0, s} =p e_s$ for a.e. $s$. The formulas imply $q_{t,s}=0$ and $H_{t, s}=p e_s$ for every $t \in [0,T]$ and a.e. $s$, hence $\rho_t\in\cE$ for every $t$.
	
	Finally, for every $s\in I_{\rm FP}$, combine the narrow continuity of the curve $t \mapsto \rho_{t,s}$ in Step 2 and the absolute continuity of $t \mapsto H_{t ,s}$. \citet[Proposition~7.1.5]{AGS} yields $\Wtwo(\rho_{t_n,s},\rho_{t,s}) \to 0$ when $t_n \to t$.
\end{proof}

\subsection*{Proof of the well-posedness of the McKean--Vlasov SDE}

\begin{proof}[{\bf Proof of Lemma \ref{lem:jointly-Borel-time-depth-law}}]
	Equip $C([0, T]; \Theta)$  with the uniform topology. Disintegrating the law of $(S, V_\cdot)$ on the Polish space $I \times C([0,T];\Theta)$ gives a Borel kernel $s \mapsto Q_s \in \cP(C([0,T];\Theta))$ with
	\begin{equation}\label{eq:path-law-disintegration}
		\Law(S, V_\cdot)(\dd s,\dd\gamma) =\dd s\,Q_s(\dd\gamma).
	\end{equation}
	The function
	\[
	J(s) := \int_{C([0, T]; \Theta)} \sup_{0\le r\le T}|\gamma(r)|^2Q_s(\dd\gamma)
	\]
	is Borel and satisfies
	\begin{equation}\label{eq:intJ}
		\int_I J(s)\dd s = \E\left[\sup_{0\le r\le T}|V_r|^2\right]<\infty.
	\end{equation}
	Thus $I_*:=\{s : J(s)<\infty\}$ is Borel and has full measure. Redefining $Q_s$ as the Dirac mass at the zero path on $I\setminus I_*$ preserves \eqref{eq:path-law-disintegration} and ensures $J(s) < \infty$ for every $s \in I$.
	
	Let $e_t(\gamma)=\gamma(t)$ and set $\rho_{t, s} := (e_t)_\#Q_s $.
	The map $(t,\gamma)\mapsto\gamma(t)$ is continuous.  For every $\phi \in C_b(\Theta)$,
	\[
	(t, s) \longmapsto \int \phi(\theta) \, \rho_{t, s}(\dd \theta) = \int_{C([0, T]; \Theta)}\phi(\gamma(t))Q_s(\dd\gamma)
	\]
	is Borel. Indeed, for fixed $s$, $t \mapsto \int \phi(\gamma(t)) Q_s(\dd\gamma)$ is continuous by dominated convergence. For fixed $t$, $s \mapsto \int \phi(\gamma(t)) Q_s(\dd\gamma)$ is Borel. A function continuous in one variable and measurable in the other is a Carathéodory function, which is guaranteed to be jointly Borel. Hence, $(t, s) \mapsto \rho_{t, s}$ is Borel as a $\cP(\Theta)$-valued map. Moreover,
	\[
	\int|\theta|^2\rho_{t,s}(\dd\theta) = \int_{C([0, T]; \Theta)}|\gamma(t)|^2Q_s(\dd\gamma)\le J(s).
	\]
	Then, $(t, s) \mapsto \rho_{t, s}$ is Borel with values in $\cP_2(\Theta)$ equipped with the $W_2$ topology.

	For every bounded Borel $h : I \times \Theta \to \R$ and every $t \in [0, T]$, \eqref{eq:path-law-disintegration} yields
	\begin{align*}
		\E[h(S, V_t)] & = \int_I\int_{C([0, T]; \Theta)} h(s, \gamma(t)) Q_s(\dd\gamma)\dd s = \int_I\int_\Theta h(s, \theta) \rho_{t, s}(\dd\theta)\dd s,
	\end{align*}
	which proves \eqref{eq:path-disintegration-time-marginal} at every time. For every fixed $s\in I$, the plan $(e_t,e_u)_\#Q_s$ couples $\rho_{t, s}$ and $\rho_{u, s}$. Consequently, by dominated convergence,
	\[
	W_2^2(\rho_{t, s}, \rho_{u, s}) \le\int_{C([0, T]; \Theta)}|\gamma(t)-\gamma(u)|^2Q_s(\dd\gamma) \longrightarrow 0 \qquad \text{ when } u \to t.
	\]
	Integrating the same coupling inequality in $s$ gives $d^2(\rho_t, \rho_u) \le \E[|V_t - V_u|^2] \to 0$, again by dominated convergence and \eqref{eq:path-disintegration-maximal-moment}.
\end{proof}

\begin{proof}[{\bf Proof of Lemma \ref{lem:fixed-point-space-complete}}]
	The constant curve $\mu_t=\rho_0$ belongs to $\mathscr X_{T,R}$. The space $(\cP_2^{\rm Leb}(I\times\Theta), d)$ is complete. Hence, the space of continuous curves with the uniform metric is complete. Let $(\mu^k)$ be a $d_T$-Cauchy sequence in $\mathscr X_{T, R}$.  There is $\mu \in C\bigl([0,T];\cP_2^{\rm Leb}(I\times\Theta)\bigr)$ such that $d_T(\mu^k,\mu) \to 0$.  At $t=0$, it implies $\mu_0 = \rho_0$. Next, we verify the layerwise moment bound. Fix $t \in [0,T]$.  Since
	\[
	\int_0^1\Wtwo^2(\mu^k_{t,s},\mu_{t,s})\dd s
	=d^2(\mu_t^k,\mu_t)\longrightarrow0,
	\]
	there is a subsequence, depending on this fixed $t$, such that $\Wtwo(\mu^{k_\ell}_{t,s},\mu_{t,s}) \longrightarrow 0$ for a.e. $s$. It implies
	\[
	\int\abs{\theta-m_s}^2\mu_{t,s}(\dd\theta)
	=\lim_{\ell\to\infty}
	\int\abs{\theta-m_s}^2\mu^{k_\ell}_{t,s}(\dd\theta)
	\le R^2, \quad \text{for a.e.} \, s.
	\]
	Since $t$ was arbitrary, $\mu \in\mathscr X_{T,R}$, proving completeness.
\end{proof}

\begin{proof}[{\bf Proof of Theorem \ref{thm:wellposedness}}]
	\medskip
	\noindent {\bf Step 1: the frozen conditional SDE.}
	Set $R_0^2:=p e_{\max}+1$. Fix $\mu\in\mathscr X_{T,R_0}$ and consider
	\begin{equation}\label{eq:frozen-conditional-SDE}
		\dd V_t^\mu=b_S(\mu_t,V_t^\mu)\dd t
		+\sqrt{2\beta}\,\dd W_t,
		\qquad V_0^\mu=V_0.
	\end{equation}
	
	Since $t \mapsto \mu_t$ is Borel and the marginal of $\mu_t$ on the depth is the Lebesgue measure, \citet[Corollary~3.6]{kallenberg2021foundations} provides a jointly Borel probability kernel $(t, s) \mapsto \mu_{t, s}$ such that
	\[
	\mu_t(\dd s,\dd\theta) =\dd s\,\mu_{t,s}(\dd\theta) \qquad \text{for every } t \in [0, T].
	\]
	Since $\mu_t\in\cP_2^{\rm Leb}(I\times\Theta)$, redefining on a jointly Borel exceptional set if needed ensures that $\mu_{t,s}\in\cP_2(\Theta)$ for all $(t,s)$.
	
	The set
	\[
	\mathcal G_\mu:=\left\{(t,s)\in[0,T]\times(I\setminus N_F):
	\int_\Theta|\theta-m_s|^2\mu_{t,s}(\dd\theta)
	\le R_0^2\right\}
	\]
	is Borel. Since $\mu_t\in\cB_{R_0}$ for every $t$, the set $\mathcal G_\mu$ has full measure. By Proposition~\ref{prop:conditional-drift-estimates}, for every $(t, s) \in \mathcal G_\mu$ and all $\theta, \vartheta \in \Theta$, we have
	\begin{align}
		|b_s(\mu_t,\theta)-b_s(\mu_t,\vartheta)| &\le K_{R_0}|\theta-\vartheta|,	\label{eq:frozen-global-Lipschitz}\\
		|b_s(\mu_t,\theta)| &\le K_{R_0}(1+|\theta-m_s|). \label{eq:frozen-linear-growth}
	\end{align}
	To ensure \eqref{eq:frozen-global-Lipschitz}-\eqref{eq:frozen-linear-growth} hold for all $(t, s, \theta, \vartheta)$, we can redefine $b_s(\mu_t, \cdot)$ as zero on $([0, T] \times I) \setminus \mathcal G_\mu$. It is still jointly Borel and does not change the expected values. Because $S$ is $\mathcal F_0$-measurable, the drift $b_S(\mu_t, X_t)$ is progressively measurable for adapted continuous $X$.
	
	Let $\mathcal S_T^2$ be the Banach space of continuous adapted processes, equipped with norm $\norm{X}_{\mathcal S_T^2}^2 := \E \sup_{0\le t\le T}|X_t|^2$. Define an operator as
	\begin{equation*}
		(\Gamma X)_t := V_0 + \int_0^t b_S(\mu_r,X_r)\dd r + \sqrt{2\beta} \,W_t.
	\end{equation*}
	By the linear growth property \eqref{eq:frozen-linear-growth} and Doob's maximal inequality, we have
	\begin{align*}
		\norm{\Gamma X}_{\mathcal S_T^2}^2
		&\le3\E|V_0|^2
		+3T\int_0^T\E|b_S(\mu_r,X_r)|^2\dd r
		+6\beta\E\sup_{u\le T}|W_u|^2 \le C_T\bigl(1+\norm X_{\mathcal S_T^2}^2\bigr)<\infty.
	\end{align*}
	Similarly, for $X, Y \in \mathcal S_T^2$,
	\[
	\norm{\Gamma X-\Gamma Y}_{\mathcal S_T^2}^2 \le K_{R_0}^2T^2\norm{X-Y}_{\mathcal S_T^2}^2.
	\]
	Hence, $\Gamma$ is a contraction when $K_{R_0}T<1$. Repeating the argument over successive short intervals gives a unique strong solution $V^\mu$ of the frozen equation \eqref{eq:frozen-conditional-SDE} on every finite horizon. The solution also satisfies
	\begin{equation*}\label{eq:frozen-BDG}
		\E\sup_{0\le r\le T}|V_r^\mu|^2
		=\norm{V^\mu}_{\mathcal S_T^2}^2<\infty.
	\end{equation*}
	
	Denote $Q_s^\mu$ as the Borel conditional law of $V^\mu_\cdot$ given $S=s$. Lemma~\ref{lem:jointly-Borel-time-depth-law} shows that $Q_s^\mu$ can be modified to satisfy
	\begin{equation}
		J(s) := \int_{C([0, T]; \Theta)} \sup_{0 \le r \le T}|\gamma(r)|^2 Q_s^\mu(\dd\gamma) < \infty \qquad \text{for every } s \in I.
	\end{equation}
	Denote $\mathcal T(\mu)_{t,s}:=(e_t)_\#Q_s^\mu$, where $e_t(\gamma) = \gamma(t)$.  We want to prove $\mathcal T(\mu) \in \mathscr X_{T, R_0}$ for some suitable $T$. First, \eqref{eq:path-disintegration-COT-continuity} in Lemma~\ref{lem:jointly-Borel-time-depth-law} shows that $\mathcal T(\mu) \in C\bigl([0, T]; (\cP_2^{\rm Leb}(I\times\Theta), d)\bigr)$. We only need to prove the moment bound property. Define the jointly Borel functions
	\begin{align*}
		u_s(t)&:=\int_\Theta |\theta - m_s|^2 \mathcal T(\mu)_{t, s}(\dd\theta),\\
		g_\mu(r, s)&:=2\int_\Theta \ip{\theta - m_s}{b_s(\mu_r, \theta)} \mathcal T(\mu)_{r, s}(\dd\theta).
	\end{align*}
	For each fixed $s$, $t\mapsto u_s(t)$ is continuous by
	dominated convergence under $Q_s^\mu$. Moreover,
	\begin{equation}\label{eq:frozen-pathwise-fiber-domination}
		0\le u_s(t)\le 2 J(s)+2\norm m_{L^\infty}^2
		\quad\text{for every }(t,s)\in[0,T]\times I.
	\end{equation}
	For all $(r, s)$, because
	\begin{align*}
		|g_\mu(r, s)| & \le\int_\Theta\bigl(|\theta-m_s|^2 + |b_s(\mu_r,\theta)|^2\bigr) \mathcal T(\mu)_{r,s}(\dd\theta) \le (1 + 2K^2_{R_0}) u_s(r) + 2 K^2_{R_0},
	\end{align*}
	\eqref{eq:frozen-pathwise-fiber-domination} and \eqref{eq:intJ} ensure that $g_\mu(\cdot,s)\in L^1(0,T)$ for every $s\in I$. Moreover,
	\begin{equation}\label{eq:frozen-conditional-drift-inequality}
		g_\mu(r,s)+2\beta p
		\le C_{R_0}(1+u_s(r))\qquad\text{for all }(r, s),
	\end{equation}
	where $C_{R_0} := 1+ 2 K^2_{R_0} + 2 \beta p$.
	
	By It\^o's formula,
	\begin{equation}\label{eq:frozen-Ito-pathwise}
		|V_t^\mu - m_S|^2-|V_0^\mu - m_S|^2 =\int_0^t\bigl[ 2\ip{V_r^\mu - m_S}{b_S(\mu_r, V_r^\mu)} +2 \beta p \bigr]\dd r + 2\sqrt{2 \beta} \int_0^t \ip{V_r^\mu - m_S}{\dd W_r}.
	\end{equation}
	Since $V^\mu\in\mathcal S_T^2$ and $m$ is bounded, the stochastic integral above is a square-integrable martingale. Fix a time point $q \in \mathbb Q\cap(0, T)$ and test function $\eta \in L^\infty(I)$. Multiplying \eqref{eq:frozen-Ito-pathwise} by $\eta(S)$ and taking expectations give
	\[
	\int_I\eta(s)\left[ u_s(q) - u_s(0) - \int_0^q\bigl(g_\mu(r,s) + 2\beta p\bigr)\dd r \right]\dd s = 0.
	\]
	Since $\eta$ is arbitrary, the bracket vanishes for a.e.
	$s$. Given $\mu$ and $q$, define
	\[
	N_{\mu,q}^{\rm Ito}:=
	\left\{s\in I:
	u_s(q)-u_s(0)\ne
	\int_0^q\bigl(g_\mu(r,s)+2\beta p\bigr)\dd r
	\right\}.
	\]
	Then $\mathcal L^1(N_{\mu,q}^{\rm Ito})=0$, but this
	set may depend on both $\mu$ and $q$. Also define
	\begin{align*}
		N_\mu^{\rm coef}
		&:=\left\{s \in I: \int_0^T\ind_{\mathcal G_\mu^c}(r, s) \dd r > 0 \right\}, \qquad N_\mu^{\rm init} := \{s\in I:u_s(0)\ne p e_s\}.
	\end{align*}
	Clearly, both sets are Borel and null. Then
	\begin{equation}
		I_\mu:=I\setminus\Big( N_\mu^{\rm coef}\cup N_\mu^{\rm init} \cup \bigcup_{q\in\mathbb Q\cap(0,T)} N_{\mu,q}^{\rm Ito}\Big)
	\end{equation}
	is a Borel full-measure set. It may depend on $\mu$, but it is independent of the time $t$. For every $s\in I_\mu$, the identity
	\[
	u_s(q)-u_s(0)
	=\int_0^q\bigl(g_\mu(r,s)+2\beta p\bigr)\dd r
	\]
	holds simultaneously for all rational $q\in(0,T)$. The left side is continuous in $q$, while the right side is absolutely continuous. Then the same equality holds for every $t\in[0,T]$. Together with
	\eqref{eq:frozen-conditional-drift-inequality}, this proves
	\begin{equation}\label{eq:frozen-conditional-moment-ineq}
		u_s(t)\le u_s(0)
		+C_{R_0}\int_0^t(1+u_s(r))\dd r,
		\qquad t\in[0,T],\ s\in I_\mu.
	\end{equation}
	Since $u_s(0)=p e_s\le p e_{\max}$ on $I_\mu$, Gronwall's inequality yields
	\begin{equation}\label{eq:frozen-conditional-moment-bound}
		u_s(t) \le \bigl(p e_{\max}+C_{R_0}t\bigr)e^{C_{R_0}t} =: M(t), \qquad \text{for all } t \in [0, T], \;  s \in I_\mu.
	\end{equation}
	The bound $M(t)$ is uniform in $s$ and $\mu$. Since $M(0) < R_0^2$, we can choose $T_1>0$, independently of $\mu$, such that $M(T_1) \le R_0^2$. For $T \le T_1$, \eqref{eq:frozen-conditional-moment-bound} gives
	\[
	\esssup_{s\in I}\int_\Theta|\theta-m_s|^2
	\mathcal T(\mu)_{t,s}(\dd\theta)
	\le R_0^2\qquad\text{for every }t\in[0,T].
	\]
	Together with $\mathcal T(\mu)_0=\rho_0$, this proves
	$\mathcal T(\mu)\in\mathscr X_{T,R_0}$.

	\medskip
	\noindent\textbf{Step 2: contraction of the law map.}
	Let $\mu, \nu \in \mathscr X_{T, R_0}$, $T\le T_1$, and solve their frozen SDEs with the same $(S, V_0, W)$. Define $\Delta_t := V_t^\mu - V_t^\nu$. The difference $\Delta$ is absolutely continuous, since its Brownian terms cancel. Consider the common Borel good set
	\begin{equation*}
		\mathcal G_{\mu,\nu}:= \Big\{ (t,s)\in[0,T]\times(I\setminus N_F): \int_\Theta|\theta-m_s|^2 \mu_{t,s}(\dd\theta) \le R_0^2, \quad \int_\Theta|\theta-m_s|^2 \nu_{t,s}(\dd\theta) \le R_0^2 \Big\}.
	\end{equation*}
	Since $\mu_t,\nu_t\in\cB_{R_0}$ for every $t$,  $\mathcal G_{\mu,\nu}$ has full measure. Moreover, the Lipschitz property \eqref{eq:drift-weighted-law} in Proposition~\ref{prop:conditional-drift-estimates} (ii) holds for all $\theta, \vartheta \in \Theta$. Then we can replace $(s, \theta, \vartheta)$ in \eqref{eq:drift-weighted-law} by random variables $(S, V_t^\mu, V_t^\nu)$ and obtain that 
	\begin{equation*}
		|b_S(\mu_t,V_t^\mu)-b_S(\nu_t,V_t^\nu)| \le A_{R_0}|\Delta_t| + B_{R_0}(1+|V_t^\nu-m_S|) (W_2(\mu_{t, S}, \nu_{t, S}) + d(\mu_t,\nu_t))
	\end{equation*}
	holds for $\dd t\otimes\dd\mathbb P$-a.e. $(t,\omega)$. Consequently, for a.e. $t$,
	\begin{align*}
		\frac\dd{\dd t}\E|\Delta_t|^2 &=2\E\ip{\Delta_t}{ b_S(\mu_t,V_t^\mu)-b_S(\nu_t,V_t^\nu)}\\
		&\le2A_{R_0}\E|\Delta_t|^2 +2B_{R_0}\E\bigl[ |\Delta_t|(1+|V_t^\nu-m_S|)(W_2(\mu_{t, S}, \nu_{t, S}) + d(\mu_t,\nu_t))\bigr].
	\end{align*}
	For the second term, conditioning on $S$ yields
	\begin{align*}
		&2B_{R_0}\E\bigl[|\Delta_t| (1 + |V_t^\nu - m_S|)(W_2(\mu_{t, S}, \nu_{t, S}) + d(\mu_t,\nu_t))\bigr]\\
		&\qquad\le\E|\Delta_t|^2 + B_{R_0}^2\int_I(W_2(\mu_{t, s}, \nu_{t, s}) + d(\mu_t,\nu_t))^2 \E[(1+|V_t^\nu-m_s|)^2\mid S=s]\dd s.
	\end{align*}
	From Step~1, we have
	\[
	\E[(1+|V_t^\nu-m_s|)^2\mid S=s] \le 2(1+R_0^2) \quad\text{for a.e. }s.
	\]
	Furthermore, $$\int_I (W_2(\mu_{t, s},\nu_{t, s}) + d(\mu_t,\nu_t))^2 \dd s \le 4 d(\mu_t,\nu_t)^2. $$ 
	Thus,
	\begin{equation*}
		\frac\dd{\dd t}\E|\Delta_t|^2 \le a_0\E|\Delta_t|^2+a_1d(\mu_t,\nu_t)^2 \qquad\text{for a.e. }t,
	\end{equation*}
	where $a_0:=2A_{R_0}+1$ and $a_1:=8B_{R_0}^2(1+R_0^2)$. Since $\Delta_0=0$, Gronwall's inequality gives
	\[
	\E|\Delta_t|^2 \le a_1\int_0^t e^{a_0(t-r)} d(\mu_r, \nu_r)^2 \dd r \le a_1 t e^{a_0t} d_T^2(\mu, \nu).
	\]
	Under a fixed $t$, the conditional joint law of $(V_t^\mu, V_t^\nu)$ given $S=s$ is a coupling for $(\mathcal T(\mu)_{t,s},\mathcal T(\nu)_{t,s})$ for a.e. $s$. Therefore,
	\[ W_2^2(\mathcal T(\mu)_{t,s},\mathcal T(\nu)_{t,s}) \le \E[|\Delta_t|^2\mid S = s] \qquad \text{for a.e. }s, \]
	and integration over $s$ yields $d^2(\mathcal T(\mu)_t,\mathcal T(\nu)_t)
	\le\E|\Delta_t|^2$. Taking the supremum over $t$,
	\begin{equation*}
		d_T^2(\mathcal T(\mu),\mathcal T(\nu))	\le a_1 T e^{a_0T} d_T^2(\mu, \nu).
	\end{equation*}
	Choose $0<T_0\le T_1$ such that $a_1T_0e^{a_0T_0}<1$. Lemma~\ref{lem:fixed-point-space-complete} and Banach's fixed point theorem give a unique fixed point of $\mathcal T$ on $[0,T_0]$. The corresponding frozen solution $V$ satisfies \eqref{eq:conditional-MKV-SDE}.
	
	\medskip
	\noindent\textbf{Step 3: continuation for all training horizons.} 
	Let $\rho=\mathcal T(\rho)$ be the fixed point on $[0, T_0]$. We want to extend the existence to all horizons $T$. 
	
	First, we show that the layerwise moments are preserved. Lemma~\ref{lem:jointly-Borel-time-depth-law} provides a  jointly Borel conditional kernel $\rho_{t, s}$. Define the centralized moments as
	\[
	q_{t,s}:=\int_\Theta(\theta-m_s)\rho_{t,s}(\dd\theta), \qquad H_{t,s}:=\int_\Theta|\theta-m_s|^2\rho_{t,s}(\dd\theta).
	\]
	Since $t \mapsto \rho_{t, s}$ is continuous in $W_2$, both $t \mapsto q_{t, s}$ and $t \mapsto H_{t, s}$ are continuous on $[0, T_0]$ for every $s$.
	
	Define the jointly Borel functions
	\begin{align*}
		a(r,s)&:=\int_\Theta b_s(\rho_r,\theta) \rho_{r, s}(\dd\theta), \qquad g(r, s) := 2\int_\Theta \ip{\theta-m_s}{b_s(\rho_r,\theta)} \rho_{r,s}(\dd\theta).
	\end{align*}
	As in Step~1, we can prove that $a(\cdot,s), g(\cdot,s)\in L^1(0, T_0)$ for every depth $s$. Their integrals are also integrable over $I$, because $\int_I J(s)\dd s < \infty$.
	
	Similar to Step 1, we can find one common good depth set $I_3$, which is Borel and has full Lebesgue measure. It may depend on $\rho$ and $T_0$, but not on the time $t$ or spatial arguments. For $s \in I_3$, applying It\^o's formula on $|V_t-m_S|^2$, the following identities are first proved at rational times and then extended to all $0 \le t \le T_0$:
	\begin{equation*}
		q_{t,s} - q_{0,s} = \int_0^t a(r,s)\dd r, \qquad H_{t,s}-H_{0,s} =\int_0^t(g(r,s)+2\beta p)\dd r.
	\end{equation*}

	By \eqref{eq:conditional-Gbar}, \eqref{eq:conditional-c}, and \eqref{eq:conditional-drift}, we can obtain the same equations \eqref{eq:conditional-mean-ODE}--\eqref{eq:conditional-variance-ODE} in Lemma~\ref{lem:weak-FP-moments}. It ensures that $\rho_t \in \cE$ for every $t \in [0, T_0]$, which improves the moment bound to
	\[
	\int_\Theta|\theta-m_s|^2\rho_{t,s}(\dd\theta) = p e_s \le p e_{\max} \quad \text{for all }t\in[0,T_0],\ s\in I_3.
	\]
	Hence, the fixed radius $R_0^2 = p e_{\max} + 1$ remains admissible at the endpoint. Note that the short-time constants in Steps~1--2 depend only on the model parameters and the profile bounds, not on the initial training time.
	
	Set $t_j := j T_0$. At each endpoint $t_j$, $V_{t_j}$ is $\mathcal F_{t_j}$-measurable and has a constrained law. We shift the Brownian motion as follows:
	\[
	W_u^{(j)} := W_{t_j+u} - W_{t_j}, \qquad 0 \le u \le T_0.
	\]
	It is a Brownian motion relative to the shifted filtration and is independent of $\mathcal F_{t_j}$. In particular, it is independent of $(S,V_{t_j})$. The same arguments therefore apply on $[t_j, t_{j+1}]$. Indeed, we can find a Borel full-measure depth set $I_3^{(j)}$ on the $j$-th interval, which may depend on the constructed solution segment and on $j$, but not on time within that interval. The intervals are countable, so their exceptional depth sets can be combined into the single null set $I\setminus\bigcap_{j\ge0}I_3^{(j)}$. Concatenation yields a global strong solution, with $\rho_t \in \cE$ for every $t \ge 0$.
	
	\medskip
	\noindent\textbf{Step 4: pathwise uniqueness.} Fix $T<\infty$. Let $V$ and $\widetilde V$ be two strong solutions driven by the same $(S, V_0, W)$. Suppose there is a constant $R_T < \infty$ such that their laws $\rho$ and $\nu$ satisfy $ \rho|_{[0,T]}, \,\nu|_{[0,T]} \in \mathscr X_{T, R_T}$.
	
	The same arguments in Step 3 show that, there is a Borel depth set $I_{4}$ with full Lebesgue measure, for every $t \in [0, T]$ and $s \in I_{4}$,
	\begin{equation*}
		\int_\Theta |\theta - m_s|^2\rho_{t, s}(\dd\theta) = \int_\Theta|\theta - m_s|^2\nu_{t, s}(\dd\theta) = p e_s.
	\end{equation*}
	Notice that $I_{4}$ may depend on both solutions and on the horizon $T$, but not on $t$.
	
	With a slight abuse of notation, denote $\Delta_t := V_t - \widetilde V_t$. The same argument in Step 2 ensures that, there is a constant $C > 0$ such that
	\[
	\frac\dd{\dd t} \E|\Delta_t|^2 \le C \E|\Delta_t|^2 \quad \text{for a.e. }t\in(0,T).
	\]
	Since $\Delta_0 = 0$, by Gronwall's inequality, $\E|\Delta_t|^2 = 0$ for every $t \in [0, T]$. Then continuity of the paths yields indistinguishability.
	
	Finally, for every finite $T$, the bound $\E[ \sup_{0\le t\le T}|V_t|^2] < \infty$ holds.
\end{proof}

\subsection*{Proof of the well-posedness of the gradient flow equation}

\begin{proof}[{\bf Proof of Theorem \ref{thm:fp_wellposedness}}]
	\medskip
	\noindent {\bf Step 1: existence and uniqueness of weak solutions.}
	Theorem~\ref{thm:wellposedness} obtains the strong solution $V$ of \eqref{eq:conditional-MKV-SDE}. Lemma~\ref{lem:jointly-Borel-time-depth-law} ensures one jointly Borel kernel $(t, s) \mapsto \rho_{t,s}$ satisfying the desired marginal laws and moment constraints. Then it is direct to verify the first two conditions in Definition~\ref{def:weak-FP}. For the third condition, fix $\eta\in L^\infty(I)$ and $\varphi\in C_c^{1,2}((0,T)\times\Theta)$.  It\^o's formula gives
	\begin{align*}
		\dd\varphi(t, V_t) = & \bigl[\partial_t\varphi(t, V_t) +b_S(\rho_t, V_t) \cdot \nabla_\theta \varphi(t, V_t) + \beta \Delta_\theta \varphi(t, V_t) \bigr] \dd t\\
		& + \sqrt{2 \beta} \, \nabla_\theta \varphi(t, V_t) \cdot \dd W_t.
	\end{align*}
	Multiply by $\eta(S)$ and integrate over $[0,T]$.  The endpoint terms vanish and the stochastic integral has zero expectation. Then \eqref{eq:weak-FP-formulation} follows. 
	
	We prove the uniqueness of weak solutions by the superposition principle and synchronous coupling. Let $\rho$ and $\widetilde\rho$ be two weak solutions in the sense of Definition~\ref{def:weak-FP}, with the same initial joint law $\rho_0\in\cE$. By Lemma~\ref{lem:weak-FP-moments}, after choosing jointly Borel conditional kernels, there is a Borel set $I_*\subset I$ of full measure, depending on $\rho$, $\widetilde\rho$, and $T$, such
	that for every $s\in I_*$, both curves
	$t\mapsto\rho_{t,s}$ and $t\mapsto\widetilde\rho_{t,s}$ are
	$W_2$-continuous, solve their respective fiberwise Fokker--Planck
	equations, and satisfy
	\[
	\rho_{0,s}=\widetilde\rho_{0,s}, \qquad \int_\Theta|\theta-m_s|^2\rho_{t,s}(\dd\theta) =\int_\Theta|\theta-m_s|^2\widetilde\rho_{t,s}(\dd\theta) = p e_s, \qquad t \in [0, T].
	\]
	Proposition~\ref{prop:conditional-drift-estimates} gives the Lipschitz and linear-growth properties of the drifts $b_s(\rho_t,\theta)$ and $b_s(\widetilde\rho_t, \theta)$, which hold for every $s\in I_*$, $t\in[0,T]$, and $\theta, \vartheta \in \Theta$.
	
	We freeze the laws in the drifts. Fix $s \in I_*$. The superposition principle \citep[Theorem~2.5]{Trevisan} applies to our fiberwise Fokker--Planck equations. In particular, for the equation with $\rho$, it provides a probability measure $\mathbb Q_s$ on $C([0, T];\Theta)$ such that $(e_t)_\#\mathbb Q_s=\rho_{t,s}$ for every $t$ and, under $\mathbb Q_s$, the canonical process $V$ solves the martingale problem for $b_s(\rho_t,\cdot)\cdot\nabla+\beta\Delta$. Moreover, $\rho_{t, s}$ is the law of a weak solution of
	\begin{equation}\label{eq:frozen-fiber-SDE}
		\dd V_t = b_s(\rho_t, V_t)\dd t + \sqrt{2\beta}\,\dd W_t, \qquad V_0 \sim\rho_{0, s}.
	\end{equation}
	The same argument applies to $\widetilde\rho$ with frozen drift $b_s(\widetilde\rho_t,\cdot)$. Since both drifts are Borel in time, globally Lipschitz in space, and of uniform linear growth, their frozen SDEs like \eqref{eq:frozen-fiber-SDE} have strong existence and uniqueness in law.
	
	To use the synchronous coupling, we realize the two frozen equations on an auxiliary probability space, chosen for this fixed $s$, with an initial random variable of law $\rho_{0, s}$ and an independent Brownian motion $W$. We solve them synchronously:
	\[
	\begin{aligned}
		\dd V_t & = b_s(\rho_t, V_t)\dd t + \sqrt{2\beta}\,\dd W_t, \qquad \dd\widetilde V_t = b_s(\widetilde\rho_t, \widetilde V_t)\dd t + \sqrt{2\beta}\,\dd W_t, \qquad V_0 = \widetilde V_0 \sim \rho_{0,s}.
	\end{aligned}
	\]
	Uniqueness in law ensures that $\Law(V_t) = \rho_{t, s}$, $\Law(\widetilde V_t) = \widetilde\rho_{t,s}$, for $t \in [0, T]$. We use only the following deterministic inequalities for the fiber laws, so no jointly measurable selection of $\mathbb Q_s$ is required. Gronwall's inequality and the fact that $(V_t, \widetilde V_t)$ couples $(\rho_{t,s},\widetilde\rho_{t,s})$ give
	\begin{align*}
		W_2(\rho_{t, s}, \widetilde\rho_{t, s})^2 \le C_T \int_0^t(W_2(\rho_{r, s},\widetilde\rho_{r, s}) + d(\rho_r, \widetilde\rho_r))^2\dd r, \qquad t\in[0, T],\ s \in I_*,
	\end{align*}
	for some constant $C_T > 0$. Since the kernels are jointly Borel, the function $(t, s)\mapsto W_2(\rho_{t, s},\widetilde\rho_{t, s})$ is Borel. Integrating the inequality in $s$ and using Gronwall's inequality give $\rho_t = \widetilde\rho_t$ for $t \in [0, T]$. This proves uniqueness of the weak conditional Fokker--Planck solution.

	\medskip
	\noindent {\bf Step 2: density.} 
	For the remainder of the proof, we take the jointly Borel representative of $\rho_{t,s}$ furnished by Lemma~\ref{lem:weak-FP-moments}. Set $I_T := I_{\rm FP} \cap \{s\in I:q_{0,s}=0,\ H_{0,s}=pe_s\}$. This is a Borel set of full Lebesgue measure. Lemma~\ref{lem:weak-FP-moments} gives $q_{t,s}=0$, $H_{t,s}=pe_s$ for every $t \in [0, T]$, $s \in I_T$. 
	
	Fix $s\in I_T$ and abbreviate $b_{t, s}(\theta) := b_s(\rho_t, \theta)$ and $M_{t, s} := b_{t, s} \rho_{t, s}$. Then $M_{t, s}$ is an $\R^p$-valued finite measure. Denote $R_* := \sqrt{p e_{\max}}$ and recall the constant $K_R$ in Proposition \ref{prop:conditional-drift-estimates}. Then
	\begin{align}
		\int_\Theta\abs{b_{t,s}(\theta)}^2\rho_{t,s}(\dd\theta) &\le K^2_{R_*} \int(1+\abs{\theta-m_s})^2\dd\rho_{t,s} \le 2K^2_{R_*} (1+p e_{\max}) =: C_b,
		\label{eq:drift-L2-uniform}
	\end{align}
	for every $t$ and every $s\in I_T$. Moreover,
	\begin{equation}\label{eq:M-total-variation}
		\norm{M_{t,s}}_{\rm TV} =\int\abs{b_{t,s}}\dd\rho_{t,s}	\le C_b^{1/2}.
	\end{equation}
	
	Let
	\[
	g_{\beta t}(x):=(4\pi\beta t)^{-p/2}
	\exp\left(-\frac{\abs x^2}{4\beta t}\right),
	\qquad
	P_t\phi:=g_{\beta t}*\phi.
	\]
	Fix $t>0$, $0<\varepsilon<t$, and $\phi\in C_c^\infty(\Theta)$.  On $0 \le r \le t-\varepsilon$, use the time-dependent spatial test
	\[
	\psi_r(\theta):=P_{t-r}\phi(\theta).
	\]
	Although $\psi_r$ is not compactly supported, it and all of its spatial derivatives have Gaussian decay, uniformly for $r\in[0, t - \varepsilon]$. Lemma \ref{lem:weak-FP-moments} allows us to use $\psi_r$ directly in \eqref{eq:fiberwise-time-dependent-endpoint}, which yields
	\begin{align*}
		\langle\psi_{t-\varepsilon},\rho_{t-\varepsilon,s}\rangle
		-\langle\psi_0,\rho_{0,s}\rangle
		=\int_0^{t-\varepsilon}\int
		\left(\partial_r\psi_r+b_{r,s}\cdot\nabla\psi_r
		+\beta\Delta\psi_r\right)\dd\rho_{r,s}\dd r.
	\end{align*}
	Since $\partial_r P_{t-r} \phi = -\beta\Delta P_{t-r}\phi$, the heat terms cancel. Then we let $\varepsilon \downarrow 0$ to obtain
	\begin{equation}\label{eq:mild-dual}
		\langle\phi,\rho_{t,s}\rangle =\langle P_t\phi,\rho_{0,s}\rangle + \int_0^t\int_\Theta b_{r,s}(\theta)\cdot\nabla P_{t-r}\phi(\theta) \rho_{r,s}(\dd\theta)\dd r.
	\end{equation}
	For an $\R^p$-valued measure $M=(M^1,\ldots,M^p)$, introduce the notation $\nabla g*M:=\sum_{k=1}^p(\partial_k g)*M^k$. The duality identity
	\[
	\left\langle\phi,-\nabla g*M\right\rangle
	=\int\nabla(g*\phi)(\theta)\cdot M(\dd\theta)
	\]
	shows that \eqref{eq:mild-dual} is equivalent, in distributions, to
	\begin{equation}\label{eq:mild-FP}
		\rho_{t,s}
		=g_{\beta t}*\rho_{0,s}
		-\int_0^t\nabla g_{\beta(t-r)}*M_{r,s}\dd r.
	\end{equation}
	The time integral is initially understood as a distributional integral. Next, it is shown to be a Bochner integral in $L^q$.

	The Gaussian kernel satisfies, for every $1 < q < \infty$,
	\begin{equation}\label{eq:heat-gradient-Lq}
		\|g_{\beta t}\|_{L^q}
		\le C_{p,q,\beta}
		t^{-\frac p2(1-1/q)},
		\qquad
		\|\nabla g_{\beta t}\|_{L^q}
		\le C_{p,q,\beta}
		t^{-\frac12-\frac p2(1-1/q)},
	\end{equation}
	where $C_{p,q,\beta}<\infty$ depends only on
	$p,q,\beta$. Choose $q > 1$ sufficiently close to one that
	\begin{equation*}
		\alpha_q:=\frac12+\frac p2\left(1-\frac1q\right)<1.
	\end{equation*}
	
	Convolution of an $L^q$ function with a finite measure satisfies $\norm{h*\sigma}_{L^q} \le\norm h_{L^q}\norm\sigma_{\rm TV}$. Therefore the first term in \eqref{eq:mild-FP} is an $L^q$ function and
	\[
	\norm{g_{\beta t}*\rho_{0,s}}_{L^q} \le C_{p,q,\beta} t^{-\frac p2(1-1/q)}.
	\]

	Consider the second term. For fixed $t>0$ and $s\in I_T$, the function $(r, x) \mapsto \nabla g_{\beta(t-r)}*M_{r,s}(x)$, $0 \le r < t$, is jointly Borel. Since $L^q(\Theta)$ is separable, this gives strong measurability of the corresponding $L^q$-valued map. With Minkowski's integral inequality, \eqref{eq:M-total-variation}, and \eqref{eq:heat-gradient-Lq}, the estimate below then establishes its Bochner integrability:
	\begin{align*}
		\left\|\int_0^t \nabla g_{\beta(t-r)}*M_{r,s}\dd r\right\|_{L^q} & \le \int_0^t \norm{\nabla g_{\beta(t-r)}}_{L^q} \norm{M_{r,s}}_{\rm TV}\dd r \le C_{p,q,\beta}C_b^{1/2} \int_0^t(t-r)^{-\alpha_q}\dd r \\
		& = \frac{C_{p,q,\beta}C_b^{1/2}}{1-\alpha_q} t^{1-\alpha_q}<\infty.
	\end{align*}
	Thus, the right-hand side of \eqref{eq:mild-FP} is represented by a function $f_{t,s}\in L^q(\Theta)$, with
	\begin{equation}\label{eq:explicit-Lq-bound}
		\norm{f_{t,s}}_{L^q}
		\le C_{p,q,\beta}t^{-\frac p2(1-1/q)} +\frac{C_{p,q,\beta}C_b^{1/2}}{1-\alpha_q} t^{1-\alpha_q}.
	\end{equation}
	The bound is uniform in $s$.  Since the distribution on the left of \eqref{eq:mild-FP} is the positive probability measure $\rho_{t,s}$, equality of distributions implies $\rho_{t,s}=f_{t,s}\dd\theta$.  In particular, the $L^q$ representative $f_{t, s}$ is nonnegative a.e., while the null set depends on $(t, s)$.  This proves \eqref{eq:positive-time-Lq}.

	It remains to choose the densities jointly Borel. By \citet[Theorem~4.44]{cinlar2011probability}, the densities on $(0,T]\times I_T$ admit a jointly Borel nonnegative representative $f_{t,s}(\theta)$. On the remaining depths, let
	\[
	\gamma_s(\theta) =(2\pi e_s)^{-p/2} \exp\left(-\frac{|\theta-m_s|^2}{2e_s}\right),
	\]
	and redefine
	\[
	\rho_{t,s}(\dd\theta)
	:=\gamma_s(\theta)\dd\theta,
	\qquad
	f_{t,s}(\theta):=\gamma_s(\theta),
	\quad s\in I\setminus I_T,
	\]
	where the modification of $\rho_{t,s}$ is made for all $t\in[0, T]$. This preserves the joint laws $\rho_t$ for every $t$ and the joint Borel measurability of the conditional kernel. It also preserves fiberwise $W_2$-continuity. Consequently,
	\[
	\rho_{t, s} = f_{t, s} \dd\theta \qquad \text{for every } t \in (0, T],\ s \in I.
	\]
	Moreover, the uniform $L^q$ estimate remains valid. A remark is that all subsequent fiberwise PDE identities are understood on \(I_T\).
	
	To prove \eqref{eq:positive-time-entropy}, we first note that the entropy values are Borel measurable. Indeed, $(t,s)\mapsto\rho_{t,s}$ is Borel with values in $(\cP_2(\Theta),W_2)$, and $\Ent$ is lower semicontinuous on $\cP_2(\Theta)$, hence Borel. Consider the lower bound first. For every $s \in I$ and $ t > 0$, the moment constraints and nonnegativity of relative entropy give
	\begin{align*}
		0 \le\KL(\rho_{t,s}\mid\gamma_s) & = \Ent(\rho_{t,s}) +\frac p2\log(2\pi e_s) + \frac1{2e_s} \int_\Theta|\theta-m_s|^2 \rho_{t,s}(\dd\theta) \\
		&=\Ent(\rho_{t,s}) +\frac p2\bigl(1+\log(2\pi e_s)\bigr).
	\end{align*}
	Consequently, $\Ent(\rho_{t,s}) \ge -C_{\rm ent}$, where
	$$C_{\rm ent} :=  \frac p2\left[ 1+|\log(2\pi e_{\min})| +|\log(2\pi e_{\max})| \right]. $$
	For the upper bound, since $q > 1$ and $z \log z \le z^q/(q-1)$ for $z\ge1$,
	\begin{align*}
		\Ent(\rho_{t,s}) &= \int_\Theta f_{t,s}\log f_{t,s}\dd\theta \le \int_{\{f_{t,s}\ge1\}} f_{t,s}\log f_{t,s}\dd\theta \le \frac1{q-1} \int_\Theta f_{t,s}^q\dd\theta = \frac1{q-1}\|f_{t,s}\|_{L^q}^q.
	\end{align*}
	Thus, by \eqref{eq:positive-time-Lq}, we obtain \eqref{eq:positive-time-entropy}.

	\medskip
	\noindent {\bf Step 3: Fisher information.} We first show that the Fisher information is Borel in $(t,s)$ without assuming it is finite.  Choose a nonnegative function $\kappa\in C_c^\infty(\Theta)$ with $\int_\Theta\kappa\dd\theta=1$, and set $\kappa_n(\theta):=n^p\kappa(n\theta)$. By Step 2, $f_{t,s}(\theta)\ge0$ is jointly Borel and $\int_\Theta f_{t,s}\dd\theta=1$ for every $t>0$ and $s\in I$. For each $n$, the map
	\[
	(t,s,\theta)\longmapsto\nabla(\kappa_n*\sqrt{f_{t,s}})(\theta)=\int_\Theta\nabla\kappa_n(\theta-\vartheta)\sqrt{f_{t,s}(\vartheta)}\dd\vartheta
	\]
	is jointly Borel. The integral is absolutely convergent, since $\|\sqrt{f_{t,s}}\|_{L^2}=1$ and $\nabla\kappa_n\in L^2(\Theta)$.
	
	For every probability density $f$, we claim that
	\begin{equation}\label{eq:joint-Fisher-mollifier}
		\Ical(f)=4\sup_{n\ge1}\int_\Theta\bigl|\nabla(\kappa_n*\sqrt f)(\theta)\bigr|^2\dd\theta.
	\end{equation}
	Indeed, if $\sqrt f\in W^{1,2}(\Theta)$, then $\nabla(\kappa_n*\sqrt f)=\kappa_n*\nabla\sqrt f$ converges to $\nabla\sqrt f$ in $L^2$. The $L^2$ contraction property of convolution shows that the supremum equals $\|\nabla\sqrt f\|_{L^2}^2$. Conversely, if the supremum is finite, the mollified gradients are bounded in $L^2(\Theta;\R^p)$, so a subsequence converges weakly in $L^2$. Since $\kappa_n*\sqrt f\to\sqrt f$ in $L^2$, integration by parts against compactly supported smooth tests identifies this weak limit with the distributional gradient of $\sqrt f$. Thus $\sqrt f\in W^{1,2}(\Theta)$, proving \eqref{eq:joint-Fisher-mollifier} also when $\Ical(f)=+\infty$. The integrands on the right-hand side of \eqref{eq:joint-Fisher-mollifier} are jointly Borel, so Tonelli's theorem and the countable supremum show that $(t,s)\mapsto\Ical(f_{t,s})\in[0,+\infty]$ is Borel.

	Next, we prove that the Fisher information $\Ical(f_{t,s})$ is finite for a.e. $(t, s)\in(0, T)\times I$. We apply \citet[Theorem~7.4.1]{Bogachev2015FPK} to the fiberwise Fokker--Planck equation. Fix $0\le t_0<T$ such that $\int_I\Ent(\rho_{t_0,s})\dd s\in\R$. By Step 2, this condition holds for every $t_0 > 0$. Moreover, since the entropy integral $\int_I\Ent(\rho_{t_0,s})\dd s$ is finite, the set $\{s \in I_T:\Ent(\rho_{t_0,s})=+\infty\}$ must have Lebesgue measure zero. Then we can claim that for a.e. $s \in I_T$, instead of every $s \in I_T$, the fiber $\rho_{t_0,s}$ has finite entropy, and Lemma~\ref{lem:weak-FP-moments} gives a narrowly continuous probability solution on $[t_0,T]$ with the prescribed initial condition.
	
	In the notation of \citet{Bogachev2015FPK}, the diffusion matrix is $A=\beta I_p$ and the drift is $b_s(\rho_t,\theta)$. Since $\beta>0$, the diffusion is uniformly elliptic and satisfies their spatial Lipschitz condition. Moreover, \eqref{eq:drift-L2-uniform} gives
	\[
	\int_{t_0}^T\int_\Theta
	|b_s(\rho_t,\theta)|^2
	\rho_{t,s}(\dd\theta)\dd t
	\le C_b(T-t_0).
	\]
	Their logarithmic moment condition also holds. Indeed, with $\Lambda(\theta):=\log\max\{|\theta|,1\}$, we have $\Lambda(\theta)^2\le|\theta|^2$, and the moment constraints yield
	\[
	\sup_{t\in[0,T]}
	\int_\Theta\Lambda(\theta)^2
	\rho_{t,s}(\dd\theta)
	\le |m_s|^2+pe_s
	\le\|m\|_{L^\infty}^2+pe_{\max}.
	\]
	Thus all assumptions of their Theorem~7.4.1 are satisfied, including the additional terminal logarithmic moment bound. Applying their estimate (7.4.13), with the time origin shifted to $t_0$ and the diffusion matrix fixed at $\beta I_p$, gives
	\[
	\int_{t_0}^T\Ical(f_{t,s})\dd t
	\le\frac{C_b}{\beta^2}(T-t_0)
	+\frac2\beta\Ent(\rho_{t_0,s})
	+C_{p,\beta}
	\bigl(1+\|m\|_{L^\infty}^2+pe_{\max}\bigr),
	\]
	where $C_{p,\beta}<\infty$ is independent of $s$. Then
	\[
	\int_{t_0}^T\int_I\Ical(f_{t,s})\dd s\dd t \le \frac{C_b}{\beta^2}(T - t_0) +\frac2\beta\int_I\Ent(\rho_{t_0,s})\dd s + C_{p, \beta} \bigl(1 + \|m\|_{L^\infty}^2 + p e_{\max} \bigr) < \infty.
	\]
	This proves \eqref{eq:conditional-Fisher-bound}. In particular, taking $t_0>0$ arbitrarily small shows that $\Ical(f_{t,s})<\infty$ for a.e. $(t,s)\in(0,T)\times I$.
	
	\medskip
	\noindent {\bf Step 4: Weak score.} Define the weak score function by
	\begin{equation}\label{eq:joint-score-definition}
		\xi_{t,s}(\theta):=\frac{2}{\sqrt{f_{t,s}(\theta)}}\lim_{n\to\infty}\nabla(\kappa_n*\sqrt{f_{t,s}})(\theta)
	\end{equation}
	whenever $\Ical(f_{t,s})<\infty$, $f_{t,s}(\theta)>0$, and the limit exists in $\R^p$; set $\xi_{t,s}(\theta)=0$ otherwise. The convergence set and all quantities in this definition are Borel, so $\xi$ is jointly Borel on $(0,T]\times I\times\Theta$.
	
	Fix any $(t,s)$ with $\Ical(f_{t,s})<\infty$. Then $\sqrt{f_{t,s}}\in W^{1,2}(\Theta)$ and $\nabla(\kappa_n*\sqrt{f_{t,s}})=\kappa_n*\nabla\sqrt{f_{t,s}}$. At Lebesgue points of the weak gradient, the latter converges to $\nabla\sqrt{f_{t,s}}$ as $n\to\infty$. Hence, \eqref{eq:joint-score-definition} agrees a.e. in $\theta$ with $2\nabla\sqrt{f_{t,s}}/\sqrt{f_{t,s}}$ on $\{f_{t,s} > 0\}$. By the locality property of Sobolev gradients in \cite[Theorem~4.4(iv)]{EvansGariepy2015}, we have $\nabla\sqrt{f_{t,s}}=0$ a.e. on $\{f_{t,s}=0\}$, proving \eqref{eq:FP-joint-score}. 
	
	By the Sobolev chain rule in \citet[Proposition~9.5]{brezis2011functional} and a truncation argument, we obtain $f_{t,s}\in W^{1,1}(\Theta)$ and
	\[
	\nabla f_{t,s}=2\sqrt{f_{t,s}}\nabla\sqrt{f_{t,s}}=f_{t,s}\xi_{t,s}\quad\text{in }\mathcal D'(\Theta),\qquad \int_\Theta|\xi_{t,s}|^2f_{t,s}\dd\theta=\Ical(f_{t,s}).
	\]
	
	\medskip
	\noindent\textbf{Step 5: continuity-equation form and the minimal tangent velocity.}
	Fix $0<a<b\le T$. By Steps 3--4, for a.e. $(t, s)\in(a, b) \times I_T$ we have $\Delta_\theta f_{t,s}=\diver_\theta(f_{t,s}\xi_{t,s})$ in distributions in the spatial variable. Hence, for every $\varphi\in C_c^{1,2}((a,b)\times\Theta)$ and $\eta\in L^\infty(I)$, spatial integration by parts and the weak Fokker--Planck equation give
	\begin{align*}
		0&=\int_a^b\int_I\int_\Theta\eta(s)\bigl[\partial_t\varphi+b_s(\rho_t,\theta)\cdot\nabla_\theta\varphi+\beta\Delta_\theta\varphi\bigr]f_{t,s}(\theta)\dd\theta\dd s\dd t\\
		&=\int_a^b\int_I\int_\Theta\eta(s)\bigl[\partial_t\varphi+(b_s(\rho_t,\theta)-\beta\xi_{t,s}(\theta))\cdot\nabla_\theta\varphi\bigr]\rho_{t,s}(\dd\theta)\dd s\dd t.
	\end{align*}
	All terms are integrable. Indeed, the bounds \eqref{eq:drift-L2-uniform} and \eqref{eq:conditional-Fisher-bound} yield
	\begin{align}\label{eq:FP-action-bound-proof}
		\int_a^b\norm{v_t}_{\rho_t}^2\dd t&\le2\int_a^b\int_I\int_\Theta|b_s(\rho_t,\theta)|^2\rho_{t,s}(\dd\theta)\dd s\dd t+2\beta^2\int_a^b\int_I\Ical(f_{t,s})\dd s\dd t\\
		&\le2C_b(b-a)+2\beta^2\int_a^b\int_I\Ical(f_{t,s})\dd s\dd t<\infty.\notag
	\end{align}
	Thus, $\partial_t\rho_{t,s}+\diver_\theta(\rho_{t,s}v_{t,s})=0$ in the weak conditional sense on $(a,b)$. Since $a, b$ are arbitrary, this proves the continuity-equation representation and \eqref{eq:FP-local-quadratic-action}. If the initial integrated entropy is finite, the same argument and \eqref{eq:conditional-Fisher-bound} with $t_0=0$ give the bound \eqref{eq:FP-local-quadratic-action} on $[0,T]$.
	
	We next identify the projection of the weak score. Fix $t\in(0,T)$ for which $\int_I\Ical(f_{t,s})\dd s<\infty$, and then fix $s\in I_T$ with $\Ical(f_{t,s})<\infty$. By Step 4, $\nabla f_{t,s}=f_{t,s}\xi_{t,s}\in L^1(\Theta;\R^p)$. Moreover, the centered moment constraint and Cauchy--Schwarz inequality give
	\[
	\int_\Theta|\theta-m_s|\,|\nabla f_{t,s}|\dd\theta\le\sqrt{pe_s}\,\sqrt{\Ical(f_{t,s})}<\infty.
	\]
	Take the spatial cutoff $\chi_L(\theta-m_s)$ used in Lemma~\ref{lem:weak-FP-moments}, with $\chi_L=1$ on $|\theta-m_s|\le L$, $\chi_L=0$ on $|\theta-m_s|\ge2L$, and $|\nabla\chi_L|\le C/L$. Integration by parts gives, for $i,j=1,\ldots,p$,
	\begin{align*}
		\int_\Theta\chi_L\,\xi_{t,s,j}f_{t,s}\dd\theta&=-\int_\Theta f_{t,s}\partial_j\chi_L\dd\theta\longrightarrow0,\\
		\int_\Theta(\theta_i-m_{s,i})\chi_L\,\xi_{t,s,j}f_{t,s}\dd\theta&=-\delta_{ij}\int_\Theta\chi_L f_{t,s}\dd\theta-\int_\Theta(\theta_i-m_{s,i})f_{t,s}\partial_j\chi_L\dd\theta\longrightarrow-\delta_{ij}.
	\end{align*}
	Indeed, the two cutoff errors are bounded by $C/L$ and $C\rho_{t,s}(\{|\theta-m_s|\ge L\})$, respectively, and the left-hand sides converge by the preceding integrability bounds. Therefore,
	\begin{equation}\label{eq:FP-score-moments-proof}
		\int_\Theta\xi_{t,s}\dd\rho_{t,s}=0,\qquad\int_\Theta(\theta-m_s)\cdot\xi_{t,s}\dd\rho_{t,s}=-p.
	\end{equation}
	With Lemma~\ref{lem:projection}, \eqref{eq:FP-score-moments-proof} and $\int_\Theta|\theta-m_s|^2\dd\rho_{t,s}=pe_s$ yield
	\begin{equation}\label{eq:entropy-projection-layerwise}
		(\Pi_{\rho_t}\xi_t)_s=\xi_{t,s}+\frac{\theta-m_s}{e_s}\qquad\text{for a.e. }s\in I.
	\end{equation}

	Next, we verify the ambient tangent property. Fix $(t,s)$ with finite Fisher information. In the notation of \citet[Theorem~10.4.6]{AGS}, take the internal-energy integrand $F(r)=r\log r$, so that $L_F(r):=rF'(r)-F(r)=r$. By Step~4,
	\[
	f_{t,s}\in W^{1,1}(\Theta),\qquad
	\nabla L_F(f_{t,s})=\nabla f_{t,s}
	=f_{t,s}\xi_{t,s},\qquad
	\xi_{t,s}\in L^2(\rho_{t,s}).
	\]
	The converse assertion of \citet[Theorem~10.4.6]{AGS} therefore identifies $\xi_{t,s}$ with the minimal Wasserstein subgradient of entropy at $\rho_{t,s}$. Since $\rho_{t,s}$ is absolutely continuous, it is regular in the terminology of \citet{AGS}. Their Corollary~10.3.15 and Definition~8.4.1 then imply
	\[
	\xi_{t,s}\in
	\operatorname{Tan}_{\rho_{t,s}}\cP_2(\Theta)
	=\overline{\{\nabla\phi:\phi\in C_c^\infty(\Theta)\}}^{L^2(\rho_{t,s})}.
	\]
	As $\int_I\Ical(f_{t,s})\dd s<\infty$ for a.e. $t$, Lemma \ref{lem:fiber-tangent} yields $\xi_t\in\cT_{\rho_t}$ for a.e. $t$.
	
	To prove that $G_s^{\rho_t}$ also belongs to the same tangent space, we use the normalized potential $U^{(1)}(\rho_t;s,\theta)$ from Proposition~\ref{prop:controlled-first-variation}, for which $\nabla_\theta U^{(1)}=G_s^{\rho_t}$, $|G_s^{\rho_t}|\le M_{R_{\max}}$, and $|U^{(1)}(\rho_t;s,\theta)|\le M_{R_{\max}}|\theta-m_s|$. For the above cutoff,
	\[
	\nabla_\theta(\chi_L U^{(1)})=\chi_LG_s^{\rho_t}+U^{(1)}\nabla_\theta\chi_L,
	\]
	so, using $|\nabla\chi_L|\le C/L$ and $\rho_{t,s}\in\cP_2(\Theta)$,
	\begin{align*}
		\int_\Theta|\nabla_\theta(\chi_LU^{(1)})-G_s^{\rho_t}|^2\dd\rho_{t,s}
		&\le2M_{R_{\max}}^2\rho_{t,s}(\{|\theta-m_s|>L\})\\
		&\quad+\frac{2C^2M_{R_{\max}}^2}{L^2}\int_{L\le|\theta-m_s|\le2L}|\theta-m_s|^2\dd\rho_{t,s}\longrightarrow0.
	\end{align*}
	For fixed $L$, the compactly supported $C^1$ function $\chi_LU^{(1)}$ can be approximated in the uniform norm of its gradient by functions in $C_c^\infty(\Theta)$. Consequently, Lemma~\ref{lem:fiber-tangent} also shows that $G^{\rho_t}$ belongs to $\cT_{\rho_t}$ for a.e. $t$. Since Lemma~\ref{lem:projection} gives $\Pi_{\rho_t}(\cT_{\rho_t})\subset\cT_{\rho_t}\cap\cK_{\rho_t}$, we obtain
	\begin{equation}\label{eq:projected-free-energy-gradient}
		\Gcal_\beta[\rho_t]:=\Pi_{\rho_t}(G^{\rho_t}+\beta\xi_t)\in\cT_{\rho_t}\cap\cK_{\rho_t}\qquad\text{for a.e. }t.
	\end{equation}
	Using the projected drift formula \eqref{eq:drift-projected-form} and \eqref{eq:entropy-projection-layerwise}, we get, for a.e. $(t,s)$,
	\begin{align*}
		v_{t,s} &= -(\Pi_{\rho_t}G^{\rho_t})_s-\frac\beta{e_s}(\theta-m_s)-\beta\xi_{t,s} = -\bigl(\Pi_{\rho_t}(G^{\rho_t}+\beta\xi_t)\bigr)_s.
	\end{align*}
	In particular, $v_t\in\cT_{\rho_t}\cap\cK_{\rho_t}$ for a.e. $t$, proving \eqref{eq:negative-projected-gradient-velocity}.

	We now prove minimality. Let $w$ be any other jointly Borel velocity satisfying the same weak conditional continuity equation, with finite quadratic action on $[a,b]$. Recall the countable family $\{\phi_k\}_{k\ge1}\subset C_c^\infty(\Theta)$ and the family $\mathscr A$ of intervals with rational endpoints from Lemma~\ref{lem:fiber-tangent}.  We use tests $\zeta(t) \mathbf1_A(s) \phi_k(\theta)$, with $A \in \mathscr A$ and $\zeta \in C_c^1((a,b))$. Subtracting the weak equations gives
	\[
	\int_a^b\zeta(t) \int_I \int_\Theta \mathbf1_A(s) \nabla\phi_k(\theta) \cdot(w_{t,s} - v_{t,s}) \rho_{t,s}(\dd\theta)\dd s\dd t = 0.
	\]
	Countable intersection ensures that there is a common full-measure set of time $t$ such that for a.e. $t \in (a, b)$,
	\[
	\int_I \int_\Theta \mathbf1_A(s) \nabla\phi_k(\theta) \cdot(w_{t,s} - v_{t,s}) \rho_{t,s}(\dd\theta)\dd s = 0
	\qquad\text{for every }A\in\mathscr A,\ k\ge1.
	\]
	By the density of test functions $\mathbf1_A(s) \nabla \phi_k(\theta)$,  we obtain $w_t - v_t \in \cT_{\rho_t}^\perp$ for a.e. $t$. As $v_t\in\cT_{\rho_t}$, we have
	\[
	\norm{w_t}_{L^2(\rho_t)}^2=\norm{v_t}_{L^2(\rho_t)}^2 + \norm{w_t-v_t}_{L^2(\rho_t)}^2 \ge \norm{v_t}_{L^2(\rho_t)}^2 \qquad \text{for a.e. } t \in (a, b).
	\]
	Equality holds only when $w_t=v_t$ in $L^2(\rho_t)$. Thus $v$ is the unique minimal conditional velocity, in the natural almost-everywhere sense.
	
	Finally, Proposition~\ref{prop:AC-COT} (ii), applied on $(a,b)$, shows that $\rho\in AC^2((a,b);(\cE,\dE))$ and $|\dot\rho_t|_{\dE}\le\norm{v_t}_{L^2(\rho_t)}$ for a.e. $t$. The bound $\dE\le(\pi/2)d$ and the already known $d$-continuity extend the absolute-continuity estimate to the endpoints $a,b$. Since $d\le\dE$, the curve is also $d$-absolutely continuous, with $|\dot\rho_t|_d\le|\dot\rho_t|_{\dE}$. Part (i) of the same proposition supplies a tangent continuity-equation velocity $w$ such that $\norm{w_t}_{L^2(\rho_t)}\le|\dot\rho_t|_d$. By the minimality argument above, this tangent velocity equals $v_t$ in $L^2(\rho_t)$ for a.e. $t$. Consequently,
	\[
	\norm{v_t}_{L^2(\rho_t)} \le |\dot\rho_t|_d \le |\dot\rho_t|_{\dE} \le \norm{v_t}_{L^2(\rho_t)} \qquad \text{for a.e. } t \in (a, b).
	\]
	Because $0 < a <b \le T$ were arbitrary, this proves \eqref{eq:FP-speed-identity} and completes the theorem.
\end{proof}

\section{Proofs of Section \ref{sec:flowdynamics}}

\begin{proof}[{\bf Proof of Lemma \ref{lem:coupling-Taylor}}]
	Since both marginals of $\gamma$ belong to $\cB_R$,
	\[
	\int|\vartheta-\theta|^2\dd\gamma\le 2\int|\theta-m_s|^2\dd\gamma+2\int|\vartheta-m_s|^2\dd\gamma\le4R^2.
	\]
	Let $\rho^r=(1-r)\rho+r\nu$ for $0\le r\le1$. Then $\rho^r\in\cB_R$. For a.e. $s$, the plan $(1-r)(\Id,\Id)_\#\rho_s+r\pi_s$ couples $\rho_s$ with $\rho_s^r$, so
	\begin{equation*}
		d(\rho^r,\rho)^2\le r\int|\vartheta-\theta|^2\dd\gamma.
	\end{equation*}
	By the first-variation formula \eqref{eq:controlled-fundamental-variation}, the identity $\nabla_\theta U^{(1)}(\mu;s,\theta)=G_s^\mu(\theta)$ from \eqref{eq:controlled-gradient-identity}, and the fundamental theorem of calculus in the spatial variable,
	\begin{equation}\label{eq:Udiff}
		\begin{aligned}
			\cU(\nu)-\cU(\rho)
			&=\int_0^1\int\bigl[U^{(1)}(\rho^r;s,\vartheta)-U^{(1)}(\rho^r;s,\theta)\bigr]\dd\gamma\dd r\\
			&=\int_0^1\int_0^1\int G_s^{\rho^r}\bigl(\theta+u(\vartheta-\theta)\bigr)\cdot(\vartheta-\theta)\dd\gamma\dd u\dd r.
		\end{aligned}
	\end{equation} 
	Fubini's theorem applies because \eqref{eq:controlled-force-bound} bounds the absolute value of the integrand by $M_R|\vartheta-\theta|$, which is $\gamma$-integrable. Consequently,
	\[
	|\cU(\nu)-\cU(\rho)|\le M_R\int|\vartheta-\theta|\dd\gamma\le M_R\left(\int|\vartheta-\theta|^2\dd\gamma\right)^{1/2}.
	\]
	Choosing a Borel family of optimal quadratic couplings gives \eqref{eq:U-Lipschitz}.
	
	For the quadratic remainder in \eqref{eq:U-Taylor}, we use \eqref{eq:controlled-force-fixed-law} and \eqref{eq:controlled-force-law-lip} to obtain that
	\begin{align*}
		\left|G_s^{\rho^r}\bigl(\theta+u(\vartheta-\theta)\bigr)-G_s^\rho(\theta)\right| & \leq \left|G_s^{\rho^r}\bigl(\theta+u(\vartheta-\theta)\bigr) - G_s^{\rho^r}(\theta) \right| + \left| G_s^{\rho^r}(\theta) - G_s^\rho(\theta)\right| \\
		&\le L_{\theta, R} u|\vartheta - \theta| + L_{\rho,R}(1+ 2|\theta - m_s|)d(\rho^r,\rho).
	\end{align*}
	To bound the right-hand side of \eqref{eq:Udiff}, we note that
	\begin{align*}
		\int(1+2|\theta-m_s|)|\vartheta-\theta|\dd\gamma
		& \le\left(\int(1+2|\theta-m_s|)^2\dd\gamma\right)^{1/2}\left(\int|\vartheta-\theta|^2\dd\gamma\right)^{1/2}\\
		& \le(1+2R)\left(\int|\vartheta-\theta|^2\dd\gamma\right)^{1/2}.
	\end{align*}
	Using the preceding estimate for $d(\rho^r,\rho)$, we therefore obtain
	\begin{align*}
		&\left|\int\bigl[G_s^{\rho^r}(\theta+u(\vartheta-\theta))-G_s^\rho(\theta)\bigr]\cdot(\vartheta-\theta)\dd\gamma\right| \le \bigl[L_{\theta,R}u+L_{\rho,R}(1+2R)\sqrt r\bigr]\int|\vartheta-\theta|^2\dd\gamma.
	\end{align*}
	Subtract $\int G_s^\rho(\theta)\cdot(\vartheta-\theta)\dd\gamma$ from the first-variation formula and integrate the last inequality over $(r,u)\in[0,1]^2$. With $\int_0^1u\dd u=1/2$ and $\int_0^1\sqrt r\dd r=2/3$, we prove \eqref{eq:U-Taylor}--\eqref{eq:Taylor-constant}.
\end{proof}

\begin{proof}[{\bf Proof of Lemma \ref{lem:tangent-approx}}]
	By the conditional continuity-equation characterization in \citet[Proposition~2.4]{BPV}, for a.e. $t \in (a, b)$,
	\[
	v_t\in\cT_{\rho_t},\qquad \lim_{h\to0}\frac{d(\rho_{t+h},\rho_t)}{|h|}=|\dot\rho_t|_d=\norm{v_t}_{L^2(\rho_t)}.
	\]
	Recall the countable family $\{\phi_k\}_{k\ge1}\subset C_c^\infty(\Theta)$ and the family $\mathscr A$ of rational-endpoint intervals from Lemma~\ref{lem:fiber-tangent}. For every $A\in\mathscr A$ and $k\ge1$, the weak continuity equation gives
	\begin{equation*}
		\frac{\dd}{\dd t}\int_A\int_\Theta\phi_k(\theta)\rho_{t,s}(\dd\theta)\dd s=\int_A\int_\Theta\nabla\phi_k(\theta)\cdot v_{t,s}(\theta)\rho_{t,s}(\dd\theta)\dd s
	\end{equation*}
	for a.e. $t$. The pairing on the left is absolutely continuous: for $a\le r,u\le b$,
	\[
	\left|\int_A\int_\Theta\phi_k(\theta)(\rho_{u,s}-\rho_{r,s})(\dd\theta)\dd s\right|\le\norm{\nabla\phi_k}_{L^\infty}\,d(\rho_u,\rho_r).
	\]
	By countability, fix a time $t$ at which these derivative identities hold simultaneously for every $A,k$, and at which the preceding metric-speed identity holds.
	
	Since $\gamma_h$ is optimal,
	\begin{equation*}
		\int|\vartheta-\theta|^2\dd\gamma_h=d(\rho_{t+h},\rho_t)^2.
	\end{equation*}
	Taylor's formula yields, for every $A\in\mathscr A$ and $k\ge1$,
	\begin{align*}
		&\left|\frac1h\int\mathbf1_A(s)[\phi_k(\vartheta)-\phi_k(\theta)]\dd\gamma_h-\int\mathbf1_A(s)\nabla\phi_k(\theta)\cdot\frac{\vartheta-\theta}{h}\dd\gamma_h\right|\\
		&\qquad\le\frac{\norm{D^2\phi_k}_{L^\infty}}{2|h|}\int|\vartheta-\theta|^2\dd\gamma_h
		=\frac{\norm{D^2\phi_k}_{L^\infty}}{2}|h|\left(\frac{d(\rho_{t+h},\rho_t)}{|h|}\right)^2\longrightarrow0.
	\end{align*}
	The first term inside the absolute value is the difference quotient of the preceding pairing. It follows that
	\begin{equation*}
		\lim_{h\to0}\int\mathbf1_A(s)\nabla\phi_k(\theta)\cdot\frac{\vartheta-\theta}{h}\dd\gamma_h
		=\int_A\int_\Theta\nabla\phi_k(\theta)\cdot v_{t,s}(\theta)\rho_{t,s}(\dd\theta)\dd s.
	\end{equation*}
	By linearity, the same convergence holds for every finite linear combination $z_s(\theta)$ of the fields $\mathbf1_A(s)\nabla\phi_k(\theta)$. Moreover, Cauchy--Schwarz inequality and optimality of $\gamma_h$ give
	\[
	\left|\int(z_s(\theta)-v_{t,s}(\theta))\cdot\frac{\vartheta-\theta}{h}\dd\gamma_h\right|
	\le\norm{z-v_t}_{L^2(\rho_t)}\frac{d(\rho_{t+h},\rho_t)}{|h|}.
	\]
	Note that
	\[
	\begin{aligned}
		\left|\int v_{t,s}(\theta)\cdot\frac{\vartheta-\theta}{h}\,d\gamma_h-\|v_t\|_{L^2(\rho_t)}^2\right| \le & \left|\int(v_{t,s}(\theta) - z_s(\theta))\cdot\frac{\vartheta-\theta}{h}\,d\gamma_h\right| \\
		& + \left|\int z_s(\theta)\cdot\frac{\vartheta-\theta}{h}\,d\gamma_h-\langle z,v_t\rangle_{L^2(\rho_t)}\right| + \left|\langle z-v_t,v_t\rangle_{L^2(\rho_t)}\right|.
	\end{aligned}
	\]
	Therefore,
	\[
	\limsup_{h\to0}\left|\int v_{t,s}(\theta)\cdot\frac{\vartheta-\theta}{h}\dd\gamma_h-\norm{v_t}_{L^2(\rho_t)}^2\right|
	\le2\norm{z-v_t}_{L^2(\rho_t)}\norm{v_t}_{L^2(\rho_t)}.
	\]
	By the density identity \eqref{eq:countable-tangent-core} and $v_t\in\cT_{\rho_t}$, the right-hand side can be made arbitrarily small. Hence
	\begin{equation*}
		\lim_{h\to0}\int v_{t,s}(\theta)\cdot\frac{\vartheta-\theta}{h}\dd\gamma_h=\norm{v_t}_{L^2(\rho_t)}^2.
	\end{equation*}
	Expanding the square and using the metric-speed identity now yields
	\begin{align*}
		\int\left|\frac{\vartheta-\theta}{h}-v_{t,s}(\theta)\right|^2\dd\gamma_h
		&=\frac{d(\rho_{t+h},\rho_t)^2}{h^2}-2\int v_{t,s}(\theta)\cdot\frac{\vartheta-\theta}{h}\dd\gamma_h+\norm{v_t}_{L^2(\rho_t)}^2\longrightarrow0.
	\end{align*}
	Finally, the image of $\gamma_h$ under $(s,\theta,\vartheta)\mapsto(s,\theta+hv_{t,s}(\theta),\vartheta)$ is a conditional coupling of $(s,\theta+hv_{t,s}(\theta))_\#\rho_t$ and $\rho_{t+h}$. Consequently,
	\[
	\frac{d\bigl(\rho_{t+h},(s,\theta+hv_{t,s}(\theta))_\#\rho_t\bigr)^2}{h^2}
	\le\int\left|\frac{\vartheta-\theta}{h}-v_{t,s}(\theta)\right|^2\dd\gamma_h\longrightarrow0,
	\]
	which proves \eqref{eq:tangent-pushforward}.
\end{proof}

\begin{proof}[{\bf Proof of Theorem \ref{thm:conditional-chain-rule}}]
	For every $a\le r\le t\le b$, Lemma~\ref{lem:coupling-Taylor} and the absolute continuity of $\rho$ give
	\begin{equation*}
		|\cU(\rho_t)-\cU(\rho_r)|\le M_Rd(\rho_t,\rho_r)\le M_R\int_r^t|\dot\rho_\tau|_d\dd\tau=M_R\int_r^t\norm{v_\tau}_{L^2(\rho_\tau)}\dd\tau.
	\end{equation*}
	The last equality uses the ambient conditional minimal-velocity property from \citet[Proposition~2.4]{BPV}. The right-hand side is finite. Thus, $\cU\circ\rho$ is absolutely continuous on $[a,b]$.
	
	Fix $t\in(a,b)$ in the full-measure set where Lemma~\ref{lem:tangent-approx} and metric differentiation hold. For every $h\ne0$ with $t+h\in[a,b]$, recall the Borel family $\pi_{h, s}\in\Pi_o(\rho_{t, s},\rho_{t+h, s})$ and $\gamma_h(\dd s,\dd\theta,\dd\vartheta)=\dd s\,\pi_{h,s}(\dd\theta,\dd\vartheta)$ in Lemma~\ref{lem:tangent-approx}.
	Applying \eqref{eq:U-Taylor} to $\rho_t$, $\rho_{t+h}$, and $\gamma_h$, and dividing by $|h|$, yields
	\begin{align*}
		&\left|\frac{\cU(\rho_{t+h})-\cU(\rho_t)}{h}-\int G_s^{\rho_t}(\theta)\cdot\frac{\vartheta-\theta}{h}\dd\gamma_h\right| \le C_R\frac{d(\rho_{t+h},\rho_t)^2}{|h|}=C_R|h|\left(\frac{d(\rho_{t+h},\rho_t)}{|h|}\right)^2\longrightarrow0.
	\end{align*}
	On the other hand, the $(s,\theta)$-marginal of $\gamma_h$ is $\rho_t$, so Cauchy--Schwarz inequality, \eqref{eq:controlled-force-bound}, and \eqref{eq:strong-displacement} give
	\begin{align*}
		\left|\int G_s^{\rho_t}(\theta)\cdot\frac{\vartheta-\theta}{h}\dd\gamma_h-\ip{G^{\rho_t}}{v_t}_{\rho_t}\right|  & = \left|\int G_s^{\rho_t}(\theta)\cdot\left(\frac{\vartheta-\theta}{h}-v_{t,s}(\theta)\right)\dd\gamma_h\right| \\
		& \le \left(\int|G_s^{\rho_t}(\theta)|^2\dd\gamma_h\right)^{1/2}\left(\int\left|\frac{\vartheta-\theta}{h}-v_{t,s}(\theta)\right|^2\dd\gamma_h\right)^{1/2}\\
		&\le M_R\left(\int\left|\frac{\vartheta-\theta}{h}-v_{t,s}(\theta)\right|^2\dd\gamma_h\right)^{1/2} \longrightarrow 0.
	\end{align*}
	Combining the two limits proves
	\[
	\lim_{h\to0}\frac{\cU(\rho_{t+h})-\cU(\rho_t)}{h}=\ip{G^{\rho_t}}{v_t}_{\rho_t}=\int_I\int_\Theta G_s^{\rho_t}(\theta)\cdot v_{t,s}(\theta)\rho_{t,s}(\dd\theta)\dd s,
	\]
	which is \eqref{eq:conditional-U-chain-rule}. Moreover, for a.e. $t$,
	\[
	|\ip{G^{\rho_t}}{v_t}_{\rho_t}|\le\norm{G^{\rho_t}}_{L^2(\rho_t)}\norm{v_t}_{L^2(\rho_t)}\le M_R\norm{v_t}_{L^2(\rho_t)}.
	\]
	This proves the derivative bound and shows that the derivative is integrable. The fundamental theorem of calculus for the absolutely continuous function $\cU\circ\rho$ gives \eqref{eq:U-endpoint-chain} for every $a\le r\le t\le b$.
\end{proof}

We quote the following properties of the entropy functional for later use.
\begin{proposition}\label{input:entropy}
	Let $\mu=f\,\dd\theta\in\cP_2(\R^p)$ with $\Ical(f)<\infty$, and let $\xi_f$ denote the weak score in \eqref{eq:weak-score}. Then:
	\begin{enumerate}[label=\textup{(\roman*)}]
		\item $\xi_f\in L^2(\mu;\R^p)\cap\Tan_\mu\cP_2(\R^p)$ and
		\begin{equation}\label{eq:entropy-slope-verified}
			\xi_f=\partial^\circ\Ent(\mu),\qquad |\partial\Ent|(\mu)=\norm{\xi_f}_{L^2(\mu)}=\sqrt{\Ical(f)}.
		\end{equation}
		Here $\partial^\circ\Ent(\mu)$ is the minimal Wasserstein subgradient (\citet[Section~10.3]{AGS}), and $|\partial\Ent|$ is the descending local slope (\citet[Definition~1.2.4]{AGS}).
		\item For every $\nu\in\cP_2(\R^p)$ and every $\pi\in\Pi_o(\mu,\nu)$,
		\begin{equation}\label{eq:entropy-subgradient}
			\Ent(\nu)-\Ent(\mu)\ge\int_{\R^p\times\R^p}\xi_f(\theta)\cdot(\vartheta-\theta)\,\pi(\dd\theta,\dd\vartheta),
		\end{equation}
		with the usual extended-real interpretation when $\Ent(\nu)=+\infty$.
		\item The map $\mu\mapsto\sqrt{\Ical(f)}$, set to $+\infty$ outside the finite-Fisher domain, equals $|\partial\Ent|$ and is a strong upper gradient of $\Ent$ on $(\cP_2(\R^p),W_2)$ in the sense of \citet[Definition~1.2.1]{AGS}.	
	\end{enumerate}
\end{proposition}
\begin{proof}
	Since $\sqrt f\in W^{1,2}(\R^p)$, Sobolev embedding gives $f\in L^q(\R^p)$ for some $q>1$; the second-moment bound and comparison with a Gaussian then give $\Ent(\mu)\in\R$. The Sobolev product rule gives $f\in W^{1,1}(\R^p)$, $\nabla f=f\xi_f$, and $\norm{\xi_f}_{L^2(\mu)}^2=\Ical(f)$. Apply the converse of \citet[Theorem~10.4.6]{AGS} with $F(r)=r\log r$, $L_F(r)=rF'(r)-F(r)=r$, and Wasserstein exponent $2$. This identifies $\xi_f$ as the minimal entropy subgradient and gives \eqref{eq:entropy-slope-verified}; tangent-space membership follows from \citet[Corollary~10.3.15 and Definition~8.4.1]{AGS}. Since entropy is $0$-displacement convex, \citet[Theorem~10.3.6]{AGS} yields \eqref{eq:entropy-subgradient}. The converse slope characterization in Theorem~10.4.6 gives the extended-real assertion in (iii). Finally, the local and global slopes coincide by \citet[Theorem~2.4.9]{AGS}, and the latter is a strong upper gradient by \citet[Theorem~1.2.5]{AGS}, using lower semicontinuity of entropy.
\end{proof}

\begin{proof}[{\bf Proof of Proposition \ref{prop:conditional-entropy-chain}}]
	Fix $0\le a<b\le T$ such that $\Hcal(\rho_a)\in\R$; this holds for every $a>0$ by \eqref{eq:positive-time-entropy}. Theorem~\ref{thm:fp_wellposedness}, \eqref{eq:drift-L2-uniform}, and \eqref{eq:conditional-Fisher-bound} give
	\begin{align}\label{eq:conditional-score-action}
		&\int_a^b\int_I\left[\int_\Theta|v_{t,s}|^2\dd\rho_{t,s}+\Ical(f_{t,s})\right]\dd s\dd t \le  2C_b(b-a)+(2\beta^2+1)\int_a^b\int_I\Ical(f_{t,s})\dd s\dd t<\infty.
	\end{align}
	We consider the conditional kernel from Theorem~\ref{thm:fp_wellposedness}. By the conditional continuity equation and Corollary~\ref{cor:fiberwise-AC}, for a.e. $s\in I_T$ the curve $t\mapsto\rho_{t,s}$ is $W_2$-absolutely continuous on $[a,b]$ and has velocity $v_{t,s}$. By Theorem~\ref{thm:fp_wellposedness} and Lemma~\ref{lem:fiber-tangent}, this velocity belongs to $\Tan_{\rho_{t,s}}\cP_2(\Theta)$ for a.e. $(t,s)$, so it is the fiberwise tangent velocity. We restrict to depths where $\Ent(\rho_{a,s}),\Ent(\rho_{b,s})\in\R$ and both time integrals in \eqref{eq:conditional-score-action} are finite; these depths have full measure by Fubini's theorem, the Gaussian entropy lower bound, and the finiteness of $\Hcal(\rho_a),\Hcal(\rho_b)$. At any such depth, Proposition~\ref{input:entropy} and Cauchy--Schwarz inequality imply
	\[
	\int_a^b|\partial\Ent|(\rho_{t,s})|\dot\rho_{t,s}|_{W_2}\dd t\le\left(\int_a^b\Ical(f_{t,s})\dd t\right)^{1/2}\left(\int_a^b\int_\Theta|v_{t,s}|^2\dd\rho_{t,s}\dd t\right)^{1/2}<\infty.
	\]
	The strong-upper-gradient property in Proposition~\ref{input:entropy}, in the open-interval sense of \citet[Definition~1.2.1]{AGS}, makes $t\mapsto\Ent(\rho_{t,s})$ absolutely continuous on $(a,b)$, with finite one-sided limits at $a$ and $b$. The scalar chain rule in \citet[Proposition~10.3.18]{AGS} gives
	\[
	\frac\dd{\dd t}\Ent(\rho_{t,s})=\int_\Theta\xi_{t,s}\cdot v_{t,s}\dd\rho_{t,s}\quad\text{for a.e. }t\in(a,b).
	\]
	It remains to identify the endpoint limits. First, by the Cauchy criterion, the one-sided limit  $\lim_{t \downarrow a} \Ent(\rho_{t,s})$ must exist as a finite real number. Then we show it equals $\Ent(\rho_{a, s})$. For every sufficiently small $\varepsilon>0$, choose a finite-Fisher time $t_\varepsilon\in(a,a+\varepsilon)$ satisfying
	\[
	\Ical(f_{t_\varepsilon,s})\le\frac2\varepsilon\int_a^{a+\varepsilon}\Ical(f_{r,s})\dd r.
	\]
	Such a time exists within any prescribed full-measure set, since the set where this inequality fails has measure at most $\varepsilon/2$, and the case when the integral equals zero is straightforward. The metric estimate above and the entropy subgradient inequality \eqref{eq:entropy-subgradient} yield
	\begin{align*}
		\Ent(\rho_{t_\varepsilon,s})-\Ent(\rho_{a,s})
		&\le\sqrt{\Ical(f_{t_\varepsilon,s})}\,W_2(\rho_{t_\varepsilon,s},\rho_{a,s})\\
		&\le\left(2\int_a^{a+\varepsilon}\Ical(f_{r,s})\dd r\int_a^{a+\varepsilon}\int_\Theta|v_{r,s}|^2\dd\rho_{r,s}\dd r\right)^{1/2}\longrightarrow0.
	\end{align*}
	Letting $\varepsilon \downarrow 0$ therefore yields $ \lim_{t \downarrow a} \Ent(\rho_{t,s}) = \lim_{\varepsilon \downarrow 0} \Ent(\rho_{t_\varepsilon, s}) \le \Ent(\rho_{a,s})$. On the other hand, by lower semicontinuity of entropy and $W_2$-continuity, $\Ent(\rho_{a,s})\le\liminf_{\varepsilon\downarrow0}\Ent(\rho_{t_\varepsilon,s})$. Hence the one-sided limit equals $\Ent(\rho_{a,s})$. The same argument identifies the limit at $b$. Therefore the fiberwise entropy is absolutely continuous on $[a,b]$, and integration of its derivative gives the chain rule for every $a\le u\le t\le b$.
	
	Finally, the weak-score identity and Cauchy--Schwarz inequality give
	\[
	\int_a^b\int_I\int_\Theta|\xi_{t,s}\cdot v_{t,s}|\dd\rho_{t,s}\dd s\dd t\le\left(\int_a^b\int_I\Ical(f_{t,s})\dd s\dd t\right)^{1/2}\left(\int_a^b\int_I\int_\Theta|v_{t,s}|^2\dd\rho_{t,s}\dd s\dd t\right)^{1/2}<\infty.
	\]
	Then integrating the fiberwise chain rule over $I$ proves \eqref{eq:conditional-entropy-chain} on $[a,b]$. The integrable right-hand side yields absolute continuity and \eqref{eq:conditional-entropy-derivative}. Since $a,b$ are arbitrary, the assertions follow.
\end{proof}

\begin{proof}[{\bf Proof of Theorem \ref{thm:energy-dissipation}}]
	Since $\rho_t\in\cE\subset\cB_{R_{\max}}$, the risk chain rule of Theorem~\ref{thm:conditional-chain-rule} applies. Moreover, $\cU$ is finite on $\cE$, so $\cJ_\beta(\rho_{t_0})<\infty$ implies $\Hcal(\rho_{t_0})\in\R$, and Proposition~\ref{prop:conditional-entropy-chain} applies as well. Hence, for a.e. $t\in(t_0,T)$,
	\[
	\frac\dd{\dd t}\cJ_\beta(\rho_t)=\ip{G^{\rho_t}+\beta\xi_t}{v_t}_{\rho_t}=-\ip{G^{\rho_t}+\beta\xi_t}{\Pi_{\rho_t}(G^{\rho_t}+\beta\xi_t)}_{\rho_t}.
	\]
	By Lemma~\ref{lem:projection}, $\Pi_{\rho_t}$ is an orthogonal projection and thus self-adjoint and idempotent. Consequently,
	\[
	\ip{G^{\rho_t}+\beta\xi_t}{\Pi_{\rho_t}(G^{\rho_t}+\beta\xi_t)}_{\rho_t}=\norm{\Pi_{\rho_t}(G^{\rho_t}+\beta\xi_t)}_{\rho_t}^2.
	\]
	This gives \eqref{eq:conditional-energy-identity}. Integrating on $[t_0, T]$ proves \eqref{eq:energy-endpoints}.
\end{proof}

\section{Proofs of Section \ref{sec:convergence}}

\subsection*{Proof of the local-slope property}

First, we prove some helper lemmas related to the perturbations used in the local-slope property proof. Let $\cV$ denote the linear space of Borel vector fields of the form
\begin{equation}\label{eq:vector-test-class}
	z_s(\theta)=\sum_{j=1}^N\eta_j(s)z_j(\theta),\qquad \eta_j\text{ bounded Borel simple},\quad z_j\in C_c^\infty(\Theta;\R^p).
\end{equation}
In particular, the spatial functions $z_j$ need not be gradients. In the following lemma, we denote $\| D_\theta z \|_\infty := \sup_{s, \theta} \| D_\theta z_s(\theta)\|_{\mathrm{op}}$.

\begin{lemma}[Density and moment correction]\label{lem:dense-directions}
	For every $\rho\in\cE$, the class $\cV$ is dense in $L^2(\rho;\R^p)$, and $\Pi_\rho\cV$ is dense in $\cK_\rho$. If $z\in\cV$ and $u:=\Pi_\rho z$, then $u\in\cK_\rho$, $u_s$ is smooth and globally Lipschitz in $\theta$ with a Lipschitz constant independent of $s$, and, for a.e. $s$,
	\begin{align}\label{eq:direction-growth}
		|u_s(\theta)|&\le2\|z\|_\infty+\frac{\|z\|_\infty}{R_{\min}}|\theta-m_s|,\quad \|D_\theta u_s\|_\infty\le\|D_\theta z\|_\infty+\frac{\|z\|_\infty}{R_{\min}}, \quad \int_\Theta|u_s|^2\dd\rho_s \le \|z\|_\infty^2.
	\end{align}
\end{lemma}
\begin{proof}
	Finite linear combinations of indicators of measurable rectangles $A\times B\subset I\times\Theta$ are dense in $L^2(\rho)$, since such rectangles generate the product Borel sigma-field. For any Borel $A\subset I$ and $B\subset\Theta$, smooth compactly supported functions $\phi_n$ may be chosen so that
	\[
	\int_A\int_\Theta|\mathbf1_B(\theta)-\phi_n(\theta)|^2\rho_s(\dd\theta)\dd s\longrightarrow0;
	\]
	indeed, $C_c^\infty(\Theta)$ is dense in $L^2$ of the finite Borel measure $\int_A\rho_s\dd s$. As $\mathbf1_A\phi_n$ is admissible in \eqref{eq:vector-test-class}, approximation componentwise proves density of $\cV$. If $w\in\cK_\rho$ and $z_n\to w$ in $L^2(\rho)$, Lemma~\ref{lem:projection} gives $\|\Pi_\rho z_n-w\|_\rho\le\|z_n-w\|_\rho\to0$, proving density of $\Pi_\rho\cV$.
	
	For a.e. $s$, the projection formula \eqref{eq:conditional-projection} and the constraints yield
	\[
	\left|\int_\Theta z_s\dd\rho_s\right|\le\|z\|_\infty,\qquad \left|\frac1{R_s^2}\int_\Theta(\theta-m_s)\cdot z_s(\theta)\dd\rho_s\right|\le \frac{\|z\|_\infty}{R_{\min}}.
	\]
	Substituting into \eqref{eq:conditional-projection} and differentiating in $\theta$ give the first two inequalities in \eqref{eq:direction-growth}. The last estimate follows from the contractivity of orthogonal projection.
\end{proof}

\begin{lemma}[Constraint-preserving perturbations and metric cost]\label{lem:retraction}
	Fix $\rho\in\cE$, $z\in\cV$, and $u=\Pi_\rho z$. For $h\in\R$, define
	\begin{align}
		\alpha_{h,s}&:=\left(1+\frac{h^2}{R_s^2}\int_\Theta|u_s(\theta)|^2\dd\rho_s\right)^{-1/2},\label{eq:retraction-alpha}\\
		T_{h,s}(\theta)&:=m_s+\alpha_{h,s}\bigl(\theta-m_s+hu_s(\theta)\bigr),\qquad \rho_s^h:=(T_{h,s})_\#\rho_s.\label{eq:retraction-map}
	\end{align}
	Then $\rho^h\in\cE$ for every $h$, and $T_{h,s}$ is a global smooth diffeomorphism for every sufficiently small $|h|$ and a.e. $s$. Moreover,
	\begin{align}
		\frac{T_h-\Id}{h}&\longrightarrow u\quad\text{in }L^2(\rho;\R^p),\label{eq:retraction-velocity}\\
		\dE(\rho,\rho^h)&\le|h|\|u\|_\rho.\label{eq:retraction-distance}
	\end{align}
	The risk is differentiable along this perturbation at $h=0$, with
	\begin{equation}\label{eq:U-retraction-derivative}
		\left.\frac\dd{\dd h}\right|_{h=0}\cU(\rho^h)=\langle G^\rho,u\rangle_\rho.
	\end{equation}
\end{lemma}
\begin{proof}
	The maps $(h,s,\theta)\mapsto T_{h,s}(\theta)$ and $(h,s)\mapsto\rho_s^h$ are Borel by kernel integration. Since $u\in\cK_\rho$, the mean and radial tangency identities give, for a.e. $s$,
	\begin{align*}
		\int_\Theta(T_{h,s}(\theta)-m_s)\dd\rho_s&=\alpha_{h,s}\left(\int_\Theta(\theta-m_s)\dd\rho_s+h\int_\Theta u_s\dd\rho_s\right)=0,\\
		\int_\Theta|T_{h,s}(\theta)-m_s|^2\dd\rho_s&=\alpha_{h,s}^2\left(R_s^2+2h\int_\Theta(\theta-m_s)\cdot u_s\dd\rho_s+h^2\int_\Theta|u_s|^2\dd\rho_s\right)=R_s^2.
	\end{align*}
	Thus, $\rho^h\in\cE$. 
	
	To prove the properties of $T_{h,s}$, note that $\theta\mapsto\theta+hu_s(\theta)$ is a bijection for $|h|\|D_\theta u\|_\infty<1$. Indeed, for each $x\in\Theta$, the map $\theta\mapsto x-hu_s(\theta)$ is a contraction, while $\Id+hD_\theta u_s$ is invertible by the Neumann series. The inverse function theorem gives a global smooth inverse. And $T_{h,s}$ preserves this property.
	
	The constraint identities also imply
	\begin{align*}
		\int_\Theta|T_{h,s}(\theta)-\theta|^2\dd\rho_s&=2R_s^2-2\int_\Theta(\theta-m_s)\cdot(T_{h,s}(\theta)-m_s)\dd\rho_s = 2R_s^2(1-\alpha_{h,s})\le h^2\int_\Theta|u_s|^2\dd\rho_s,
	\end{align*}
	where $1-(1+x)^{-1/2}\le x/2$ was used. Since $(\Id,T_{h,s})_\#\rho_s$ is a coupling of $\rho_s$ and $\rho_s^h$, the Carlen--Gangbo formula \eqref{eq:fiber-distance} gives
	\begin{align*}
		d_s(\rho_s,\rho_s^h)&\le2R_s\arcsin\sqrt{\frac{1-\alpha_{h,s}}2}=R_s\arccos(\alpha_{h,s})\\
		&=R_s\arctan\left(\frac{|h|}{R_s}\left(\int_\Theta|u_s|^2\dd\rho_s\right)^{1/2}\right)\le|h|\left(\int_\Theta|u_s|^2\dd\rho_s\right)^{1/2}.
	\end{align*}
	Integrating its square over $I$ proves \eqref{eq:retraction-distance}. To prove \eqref{eq:retraction-velocity}, observe that
	\[
	\frac{T_{h,s}(\theta)-\theta}{h}-u_s(\theta)=(\alpha_{h,s}-1)u_s(\theta)+\frac{\alpha_{h,s}-1}{h}(\theta-m_s),\qquad 0\le1-\alpha_{h,s}\le\frac{h^2\|z\|_\infty^2}{2R_{\min}^2}.
	\]
	The uniform bound in Lemma~\ref{lem:dense-directions} ensures that the right-hand side tends to zero in $L^2(\rho)$.
	
	Finally, $\rho,\rho^h\in\cE\subset\cB_{R_{\max}}$. Apply Lemma~\ref{lem:coupling-Taylor} to the coupling $(\Id,T_h)_\#\rho$, using the preceding displacement bound:
	\[
	\left|\frac{\cU(\rho^h)-\cU(\rho)}h-\int_I\int_\Theta G_s^\rho(\theta)\cdot\frac{T_{h,s}(\theta)-\theta}{h}\rho_s(\dd\theta)\dd s\right|\le C_{R_{\max}}|h|\|u\|_\rho^2\longrightarrow0.
	\]
	The boundedness of $G^\rho$ and \eqref{eq:retraction-velocity} establish \eqref{eq:U-retraction-derivative}.
\end{proof}

\begin{lemma}[Entropy derivative along the retraction]\label{lem:entropy-retraction}
	Let $\rho\in\Dom(\cJ_\beta)$, and let $\rho^h$ be defined by \eqref{eq:retraction-alpha}--\eqref{eq:retraction-map} for $z\in\cV$ and $u=\Pi_\rho z$. Then $h\mapsto\Hcal(\rho^h)$ is finite in a neighborhood of zero and differentiable at zero, with
	\begin{equation}\label{eq:entropy-retraction-derivative}
		\left.\frac\dd{\dd h}\right|_{h=0}\Hcal(\rho^h)=-\int_I\int_\Theta\diver_\theta u_s(\theta)\dd\rho_s\dd s.
	\end{equation}
	Consequently, 
	\begin{equation}\label{eq:J-directional}
		\left.\frac\dd{\dd h}\right|_{h=0}\cJ_\beta(\rho^h)=\mathscr L_\rho(u):=\langle G^\rho,u\rangle_\rho-\beta\int_I\int_\Theta\diver_\theta u_s\dd\rho_s\dd s.
	\end{equation}
	If $\int_I\Ical(f_s)\dd s<\infty$, let $\xi$ be the jointly Borel weak score fixed above. Then
	\begin{equation}\label{eq:J-directional-score}
		\mathscr L_\rho(u)=\langle G^\rho+\beta\xi,u\rangle_\rho=\langle\Pi_\rho(G^\rho+\beta\xi),u\rangle_\rho.
	\end{equation}
\end{lemma}
\begin{proof}
	For a.e. $s$, the density $f_s$ has finite entropy because $\Hcal(\rho)<\infty$ and its negative part has the uniform Gaussian lower bound. Consider sufficiently small $h$ such that $|h|\|D_\theta u\|_\infty<1/2$. The change-of-variables formula for the diffeomorphism $T_{h,s}$ gives
	\begin{equation}\label{eq:entropy-Jacobian}
		\Ent(\rho_s^h)-\Ent(\rho_s)=-p\log\alpha_{h,s}-\int_\Theta\log\det(\Id+hD_\theta u_s(\theta))\dd\rho_s.
	\end{equation}
	Indeed, $\det D_\theta T_{h,s}=\alpha_{h,s}^p\det(\Id+hD_\theta u_s)$ is positive, and the transported density satisfies $f_s^h(T_{h,s}(\theta))\det D_\theta T_{h,s}(\theta)=f_s(\theta)$ a.e. The Jacobian logarithm is uniformly bounded in $(s,\theta)$ for small $h$, so \eqref{eq:entropy-Jacobian} is integrable in $s$ and both sides are finite. Differentiating the two terms gives
	\[
	\frac\dd{\dd h}\log\alpha_{h,s}=-\frac{h\int_\Theta|u_s|^2\dd\rho_s}{R_s^2+h^2\int_\Theta|u_s|^2\dd\rho_s},\qquad \frac\dd{\dd h}\log\det(\Id+hD_\theta u_s)=\Tr\bigl[(\Id+hD_\theta u_s)^{-1}D_\theta u_s\bigr].
	\]
	The first derivative is of the order $O(|h|)$ by \eqref{eq:direction-growth}, while the second is bounded by $2p\|D_\theta u\|_\infty$. Dominated convergence in $s$ and $\theta$ therefore gives \eqref{eq:entropy-retraction-derivative}; together with \eqref{eq:U-retraction-derivative}, this proves \eqref{eq:J-directional}.
	
	If the integrated Fisher information is finite, then $\nabla f_s=f_s\xi_s$ in distributions for a.e. $s$ and
	\[
	\int_I\int_\Theta|u_s\cdot\nabla f_s|\dd\theta\dd s\le\|u\|_\rho\left(\int_I\Ical(f_s)\dd s\right)^{1/2}<\infty.
	\]
	The truncation argument with the cutoff $\chi_L(\theta-m_s)$ in Lemma~\ref{lem:projection} yields $-\int\diver_\theta u\dd\rho=\langle\xi,u\rangle_\rho$. Finally, $u\in\cK_\rho$ and Lemma~\ref{lem:projection} give $\langle G^\rho+\beta\xi,u\rangle_\rho=\langle\Pi_\rho(G^\rho+\beta\xi),u\rangle_\rho$, proving \eqref{eq:J-directional-score}.
\end{proof}

\begin{proof}[{\bf Proof of Theorem \ref{thm:local-slope}}]
	\medskip
	\noindent\textbf{Step 1: upper bound at a finite-Fisher law.} Suppose $\int_I\Ical(f_s)\dd s<\infty$. Use the jointly Borel density and weak score fixed above in all depth integrals. Let $\nu\in\Dom(\cJ_\beta)$ and choose a Borel family $\pi_s\in\Pi_o(\rho_s,\nu_s)$. By the entropy subgradient inequality \eqref{eq:entropy-subgradient} and the quadratic coupling estimate \eqref{eq:U-Taylor}, applied with $\gamma=\dd s\,\pi_s$, we have
	\begin{equation}\label{eq:J-coupling-subgradient}
		\cJ_\beta(\nu)-\cJ_\beta(\rho)\ge\int_I\int_{\Theta^2}\bigl(G_s^\rho(\theta)+\beta\xi_s(\theta)\bigr)\cdot(\vartheta-\theta)\dd\pi_s\dd s-C_{R_{\max}}d(\rho,\nu)^2.
	\end{equation}
	The score integral is finite by $\left|\int\xi_s(\theta)\cdot(\vartheta-\theta)\dd\gamma\right|\le (\int_I\Ical(f_s)\dd s)^{1/2}d(\rho,\nu)$. The spatial-cutoff calculation in Step~5 of Theorem~\ref{thm:fp_wellposedness}, which uses only $\nabla f_s=f_s\xi_s$ and the centered second moment, applies to every finite-Fisher $\rho_s\in\cE_s$ and gives
	\[
	\int_\Theta\xi_s\dd\rho_s=0,\qquad \int_\Theta(\theta-m_s)\cdot\xi_s\dd\rho_s=-p\quad\text{for a.e. }s.
	\]
	Also, the tangent-space arguments in the same step, Proposition~\ref{input:entropy}, and Lemma~\ref{lem:fiber-tangent} show that $G^\rho+\beta\xi\in\cT_\rho$; by Lemma~\ref{lem:projection}, its projection belongs to $\cT_\rho\cap\cK_\rho$. The projection formula \eqref{eq:conditional-projection} therefore simplifies to
	\begin{equation}\label{eq:projected-score-static}
		G_s^\rho+\beta\xi_s-\bigl(\Pi_\rho(G^\rho+\beta\xi)\bigr)_s=\overline G_s^\rho+\left(c_s^\rho-\frac\beta{e_s}\right)(\theta-m_s).
	\end{equation}
	%	Moreover, \eqref{eq:conditional-c} and the bound $|G_s^\rho|\le M_{R_{\max}}$ give
	%	\begin{equation}\label{eq:normal-coefficient-bound}
		%		\left|c_s^\rho-\frac\beta{e_s}\right|\le\frac{M_{R_{\max}}}{R_s}+\frac\beta{e_s}\le\frac{M_{R_{\max}}}{R_{\min}}+\frac\beta{e_{\min}}.
		%	\end{equation}
	Since both endpoints lie in $\cE$, their moment constraints yield, for a.e. $s$,
	\begin{equation}\label{eq:normal-coupling-identities}
		\int_{\Theta^2}(\vartheta-\theta)\dd\pi_s=0,\qquad 2\int_{\Theta^2}(\theta-m_s)\cdot(\vartheta-\theta)\dd\pi_s=-W_2(\rho_s,\nu_s)^2.
	\end{equation}
	Inserting \eqref{eq:projected-score-static} into \eqref{eq:J-coupling-subgradient} and using \eqref{eq:normal-coupling-identities} gives
	\begin{align*}
		\cJ_\beta(\rho)-\cJ_\beta(\nu)&\le-\int_I\int_{\Theta^2}\bigl(\Pi_\rho(G^\rho+\beta\xi)\bigr)_s(\theta)\cdot(\vartheta-\theta)\dd\pi_s\dd s\\
		&\quad+\frac12\int_I\left(c_s^\rho-\frac\beta{e_s}\right)W_2(\rho_s,\nu_s)^2\dd s+C_{R_{\max}}d(\rho,\nu)^2\\
		&\le\|\Pi_\rho(G^\rho+\beta\xi)\|_\rho d(\rho,\nu)+\left(C_{R_{\max}}+\frac{M_{R_{\max}}}{2R_{\min}}+\frac\beta{2e_{\min}}\right)d(\rho,\nu)^2.
	\end{align*}
	Since $d(\rho,\nu)\le\dE(\rho,\nu)$, dividing the positive part by $\dE(\rho,\nu)$ and letting $\nu\to\rho$ proves $\Slope(\rho)\le\|\Pi_\rho(G^\rho+\beta\xi)\|_\rho$.
	
	\medskip
	\noindent\textbf{Step 2: lower bound by admissible perturbations.} Write $w:=\Pi_\rho(G^\rho+\beta\xi)\in\cK_\rho$. If $w=0$, Step~1 already proves equality. We consider $w \neq 0$ only. Lemma~\ref{lem:dense-directions} gives $z_n\in\cV$ such that $u_n:=\Pi_\rho z_n\to w$ in $L^2(\rho)$. In particular,
	\[
	\langle w,u_n\rangle_\rho\longrightarrow\|w\|_\rho^2>0,\qquad \|u_n\|_\rho\longrightarrow\|w\|_\rho.
	\]
	For each sufficiently large fixed $n$, use Lemma~\ref{lem:retraction} with direction $-u_n$ and parameter $h>0$, and denote the resulting measure by $\rho^{h,n}$. Lemma~\ref{lem:entropy-retraction} and Lemma~\ref{lem:retraction} yield
	\[
	\lim_{h\downarrow0}\frac{\cJ_\beta(\rho)-\cJ_\beta(\rho^{h,n})}{h}=\langle w,u_n\rangle_\rho>0,\qquad \dE(\rho,\rho^{h,n})\le h\|u_n\|_\rho.
	\]
	The energy strictly decreases for small $h>0$, so $\rho^{h,n}\ne\rho$; the definition of the slope gives
	\[
	\Slope(\rho)\ge\limsup_{h\downarrow0}\frac{\cJ_\beta(\rho)-\cJ_\beta(\rho^{h,n})}{\dE(\rho,\rho^{h,n})}\ge\frac{\langle w,u_n\rangle_\rho}{\|u_n\|_\rho}.
	\]
	Letting $n\to\infty$ establishes the reverse bound and \eqref{eq:local-slope-equality} whenever the Fisher information is integrable.
	
	\medskip
	\noindent\textbf{Step 3: finite slope implies finite Fisher information.} Let $\rho\in\Dom(\cJ_\beta)$ satisfy $L:=\Slope(\rho)<\infty$. For $z\in\cV$, apply the slope definition to both signs of the retraction with $u=\Pi_\rho z$. By \eqref{eq:retraction-distance} and \eqref{eq:J-directional}, choosing the sign for which the free energy decreases and then taking $h\to0$ gives
	\begin{equation}\label{eq:finite-slope-functional}
		|\mathscr L_\rho(\Pi_\rho z)|\le L\|\Pi_\rho z\|_\rho, \qquad z \in \cV.
	\end{equation}
	If $\Pi_\rho z=0$ in $L^2(\rho)$, then $\alpha_{h,s}=1$ and $T_{h,s}(\theta)=\theta$ for $\rho_s$-a.e. $\theta$ and a.e. $s$; hence $\rho^h=\rho$ and $\mathscr L_\rho(\Pi_\rho z)=0$. Thus the functional in \eqref{eq:finite-slope-functional} depends only on $\Pi_\rho z$ as an $L^2(\rho)$ class, and it is linear. Since $\Pi_\rho\cV$ is dense in $\cK_\rho$, the Riesz representation theorem gives $k\in\cK_\rho$ with $\|k\|_\rho\le L$ and
	\begin{equation}\label{eq:Riesz-functional}
		\langle k,\Pi_\rho z\rangle_\rho=\langle G^\rho,\Pi_\rho z\rangle_\rho-\beta\int_I\int_\Theta\diver_\theta(\Pi_\rho z)_s\dd\rho_s\dd s, \qquad z \in \cV.
	\end{equation}
	Choose a jointly Borel representative of $k\in L^2(\rho;\R^p)$. For $z\in\cV$, differentiating \eqref{eq:conditional-projection} in $\theta$ and using $R_s^2=pe_s$ give
	\begin{align*}
		\diver_\theta(\Pi_\rho z)_s(\theta)&=\diver_\theta z_s(\theta)-\frac p{R_s^2}\int_\Theta(\vartheta-m_s)\cdot z_s(\vartheta)\dd\rho_s.
	\end{align*}
	Integrate over $s \in I$. By self-adjointness of $\Pi_\rho$ and $k\in\cK_\rho$, rearranging \eqref{eq:Riesz-functional} gives
	\begin{equation}\label{eq:score-from-slope}
		-\int_I\int_\Theta\diver_\theta z_s\dd\rho_s\dd s=\int_I\int_\Theta\xi_s(\theta)\cdot z_s(\theta)\dd\rho_s\dd s,\qquad \xi_s:=\frac{k_s-(\Pi_\rho G^\rho)_s}{\beta}-\frac{\theta-m_s}{e_s}.
	\end{equation}
	Since $\|\Pi_\rho G^\rho\|_\rho\le M_{R_{\max}}$ and
	\[
	\int_I\int_\Theta\left|\frac{\theta-m_s}{e_s}\right|^2\dd\rho_s\dd s=p\int_I\frac1{e_s}\dd s\le\frac p{e_{\min}},
	\]
	we have $\|\xi\|_\rho\le(L+M_{R_{\max}})/\beta+\sqrt{p/e_{\min}}$.
	
	Take $z_s(\theta)=\mathbf1_A(s)\varphi_j(\theta)\mathbf e_i$ in \eqref{eq:score-from-slope}, where $A$ ranges over the rational-endpoint depth intervals and $\{\varphi_j\}$ is the countable $C^1$-dense family from Lemma~\ref{lem:fiber-tangent}. Fubini's theorem and countability give, on one common full-measure set of depths,
	\[
	-\int_\Theta f_s\partial_i\varphi_j\dd\theta=\int_\Theta f_s\xi_{s,i}\varphi_j\dd\theta\qquad(i=1,\ldots,p,\ j\ge1).
	\]
	As $f_s\in L^1(\Theta)$ and $f_s\xi_s\in L^1(\Theta;\R^p)$, density extends the identity to every test in $C_c^\infty(\Theta)$. Hence, $f_s\in W^{1,1}(\Theta)$ and $\nabla f_s=f_s\xi_s$ distributionally for a.e. $s$.
	
	For $\delta > 0$, define a helper function $\Phi_\delta(u) = \sqrt{u + \delta} - \sqrt{\delta}$ when $u \geq 0$, and equals $u/(2\sqrt{\delta})$ when $u < 0$. We apply the Sobolev chain rule in \citet[Proposition~9.5]{brezis2011functional} to $\Phi_\delta(f_s)$. As $\delta \downarrow 0$, weak compactness and lower semicontinuity yield
	\[
	\sqrt{f_s}\in W^{1,2}(\Theta),\qquad \Ical(f_s)\le\int_\Theta|\xi_s|^2\dd\rho_s\quad\text{for a.e. }s,
	\]
	and thus
	\begin{equation}\label{eq:finite-slope-fisher-bound}
		\int_I\Ical(f_s)\dd s\le\|\xi\|_\rho^2\le\left(\frac{L+M_{R_{\max}}}{\beta}+\sqrt{\frac p{e_{\min}}}\right)^2<\infty.
	\end{equation}
	By the Sobolev product identity, $\xi_s=2\nabla\sqrt{f_s}/\sqrt{f_s}$ $\rho_s$-a.e. on $\{f_s>0\}$, so this field agrees $\rho$-a.e. with the jointly Borel weak score constructed above. Finally, \eqref{eq:score-from-slope} and $\Pi_\rho((\theta-m_s)/e_s)=0$ imply $\Pi_\rho(G^\rho+\beta\xi)=k$. 
	
	Since $\|k\|_\rho \le L = |\partial\mathcal J_\beta|(\rho) $, we obtain $\|\Pi_\rho(G^\rho+\beta\xi)\|_\rho = \|k\|_\rho \le|\partial\mathcal J_\beta|(\rho)$. On the other hand, since finite integrated Fisher information has now been proved, Step 1 gives the reverse inequality. We obtain the desired equality \eqref{eq:local-slope-equality} and the extended-real characterization \eqref{eq:extendedslope}.
\end{proof}

\subsection*{Exponential convergence}

\begin{proof}[{\bf Proof of Lemma \ref{lem:energy-basic}}]
	\medskip
	\noindent\textbf{Property (i).} Recall the Gaussian density $\gamma_s$ in Step~2 of the proof of Theorem~\ref{thm:fp_wellposedness}. The Borel kernel $s\mapsto\gamma_s(\theta)\dd\theta$ belongs to $\cE$. Moreover, for every $\rho\in\cE$ and a.e. $s\in I$,
	\[
	\Ent(\rho_s)=\KL(\rho_s \mid \gamma_s)-\frac p2\bigl(1+\log(2\pi e_s)\bigr)\ge-\frac p2\bigl(1+\log(2\pi e_{\max})\bigr).
	\]
	Then $\Hcal$ is bounded below and proper. By Theorem~\ref{thm:forward-adjoint-wellposedness} and Assumption~\ref{ass:controlled-derivatives} (iv), for every $\rho\in\cE\subset\cB_{R_{\max}}$, we obtain that $\cU(\rho)$ is finite. It implies that $\cJ_\beta$ is bounded below and proper.
	
	By \eqref{eq:U-Lipschitz} and \eqref{eq:metric-comparison}, $\cU$ is Lipschitz continuous with respect to $\dE$. To prove lower semicontinuity of $\Hcal$, let $\dE(\rho^n,\rho)\to0$. If $\liminf_n\Hcal(\rho^n)=+\infty$, the assertion is immediate. Otherwise, take a subsequence realizing the limit inferior. As $d(\rho^n,\rho)\to0$, the same argument as in Proposition~\ref{prop:geometry} gives $W_2(\rho_s^n,\rho_s)\to0$ for a.e. $s$ along a further subsequence, still denoted by $\rho^n$. By the Borel measurability and lower semicontinuity of $\Ent$ on $(\cP_2(\Theta),W_2)$, and the uniform entropy lower bound above, Fatou's lemma yields
	\[
	\Hcal(\rho)\le\int_I\liminf_{n\to\infty}\Ent(\rho_s^n)\dd s\le\liminf_{n\to\infty}\Hcal(\rho^n).
	\]
	This proves the lower semicontinuity of $\cJ_\beta$.
	
	\medskip
	\noindent\textbf{Property (ii).} It mainly follows from \citet[Theorems~3.5--3.6]{CG}. Since we do not include the factor $1/2$ in $W_2$, the geodesic convexity constant is $p/R_s^2 = 1/e_s$. To consider finite-entropy endpoints without additional smoothness assumptions, we use the midpoint dilation argument in \citet[equations (3.39)--(3.40)]{CG}.
	
	If either $\Hcal(\rho^0)$ or $\Hcal(\rho^1)$ is infinite, \eqref{eq:conditional-entropy-convexity} follows directly. Hence, we suppose that both $\Hcal(\rho^0)$ and $\Hcal(\rho^1)$ are finite. Then $\Ent(\rho_s^0),\Ent(\rho_s^1) < \infty$ for a.e. $s \in I$. Fix a depth $s$ in the common full-measure set where both endpoint entropies are finite and the moment constraints and fiberwise geodesic identities in Proposition~\ref{prop:spherical-geodesic} hold. Then consider $r, u\in[0, 1]$ with $\Ent(\rho_s^r),\Ent(\rho_s^u)<\infty$. By the spherical interpolation formula in Proposition~\ref{prop:spherical-geodesic}, we have
	\[
	\frac{X_{r,s}+X_{u,s}}{2}-m_s
	=c\left(X_{(r+u)/2,s}-m_s\right),
	\qquad c:=\cos\left(\frac{(r-u)\alpha_s}{2}\right)>0.
	\]
	Moreover, by the proof of Proposition~\ref{prop:spherical-geodesic}, $(X_{r,s},X_{u,s})_\#\pi_s$ is an optimal coupling of $\rho_s^r$ and $\rho_s^u$. Hence, $((X_{r,s}+X_{u,s})/2)_\#\pi_s$ is their ordinary Wasserstein midpoint. By the ordinary displacement convexity of entropy \citep[Section~9.3]{AGS}, this midpoint has finite entropy and thus admits a probability density $g$, i.e.,
	\[
	\left(\frac{X_{r,s}+X_{u,s}}{2}\right)_\#\pi_s
	=g(\theta)\dd\theta.
	\]
	The preceding spherical midpoint identity implies that
	\[
	\rho_s^{(r+u)/2}=T_\#(g(\theta)\dd\theta),
	\qquad T(\theta):=m_s+\frac{\theta-m_s}{c}.
	\]
	Since $T^{-1}(\theta)=m_s+c(\theta-m_s)$ and $\det DT^{-1}(\theta)=c^p$, the change-of-variables formula gives the density of $\rho_s^{(r+u)/2}$ as $c^p g\left(m_s+c(\theta-m_s)\right)$.
	Consequently, using $\vartheta=m_s+c(\theta-m_s)$, we obtain
	\begin{align*}
		\Ent(\rho_s^{(r+u)/2})
		&=\int_\Theta c^p g\left(m_s+c(\theta-m_s)\right)
		\log\left[c^p g\left(m_s+c(\theta-m_s)\right)\right]\dd\theta\\
		&=\int_\Theta g(\vartheta)\log\left(c^p g(\vartheta)\right)\dd\vartheta = \int_\Theta g(\vartheta)\log g(\vartheta)\dd\vartheta
		+p\log c\int_\Theta g(\vartheta)\dd\vartheta\\
		&=\Ent\left(\left(\frac{X_{r,s}+X_{u,s}}{2}\right)_\#\pi_s\right)
		+p\log\cos\left(\frac{(r-u)\alpha_s}{2}\right).
	\end{align*}
	Applying the ordinary displacement convexity of entropy again yields
	\begin{align*}
		\Ent(\rho_s^{(r+u)/2})
		&\le\frac12\Ent(\rho_s^r)+\frac12\Ent(\rho_s^u)
		+p\log\cos\left(\frac{(r-u)\alpha_s}{2}\right)\\
		&\le\frac12\Ent(\rho_s^r)+\frac12\Ent(\rho_s^u)
		-\frac{(r-u)^2}{8e_s}d_s(\rho_s^0,\rho_s^1)^2,
	\end{align*}
	where the last inequality follows from $\log\cos x\le-x^2/2$ for $|x|<\pi/2$, $0\le\alpha_s\le\pi/2$, $d_s(\rho_s^0,\rho_s^1)=R_s\alpha_s$, and $R_s^2=pe_s$.	
	
	We next prove by induction that
	\[
	\Ent(\rho_s^r)\le(1-r)\Ent(\rho_s^0)+r\Ent(\rho_s^1)
	-\frac{r(1-r)}{2e_s}d_s(\rho_s^0,\rho_s^1)^2
	\]
	for every $r=k/2^n$, $k=0,\ldots,2^n$. The inequality clearly holds for $n=0$, corresponding to the two endpoints. Suppose that it holds for some $n\ge0$. Let $r$ and $u$ be two adjacent grid points at level $n$. By induction, both $\Ent(\rho_s^r)$ and $\Ent(\rho_s^u)$ are finite. Applying the preceding midpoint inequality gives
	\begin{align*}
		\Ent(\rho_s^{(r+u)/2})
		&\le\left(1-\frac{r+u}{2}\right)\Ent(\rho_s^0) + \frac{r+u}{2}\Ent(\rho_s^1)\\
		&\quad-\frac{2r(1-r)+2u(1-u)+(r-u)^2}{8e_s} d_s(\rho_s^0,\rho_s^1)^2\\
		&=\left(1-\frac{r+u}{2}\right)\Ent(\rho_s^0) +\frac{r+u}{2}\Ent(\rho_s^1) - \frac{1}{2e_s}\frac{r+u}{2} \left(1-\frac{r+u}{2}\right) d_s(\rho_s^0,\rho_s^1)^2.
	\end{align*}
	Since every new grid point at level $n+1$ is the midpoint of two adjacent  grid points at level $n$, this completes the induction.
	
	For an arbitrary $r\in[0,1]$, choose a sequence of $r_n \to r$. By the $W_2$-continuity of the spherical interpolation in Proposition~\ref{prop:spherical-geodesic} and the lower semicontinuity of entropy, we obtain
	\begin{align*}
		\Ent(\rho_s^r)
		&\le\liminf_{n\to\infty}\Ent(\rho_s^{r_n})\\
		&\le\lim_{n\to\infty}\left[(1-r_n)\Ent(\rho_s^0)
		+r_n\Ent(\rho_s^1)
		-\frac{r_n(1-r_n)}{2e_s}d_s(\rho_s^0,\rho_s^1)^2\right]\\
		&=(1-r)\Ent(\rho_s^0)+r\Ent(\rho_s^1)
		-\frac{r(1-r)}{2e_s}d_s(\rho_s^0,\rho_s^1)^2.
	\end{align*}
	This proves the fiberwise geodesic convexity inequality for arbitrary finite-entropy endpoints. Integrating it, using the uniform lower bound on entropy, $e_s\le e_{\max}$, and \eqref{eq:intrinsic-dist}, yields \eqref{eq:conditional-entropy-convexity}.
	
	\medskip
	\noindent\textbf{Property (iii).} Consider $\bar\gamma(\dd s,\dd\theta,\dd\vartheta) =\dd s\,\pi_s(\dd\theta,\dd\vartheta)$ from Proposition~\ref{prop:spherical-geodesic}. Since $\rho^r\in\cE$ for every $r\in[0,1]$, Lemma~\ref{lem:coupling-Taylor} applies to $\rho^r$ and $\rho^{r+h}$ with the conditional coupling given by $(X_{r,s},X_{r+h,s})_\#\pi_s$. For $h\ne0$ and $r+h\in[0,1]$, by \eqref{eq:U-Taylor} and \eqref{eq:spherical-map-increment},
	\begin{align*}
		&\left|\frac{\cU(\rho^{r+h})-\cU(\rho^r)}h
		-\int G_s^{\rho^r}(X_{r,s})\cdot
		\frac{X_{r+h,s}-X_{r,s}}h\dd\bar\gamma\right|\\
		&\qquad\le\frac{C_{R_{\max}}}{|h|}
		\int|X_{r+h,s}-X_{r,s}|^2\dd\bar\gamma
		\le C_{R_{\max}}|h|\dE(\rho^0,\rho^1)^2.
	\end{align*}
	The last quantity tends to zero as $h\to0$. By \eqref{eq:spherical-velocity} and $0\le\alpha_s\le\pi/2$,
	\[
	|\partial_rX_{r,s}(\theta,\vartheta)|
	\le\frac\pi2\bigl(|\theta-m_s|+|\vartheta-m_s|\bigr).
	\]
	This bound is square-integrable with respect to $\bar\gamma$, because both endpoint marginals satisfy the moment constraints. Dominated convergence thus gives
	\[
	\frac{X_{r+h}-X_r}{h}\longrightarrow\partial_rX_r
	\quad\text{in }L^2(\bar\gamma).
	\]
	Together with \eqref{eq:controlled-force-bound}, the previous coupling estimate proves that $r\mapsto\cU(\rho^r)$ is differentiable for $r\in(0,1)$, with one-sided derivatives at the endpoints, and
	\begin{equation}\label{eq:risk-spherical-derivative}
		\frac{\dd}{\dd r}\cU(\rho^r)
		=\int G_s^{\rho^r}(X_{r,s})\cdot\partial_rX_{r,s}\dd\bar\gamma.
	\end{equation}
	
	We next estimate the difference of the derivatives at $r,u\in[0,1]$. By Minkowski's inequality and \eqref{eq:controlled-force-law-lip} in Proposition~\ref{prop:controlled-force-regularity},
	\begin{align*}
		&\norm{G_s^{\rho^r}(X_{r,s})-G_s^{\rho^u}(X_{u,s})}_{L^2(\bar\gamma)}\\
		&\quad\le L_{\theta,R_{\max}}\norm{X_r-X_u}_{L^2(\bar\gamma)} + L_{\rho,R_{\max}}d(\rho^r,\rho^u) \norm{1+|X_r-m_s|+|X_u-m_s|}_{L^2(\bar\gamma)}.
	\end{align*}
	Since $\rho^r,\rho^u\in\cE$, we have $\norm{1+|X_r-m_s|+|X_u-m_s|}_{L^2(\bar\gamma)} \le 1+2R_{\max}$. By \eqref{eq:metric-comparison} and \eqref{eq:conditional-constant-speed}, $d(\rho^r,\rho^u)\le |r-u|\dE(\rho^0,\rho^1)$. Together with \eqref{eq:spherical-map-increment}, these estimates yield
	\begin{align*}
		&\norm{G_s^{\rho^r}(X_{r,s})-G_s^{\rho^u}(X_{u,s})}_{L^2(\bar\gamma)} \le \bigl[L_{\theta,R_{\max}}+L_{\rho,R_{\max}}(1+2R_{\max})\bigr] |r-u| \dE(\rho^0,\rho^1).
	\end{align*}
	Moreover, \eqref{eq:spherical-acceleration-L1} implies
	\begin{align*}
		\int|\partial_rX_{r,s}-\partial_uX_{u,s}|\dd\bar\gamma
		&\le\int_{\min\{r,u\}}^{\max\{r,u\}}
		\int|\partial_{aa}X_{a,s}|\dd\bar\gamma\dd a \le \frac{|r-u|}{R_{\min}}\dE(\rho^0,\rho^1)^2.
	\end{align*}
	All these integrals are well-defined by the Borel versions in Propositions~\ref{prop:spherical-geodesic} and \ref{prop:controlled-force-regularity}. Using \eqref{eq:risk-spherical-derivative}, Cauchy--Schwarz inequality, \eqref{eq:conditional-geodesic-speed-L2}, and the force bound, we obtain
	\begin{align*}
		&\left|\frac{\dd}{\dd r}\cU(\rho^r)-\frac{\dd}{\dd u}\cU(\rho^u)\right|\\
		&\quad\le\left|\int\bigl[G_s^{\rho^r}(X_{r,s})-G_s^{\rho^u}(X_{u,s})\bigr]
		\cdot\partial_rX_{r,s}\dd\bar\gamma\right|  + \left|\int G_s^{\rho^u}(X_{u,s})\cdot	(\partial_rX_{r,s}-\partial_uX_{u,s})\dd\bar\gamma\right|\\
		&\quad\le\norm{G_s^{\rho^r}(X_{r,s})-G_s^{\rho^u}(X_{u,s})}_{L^2(\bar\gamma)}
		\norm{\partial_rX_r}_{L^2(\bar\gamma)} + M_{R_{\max}}\int|\partial_rX_{r,s}-\partial_uX_{u,s}|\dd\bar\gamma\\
		&\quad\le\left[L_{\theta,R_{\max}}+L_{\rho,R_{\max}}(1+2R_{\max})
		+\frac{M_{R_{\max}}}{R_{\min}}\right]|r-u|\dE(\rho^0,\rho^1)^2\\
		&\quad=\kappa|r-u|\dE(\rho^0,\rho^1)^2.
	\end{align*}
	In particular, for $r>u$,
	\[
	\frac{\dd}{\dd r}\cU(\rho^r)-\frac{\dd}{\dd u}\cU(\rho^u)
	\ge-\kappa(r-u)\dE(\rho^0,\rho^1)^2.
	\]
	Hence the derivative of $r\mapsto\cU(\rho^r)+(\kappa/2)r^2\dE(\rho^0,\rho^1)^2$ is nondecreasing, so this function is convex. Then
	\begin{align*}
		\cU(\rho^r)+\frac{\kappa}2r^2\dE(\rho^0,\rho^1)^2
		&\le(1-r)\cU(\rho^0)+r\cU(\rho^1)
		+\frac{\kappa}2r\dE(\rho^0,\rho^1)^2.
	\end{align*}
	This is exactly \eqref{eq:risk-geodesic-convexity} after rearrangement.
\end{proof}

\begin{proof}[{\bf Proof of Theorem \ref{thm:minimizer}}]
	To use Lemma~\ref{lem:energy-basic}, we multiply \eqref{eq:conditional-entropy-convexity} by $\beta$ and add \eqref{eq:risk-geodesic-convexity}. Consider finite-energy endpoints $\rho^0$ and $\rho^1$ and a spherical conditional geodesic $(\rho^r)_{r\in[0,1]}$ from Proposition~\ref{prop:spherical-geodesic}. Then
	\begin{equation}\label{eq:J-geodesic-convexity}
		\cJ_\beta(\rho^r)\le(1-r)\cJ_\beta(\rho^0)+r\cJ_\beta(\rho^1)
		-\frac\lambda2r(1-r)\dE(\rho^0,\rho^1)^2.
	\end{equation}
	In particular, $\cJ_\beta(\rho^r)<\infty$ for every $r\in[0,1]$.
	
	\medskip
	\noindent\textbf{Property (i).} Lemma~\ref{lem:energy-basic} shows that $\inf_{\rho\in\cE}\cJ_\beta(\rho)=J_*\in\R$. Choose a minimizing sequence $(\rho^n)_{n\ge1}\subset\Dom(\cJ_\beta)$ such that $\cJ_\beta(\rho^n)\to J_*$. For any $n,m\ge1$, let $\rho_{n,m}^{1/2}$ denote the midpoint of a spherical conditional geodesic from $\rho^n$ to $\rho^m$ provided by Proposition~\ref{prop:spherical-geodesic}. By \eqref{eq:J-geodesic-convexity},
	\[
	J_*\le\cJ_\beta(\rho_{n,m}^{1/2})
	\le\frac12\cJ_\beta(\rho^n)+\frac12\cJ_\beta(\rho^m)
	-\frac\lambda8\dE(\rho^n,\rho^m)^2.
	\]
	Rearranging and using $\lambda>0$, we have
	\[
	\dE(\rho^n,\rho^m)^2\le\frac4\lambda
	\bigl[\cJ_\beta(\rho^n)-J_*+\cJ_\beta(\rho^m)-J_*\bigr]
	\longrightarrow0\quad\text{as }n,m\to\infty.
	\]
	Hence the sequence is $\dE$-Cauchy. By completeness of $(\cE,\dE)$ in Proposition~\ref{prop:geometry}, there is $\rho_*\in\cE$ such that $\dE(\rho^n,\rho_*)\to0$. Lower semicontinuity from Lemma~\ref{lem:energy-basic} gives
	\[
	J_*\le\cJ_\beta(\rho_*)\le\liminf_{n\to\infty}\cJ_\beta(\rho^n)=J_*.
	\]
	Therefore $\rho_*$ is a minimizer. Since $\cU(\rho_*)\in\R$ and $\beta>0$, we obtain $\Hcal(\rho_*)\in\R$.
	
	We prove \eqref{eq:energy-distance-bound}, which also yields uniqueness. For $\rho\in\Dom(\cJ_\beta)$, consider a spherical conditional geodesic $\rho^r$ from $\rho_*$ to $\rho$. Minimality of $\rho_*$ and \eqref{eq:J-geodesic-convexity} give, for $0<r<1$,
	\[
	J_*\le\cJ_\beta(\rho^r)\le(1-r)J_*+r\cJ_\beta(\rho)
	-\frac\lambda2r(1-r)\dE(\rho,\rho_*)^2.
	\]
	Subtracting $(1-r)J_*$ and dividing by $r$ yields
	\[
	\cJ_\beta(\rho)-J_*\ge\frac\lambda2(1-r)\dE(\rho,\rho_*)^2.
	\]
	Letting $r\downarrow0$ proves \eqref{eq:energy-distance-bound}. The inequality also holds trivially for $\rho\notin\Dom(\cJ_\beta)$. If $\rho$ is another minimizer, then $0\ge(\lambda/2)\dE(\rho,\rho_*)^2$, so $\rho=\rho_*$.
	
	\medskip
	\noindent\textbf{Property (ii).} If $\rho=\rho_*$ or $\Slope(\rho)=+\infty$, then \eqref{eq:metric-PL} holds immediately. Suppose otherwise, and let $\rho^r$ be a spherical conditional geodesic from $\rho$ to $\rho_*$. By \eqref{eq:conditional-constant-speed},
	\[
	\dE(\rho,\rho^r)=r\dE(\rho,\rho_*)>0,\qquad 0<r\le1.
	\]
	Using \eqref{eq:J-geodesic-convexity} again gives
	\begin{align*}
		\cJ_\beta(\rho)-J_*
		&\le\frac{\cJ_\beta(\rho)-\cJ_\beta(\rho^r)}r
		-\frac\lambda2(1-r)\dE(\rho,\rho_*)^2\\
		&\le\frac{(\cJ_\beta(\rho)-\cJ_\beta(\rho^r))_+}{\dE(\rho,\rho^r)}
		\dE(\rho,\rho_*)-\frac\lambda2(1-r)\dE(\rho,\rho_*)^2.
	\end{align*}
	Taking the limit superior as $r\downarrow0$ and using the local-slope definition \eqref{eq:local-slope-definition}, we obtain
	\begin{align*}
		\cJ_\beta(\rho)-J_*
		&\le\Slope(\rho)\dE(\rho,\rho_*)-\frac\lambda2\dE(\rho,\rho_*)^2\\
		&=\frac{\Slope(\rho)^2}{2\lambda}
		-\frac\lambda2\left(\dE(\rho,\rho_*)-\frac{\Slope(\rho)}\lambda\right)^2
		\le\frac{\Slope(\rho)^2}{2\lambda}.
	\end{align*}
	This proves \eqref{eq:metric-PL}. When the integrated Fisher information is finite, the projected-force expression follows from \eqref{eq:local-slope-equality} in Theorem~\ref{thm:local-slope}.
	
	Moreover, $(\cE,\dE)$ is complete by Proposition~\ref{prop:geometry}, $\cJ_\beta$ is proper and lower semicontinuous by Lemma~\ref{lem:energy-basic}, and \eqref{eq:J-geodesic-convexity} along a spherical conditional geodesic for every pair of finite-energy laws implies Assumption~2.4.5 of \citet{AGS}. Hence their Corollary~2.4.10 shows that $\Slope$ is a strong upper gradient of $\cJ_\beta$.
	
	\medskip
	\noindent\textbf{Property (iii).} Fix $T>t_0$. Theorem~\ref{thm:fp_wellposedness} gives $\rho_t\in\cE$ for all $t\in[0,T]$. Since $\cU$ is finite on $\cE$ and $\beta>0$, the assumption $\cJ_\beta(\rho_{t_0})<\infty$ implies $\Hcal(\rho_{t_0})\in\R$. By \eqref{eq:conditional-Fisher-bound} and \eqref{eq:FP-local-quadratic-action} in the same theorem,
	\[
	\int_{t_0}^T\int_I\Ical(f_{t,s})\dd s\dd t<\infty,
	\qquad\int_{t_0}^T\norm{v_t}_{L^2(\rho_t)}^2\dd t<\infty.
	\]
	By the local $AC^2$ property and \eqref{eq:FP-speed-identity}, for $t_0<a<b\le T$,
	\[
	\dE(\rho_a,\rho_b)\le\int_a^b\norm{v_t}_{L^2(\rho_t)}\dd t.
	\]
	By $\dE$-continuity (from $d$-continuity and \eqref{eq:metric-comparison}), the same estimate holds for $a=t_0$, including $t_0=0$. Thus $\rho\in AC^2([t_0,T];(\cE,\dE))$ and also $\rho\in AC^2([t_0,T];(\cE,d))$. In particular, $\int_I\Ical(f_{t,s})\dd s<\infty$ for a.e. $t$. The fixed-law weak score in Theorem~\ref{thm:local-slope} agrees with $\xi_t$ in $L^2(\rho_t)$ at these times, since both are identified by $\nabla f_{t,s}=f_{t,s}\xi_{t,s}$ for a.e. $s$. The velocity formula \eqref{eq:negative-projected-gradient-velocity}, the metric-speed identity \eqref{eq:FP-speed-identity}, and the local-slope identity \eqref{eq:local-slope-equality} therefore give, for a.e. $t\in(t_0,T)$,
	\begin{equation}\label{eq:convergence-speed-slope}
		|\dot\rho_t|_{\dE}=\norm{v_t}_{L^2(\rho_t)}
		=\norm{\Pi_{\rho_t}(G^{\rho_t}+\beta\xi_t)}_{\rho_t}
		=\Slope(\rho_t).
	\end{equation}
	Moreover, Theorem~\ref{thm:energy-dissipation} gives absolute continuity of $t\mapsto\cJ_\beta(\rho_t)$ on $[t_0,T]$ and, by \eqref{eq:conditional-energy-identity},
	\begin{equation}\label{eq:convergence-differential-identity}
		\frac{\dd}{\dd t}\cJ_\beta(\rho_t)
		=-\norm{\Pi_{\rho_t}(G^{\rho_t}+\beta\xi_t)}_{\rho_t}^2
		=-\Slope(\rho_t)^2\quad\text{for a.e. }t\in(t_0,T).
	\end{equation}
	Using \eqref{eq:metric-PL}, we obtain
	\[
	\frac{\dd}{\dd t}(\cJ_\beta(\rho_t)-J_*)
	\le-2\lambda(\cJ_\beta(\rho_t)-J_*)
	\quad\text{for a.e. }t\in(t_0,T).
	\]
	By the product rule for absolutely continuous functions,
	\begin{align*}
		\frac{\dd}{\dd t}\left[e^{2\lambda(t-t_0)}
		\bigl(\cJ_\beta(\rho_t)-J_*\bigr)\right]
		&=e^{2\lambda(t-t_0)}\left[
		2\lambda\bigl(\cJ_\beta(\rho_t)-J_*\bigr)
		+\frac{\dd}{\dd t}\cJ_\beta(\rho_t)\right]\le0
	\end{align*}
	for a.e. $t\in(t_0,T)$. Integrating from $t_0$ to $t$ proves \eqref{eq:limit_energy_decay} for every $t\in[t_0,T]$. Then \eqref{eq:energy-distance-bound} gives
	\begin{align*}
		\dE(\rho_t,\rho_*)^2
		&\le\frac2\lambda\bigl(\cJ_\beta(\rho_t)-J_*\bigr) \le \frac2\lambda e^{-2\lambda(t-t_0)} \bigl(\cJ_\beta(\rho_{t_0})-J_*\bigr).
	\end{align*}
	Taking square roots proves \eqref{eq:limit_distance_decay}.
	
	Finally, for $t_0\le a\le b\le T$, absolute continuity and \eqref{eq:convergence-differential-identity} give
	\begin{align*}
		\cJ_\beta(\rho_a)-\cJ_\beta(\rho_b)
		&=\int_a^b\Slope(\rho_t)^2\dd t = \frac12\int_a^b|\dot\rho_t|_{\dE}^2\dd t +\frac12\int_a^b\Slope(\rho_t)^2\dd t,
	\end{align*}
	where \eqref{eq:convergence-speed-slope} is used in the last equality. This is \eqref{eq:metric-EDE}. Together with Property~(ii) and the $AC^2$ property on $[t_0,T]$, it shows that $\rho$ is a curve of maximal slope for $\cJ_\beta$ with respect to $\Slope$ in the sense of \citet[Definition~1.3.2 and Remark~1.3.3]{AGS}. Since $T>t_0$ was arbitrary and the finite-horizon solutions agree by uniqueness, the assertions hold on the whole time interval $[t_0,\infty)$.
\end{proof}

\section{Proofs of Section \ref{sec:NNs}}

We first record a common argument that will be used in the three proofs. Suppose that $F_s$ is jointly $C^2$ in $(z,\theta)$ outside a Borel null set $N_F\subset I$, and that the measurability and global growth requirements of Assumption~\ref{ass:controlled-derivatives} (i)--(ii) hold. It suffices to verify that, for every $K>0$, all $s\in I\setminus N_F$, all $|z|\le K$, and all $\theta\in\Theta$, the following five estimates hold with a finite constant $C_K$ independent of $s,z,\theta$:
\begin{align}
	\norm{D_zF_s(z,\theta)}&\le C_K(1+|\theta|), & \norm{D_z^2F_s(z,\theta)}&\le C_K(1+|\theta|^2), \label{eq:model-state-derivatives}\\
	\norm{D_\theta F_s(z,\theta)}&\le C_K, & \norm{D_\theta^2F_s(z,\theta)}&\le C_K, \label{eq:model-parameter-derivatives}\\
	\norm{D_zD_\theta F_s(z,\theta)}&\le C_K(1+|\theta|). \label{eq:model-mixed-derivative}
\end{align}
Here the norms of derivatives are the induced operator norms, including the bilinear operator norms for second derivatives. The first estimate in \eqref{eq:model-state-derivatives} yields \eqref{eq:DzF-local-growth}, since $1+|\theta|\le 2(1+|\theta|^2)$, with $\lambda_K(s)=2C_K$. For $|z|,|z'|\le K$, the fundamental theorem of calculus along the state segment gives
\begin{align*}
	\norm{D_zF_s(z,\theta)-D_zF_s(z',\theta)}&\le\int_0^1\norm{D_z^2F_s(z'+u(z-z'),\theta)}|z-z'|\dd u\\
	&\le C_K(1+|\theta|^2)|z-z'|,\\
	\norm{D_\theta F_s(z,\theta)-D_\theta F_s(z',\theta)}&\le\int_0^1\norm{D_zD_\theta F_s(z'+u(z-z'),\theta)}|z-z'|\dd u\\
	&\le C_K(1+|\theta|)|z-z'|.
\end{align*}
These are \eqref{eq:DzF-state-Lipschitz} and \eqref{eq:DthetaF-state-Lipschitz}. Similarly, integrating the parameter derivatives along the segment from $\vartheta$ to $\theta$, and using $D_\theta D_zF_s=D_zD_\theta F_s$ with the corresponding order of arguments and $|\vartheta+u(\theta-\vartheta)|\le |\theta|+|\vartheta|$, we obtain
\begin{align*}
	|F_s(z,\theta)-F_s(z,\vartheta)|&\le C_K|\theta-\vartheta|,\\
	\norm{D_zF_s(z,\theta)-D_zF_s(z,\vartheta)}&\le C_K(1+|\theta|+|\vartheta|)|\theta-\vartheta|,\\
	\norm{D_\theta F_s(z,\theta)-D_\theta F_s(z,\vartheta)}&\le C_K|\theta-\vartheta|.
\end{align*}
These estimates imply \eqref{eq:F-parameter-Lipschitz}, \eqref{eq:DzF-parameter-Lipschitz}, and \eqref{eq:DthetaF-theta-Lipschitz}. The first estimate in \eqref{eq:model-parameter-derivatives} is precisely \eqref{eq:DthetaF-bound-minimal}. Thus we may choose $\gamma_K=\chi_K=\zeta_K=C_K$ as constant functions on $I$, which belong to the required $L^2(I)$ or $L^1(I)$ spaces, and $A_{0,K}=A_{1,K}=D_{0,K}=D_{1,K}=C_K$. The case $K=0$ follows by taking the constants for $K=1$. Finally, if each terminal loss $\ell_j$ is $C^1$ with locally Lipschitz gradient, then Assumption~\ref{ass:controlled-derivatives} (iv) holds, and \eqref{eq:loss-gradient-Lipschitz} follows from local Lipschitz continuity on the compact state ball and the finiteness of the number of samples. We will use this argument below without repeating the mean-value estimates.

\begin{proof}[{\bf Proof of Proposition \ref{prop:model-attention}}]
	The residual field is $C^2$ in $(Z,\theta)$ and independent of $s$, so the measurability and differentiability conditions in Assumption~\ref{ass:controlled-derivatives} (i) hold with $N_F=\varnothing$. The conditions on the losses verify Assumption~\ref{ass:controlled-derivatives} (iv) and \eqref{eq:loss-gradient-Lipschitz}. Moreover, $\alpha_{ik}\ge0$ and $\sum_k\alpha_{ik}=1$, so
	\[
	|c_i(Z,Q,q)|\le\max_{1\le k\le N}|z_k|\le|Z|,\qquad |F(Z,\theta)|^2=\sum_{i=1}^N|V(r)c_i|^2\le Nv_0^2|Z|^2.
	\]
	This proves \eqref{eq:F-global-growth} with $\alpha_0=0$ and $\alpha_1=\sqrt N v_0$.
	
	We next prove \eqref{eq:model-state-derivatives}--\eqref{eq:model-mixed-derivative}. Fix $|Z|\le K$, state directions $H=(h_1,\ldots,h_N)$ and $K'=(k_1,\ldots,k_N)$, and parameter directions $\eta=(\eta_Q,\eta_q,\eta_r)$ and $\xi=(\xi_Q,\xi_q,\xi_r)$. All state and parameter norms are Euclidean product norms, using the Frobenius norm for matrix parameters. Differentiating the attention scores gives
	\begin{align*}
		D_Zu_{ik}[H]&=\ip{Qh_i}{z_k}+\ip{Qz_i+q}{h_k},\\
		D_Z^2u_{ik}[H,K']&=\ip{Qh_i}{k_k}+\ip{Qk_i}{h_k},\\
		D_\theta u_{ik}[\eta]&=\ip{\eta_Qz_i+\eta_q}{z_k},\qquad D_\theta^2u_{ik}[\eta,\xi]=0,\\
		D_ZD_\theta u_{ik}[H,\eta]&=\ip{\eta_Qh_i}{z_k}+\ip{\eta_Qz_i+\eta_q}{h_k}.
	\end{align*}
	As $|z_i|\le K$ and $|h_i|\le|H|$, these formulas yield, with $u_i=(u_{i1},\ldots,u_{iN})$,
	\begin{align*}
		\norm{D_Zu_i[H]}_\infty&\le(2K\norm Q_F+|q|)|H|,\\
		\norm{D_Z^2u_i[H,K']}_\infty&\le 2\norm Q_F|H||K'|,\\
		\norm{D_\theta u_i[\eta]}_\infty&\le K(K\norm{\eta_Q}_F+|\eta_q|)\le a_K(\norm{\eta_Q}_F^2+|\eta_q|^2)^{1/2},\\
		\norm{D_ZD_\theta u_i[H,\eta]}_\infty&\le(2K\norm{\eta_Q}_F+|\eta_q|)|H|\le g_K|\eta||H|,
	\end{align*}
	where, for these estimates, we use the constants $a_K=K\sqrt{K^2+1}$, $g_K=\sqrt{4K^2+1}$ and the quantity $\beta_K(\theta)=2K\norm Q_F+|q|\le g_K|\theta|$.
	
	Write $\sigma(u)=\operatorname{softmax}(u)$ for $u\in\R^N$. For directions $h,k\in\R^N$, let $\bar h=\sum_\ell\sigma_\ell(u)h_\ell$ and $\bar k=\sum_\ell\sigma_\ell(u)k_\ell$. Direct differentiation of the softmax quotient gives
	\begin{align*}
		D\sigma_j(u)[h]&=\sigma_j(u)(h_j-\bar h),\\
		D^2\sigma_j(u)[h,k]&=\sigma_j(u)\left[(h_j-\bar h)(k_j-\bar k)-\sum_{\ell=1}^N\sigma_\ell(u)(h_\ell-\bar h)(k_\ell-\bar k)\right].
	\end{align*}
	Since $|h_j-\bar h|\le2\norm h_\infty$ and $|k_j-\bar k|\le2\norm k_\infty$, we obtain
	\begin{equation}\label{eq:section2-softmax-l1}
		\sum_{j=1}^N|D\sigma_j(u)[h]|\le2\norm h_\infty,\qquad \sum_{j=1}^N|D^2\sigma_j(u)[h,k]|\le8\norm h_\infty\norm k_\infty.
	\end{equation}
	Using $\alpha_{ik}=\sigma_k(u_i)$ and the product and chain rules, we have
	\begin{align*}
		D_Zc_i[H]&=\sum_{k=1}^N\bigl(D\sigma_k(u_i)[D_Zu_i[H]]z_k+\alpha_{ik}h_k\bigr),\\
		D_\theta c_i[\eta]&=\sum_{k=1}^N D\sigma_k(u_i)[D_\theta u_i[\eta]]z_k,\\
		D_Z^2c_i[H,K']&=\sum_{k=1}^N\bigl(D^2\sigma_k(u_i)[D_Zu_i[H],D_Zu_i[K']]z_k + D\sigma_k(u_i)[D_Z^2u_i[H,K']]z_k\\
		&\qquad+D\sigma_k(u_i)[D_Zu_i[H]]k_k+D\sigma_k(u_i)[D_Zu_i[K']]h_k\bigr),\\
		D_\theta^2c_i[\eta,\xi]&=\sum_{k=1}^N D^2\sigma_k(u_i)[D_\theta u_i[\eta],D_\theta u_i[\xi]]z_k,\\
		D_ZD_\theta c_i[H,\eta]&=\sum_{k=1}^N\bigl(D^2\sigma_k(u_i)[D_Zu_i[H],D_\theta u_i[\eta]]z_k\\
		&\qquad+D\sigma_k(u_i)[D_ZD_\theta u_i[H,\eta]]z_k+D\sigma_k(u_i)[D_\theta u_i[\eta]]h_k\bigr).
	\end{align*}
	Combining the score bounds with \eqref{eq:section2-softmax-l1} and $\max_k|z_k|\le K$, we obtain the following estimates term by term in the same order:
	\begin{align*}
		|D_Zc_i[H]|&\le(2K\beta_K(\theta)+1)|H|,\\
		|D_\theta c_i[\eta]|&\le2Ka_K(\norm{\eta_Q}_F^2+|\eta_q|^2)^{1/2},\\
		|D_Z^2c_i[H,K']|&\le\bigl(8K\beta_K(\theta)^2+4K\norm Q_F+4\beta_K(\theta)\bigr)|H||K'|,\\
		|D_\theta^2c_i[\eta,\xi]|&\le8Ka_K^2|\eta||\xi|,\\
		|D_ZD_\theta c_i[H,\eta]|&\le\bigl(8K\beta_K(\theta)a_K+2Kg_K+2a_K\bigr)|H||\eta|.
	\end{align*}
	For example, in the third inequality the two terms involving $D\sigma_k(u_i)[D_Zu_i[\cdot]]$ each contribute at most $2\beta_K(\theta)|H||K'|$, while the term involving $D_Z^2u_i[H,K']$ contributes at most $4K\norm Q_F|H||K'|$. No moment of order higher than two is needed for the resulting bounds.
	
	Finally, differentiating $F_i=V(r)c_i$ gives
	\begin{align*}
		D_ZF_i[H]&=V(r)D_Zc_i[H],\\
		D_Z^2F_i[H,K']&=V(r)D_Z^2c_i[H,K'],\\
		D_\theta F_i[\eta]&=DV(r)[\eta_r]c_i+V(r)D_\theta c_i[\eta],\\
		D_\theta^2F_i[\eta,\xi]&=D^2V(r)[\eta_r,\xi_r]c_i+DV(r)[\eta_r]D_\theta c_i[\xi] + DV(r)[\xi_r]D_\theta c_i[\eta]+V(r)D_\theta^2c_i[\eta,\xi], \\
		D_ZD_\theta F_i[H,\eta]&=DV(r)[\eta_r]D_Zc_i[H]+V(r)D_ZD_\theta c_i[H,\eta].
	\end{align*}
	By Cauchy--Schwarz,
	\[
	\norm{\eta_r}_F(\norm{\xi_Q}_F^2+|\xi_q|^2)^{1/2}+\norm{\xi_r}_F(\norm{\eta_Q}_F^2+|\eta_q|^2)^{1/2}\le|\eta||\xi|.
	\]
	Thus the two mixed terms involving $DV$ in $D_\theta^2F_i$ together have norm at most $2v_1Ka_K|\eta||\xi|$. Substituting the preceding context estimates and \eqref{eq:section2-bounded-value-map} gives the operator-norm bounds
	\begin{align*}
		\norm{D_ZF_i}&\le v_0(1+2K\beta_K(\theta)),\\
		\norm{D_Z^2F_i}&\le v_0(8K\beta_K(\theta)^2+4K\norm Q_F+4\beta_K(\theta)),\\
		\norm{D_\theta F_i}&\le K(v_1+2v_0a_K),\\
		\norm{D_\theta^2F_i}&\le K(v_2+2v_1a_K+8v_0a_K^2),\\
		\norm{D_ZD_\theta F_i}&\le v_1(1+2K\beta_K(\theta))+v_0(8K\beta_K(\theta)a_K+2Kg_K+2a_K).
	\end{align*}
	Since $\beta_K(\theta)\le g_K|\theta|$ and $\norm Q_F\le|\theta|$, these bounds have exactly the growth orders required in \eqref{eq:model-state-derivatives}--\eqref{eq:model-mixed-derivative}. Stacking the $N$ components multiplies each bound by at most $\sqrt N$, so all five estimates hold for $F$. The common argument at the beginning of this section now verifies Assumption~\ref{ass:controlled-derivatives} (iii), the first three inequalities in Assumption~\ref{ass:stability}, and all of Assumption~\ref{ass:force}. This completes the proof.
\end{proof}

\begin{proof}[{\bf Proof of Proposition \ref{prop:model-additive}}]
	We first justify the common full-measure set needed in the assumptions. After redefining $\psi_s$ as zero on the exceptional Borel null set for the $C^2$ property, $(s,x)\mapsto\psi_s(x)$ is jointly Borel by the Carathéodory measurability property. Its first and second derivatives are jointly Borel. The supremum over each closed ball in \eqref{eq:section2-psi-local-C2} can be taken over a countable dense set by continuity in $x$, and is therefore Borel. Taking the union of the exceptional null sets for \eqref{eq:section2-psi-local-C2} at integer radii and the exceptional set for \eqref{eq:section2-psi-global-growth}, we obtain a single Borel null set $N_F$ independent of $(x,y,a)$. All estimates below hold for every $s\in I\setminus N_F$. Formula \eqref{eq:section2-additive-F} and the Borel spatial derivatives of $\psi_s$ give Assumption~\ref{ass:controlled-derivatives} (i). Also, $\nabla\ell_j(x,y)=(0,y-y_j)$ is globally $1$-Lipschitz, verifying Assumption~\ref{ass:controlled-derivatives} (iv) and \eqref{eq:loss-gradient-Lipschitz} with $H_{\ell,K}=1$.
	
	By the mean-value theorem and \eqref{eq:section2-psi-global-growth},
	\begin{align*}
		|F_s(Z,a)|&=|\phi(a\cdot\psi_s(x))|\le|\phi(0)|+L_\phi|a||\psi_s(x)|\\
		&\le|\phi(0)|+L_\phi|a|(\beta_0(s)+\beta_1(s)|x|)\\
		&\le(1+|a|^2)\bigl(|\phi(0)|+L_\phi\beta_0(s)+L_\phi\beta_1(s)|Z|\bigr).
	\end{align*}
	This verifies \eqref{eq:F-global-growth} with $\alpha_0(s)=|\phi(0)|+L_\phi\beta_0(s)$ and $\alpha_1(s)=L_\phi\beta_1(s)$, both in $L^1(I)$.
	
	Fix $|Z|\le K$ and denote by $C_{\psi,K}$ a finite uniform bound in \eqref{eq:section2-psi-local-C2} on $I\setminus N_F$, using the next integer radius if necessary. Write $\tau=a\cdot\psi_s(x)$. For state directions $h=(h_x,h_y)$ and $k=(k_x,k_y)$ and parameter directions $\eta,\xi\in\R^p$, differentiation of \eqref{eq:section2-additive-F} gives
	\begin{align*}
		D_ZF_s(Z,a)[h]&=\bigl(0,\phi'(\tau)a\cdot D\psi_s(x)h_x\bigr),\\
		D_Z^2F_s(Z,a)[h,k]&=\bigl(0,\phi''(\tau)(a\cdot D\psi_s(x)h_x)(a\cdot D\psi_s(x)k_x) +  \phi'(\tau)a\cdot D^2\psi_s(x)[h_x,k_x]\bigr),\\
		D_aF_s(Z,a)[\eta]&=\bigl(0,\phi'(\tau)\eta\cdot\psi_s(x)\bigr),\\
		D_a^2F_s(Z,a)[\eta,\xi]&=\bigl(0,\phi''(\tau)(\eta\cdot\psi_s(x))(\xi\cdot\psi_s(x))\bigr),\\
		D_ZD_aF_s(Z,a)[h,\eta]&=\bigl(0,\phi''(\tau)(a\cdot D\psi_s(x)h_x)(\eta\cdot\psi_s(x)) + \phi'(\tau)\eta\cdot D\psi_s(x)h_x\bigr).
	\end{align*}
	Since $|h_x|\le|h|$, $|k_x|\le|k|$, and each of $|\psi_s(x)|$, $\norm{D\psi_s(x)}$, and $\norm{D^2\psi_s(x)}$ is bounded by $C_{\psi,K}$, taking the norms gives
	\begin{align*}
		\norm{D_ZF_s(Z,a)}&\le L_\phi C_{\psi,K}|a|,\\
		\norm{D_Z^2F_s(Z,a)}&\le H_\phi C_{\psi,K}^2|a|^2+L_\phi C_{\psi,K}|a|,\\
		\norm{D_aF_s(Z,a)}&\le L_\phi C_{\psi,K},\\
		\norm{D_a^2F_s(Z,a)}&\le H_\phi C_{\psi,K}^2,\\
		\norm{D_ZD_aF_s(Z,a)}&\le H_\phi C_{\psi,K}^2|a|+L_\phi C_{\psi,K}.
	\end{align*}
	These are precisely \eqref{eq:model-state-derivatives}--\eqref{eq:model-mixed-derivative} with $\theta=a$ after increasing $C_K$ if necessary. The common argument therefore verifies Assumption~\ref{ass:controlled-derivatives} (iii), the remaining inequalities in Assumption~\ref{ass:stability}, and Assumption~\ref{ass:force}.
	
	Finally, the first component of the forward equation \eqref{eq:controlled-ode} stays equal to $x_j$. Its second component at depth one is $\int_0^1\int_\Theta\phi(a\cdot\psi_s(x_j))\rho_s(\dd a)\dd s$. Thus the risk functional \eqref{eq:controlled-risk} in this example is exactly the squared-loss risk of the additive model,
	\[
	\cU(\rho)=\frac1{2n}\sum_{j=1}^n\left|\int_0^1\int_\Theta\phi(a\cdot\psi_s(x_j))\rho_s(\dd a)\dd s-y_j\right|^2.
	\]
	This completes the proof.
\end{proof}

\begin{proof}[{\bf Proof of Proposition \ref{prop:model-smooth-relu}}]
	Let $N_F=\{s\in I:\norm{O_s}_{\mathrm{op}}>O_*\}$, which is Borel and null. For $s\in I\setminus N_F$, the residual field is $C^2$ in $(x,A)$ and its first derivatives are jointly Borel, since $s\mapsto O_s$ is Borel. This gives Assumption~\ref{ass:controlled-derivatives} (i), and the conditions on the losses give Assumption~\ref{ass:controlled-derivatives} (iv) and \eqref{eq:loss-gradient-Lipschitz}.
	
	By the componentwise mean-value theorem and \eqref{eq:section2-relu-activation},
	\begin{align*}
		|F_s(x,A)|&\le O_*|\phi(A\bar x)|\le O_*\bigl(c_\phi\sqrt h+L_\phi|A\bar x|\bigr)\\
		&\le O_*\bigl(c_\phi\sqrt h+L_\phi\norm A_F(1+|x|)\bigr)\\
		&\le (1+\norm A_F^2)\bigl(O_*(c_\phi\sqrt h+L_\phi)+O_*L_\phi|x|\bigr).
	\end{align*}
	Thus \eqref{eq:F-global-growth} holds with $\alpha_0=O_*(c_\phi\sqrt h+L_\phi)$ and $\alpha_1=O_*L_\phi$. In particular, boundedness of the activation itself is not required.
	
	For state directions $u,v\in\R^d$, write $\bar u=(u,0)$ and $\bar v=(v,0)$, and let $H,K'\in\R^{h\times(d+1)}$ be parameter directions. With $\odot$ denoting the componentwise product, direct differentiation gives
	\begin{align*}
		D_xF_s(x,A)[u]&=O_s\bigl(\phi'(A\bar x)\odot A\bar u\bigr),\\
		D_x^2F_s(x,A)[u,v]&=O_s\bigl(\phi''(A\bar x)\odot A\bar u\odot A\bar v\bigr),\\
		D_AF_s(x,A)[H]&=O_s\bigl(\phi'(A\bar x)\odot H\bar x\bigr),\\
		D_A^2F_s(x,A)[H,K']&=O_s\bigl(\phi''(A\bar x)\odot H\bar x\odot K'\bar x\bigr),\\
		D_xD_AF_s(x,A)[u,H]&=O_s\bigl(\phi''(A\bar x)\odot A\bar u\odot H\bar x+\phi'(A\bar x)\odot H\bar u\bigr).
	\end{align*}
	For $|x|\le K$ we have $|\bar x|\le\sqrt{K^2+1}$, and $|\bar u|=|u|$. Using $|a\odot b|\le|a||b|$ for Euclidean vectors, $\norm A_{\mathrm{op}}\le\norm A_F$, and \eqref{eq:section2-relu-activation}, we obtain, for example,
	\begin{align*}
		|D_xD_AF_s(x,A)[u,H]|&\le O_*\bigl(H_\phi|A\bar u||H\bar x|+L_\phi|H\bar u|\bigr)\\
		&\le O_*\bigl(H_\phi\norm A_F\sqrt{K^2+1}+L_\phi\bigr)|u|\norm H_F.
	\end{align*}
	The same estimates in the other four derivative formulas yield
	\begin{align*}
		\norm{D_xF_s(x,A)}&\le O_*L_\phi\norm A_F,\\
		\norm{D_x^2F_s(x,A)}&\le O_*H_\phi\norm A_F^2,\\
		\norm{D_AF_s(x,A)}&\le O_*L_\phi\sqrt{K^2+1},\\
		\norm{D_A^2F_s(x,A)}&\le O_*H_\phi(K^2+1),\\
		\norm{D_xD_AF_s(x,A)}&\le O_*\bigl(H_\phi\norm A_F\sqrt{K^2+1}+L_\phi\bigr).
	\end{align*}
	Hence \eqref{eq:model-state-derivatives}--\eqref{eq:model-mixed-derivative} hold with $\theta=A$. The common argument verifies Assumption~\ref{ass:controlled-derivatives} (iii), the remaining inequalities in Assumption~\ref{ass:stability}, and Assumption~\ref{ass:force}. Notice that the estimates are global in the particle parameter $A$; in particular, neither bounded weights nor bounded biases are assumed. The state bound is supplied by Theorem~\ref{thm:forward-adjoint-wellposedness}. This completes the proof.
\end{proof}

\addtocontents{toc}{\protect\setcounter{tocdepth}{1}}
\end{document}